%% file: main.tex
\documentclass[11pt]{article}

\PassOptionsToPackage{dvipsnames}{xcolor}  %
\usepackage[preprint]{acl}

\usepackage{amsmath, amssymb}
\usepackage{graphicx}
\usepackage{iftex}
\ifXeTeX                     %
  \usepackage{fontspec}
\else
  \usepackage{times}         %
  \usepackage{latexsym}
  \usepackage[T1]{fontenc}
  \usepackage[utf8]{inputenc}
  \usepackage{inconsolata}
\fi
\usepackage{microtype}
\usepackage{float}           %
\usepackage{booktabs}        %
\usepackage{subcaption}
\usepackage{tikz}                  %
\usetikzlibrary{arrows.meta,calc,positioning}

\title{Cross Encoders for Natural Logic: Data and Models}
\author{
  Maximilian Petrowitsch\thanks{Corresponding author: mpetrowi@uwo.ca} \\
  Western University
  \And
  David Bourget\thanks{Joint last authors, listed alphabetically.} \\
  Western University
  \And
  Krzysztof Kapulkin\footnotemark[2] \\
  Vanderbilt University \\
  Western University
}

\input{abbreviations}

\begin{document}

\maketitle

\begin{abstract}
\input{abstract}
\end{abstract}

\input{styles}

\input{introduction}
\input{background}
\input{datasets}
\input{model_architectures}
\input{results}

\input{applications}
\input{conclusion}
\input{limitations}

\section*{Author Contributions}
MP led the project, developed the research questions, built the datasets and the annotation pipeline with large language models, designed, trained and evaluated the models, ran the experiments and analyses, and wrote the paper. DB and KK supervised the project, gave high-level feedback on its direction and results, and commented on drafts of the paper.

\section*{AI Statement}
AI tools were used to assist with writing and coding during the development of this project. All outputs were reviewed, tested, and edited by the authors.

\bibliography{bibliography}

\input{appendix}

\end{document}

%% file: abbreviations.tex
\newcommand{\eqv}{\equiv}                          %
\newcommand{\fwd}{\sqsubset}                       %
\newcommand{\rev}{\sqsupset}                       %
\newcommand{\nega}{\mathbin{\hat{}}}                %
\newcommand{\alt}{\mid}                            %
\newcommand{\cov}{\mathbin{\smallsmile}}           %
\newcommand{\ind}{\mathbin{\#}}                    %
\newcommand{\prim}[1]{\text{\normalfont\textsc{#1}}}
\newcommand{\pfwd}{\prim{fwd}}
\newcommand{\prev}{\prim{rev}}
\newcommand{\pexc}{\prim{exc}}
\newcommand{\pexh}{\prim{exh}}

%% file: abstract.tex
Natural language inference is almost always treated as a three-way task with the labels entailment, contradiction and neutral. Natural logic distinguishes seven relations instead, separating for example equivalence from entailment and the denial of a sentence from a merely incompatible sentence, but there is almost no data to learn them from. We build a seven-way training corpus from existing three-way and paraphrase datasets. Each human annotation fixes a set of possible relations, and an LLM decides which member of the set holds. We add pairs manufactured by logical operations and a synthetic corpus with exactly computed labels. On this corpus we train cross-encoders that predict the seven relations directly, through the four primitives of natural logic, or both, with a loss that learns from label sets. The LLM labels clearly improve every test of logical relations, while label sets add little. Building the primitives into the model helps only where the labels leave the relation open. How disagreements between the LLM and the human annotators are treated decides a trade-off between agreement with crowd-labelled test sets and accuracy on benchmarks of logical inference. Our models come close to three-way models of the same size on three-way test sets and outperform them on most benchmarks of logical inference. Finetuned on philosophical theses, a model classifies the relations between philosophical positions and is competitive with current LLMs.

%% file: styles.tex
\definecolor{clsC}{HTML}{7F7F7F}   %
\definecolor{aC}{HTML}{4C78A8}     %
\definecolor{bC}{HTML}{54A24B}     %
\definecolor{encC}{HTML}{5B6C8F}   %
\definecolor{hC}{HTML}{D4A017}     %
\definecolor{relC}{HTML}{8E5BAA}   %
\definecolor{primC}{HTML}{E07B39}  %
\definecolor{decC}{HTML}{2A9D8F}   %
\definecolor{bucC}{HTML}{C0392B}   %

\tikzset{
  tok/.style={draw=#1, fill=#1!15, rounded corners=2pt, minimum height=0.55cm,
              inner sep=2pt, font=\small},
  hid/.style={draw=#1!50, fill=#1!6, rounded corners=2pt, minimum height=0.5cm,
              inner sep=2pt, font=\footnotesize, text=black!55},
  enc/.style={draw=encC, fill=encC!8, rounded corners=4pt, thick},
  head/.style={draw=#1, fill=#1!15, rounded corners=3pt, align=center,
               font=\footnotesize, inner sep=4pt, thick},
  act/.style={draw=#1, fill=white, rounded corners=7pt, font=\footnotesize,
              inner sep=2.5pt},
  arr/.style={-{Latex[length=2mm]}, thick, black!65},
  lossarr/.style={{Latex[length=2mm]}-{Latex[length=2mm]}, thick, dashed, #1},
}

\newcommand{\natlogencoder}{%
  \node[tok=clsC, minimum width=1.3cm] (cls)  at (0.65,0)  {$\langle\mathrm{cls}\rangle$};
  \node[tok=aC,   minimum width=3.6cm] (A)    at (3.3,0)   {$A$:\; $a_1\; a_2\; \cdots\; a_n$};
  \node[tok=clsC, minimum width=1.3cm] (sep1) at (5.95,0)  {$\langle\mathrm{sep}\rangle$};
  \node[tok=bC,   minimum width=3.6cm] (B)    at (8.6,0)   {$B$:\; $b_1\; b_2\; \cdots\; b_m$};
  \node[tok=clsC, minimum width=1.3cm] (sep2) at (11.25,0) {$\langle\mathrm{sep}\rangle$};
  \draw[enc] (-0.1,-0.6) rectangle (12.0,-2.35);
  \foreach \x in {0.65,2.2,3.3,4.4,5.95,7.5,8.6,9.7,11.25} {
    \draw[arr, thin] (\x,-0.3) -- (\x,-0.6);
    \foreach \y in {0.65,2.2,3.3,4.4,5.95,7.5,8.6,9.7,11.25}
      \draw[encC!30, line width=0.25pt] (\x,-0.8) -- (\y,-1.75);
  }
  \foreach \x in {0.65,2.2,3.3,4.4,5.95,7.5,8.6,9.7,11.25} {
    \fill[encC] (\x,-0.8) circle (1.2pt);
    \fill[encC] (\x,-1.75) circle (1.2pt);
    \draw[arr, thin] (\x,-2.35) -- (\x,-2.65);
  }
  \node[font=\footnotesize, text=encC!80!black] at (5.95,-2.07)
    {Transformer encoder (DeBERTa-v3-large): 24 layers of self-attention across $A$ and $B$};
  \node[tok=hC, minimum width=1.3cm, thick] (hcls) at (0.65,-2.9) {$h_{\langle\mathrm{cls}\rangle}$};
  \node[hid=aC,   minimum width=3.6cm] at (3.3,-2.9)   {$h_{a_1} \cdots h_{a_n}$};
  \node[hid=clsC, minimum width=1.3cm] at (5.95,-2.9)  {$h_{\langle\mathrm{sep}\rangle}$};
  \node[hid=bC,   minimum width=3.6cm] at (8.6,-2.9)   {$h_{b_1} \cdots h_{b_m}$};
  \node[hid=clsC, minimum width=1.3cm] at (11.25,-2.9) {$h_{\langle\mathrm{sep}\rangle}$};
}

\newcommand{\natlogbars}[5]{%
  \draw[black!40] ({#1-(#4)*0.3-0.1},#2) -- ({#1+(#4)*0.3+0.1},#2);
  \foreach \lab/\val [count=\i from 0] in {#5} {
    \pgfmathsetmacro{\bx}{#1+(\i-(#4-1)/2)*0.6}
    \fill[#3!60, draw=#3] (\bx-0.19,#2) rectangle (\bx+0.19,{#2+\val});
    \node[font=\scriptsize, anchor=north, inner sep=2pt] at (\bx,#2) {$\lab$};
  }
}
\newcommand{\relbars}[3]{\natlogbars{#1}{#2}{#3}{7}{\eqv/0.15,\fwd/0.62,\rev/0.05,\nega/0.03,\alt/0.04,\cov/0.03,\ind/0.08}}
\newcommand{\primbars}[3]{\natlogbars{#1}{#2}{#3}{4}{\pfwd{}/0.62,\prev{}/0.18,\pexc{}/0.05,\pexh{}/0.04}}

%% file: introduction.tex
\section{Introduction}

Natural Language Inference (NLI), sometimes also referred to as Recognizing Textual Entailment (RTE), is a task in Natural Language Processing (NLP) whose goal is to determine the logical relation between two short texts or sentences. Almost all datasets and models for NLI treat it as a three-way task with the labels entailment, contradiction and neutral \citep{bowman_large_2015, williams_broad-coverage_2018}. These labels are coarse. Entailment does not tell a paraphrase from a sentence that says strictly less. Contradiction does not tell two sentences of which exactly one is true (`Milo is a cat' and `Milo is not a cat') from two that merely cannot both be true (`Milo is a cat' and `Milo is a dog'). Neutral puts together pairs that have nothing to do with each other and pairs where one sentence follows from the other in the opposite direction.

Natural logic, in the form given to it by \citet{maccartney_modeling_2008, maccartney_extended_2009}, makes these distinctions. It has seven relations, equivalence, forward and reverse entailment, negation, alternation, cover and independence, defined in analogy with the relations between two sets. This seven-way task is the one we study. It matters wherever the exact relation between two sentences is needed, for example to decide whether two claims say the same, whether they are each other's denial or whether a third position is possible. There is, however, almost no data for it. The only seven-way dataset is small and unbalanced \citep{akoju_synthetic_2023}, and the only seven-way classifier predates transformers and was trained on synthetic data alone \citep{bowman_recursive_2015}.

We build a seven-way training corpus from the existing three-way and paraphrase datasets. Their annotations do not fix one of the seven relations but they do fix a set of relations. An entailment, for example, is an equivalence or a forward entailment. We record this set for every pair and let an LLM decide which relation of the set holds, under one explicit reading of the relations that applies to every label. Where the LLM finds that no relation of the set holds, we keep its answer next to the human one, so that the disagreement stays visible. We add pairs manufactured from single sentences by operations whose effect on the relation is known, such as negation, word substitution and the insertion of modifiers and quantifiers, and a synthetic corpus whose labels are computed exactly from a small model of possible worlds.

On this corpus we train cross-encoders based on DeBERTa-v3-large \citep{he_debertav3_2023}. Besides the labels we ask whether it helps to build the structure of natural logic into the model, and compare different heads. A single head predicts the seven relations directly. A primitive-only head predicts the four primitives from which the relations are built (whether one sentence entails the other in either direction, whether they exclude each other and whether together they exhaust all possibilities) and decodes them into a relation without further parameters. A dual head does both. For pairs whose annotation only fixes a set of relations we use a set loss that maximises the probability of the set, as in learning from partial labels \citep{cour_learning_2011}, combined with a term for the LLM label.

Our experiments compare how the labels are used and how disagreements between the LLM and the crowd are treated. The LLM labels pay off clearly on every test of logical relations, while the label sets add little on top of them. How the disagreements are treated matters more and involves a trade-off. Trusting the crowd gives the best scores on the three-way test sets, which are scored against the crowd. Trusting the LLM or dropping these pairs gives better scores on benchmarks that test logical inference. Building the primitives into the model does not help when every label is definite, since a finetuned encoder can learn them on its own, but it does where the labels only fix a set of relations. Our models come close to three-way models of the same size on three-way test sets, although they answer in seven classes, and they are better than them on SICK, MED and SICCK. On FraCaS they are ahead of both three-way models and of MacCartney and Manning's NatLog system. As an application, we finetune a model on theses from philosophy. It learns the relations between philosophical positions, including those that turn on what technical terms mean, and on this task it is competitive with current LLMs.

Our contributions are the following.
\begin{itemize}
    \item A seven-way training corpus built from existing NLI data, with the human annotation, the label set it licenses and the LLM label recorded for every pair, together with manufactured and synthetic pairs.
    \item A comparison of how to learn from these labels, with a set loss for pairs whose annotation fixes only a set of relations, and of policies for disagreements between human and LLM labels.
    \item A comparison of heads that do and do not build the primitives of natural logic into the model, which shows when this structure helps.
    \item A comparison with three-way models, MacCartney and Manning's NatLog system and current LLMs.
    \item An application to philosophical theses with a corpus in two styles and two test sets checked by hand.
\end{itemize}

The corpus, the trained models, and the code that builds the corpus and trains and evaluates every model, together with all annotations and data made by LLMs, are available at:

\url{https://github.com/maxipetro/natural-logic-cross-encoders}.

Section~\ref{sec:background} introduces natural logic and the existing NLI datasets and models. Section~\ref{sec:datasets} describes the corpus, Section~\ref{sec:models} the models and Section~\ref{sec:results} the experiments and their results. Section~\ref{sec:application} presents the application to philosophical theses.

%% file: background.tex
\section{Background}
\label{sec:background}

\subsection{Natural Logic}

The idea behind natural logic is to compute inferences between natural language sentences without relying on a formal language such as first-order logic. This idea goes back to Aristotelian syllogisms and the square of oppositions that represents the relations between the four basic categorical propositions as contradictories (exactly one is true), contraries (both can be false but not both can be true), subcontraries (both can be true but not both can be false) and subalterns (the universal implies the particular proposition). The term \textit{natural logic} was then introduced by \citet{lakoff_linguistics_1970} and originally used to develop a system that relates logic inference with the grammatical structure of natural language.

\Citet{benthem_essays_1986} was the first to notice that natural language inferences are closely related to monotonicity with statements inducing upward- or downward entailments such as `dogs bark' entailing `animals bark' and `no dogs bark' entailing `no animals bark'. This \textit{monotonicity calculus} was then turned into a proof system by \citet{sanchez_valencia_studies_1991} and developed further in subsequent literature \citep{dowty_role_1994, fyodorov_order-based_2003, zamansky_natural_2006, hu_monalog_2020, moss_natural_2015}. As far as NLI is concerned, the monotonicity calculus boils down to an NLI task that seeks to classify three relations: entailment ($p \vDash q$), contradiction ($p \vDash \neg q$) and independence ($p \not\vDash q$ and $p \not \vDash \neg q$). We will refer to this as the \textit{three-way NLI task}. Thus, the proof systems and any NLI task based on them is not sensitive to exclusion and exhaustion. It thus cannot for example express the exclusion relation between `Milo is a cat' and `Milo is a dog' which can only be put in the same contradiction relation as `Milo is a cat' and `Milo is not a cat'. This means that the contradiction relation cannot distinguish between sentences that cannot both be true but that can both be false (alternations) and sentences of which exactly one is true (negations).

This gap was closed by \citet{maccartney_modeling_2008, maccartney_extended_2009} who introduced a system with seven mutually exclusive relations which also adds exclusion and exhaustion. This is the system that we will use when we refer to \textit{natural logic}. The fundamental idea is, as in Sánchez Valencia's approach to the monotonicity calculus, to define these relations in analogy with set relations. An inference $p \vDash q$ means in the monotonicity calculus semantic containment $p \sqsubseteq q$ which corresponds to a set theoretic inclusion $p \subseteq q$. 

For this, consider ordered pairs $\langle x , y \rangle$ of two sets $x,y \subseteq U$ in some universe $U$ and the associated four sets $x \cap y$, $x \cap y^c$, $x^c \cap y$, and $x^c \cap y^c$. The set of all such ordered pairs can be partitioned into 16 equivalence classes depending on whether each of the four associated sets is empty or not. For 9 of these classes either $x$ or $y$ will be empty or all of $U$. These cases can be excluded for natural language as they correspond to $x$ or $y$ being vacuous/contradictory or universal/tautological assertions such as `is a round square' or `is something' which are rarely used in natural language. Thus, there remain 7 'non-degenerate' cases which constitute the mutually exclusive 7 relations.

\begin{table*}[t]
  \centering
  \caption{The seven relations of natural logic \citep{maccartney_extended_2009}, their set-theoretic definitions and their primitive signatures.}
  \label{tab:natlog-relations}
  \label{tab:relations}
  \small
  \setlength{\tabcolsep}{4pt}
  \begin{tabular}{@{}cllc|cccc@{}}
    \toprule
    symbol & name & example & definition & \pfwd & \prev & \pexc & \pexh \\
    \midrule
    $x \eqv y$ & equivalence        & \textit{couch} $\eqv$ \textit{sofa}           & $x = y$ & 1 & 1 & 0 & 0 \\
    $x \fwd y$ & forward entailment & \textit{crow} $\fwd$ \textit{bird}            & $x \subset y$ & 1 & 0 & 0 & 0 \\
    $x \rev y$ & reverse entailment & \textit{bird} $\rev$ \textit{crow}      & $x \supset y$ & 0 & 1 & 0 & 0 \\
    $x \nega y$ & negation           & \textit{human} $\nega$ \textit{non-human}       & $x \cap y = \varnothing \wedge x \cup y = U$ & 0 & 0 & 1 & 1 \\
    $x \alt y$ & alternation        & \textit{cat} $\alt$ \textit{dog}              & $x \cap y = \varnothing \wedge x \cup y \neq U$ & 0 & 0 & 1 & 0 \\
    $x \cov y$ & cover              & \textit{animal} $\cov$ \textit{non-cat}      & $x \cap y \neq \varnothing \wedge x \cup y = U$ & 0 & 0 & 0 & 1 \\
    $x \ind y$ & independence       & \textit{hungry} $\ind$ \textit{hippo}         & (all other cases) & 0 & 0 & 0 & 0 \\
    \bottomrule
  \end{tabular}

  \vspace{0.5em}
  \footnotesize All relations assume non-vacuity: $\varnothing \subset x \subset U$
  and $\varnothing \subset y \subset U$.
\end{table*}

Observe here that forward and reverse entailment are understood set theoretically as strict forward and reverse inclusions. Thus, the two entailments and equivalence exclude each other. To see this consider the case of forward entailment. This case is generated by $x \cap y, x^c \cap y, x^c \cap y^c \neq \varnothing$ and $x \cap y^c = \varnothing$. The assignments $x \cap y, x^c \cap y^c\neq \varnothing$ and $x \cap y^c = \varnothing$ guarantee $x \subseteq y$ whereas $x^c \cap y \neq \varnothing$ guarantees $x \neq y$. This analysis motivates another analogy, namely to truth tables for binary connectives in propositional logic. The four associated intersections correspond precisely to the four possible truth value assignments to the atomic formulas for a sentence consisting of a binary connective between two atomic formulas and the 16 classes to the 16 possible combinations of truth values for the four combinations of true/false for the two atomic formulas.%

This gives us now a much richer system to express the semantic relationship between natural language sentences. Contradictions can be now subdivided into two cases: The \textit{negation} relation expresses exhaustive exclusion (exactly one is true) and the \textit{alternation} relation non-exhaustive exclusion (both can be false but not both can be true). The new relation \textit{cover} expresses non-exclusive exhaustion (both can be true but not both can be false). We will refer to the resulting task of classifying these seven relations as the \textit{seven-way NLI task}.

The four sets of intersections give themselves rise to four primitive (non-exclusive) signatures $\pfwd{}, \prev{}, \pexc{}$ and $\pexh{}$ by requiring respectively that $x \cap y^c$, $x^c \cap y$, $x \cap y$, or $x^c \cap y^c$ is empty as can be easily verified using the set theoretic interpretation of these relations. We will refer to these as the \textit{primitive relations}. Table~\ref{tab:relations} gives the signature of each relation.

Relations can also be chained. If $x \mathrel{r} y$ and $y \mathrel{s} z$ hold, then the relation between $x$ and $z$ is constrained by the \textit{join} $r \bowtie s$ \citep{maccartney_extended_2009}. For example, if $x \fwd y$ and $y \alt z$, then $x$ and $z$ cannot both be true but can both be false, so $x \alt z$. For some pairs of relations the join is unique, for others several relations remain possible. Table~\ref{tab:join} in Appendix~\ref{app:join} lists the unique cases. We will use them in Section~\ref{sec:modifiers} to derive the relation of a sentence that has been edited several times.

When it comes to the meaning of such propositions $x,y$ as sets in terms of natural language we will think of them as sets of possible worlds in the sense of possible worlds semantics in philosophical logic \citep{menzel_possible_2025}. This approach to formal semantics for natural language has been taken in particular by \citet{montague_proper_1973}. Thus, a proposition is the set of the those worlds in which it is true. For example $x \alt y$ holds if and only if there is no possible world in which both $x$ and $y$ are true and there is also some possible world where both $x$ and $y$ are false. Even though this can be spelled out by a precise mathematical formulation, for our purpose it suffices to treat the semantics informally.

There is one caveat with the possible world reading. Possible world semantics is intensional and not hyperintensional. This means that it cannot distinguish between two necessarily equivalent sentences. Simple necessary truths such as `$2+2=4$' and `$3$ is odd' are true in all possible worlds and would be thus considered equivalent. To overcome this, we will consider possible worlds from an epistemic or doxastic perspective, and take a possible world to be a way the circumstances could be given our a priori knowledge or beliefs. This is a classical approach in epistemic logic \cite{rendsvig_epistemic_2025}.

\paragraph{The scene reading.} The set-theoretic definitions fix the seven relations only once it is clear which possible worlds count for a given pair of sentences. Natural language sentences can be ambiguous with respect to that and we fix therefore one reading which we call the \textit{scene reading} and use it for every label in this paper. We assume: (i) that both sentences describe the same scene, so the individuals, events, times and places they both mention correspond, whether introduced definitely or indefinitely. Thus, `A dog is running' $\alt$ `A fox is running' instead of $\ind$. (ii) Meaning of words and uncontroversial general facts rule out worlds (e.g. Borneo is not in China) and presuppositions and factive verbs are part of what a sentence says. (iii) Definitions are applied exactly within the scene. In particular, negation requires that one sentence is exactly the denial of the other and any third possibility makes the pair an alternation. For example `The meeting was cancelled' $\alt$ `The meeting took place as planned', since it could have been postponed. 

Existing NLI datasets with pairs of sentences labelled by humans used different, oftentimes less strict, conventions for their annotations and annotation conventions differ from dataset to dataset  \citep{williams_broad-coverage_2018, bowman_large_2015, marelli_sick_2014, nie_adversarial_2020,liu_wanli_2022,parrish_does_2021}, thus requiring us to settle on one fixed interpretation if we wish to combine them uniformly.

\subsection{NLI datasets and models}
\label{sec:nli-background}

Existing datasets for NLI focus almost exclusively on the three-way task. Their labels entailment, contradiction and neutral are one-way relations between a premise and a hypothesis. They therefore do not distinguish forward entailment from equivalence, merge negation and alternation into contradiction and put reverse entailment, cover and independence together under neutral. For example, SNLI labels the pair `A soccer game with multiple males playing.' / `Some men are playing a sport.' as an entailment, although it is an equivalence \citep{bowman_large_2015}. The datasets we use are described in Section~\ref{subsec:natural data}. The only dataset with labels for all seven relations is SICCK \citep{akoju_synthetic_2023}. It is small, its human annotators disagree on a large share of its pairs and it contains almost no equivalences and covers.

After SNLI and MNLI were released, NLI models were developed almost exclusively for the three-way task. The early feature-based and attention-based models \citep{bowman_large_2015, parikh_decomposable_2016, chen_enhanced_2017} were replaced by \textit{cross-encoders} \citep{devlin_bert_2019, liu_roberta_2019, he_deberta_2021, he_debertav3_2023}. These feed the two sentences, joined by a separation token, into one pretrained transformer encoder, so that its attention can relate the words of the two sentences, and a classification head predicts the label from the pooled $\langle cls\rangle$ state. \texttt{DeBERTa-v3-large} fine-tuned on MNLI is among the strongest of them \citep{he_debertav3_2023}. The model of \citet{laurer_deberta-v3-large-mnli-fever-anli-ling-wanli_nodate}, the same encoder trained on MNLI, FEVER-NLI, ANLI, LingNLI and WANLI \citep{laurer_less_2024}, and \texttt{nli-\allowbreak deberta-\allowbreak v3-\allowbreak large} \citep{sentence_transformers_cross-encodernli-deberta-v3-large_nodate}, trained on SNLI and MNLI, are the two three-way models we compare with in Section~\ref{sec:setup}. The only seven-way classifier we know of is a tree-structured recursive neural network that predates transformers and was trained only on synthetic data generated from the natural-logic rules \citep{bowman_recursive_2015}. The seven-way task is therefore a gap in the literature, both in terms of data and in terms of models based on transformers.

%% file: datasets.tex
\section{Datasets}
\label{sec:datasets}

As we saw above, existing datasets suitable for supervised training only have labels for the three-way NLI task. The only seven-way dataset, SICCK, is too small and too unbalanced to train on, and it is the only external test of the seven-way task, so we keep it as a benchmark. We therefore need to obtain new data for our seven-way training task. We achieve this by combining three ingredients.

\begin{enumerate}
    \item[(i)] We adapt the existing three-way NLI and paraphrase datasets. Their annotations do not uniquely determine one of the seven relations but each of them determines a set of possible relations. For example entailment can be equivalence or forward entailment. We therefore record for each pair its \textit{label set}, the set of relations that are compatible with the annotation. For each label set we also fix a default member, the \textit{forced label} which is the most common 7-way relation in which pairs from the datasets for a given 3-way relation are actually standing. This is $\fwd$ for entailment, $\alt$ for contradiction and $\ind$ for neutral. To still determine the actual relation in which the pair is standing we use an LLM which decides the \textit{LLM label}. This often differs from the forced label and in rare cases lies (correctly) even outside of the \textit{label set} contradicting human annotation. These cases allow us to test various settings in which we decide to drop the pair, stick to the forced label or stick to the LLM label.
    \item[(ii)] We add new pairs manufactured from the sentences of these datasets by logical operations (negation, word substitution, modifier insertion) whose effect on the relation we can derive. A manufactured pair's label is derived by a rule and where the pair is derived from a natural pair, it inherits its labels (label set, forced label and LLM label) from that pair (Section~\ref{sec:manufacture}).
    \item[(iii)] We add a synthetic dataset generated algorithmically from templates, where the relation of every pair is computed exactly from a small possible-worlds model (Section~\ref{sec:synth}).
\end{enumerate}
We build the corpus on natural data instead of generating all of it, because natural text is what the model will be applied to and a generated corpus carries the biases of its generator and loses the rare cases of the original distribution \citep{shumailov_ai_2024}.

Table \ref{tab:corpus} gives an overview of the resulting training corpus. Every training pair is an ordered pair $(A, B)$ together with a \textit{label set} $S \subseteq \{\eqv, \fwd, \rev, \nega, \alt, \cov, \ind\}$ and a \textit{label} $y \in S$. For a natural pair with $|S| > 1$, the label is the LLM label. For every other pair it is the one relation its source or rule assigns. The corpus records all three (label set, forced label and LLM label), together with the source's own verdict and which of them the label follows. The column `decided by' in Table~\ref{tab:corpus} gives where the label comes from. It is either the source's own annotation, the LLM or a rule of one of our generators. A manufactured pair whose base pair was decided by the LLM gets its label by applying the rule to the LLM label of the base pair (rule (LLM)). The last three columns give how often the LLM's answer lay inside the human set, outside it or was `unsure'.

\begin{table*}[t]
\centering
\small
\setlength{\tabcolsep}{3.5pt}
\caption{The training corpus. Under the treatment \textbf{Forced} every LLM-decided pair is trained on its forced label instead.}
\label{tab:corpus}
\begin{tabular}{l l r l c l r r r}
\toprule
 & & & & & & \multicolumn{3}{c}{LLM answer (\%)} \\
\cmidrule(l){7-9}
group & source & rows & annotation & $|S|$ & decided by & in $S$ & outside & unsure \\
\midrule
natural & MNLI (train) & 391{,}991 & three-way & 2--3 & LLM & 70.6 & 19.3 & 10.1 \\
 & ANLI (train, r1--r3) & 162{,}698 & three-way & 2--3 & LLM & 80.8 & 15.9 & 3.3 \\
 & WANLI (train) & 102{,}798 & three-way & 2--3 & LLM & 75.7 & 20.6 & 3.8 \\
 & LingNLI (train) & 44{,}916 & three-way & 2--3 & LLM & 63.2 & 27.6 & 9.2 \\
 & SICK (TRAIN), $\eqv$ / $\fwd$ & 1{,}249 & two directions & 1 & annotation & & & \\
 & SICK (TRAIN), other & 3{,}139 & two directions & 2 & LLM & 85.5 & 14.4 & 0.0 \\
 & MRPC (train) & 2{,}741 & paraphrase & 3 & LLM & 56.4 & 43.0 & 0.5 \\
 & PAWS-Wiki paraphrases & 21{,}450 & paraphrase & 1 & annotation & & & \\
 & PAWS-Wiki argument swaps & 3{,}727 & non-paraphrase & 1 & rule & & & \\
\midrule
manufactured & negations $(x, \neg x)$ & 23{,}991 & -- & 1 & rule & & & \\
 & word substitutions & 6{,}671 & -- & 1 & rule & & & \\
 & modifiers, one sentence & 27{,}681 & -- & 1 & rule & & & \\
 & modifiers, definite base & 16{,}625 & base & 1 & rule & & & \\
 & modifiers, LLM-decided base & 3{,}610 & base & 1--3 & rule (LLM) & 83.0 & 16.9 & 0.1 \\
 & distractors, definite base & 10{,}084 & base & 1 & rule & & & \\
 & distractors, LLM-decided base & 32{,}723 & base & 2--3 & rule (LLM) & 86.6 & 11.2 & 2.2 \\
\midrule
synthetic & template corpus (synth) & 56{,}000 & -- & 1 & rule & & & \\
\midrule
 & total & 912{,}094 & & & & & & \\
 & of these decided by the LLM & 744{,}616 & & & & 73.8 & 19.0 & 7.2 \\
\bottomrule
\end{tabular}
\end{table*}

\subsection{Natural data}
\label{subsec:natural data}

\subsubsection{Sources and splits}

We use the training splits of seven sources. \textit{MultiNLI} (MNLI) \citep{williams_broad-coverage_2018} has crowdworkers write an entailed, a contradicting and a neutral hypothesis for a premise from one of ten genres of written and spoken English. Its training split covers five genres, its \textit{matched} development split the same five and its \textit{mismatched} development split the other five. Three newer datasets were built to contain fewer annotation artifacts. In \textit{WANLI} \citep{liu_wanli_2022} GPT-3 generated pairs after hard MNLI examples and crowdworkers relabelled and revised them, \textit{LingNLI} \citep{parrish_does_2021} was collected like MNLI with linguists in the loop who gave the crowdworkers feedback, and in \textit{ANLI} \citep{nie_adversarial_2020} crowdworkers wrote hypotheses that fooled a strong model of the previous round. ANLI's premises are mostly Wikipedia passages and therefore much longer than the other sentences. \textit{SICK} \citep{marelli_sick_2014} annotates each pair in both directions, so it can tell forward entailment from equivalence. \textit{PAWS-Wiki} \citep{zhang_paws_2019} contains Wikipedia sentences rewritten by word swapping and back-translation and \textit{MRPC} \citep{dolan_automatically_2005} sentence pairs from news clusters, both with a paraphrase label judged by humans. This is the same collection of NLI data that was used to train the three-way model of \citet{laurer_deberta-v3-large-mnli-fever-anli-ling-wanli_nodate} except FEVER-NLI. We never train on a development or test split of any source.

\begin{itemize}
    \item[] \textit{SICK}: only TRAIN. TRIAL is our development split and TEST is a benchmark.
    \item[] \textit{MNLI:} all of train. 3000 pairs of dev-matched are used for model selection, dev-mismatched only for evaluation.
    \item[]  \textit{PAWS-Wiki}: all of train. 3000 pairs of dev are used for model selection, test is not used
    \item[]  \textit{WANLI}, \textit{LingNLI}, \textit{ANLI}: only train. WANLI test, LingNLI dev and ANLI test are only used for evaluation.
    \item[]  \textit{MRPC}: only train. Test is not used.
\end{itemize}

We leave out the pairs of \textit{SNLI}, because they were mostly labelled by a single annotator, carry strong hypothesis-only artifacts \citep{gururangan_annotation_2018, poliak_hypothesis_2018} and overlap with SICK test, and use only its premises as sentences for manufacturing (Section~\ref{sec:manufacture}).

\textbf{Cleaning.} We repair markup and normalise the text of every source, merge duplicate pairs and remove every training pair that occurs in SICK's TRIAL or TEST split. No pair is dropped for its form. The LLM is instructed to mark pairs without a truth value (questions, fragments, commands) as \textit{unsure}, and these are not used for training. It did so for about 85\% of the pairs containing a question, most of the rest being tag questions or passages that also assert something. Pairs longer than 96 tokens are truncated.

\subsubsection{From three labels to sets of relations}
\label{sec:setrelation}

In the three-way datasets, entailment covers forward entailment and equivalence, contradiction covers negation and alternation, and neutral covers reverse entailment, cover and independence. Instead of guessing one relation for each pair, we keep exactly the information the annotation gives. Every annotation corresponds to the set $S$ of relations whose primitive signature agrees with what the annotation fixes (Table~\ref{tab:sets}). Entailment fixes $\pfwd{}=1$ and $\pexc{}=\pexh{}=0$, contradiction fixes $\pexc{}=1$ and $\pfwd{}=\prev{}=0$, and neutral fixes $\pfwd{}=\pexc{}=0$, while the other primitives remain open. This will be useful for the models and their losses (Section~\ref{sec:models-prim}). A set also makes errors graded, since a prediction inside the set is closer to the truth than one outside it. The most common member of each set is the \textit{forced label}, $\fwd$ for entailment, $\alt$ for contradiction and $\ind$ for neutral. It is often wrong, so we use an LLM to find the actual \textit{label} (Section~\ref{sec:llm-labels}).

\textbf{SICK} annotates both directions, $A \to B$ and $B \to A$, so an equivalence and a strict forward entailment get a definite label. Contradiction is symmetric, so a contradiction in either direction gives $\{\nega, \alt\}$. If both directions are neutral, neither sentence entails the other and both can be true, so the pair gets $\{\cov, \ind\}$.

\textbf{Paraphrase data} labels a pair only as paraphrase or non-paraphrase, and the two sources differ in how strictly they apply this. \textit{MRPC} lets a paraphrase add details on one side (``the \$22 million deal, announced Thursday, \ldots''), so its paraphrases get the set $\{\eqv, \fwd, \rev\}$ and its non-paraphrases are dropped. Where details are added on both sides even this set is too narrow, which the LLM fixes (Section~\ref{sec:llm-labels}). \textit{PAWS-Wiki} has much cleaner paraphrases, which keep the definite label $\eqv$. Its non-paraphrases are dropped, except for \textit{argument swaps}, where two named entities trade places around an asymmetric predicate and nothing else changes, e.g.\ ``Ashley is a dancer from Los Angeles who grew up in Arizona'' / ``Ashley is a dancer from Arizona who grew up in Los Angeles''. These are alternations and are found with a heuristic (Appendix~\ref{app:generators}).

\begin{table*}[t]
\centering
\small
\setlength{\tabcolsep}{4pt}
\caption{Label sets of the natural data and the forced label.}
\label{tab:sets}
\begin{tabular}{llll}
\toprule
source & annotation & set $S$ & forced label\\
\midrule
three-way NLI & entailment & $\{\eqv, \fwd\}$ & $\fwd$ \\
 & contradiction & $\{\nega, \alt\}$ & $\alt$ \\
 & neutral & $\{\rev, \cov, \ind\}$ & $\ind$ \\
\midrule
SICK ($A \to B$, $B \to A$) & entails, entails & $\{\eqv\}$ & \\
 & entails, neutral & $\{\fwd\}$ & \\
 & contradiction (either) & $\{\nega, \alt\}$ & $\alt$ \\
 & neutral, neutral & $\{\cov, \ind\}$ & $\ind$ \\
\midrule
MRPC & paraphrase & $\{\eqv, \fwd, \rev\}$ & $\eqv$ \\
PAWS-Wiki & paraphrase & $\{\eqv\}$ & \\
 & non-paraphrase, argument swap & $\{\alt\}$ & \\
\bottomrule
\end{tabular}
\end{table*}

\subsubsection{Finding the correct label with an LLM}
\label{sec:llm-labels}

Training on the forced labels alone would lose most equivalences, negations and reverse entailments, which a hand sample found in about 14\%, 3\% and 4\% of the entailments, contradictions and neutral pairs. We therefore use an LLM to reannotate every pair of the natural NLI datasets (train, dev and test) whose label set has more than one element, using our possible-world and scene reading (Section~\ref{sec:background}). This also gives one consistent labelling across datasets whose annotators followed different guidelines.

The LLM was given a prompt that that explained the seven relations and the primitives in detail and also gave a detailed exposition of our scene reading stating examples and non-examples. It also contained an explanation about how the crowd labels determine sets. The LLM was then given a pair of sentences together with the set of relations induced by the crowd annotation (Table~\ref{tab:sets}) and was asked to determine which of the candidates fits. If no candidate fits, it should answer with the label that does indeed hold and if it cannot decide, for example because of an unsolvable ambiguity, it should reply `unsure'.

This way 748,103 pairs of sentences were annotated. Importantly, in 145,131 cases (19.4\%) the LLM predicted a relation that lay outside the given set and in 56,038 cases (7.5\%) it predicted `unsure'. Almost all answers lying outside the set were independence and a blind hand check of 91 of these pairs found the LLM right in about three quarters of the cases and the crowd in about a fifth, the reason being that our stricter interpretation of natural logic differed from the crowd reading or that there were crowd errors during the annotation. 

In the corpus we recorded for each pair the forced label, the label set and the LLM annotation (which can be outside that set or `unsure'), so no information from the original annotations got lost. For training this requires a specific label treatment when we will have to decide whether to drop pairs with outside set labels or stick to the LLM annotation (Section~\ref{sec:setup}).

\subsection{Manufacturing new pairs from natural language sentences}
\label{sec:manufacture}

Natural text contains almost no covers and few negations, and its equivalences come almost only from the paraphrase datasets. We therefore take single sentences of the natural data and manufacture new sentences that stand in a known relation to them. This is summarised in Table \ref{tab:manufacture}.

We follow here the scene reading introduced above (Section~\ref{sec:background}) and read the two sentences, like the annotators of SICK and SNLI, as descriptions of one scene.

From WordNet \citep{miller_wordnet_1995} we take gradable adjective antonyms (hot/cold), sets of co-hyponyms that exclude each other in one scene (horse/mule/donkey) and one-step hypernym pairs (motorcycle/vehicle). The adjectives and adverbs that are inserted are hand-picked (adjectives of appearance such as \textit{tired}, adverbs of manner such as \textit{slowly}) in order to create meaningful sentences. The lexicon is split into training and a development half that share no word.

\begin{table*}[t]
\centering
\small
\setlength{\tabcolsep}{4pt}
\caption{Manufactured training pairs. $x[p/p']$ is the sentence $x$ with the word $p$ replaced by $p'$.}
\label{tab:manufacture}
\begin{tabular}{p{0.14\linewidth} p{0.28\linewidth} p{0.08\linewidth} r p{0.32\linewidth}}
\toprule
operation & pair & relation & rows & example \\
\midrule
negation & $(x, \neg x)$ & $\nega$ & 23{,}991 & \emph{Chananian is a village} / \emph{Chananian is not a village} \\
contrary swap, $p \alt p'$ & $(x, x[p/p'])$ & $\alt$ & 2{,}102 & \emph{A guy is riding a horse} / \emph{A guy is riding a mule} \\
denial of both & $(\neg x, \neg x[p/p'])$ & $\cov$ & 2{,}103 & \emph{It is false that a man is playing tennis} / \emph{\ldots\ basketball} \\
denial of the rival & $(x, \neg x[p/p'])$ & $\fwd$ & 2{,}103 & \emph{A man is playing a guitar} / \emph{It is not the case that a man is playing a flute} \\
hypernym, $w \fwd v$ & $(x, x[w/v])$ & $\fwd$ & 363 & \emph{A man is riding a motorcycle} / \emph{A man is riding a vehicle} \\
\midrule
modifiers (Sec.~\ref{sec:modifiers}) & quantifiers, adjectives, adverbs or \textit{not} inserted into SICK sentences & via $\bowtie$ & 47{,}916 & \emph{A man is sitting} / \emph{No happy man is sitting} ($\cov$) \\
distractors (Sec.~\ref{sec:distractors}) & $(\neg A, B)$, $(\neg A, \neg B)$, $(\neg B, \neg A)$ of a natural pair $(A, B)$ & from $(A, B)$ & 42{,}807 & $(A, B)$ neutral, so $(\neg A, B)$ in $\{\alt, \fwd, \ind\}$ \\
\bottomrule
\end{tabular}
\end{table*}

\subsubsection{Modifier insertion and composition}
\label{sec:modifiers}

In the pairs above the number of negated sentences reveals the relation. Following SICCK \citep{akoju_synthetic_2023}, we therefore insert modifiers and quantifiers into simple SICK sentences of the form \textit{determiner -- noun phrase -- auxiliary -- verb phrase}. Unlike SICCK, whose labels were annotated by hand, we derive the label from monotonicity and MacCartney's join $\bowtie$. Table~\ref{tab:edits} in Appendix~\ref{app:generators} lists the edits.

Chains of edits are composed with the join $\bowtie$ \citep{maccartney_extended_2009}: if $A \mathrel{r} B$ and $B \mathrel{s} C$ then $A \mathrel{(r \bowtie s)} C$ (Table~\ref{tab:join} in Appendix~\ref{app:join}). For example, ``a man is sitting'' $\nega$ ``no man is sitting'' $\fwd$ ``no happy man is sitting'' gives $\nega \bowtie \fwd = \cov$ which is a cover with a single negation cue that a model can only get right by reading the quantifier.

\subsubsection{Negation distractors}
\label{sec:distractors}

Among the pairs built so far, the number of negated sentences alone separates three relations. One negated side means $\nega$, two mean $\cov$, and none means $\alt$. To break this shortcut that the model might adopt, we take a natural pair $(A, B)$ standing in a specific relation and negate one or both of its sentences. If we negate $A$, this implies that the primitives $fwd$ and $exh$ swap as well as $rev$ and $exc$. Negating both swaps $fwd$ with $rev$ and $exc$ with $exh$. Table~\ref{tab:negmaps} in Appendix~\ref{app:generators} gives the resulting maps.

\subsection{Synthetic datasets generated by algorithm}
\label{sec:synth}

The next source of data are pairs of sentences that are synthetically generated via an algorithm from templates. The main idea here is to use the possible world interpretation of natural logic to compose pairs of sentences that stand in a specific relation. 

The basic entity is a \textit{scene} $\sigma$ which is a finite set of explicitly listed possible states, for example, the set of possible birthplaces of a specific person. We write $W_{\sigma}$ for this set. An atom is then a pair $(\sigma, S)$ where $S \subseteq W_{\sigma}$ is a subset of the possible worlds associated with the scene. For example, the atom `Laura was born in Italy' denotes the set of birthplace-worlds of Laura that are actually in Italy. Every scene contains an explicit `other' world for all possibilities that are not names, so that, e.g. `Laura was born in Italy' and `Laura was born in Spain' are not accidentally exhaustive. To obtain complex sentences atoms can be composed by forming conjunctions, disjunctions and negations.

Scenes are taken to be logically independent. Thus, the worlds for a pair of sentences that mention the scenes $\sigma_1,\dots,\sigma_n$ are the tuples in $W = W_{\sigma_1} \times \dots W_{\sigma_n}$, and each sentence denotes a subset of $W$. Since $W$ is finite, the relation between the two sentences $x,y \subseteq W$ is computed exactly by checking which of the four sets $x \cap y$, $x \cap y^c$, $x^c \cap y$, $x^c \cap y^c$ are empty. Pairs in which one sentence is a tautology or contradiction ($x = W$ or $x = \varnothing$) are discarded.

The generator has seven families of templates described in Table~\ref{tab:synth} in Appendix~\ref{app:generators} with about 470 templates in total, several paraphrases per template, and pools of names, companies and towns. The lexical families take their antonyms, co-hyponyms and hypernyms from the same WordNet lexicon as in Section \ref{sec:manufacture}. Complementary antonyms (open/closed) form scenes with two worlds and gradable antonyms (cheap/expensive) scenes with a third middle world.

We generate 8{,}000 training pairs per relation (56{,}000 in total) and 1{,}000 development and 1{,}000 test pairs per relation. The test split uses its own templates and its own pools of names, companies and towns, while the development split shares the templates of the training split. 

%% file: model_architectures.tex
\section{Model Architectures}
\label{sec:models}

All model architectures that we compare are binary cross encoders for sentence pairs \citep{devlin_bert_2019, humeau_poly-encoders_2020}, apart from the biencoder that we include just for comparison. A pair of sentences $A$, $B$ is first composed to a single token sequence $\langle \mathrm{cls} \rangle \; A  \; \langle \mathrm{sep} \rangle \; B \; \langle \mathrm{sep} \rangle$ and then fed into a transformer encoder \citep{vaswani_attention_2017}. We use DeBERTA-v3-large \citep{he_debertav3_2023}, starting from the pretrained model \texttt{microsoft/deberta-v3-large} and not from a model already finetuned on NLI. From the encoders output, we only keep the final state of the transformed $\langle \mathrm{cls} \rangle$ token, which is a vector $h \in \mathbb{R}^{1024}$. This is then fed into one or two \textit{heads} which are either single linear layers or MLPs with one hidden `bottleneck' layer. The output logits are then turned into probabilities by softmax or by sigmoids, depending on whether the outputs are mutually exclusive (the seven relations), or not (the four primitives). The models only differ in their heads and in terms of their loss. The heads test whether it helps to build the structure of natural logic into the model, either by predicting the four primitives from which the relations are built or by grading the loss by them. 

The main reason why we feed the two sentences into the encoder together is that the attention mechanism needs to run over both of them simultaneously in order to detect the logical relation, allowing each token of one sentence to attend to each token of the other sentence. If we were to embed them separately and then compare the two independent embeddings (e.g. via an MLP or just cosine similarity) much of the information needed for the exact logical relation is lost. We verified this by training such a bi-encoder (Section~\ref{sec:models-other}), which was far worse than the cross-encoders.

\begin{table*}[t]
\centering
\caption{The models. MLP is Linear(1024, 256), GELU, Linear(256, $k$). Params counts the parameters of the heads.}
\label{tab:models}
\scriptsize
\setlength{\tabcolsep}{4pt}
\begin{tabular}{llllr}
\toprule
model & head(s) on $h$ & output & loss on & params \\
\midrule
single head (MLP)    & MLP, $k=7$            & softmax over 7 relations & $p$ & 0.26M \\
single head (linear) & Linear(1024, 7)       & softmax over 7 relations & $p$ & 7k \\
primitive-only       & MLP, $k=4$ + decoder  & softmax over $M u$ & $p^{\mathrm{dec}}$ & 0.26M \\
primitive-only (BCE) & MLP, $k=4$ + decoder  & 4 sigmoids, decoded to predict & $q$ (BCE) & 0.26M \\
dual head (MLP)      & MLPs, $k=7$ and $k=4$ + decoder & softmax 7 (prediction) + softmax over $M u$ & $p$, $p^{\mathrm{dec}}$ & 0.53M \\
dual head (linear)   & Linear(1024, 7) and Linear(1024, 4) + decoder & as dual head (MLP) & $p$, $p^{\mathrm{dec}}$ & 11k \\
\midrule
hierarchical         & MLPs, $k=5$ and $k=7$ & 5 buckets $\times$ relation in bucket & $p$ & 0.53M \\
bi-encoder           & MLPs on $[u; v; u-v; |u-v|; u \odot v]$ & as dual head & $p$, $p^{\mathrm{dec}}$ & 2.6M \\
frozen probe         & as dual head (MLP), encoder frozen & as dual head & $p$, $p^{\mathrm{dec}}$ & 0.53M \\
\bottomrule
\end{tabular}
\end{table*}

\subsection{What all models share}
\label{sec:models-common}

\paragraph{Input and encoder.} The tokeniser splits $A$ and $B$ into subword tokens $a_1, \dots, a_n$ and $b_1, \dots , b_m$. The pair is truncated to at most 96 tokens in total. The encoder has 24 transformer layers with hidden size $d = 1024$ and 434M parameters, 131M of which are the embeddings of its 128k-token vocabulary. We write
\begin{equation}
    h = \mathrm{Enc}_\theta(\langle \mathrm{cls}\rangle \, A \, 
    \langle \mathrm{sep}\rangle \, B \, \langle \mathrm{sep} \rangle)_{\langle \mathrm{cls} \rangle} \in \mathbb{R}^{d}
\end{equation}
for the final hidden state of the $\langle \mathrm{cls} \rangle$ token, where $\theta$ are the encoder's weights. The states of all other tokens are not used.

\paragraph{Heads.}
A head maps $h$ to $k$ logits. We use two kinds:
\begin{align}
    f^{\mathrm{lin}}(h) &= W \, \mathrm{drop}(h) + b, \\
    \begin{split}
    f^{\mathrm{mlp}}(h) &= W_2 \, \mathrm{drop} \big(\mathrm{GELU}(W_1 \, \mathrm{drop}(h) + b_1)\big) \\
      &\quad + b_2
    \end{split}
\end{align}
with $W \in \mathbb{R}^{k \times d}$, $W_1 \in \mathbb{R}^{m \times d}$, $W_2 \in \mathbb{R}^{k \times m}$, bottleneck width $m = 256$, dropout rate $0.2$ and the GELU activation \citep{hendrycks_gaussian_2016}. The linear head can be thought of as a logistic regression on $h$ which means that the seven classes must then be linearly separable in the encoder's output. The MLP head adds one non-linear layer that can recombine the features of $h$ first. Every architecture comes with an MLP version and the single and dual head also with a linear version, so the effect of the bottleneck can be measured.

\subsection{Single head}
\label{sec:models-single}

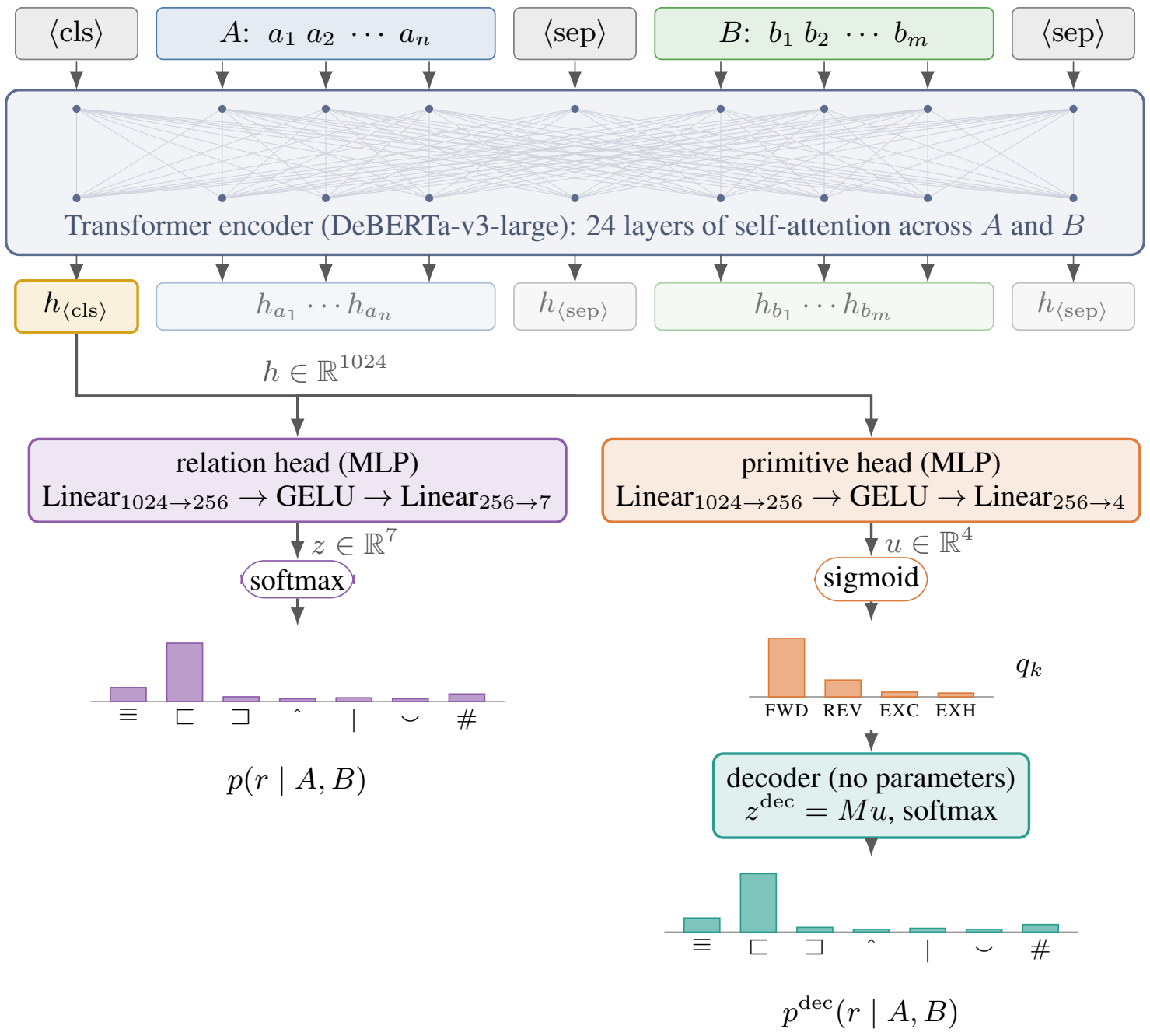
\begin{figure*}[t]
\centering
\scalebox{0.8}{%
\begin{tikzpicture}
  \natlogencoder
  \coordinate (split) at (5.95,-3.85);
  \draw[thick, black!65] (hcls.south) |- node[pos=0.75, above, font=\footnotesize] {$h \in \mathbb{R}^{1024}$} (split);
  \node[head=relC] (rh) at (3.0,-4.75)
    {relation head (MLP)\\ Linear$_{1024 \to 256}$ $\to$ GELU $\to$ Linear$_{256 \to 7}$};
  \node[head=primC] (ph) at (9.1,-4.75)
    {primitive head (MLP)\\ Linear$_{1024 \to 256}$ $\to$ GELU $\to$ Linear$_{256 \to 4}$};
  \draw[arr] (split) -| (rh.north);
  \draw[arr] (split) -| (ph.north);
  \node[act=relC] (sm) at (3.0,-5.80) {softmax};
  \draw[arr] (rh.south) -- node[right, font=\footnotesize] {$z \in \mathbb{R}^7$} (sm.north);
  \relbars{3.0}{-7.10}{relC}
  \draw[arr] (sm.south) -- (3.0,-6.30);
  \node[font=\footnotesize] at (3.0,-7.95) {$p(r \mid A, B)$};
  \node[act=primC] (sg) at (9.1,-5.80) {sigmoid};
  \draw[arr] (ph.south) -- node[right, font=\footnotesize] {$u \in \mathbb{R}^4$} (sg.north);
  \primbars{9.1}{-7.05}{primC}
  \draw[arr] (sg.south) -- (9.1,-6.25);
  \node[font=\footnotesize, anchor=west] at (10.5,-6.75) {$q_k$};
  \node[head=decC] (dec) at (9.1,-8.10)
    {decoder (no parameters)\\ $z^{\mathrm{dec}} = M u$, softmax};
  \draw[arr] (9.1,-7.40) -- (dec.north);
  \relbars{9.1}{-9.55}{decC}
  \draw[arr] (dec.south) -- (9.1,-8.75);
  \node[font=\footnotesize] at (9.1,-10.40) {$p^{\mathrm{dec}}(r \mid A, B)$};
\end{tikzpicture}}
\caption{The models. The pair is encoded jointly and the final $\langle\mathrm{cls}\rangle$ state $h$ goes to the heads. The single head is the left branch, the primitive-only model the right branch and the dual head both, predicting with the left one. In the linear versions each MLP is a single linear layer.}
\label{fig:models}
\label{fig:single}
\label{fig:prim}
\label{fig:dual}
\end{figure*}

The single head is the most direct model. One head has seven outputs, one per relation, followed by a softmax (Figure~\ref{fig:models}, left branch).
\begin{equation}
    z = f(h) \in \mathbb{R}^7, \qquad
    p_r = \frac{e^{z_r}}{\sum_{r' \in \mathcal{R}} e^{z_{r'}}} \quad (r \in \mathcal{R})
\end{equation}
where $\mathcal{R}$ is the set of seven relations and $f$ is either the MLP head ($f^{\mathrm{mlp}}$) or the linear head ($f^{\mathrm{lin}}$). The prediction is the most probable relation $\hat r = \arg\max_r p_r$. Since exactly one of the seven relations holds for any pair, a softmax gives a natural probability distribution $p$ over $\mathcal{R}$.

\paragraph{Label loss.} For a definite label $y$ we use the cross-entropy loss
\begin{equation}
     \ell^{\mathrm{CE}} = - \log p_y.
     \label{eq:ce}
\end{equation}

\paragraph{Set loss.} Some wrong answers are closer to the gold label than others. A model that predicts negation instead of equivalence is more wrong than one that predicts forward entailment, as their primitive signatures show (Table~\ref{tab:relations}). Annotators, human or LLM, also confuse close relations more often, and some pairs admit several readings. For a pair whose annotation only fixes a set $S$ of relations (Table~\ref{tab:sets}) we therefore learn from the set itself, known as learning from partial labels \citep{cour_learning_2011}, by maximising the probability that the prediction falls \textit{inside} the set. With $P(S) = \sum_{r \in S} p_r$ the \textit{set loss} is
\begin{equation}
\ell^{\mathrm{set}}(S) = - \log \sum_{r \in S} p_r .
\label{eq:setloss}
\end{equation}
For $S = \{y\}$ this is the ordinary cross-entropy. The gradient pushes probability out of the relations outside $S$ and into the set, distributed in proportion to how much the model already prefers each member, so the loss is indifferent to how the probability is spread within the set (Appendix~\ref{app:losses}).

\paragraph{Combined loss.} We also combine the two losses with a weight $\lambda \geq 0$.
\begin{equation}
  \begin{split}
    \ell^{\mathrm{set+\lambda}} &= \ell^{\mathrm{set}}(S)
    + \lambda \, \ell^{\mathrm{CE}}(y) \\
    &= -\log \sum_{r \in S} p_r - \lambda \log p_y
      \quad (|S| > 1).
  \end{split}
  \label{eq:rel-loss}
\end{equation}
For $\lambda = 0$ this is the pure set loss, and as $\lambda \to \infty$ the set term becomes negligible and the row trains like a definite label. We compare several values of $\lambda$ in our experiments.

\paragraph{Total loss.} Whichever of $\ell^{\mathrm{CE}}$, $\ell^{\mathrm{set}}$ and $\ell^{\mathrm{set + \lambda}}$ is used, we write $\ell_i^{\mathrm{rel}}$ for the loss of row $i$. The \textit{relation loss} of a batch $\mathcal{B}$ is the mean
\begin{equation}
    \mathcal{L}_{\mathrm{rel}} = \frac{1}{|\mathcal{B}|} \sum_{i \in \mathcal{B}} \omega_i \, \ell^{\mathrm{rel}}_i
\end{equation}
where $\omega_i$ is the row's weight. The single head is trained with this term alone, $\mathcal{L} = \mathcal{L}_{\mathrm{rel}}(p)$.

\subsection{Primitive-only}
\label{sec:models-prim}

The primitive-only model does not predict the seven relations directly (Figure~\ref{fig:models}, right branch). Its head has four outputs, one for each primitive ($\pfwd{}$, $\prev{}$, $\pexc{}$, $\pexh{}$), each with its own sigmoid since the primitives are not mutually exclusive.
\begin{equation}
    u = f^{\mathrm{mlp}}(h) \in \mathbb{R}^4, \quad
    q_k = \sigma(u_k)
\end{equation}
We treat $q_k$ as the probability that primitive $k$ holds and the four as independent.

\paragraph{The decoder.} Every relation $r$ has a unique signature $t_r \in \{0,1\}^4$ (Table~\ref{tab:relations}). A decoder without parameters turns the four primitives into a distribution over the seven relations, namely the probability of four independent bits with probabilities $q_k$, conditioned on the bits forming one of the seven valid signatures. This turns out to be a softmax over the sums of the primitive logits (Appendix~\ref{app:losses}),
\begin{equation}
  \begin{split}
    p^{\mathrm{dec}}_r &= \frac{e^{z_r}}{\sum_{r'}e^{z_{r'}}}
    \quad \text{with} \\
    z_r &= \sum_{k =1}^4 t_{rk} \, u_k = (M u)_r
  \end{split}
\label{eq:prim-linear}
\end{equation}
where $M \in \{0,1\}^{7 \times 4}$ is the matrix of signatures. The logit of a relation is the sum of the primitive logits of the bits it has, e.g.\ $z_{\eqv} = u_{\pfwd{}} + u_{\prev{}}$. The signatures are thus output codes in the sense of \citet{dietterich_solving_1995} and the model predicts the bits of this code. The prediction is the most probable valid signature, which need not be the pattern obtained by rounding each $q_k$ (that pattern could be invalid).

\paragraph{Relation loss.} The primitive-only model is trained with the relation loss of the single head applied to the decoded distribution, $\mathcal{L} = \mathcal{L}_{\mathrm{rel}}(p^{\mathrm{dec}})$. Since the decoder is differentiable, the gradient reaches the primitive head, and the loss becomes \textit{graded}, which the single head is not. For a label $y$ the gradient with respect to $u_k$ is $\pi_k - t_{yk}$, where $\pi_k$ is the probability of primitive $k$ implied by $p^{\mathrm{dec}}$. The error is thus measured bit by bit. If the label is negation $(0,0,1,1)$ and the model predicts alternation $(0,0,1,0)$, only the $\pexh{}$ bit receives a gradient and the $\pexc{}$ bit, which the model already got right, is left alone. A rare relation also shares its bits with frequent ones. Cover $(0,0,0,1)$ shares $\pexh{}=1$ with negation, so this bit is trained by every negation row as well.

\paragraph{Primitive loss.} A more direct way is to train the four primitives as four binary classifications, without the decoder. A row with label $y$ and label set $S$ fixes the bits $F$ on which all members of $S$ agree, with values $t_k$ for $k \in F$ (all four bits, $t = t_y$, if $S = \{y\}$). The \textit{primitive-only (BCE)} model is trained with the binary cross-entropy on exactly these bits, averaged over all supervised bits of the batch,
\begin{equation}
  \begin{split}
    \mathcal{L}_{\mathrm{Prim}}
    = \frac{1}{\sum_{i \in \mathcal{B}} |F_i|} &\sum_{i \in \mathcal{B}} \sum_{k \in F_i}
    \big(-t_{ik} \log q_{ik} \\
    &- (1-t_{ik}) \log (1- q_{ik})\big) .
  \end{split}
    \label{eq:prim-loss}
\end{equation}
The relation loss through the decoder is this binary cross-entropy plus a term that renormalises over the seven valid signatures (Appendix~\ref{app:losses}). The BCE version therefore lacks two things. It does not penalise probability on the nine impossible patterns, and the open bits of a set receive no gradient at all. For the same reason $\lambda$ has no effect on this model.

\subsection{Dual head}
\label{sec:models-dual}

The dual head combines the two previous models (Figure~\ref{fig:models}, both branches). A relation head with seven outputs and a softmax and a primitive head with four outputs, decoded exactly as in the primitive-only model, work in parallel on the same pooled vector $h$.
\begin{equation}
  \begin{aligned}
    z &= f_{\mathrm{rel}}(h) \in \mathbb{R}^7, & p &= \mathrm{softmax}(z), \\
    u &= f_{\mathrm{prim}}(h) \in \mathbb{R}^4, & p^{\mathrm{dec}} &= \mathrm{softmax} (M u)
  \end{aligned}
\end{equation}
Both heads are trained with the relation loss on the same label, label set and treatment,
\begin{equation}
    \mathcal{L} = \mathcal{L}_{\mathrm{rel}}(p) + \alpha \, \mathcal{L}_{\mathrm{rel}}(p^{\mathrm{dec}}) \qquad \alpha = 0.3,
    \label{eq:dual-loss}
\end{equation}
and only the relation head is used for prediction. The relation head can learn any decision boundary between the seven relations, while the primitive head makes the errors graded and shares the training signal of rare relations with frequent ones. Both act on the same encoder, so the encoder learns features that serve both. Both heads exist in an MLP and a linear version.

\subsection{Other models}
\label{sec:models-other}

The \textit{hierarchical} model first predicts one of five coarse buckets (same claim, one implies the other, contradictory, incompatible, neutral) and then the relation within the bucket, and is trained by the relation loss on the product of the two. Two further models serve only as points of comparison. The \textit{bi-encoder} encodes $A$ and $B$ separately into $u$ and $v$ and gives the dual head the features $[u; v; u - v; |u - v|; u \odot v]$ \citep{reimers_sentence-bert_2019}, so the two sentences never attend to each other. The \textit{frozen probe} is the dual head on an encoder whose weights are not trained, and shows how much of the task the pretrained encoder solves without fine-tuning. It collapses under set labels and is therefore trained with forced labels.

%% file: results.tex
\input{numbers}
\newcommand\best[1]{\textbf{\boldmath#1}}
\newcommand\res[2]{\nlpct{#1/#2}}
\newcommand\ressd[2]{\nlpct{#1/#2}\sbox\sdbox{\tiny\nlpctsd{#1/#2}}%
  \ifdim\wd\sdbox=0pt{\tiny\phantom{${}\pm{}$0.0}}\else{\tiny${}\pm{}$\usebox\sdbox}\fi}
\newsavebox\sdbox
\newcommand\resrow[2]{#1
  & \res{#2}{sick7-f1} & \res{#2}{sick7-negation-f1} & \res{#2}{sick7-alternation-f1}
  & \res{#2}{fracas-single-acc} & \res{#2}{med-acc} & \res{#2}{sicck-acc}
  & \res{#2}{mnli-mm-acc} & \res{#2}{anli-acc} & \res{#2}{lingnli-acc}
  & \res{#2}{mnli-mm-eq-share} & \res{#2}{own-test-ece} \\}
\newcommand\polrow[2]{#1
  & \res{#2}{sick7-f1} & \res{#2}{sick7-alternation-f1}
  & \res{#2}{fracas-single-acc} & \res{#2}{med-acc} & \res{#2}{sicck-acc}
  & \res{#2}{mnli-mm-acc} & \res{#2}{agree-mnli-mismatched-acc}
  & \res{#2}{anli-acc} & \res{#2}{agree-anli-test-acc}
  & \res{#2}{lingnli-acc} & \res{#2}{agree-lingnli-dev-acc} \\}
\newcommand\refrow[2]{#1
  & \res{#2}{mnli-mm-acc} & \res{#2}{agree-mnli-mismatched-acc}
  & \res{#2}{anli-acc} & \res{#2}{agree-anli-test-acc}
  & \res{#2}{wanli-acc} & \res{#2}{agree-wanli-test-acc}
  & \res{#2}{lingnli-acc} & \res{#2}{agree-lingnli-dev-acc}
  & \res{#2}{agree-sick-acc}
  & \res{#2}{fracas-single-acc} & \res{#2}{fracas-all-acc}
  & \res{#2}{sick-test-acc} & \res{#2}{med-acc} & \res{#2}{sicck-acc} \\}

\section{Experiments and results}
\label{sec:results}

\subsection{Experimental setup}
\label{sec:setup}

\paragraph{Training.} All models are trained on the corpus of Table~\ref{tab:corpus} with the same hyperparameters. We use AdamW \citep{loshchilov_decoupled_2019} with learning rate $10^{-5}$ for the encoder and three times that for the heads, a linear schedule with 10\% warm-up, an effective batch size of 64 and three epochs. Pairs are truncated to 96 tokens. Every epoch draws as many rows as the corpus has, sampled uniformly over the seven classes, and every row has weight $\omega_i = 1$. The checkpoint of a run is the epoch with the best seven-way macro-F1 on the development split, whose pairs are labelled and read in the same way as the run's training pairs.

\paragraph{Label treatments.} The runs differ in how they use the labels of Section~\ref{sec:datasets}.
\begin{enumerate}
    \item \textbf{Forced}. Every pair is trained on its forced label with the cross-entropy loss $\ell^{\mathrm{CE}}$ and the label sets are ignored.
    \item \textbf{LLM}. Every pair is trained on its LLM label with $\ell^{\mathrm{CE}}$ and the label sets are ignored.
    \item \textbf{Set}. Every pair is trained on its label set alone with the set loss $\ell^{\mathrm{set}}$ of \eqref{eq:setloss}.
    \item $\textbf{Set+LLM}_{\lambda}$. Every pair is trained on its label set and its LLM label with the combined loss $\ell^{\mathrm{set}+\lambda}$ of \eqref{eq:rel-loss}, for $\lambda \in \{0.1, 0.3, 1, 3\}$.
\end{enumerate}
Comparing Forced with LLM measures the value of the LLM annotation and comparing LLM with Set and $\mathrm{Set{+}LLM}_{\lambda}$ measures the value of the label sets. We also tried a soft target that puts 0.9 on the LLM label and spreads the rest over the label set. It was as accurate as LLM and $\mathrm{Set{+}LLM}_\lambda$ but the worst calibrated in every model and policy, so we do not report it further.

\paragraph{Label policies.} About a fifth of the pairs decided by the LLM lie outside the human set (Section~\ref{sec:llm-labels}). We compare three ways to treat them.
\begin{enumerate}
    \item \textbf{Replace} trusts the LLM. Its answer becomes the label and, where label sets are used, the set becomes the singleton of that answer.
    \item \textbf{Crowd} trusts the human annotation. The pair keeps its human set and is trained on the forced label of that set.
    \item \textbf{Drop} removes these pairs from training.
\end{enumerate}
Under every policy the pairs the LLM marked as unsure are not trained on. Forced needs no policy, since it never uses the LLM answer.

\paragraph{Runs.} The dual head, the primitive-only model and the linear single head are trained under Forced, under LLM, under Set and under every $\mathrm{Set{+}LLM}_\lambda$ with each of the three policies. For the primitive-only (BCE) model $\lambda$ has no effect, so it has one set run per policy. Under Forced and under drop, LLM, Set and $\mathrm{Set{+}LLM}_{0.3}$ are trained with three seeds and all other runs with one. The single head (MLP), the linear dual head, the hierarchical model and the bi-encoder are trained once under $\mathrm{Set{+}LLM}_{0.3}$ with drop, and the frozen probe once under Forced.

\paragraph{Test data.} We never train or select on the test data. The three-way test sets are MNLI-mm (MNLI's mismatched development split), the test splits of ANLI (rounds 1 to 3) and WANLI and LingNLI's development split. A seven-way prediction is counted as correct if it lies in the class of the gold label, i.e. in $\{\eqv, \fwd\}$ for entailment, $\{\nega, \alt\}$ for contradiction and $\{\rev, \cov, \ind\}$ for neutral. On the SICK test split we use the pairs whose two annotated directions fix the relation (SICK-7). We also use three benchmarks of logical inference. \textit{FraCaS} \citep{cooper_using_1996, maccartney_fracas_nodate} consists of hand-built inference problems in nine sections, answered yes, no or unknown. \textit{MED} \citep{yanaka_can_2019} contains pairs from linguistics publications and from crowdsourcing that test upward and downward monotonicity. \textit{SICCK} \citep{akoju_synthetic_2023} modifies SICK pairs with quantifiers, negation and modifiers and labels them with the seven relations. These three are scored by whether the prediction lies in the set of relations their label allows. For FraCaS we report the problems with a single premise, which MacCartney and Manning used to evaluate NatLog, and all problems with their premises joined into one text. We also score the test pairs of our own corpus separately on the pairs where the LLM agrees with the crowd, i.e. where its answer lies inside the human set. Two further columns describe the behaviour of a model rather than its accuracy. The \textit{EQ share} is the share of MNLI-mm entailments that the model calls equivalences, which shows whether it uses the relation $\eqv$ at all. The \textit{expected calibration error} (ECE) on the test pairs of our corpus measures how far the model's confidence differs from its accuracy, and lower is better.

\paragraph{Reference models.} We compare with two three-way cross-encoders of the same size. The first is \texttt{nli-\allowbreak deberta-\allowbreak v3-\allowbreak large} \citep{sentence_transformers_cross-encodernli-deberta-v3-large_nodate}, trained on SNLI and MNLI, and the second is the model of \citet{laurer_deberta-v3-large-mnli-fever-anli-ling-wanli_nodate}, trained on MNLI, FEVER-NLI, ANLI, LingNLI and WANLI. On the three-way test sets and on FraCaS they answer directly. On SICK-7, MED and SICCK we run them in both directions and map the two verdicts to one relation. Entailment in both directions gives $\eqv$, entailment in one direction and neutral in the other gives $\fwd$ or $\rev$, neutral in both gives $\ind$ and contradiction in either direction gives $\alt$. This mapping can never answer negation or cover, so on these three benchmarks the reference models are at a disadvantage by construction.

\subsection{Label treatments and architectures}
\label{sec:res-arch}

Table~\ref{tab:res-arch} shows the four models under each label treatment with the drop policy, averaged over three seeds. The standard deviations over seeds are given in Appendix~\ref{app:results}.

\paragraph{Treatments.} The LLM labels pay off clearly. In every model LLM and $\mathrm{Set{+}LLM}_{0.3}$ are far better than Forced on SICK-7, FraCaS and MED. The largest difference is on negation. Forced learns that contradictions are alternations and so it hardly separates negation from alternation, while every model trained on the LLM labels does. Forced also never calls an MNLI entailment an equivalence. On the three-way test sets Forced is ahead, since it is trained on the crowd reading of every pair, including the pairs drop removes (Section~\ref{sec:res-policies}).

Between LLM and $\mathrm{Set{+}LLM}_{0.3}$ the differences are within the spread over seeds on nearly every column, which is in line with the theory, since both share the same optimum (Section~\ref{sec:models-single}). The set loss raises the three-way accuracy on MNLI-mm slightly in every model. The exception is Set, the set loss alone. It shifts many entailments onto equivalence, as the set loss is indifferent to how the probability is spread within the set, and the shift varies strongly between seeds. Already a small $\lambda$ prevents this. Over the full range of $\lambda$ (Appendix~\ref{app:results}) the share of equivalences stays at about a fifth for every $\lambda \geq 0.1$, close to our hand estimate of the true share, and $\mathrm{Set{+}LLM}_3$ is slightly ahead of LLM on SICK-7 in every model and policy. We use $\mathrm{Set{+}LLM}_{0.3}$ in the remaining comparisons.

\paragraph{Architectures.} Building the primitives of natural logic into the model does not help when the labels are definite. Under Forced and LLM the four models are within the spread over seeds of each other on almost every column, and the label treatment affects all of them in the same way. The primitives matter where the labels leave the relation open. Under Set the label set does not say how the probability should be spread within it, and here the models differ. The dual head and the single head shift many entailments onto equivalence and vary strongly between seeds. The primitive-only model shifts fewer, and the BCE model, whose set loss supervises only the primitives the set fixes, the fewest. The primitives thus act as an inductive bias, which decides only where the data does not. The BCE model is also the best calibrated model under every treatment, and under the other two policies as well (Appendix~\ref{app:results}).

That the architecture matters so little with definite labels has a simple reason. The models differ only in the last layer, and a fully finetuned encoder can adapt its features to it. The primitive-only model, for example, is a linear single head whose seven logits are confined to the four dimensions of the signatures \eqref{eq:prim-linear}. Its graded loss, under which a wrong relation costs less the more primitives it shares with the label, could still change which errors a model makes, but it hardly does (Table~\ref{tab:app-far}). For every model nearly all errors are one primitive away from the label, such as forward entailment for equivalence or alternation for negation, and only the primitive-only models make slightly fewer errors that are farther away. In a companion study we find that the encoders of our models represent exclusion and exhaustion as distinct directions in their upper layers, so the primitives are learned inside the encoder whether or not the head contains them.

The further heads in the lower part of Table~\ref{tab:res-arch} are within or close to the range of the four models. The bi-encoder, whose sentences never attend to each other, is far behind on every column, and the frozen probe fails on most of them and stays below the best constant answer on FraCaS and SICCK (Table~\ref{tab:res-ref}). What matters is that the encoder sees both sentences together and is finetuned, not the form of the head.

\begin{table*}[t]
\centering
\caption{Label treatments and architectures (in \%, averaged over three seeds except the further models). The BCE model has no $\lambda$, so its rows under Set and $\mathrm{Set{+}LLM}_{0.3}$ are the same runs. EQ share is the share of MNLI-mm entailments predicted as equivalence.}
\label{tab:res-arch}
\scriptsize
\setlength{\tabcolsep}{4pt}
\begin{tabular}{l|rrr|rrr|rrr|rr}
\toprule
\multicolumn{12}{c}{\textbf{Every model under every label treatment, drop policy}} \\
\midrule
 & \multicolumn{3}{c|}{SICK-7 F1} & \multicolumn{3}{c|}{set accuracy} & \multicolumn{3}{c|}{three-way accuracy} & EQ & \\
model & all & NEG & ALT & FraCaS & MED & SICCK & MNLI-mm & ANLI & LingNLI & share & ECE \\
\midrule
\multicolumn{12}{l}{\emph{Forced}} \\
\resrow{dual head}{dual-head/forced}
\resrow{single head (linear)}{single-head-linear/forced}
\resrow{primitive-only}{primitive-only/forced}
\resrow{primitive-only (BCE)}{primitive-only-bce/forced}
\midrule
\multicolumn{12}{l}{\emph{LLM}} \\
\resrow{dual head}{dual-head/llm/drop}
\resrow{single head (linear)}{single-head-linear/llm/drop}
\resrow{primitive-only}{primitive-only/llm/drop}
\resrow{primitive-only (BCE)}{primitive-only-bce/llm/drop}
\midrule
\multicolumn{12}{l}{\emph{Set}} \\
\resrow{dual head}{dual-head/set0/drop}
\resrow{single head (linear)}{single-head-linear/set0/drop}
\resrow{primitive-only}{primitive-only/set0/drop}
\resrow{primitive-only (BCE)}{primitive-only-bce/set/drop}
\midrule
\multicolumn{12}{l}{\emph{$\mathrm{Set{+}LLM}_{0.3}$}} \\
\resrow{dual head}{dual-head/set0.3/drop}
\resrow{single head (linear)}{single-head-linear/set0.3/drop}
\resrow{primitive-only}{primitive-only/set0.3/drop}
\resrow{primitive-only (BCE)}{primitive-only-bce/set/drop}
\midrule
\multicolumn{12}{l}{\emph{Further models, $\mathrm{Set{+}LLM}_{0.3}$ (frozen probe Forced), one seed}} \\
\resrow{single head (MLP)}{single-head/set0.3/drop}
\resrow{dual head (linear)}{dual-head-linear/set0.3/drop}
\resrow{hierarchical}{hierarchical/set0.3/drop}
\resrow{bi-encoder}{bi-encoder/set0.3/drop}
\resrow{frozen probe (Forced)}{frozen-probe/forced}
\bottomrule
\end{tabular}
\end{table*}

\subsection{Label policies}
\label{sec:res-policies}

The policy matters much more than the treatment or the architecture, and no policy is best everywhere (Table~\ref{tab:res-policies}). It affects all four models in the same way. On the three-way test sets crowd is the best of the three. Drop loses some accuracy there and replace loses most, above all on MNLI-mm and LingNLI. On the logic benchmarks the order turns around. Replace is clearly ahead on MED, crowd is behind on SICCK, and on FraCaS the three policies are close. On SICK-7 drop is ahead of crowd and replace, mainly on alternation. SICK's annotators often judged pairs that swap a subject or an attribute as neutral, and replace learns from the LLM to call them alternations.

The \textit{agree} columns show where the differences on the three-way test sets come from. The test sets are scored against the crowd's verdict. On the pairs where the crowd and the LLM agree, most of the gap of replace disappears and it is ahead of crowd on ANLI, and drop is ahead of crowd on every source and in every model. The losses of replace and drop are therefore losses on the pairs where the LLM and the crowd disagree. On these pairs the test label is the crowd's and so it cannot decide which of the two is right. A blind hand check of such training pairs found the LLM right far more often than the crowd (Section~\ref{sec:llm-labels}). Most of them are crowd entailments or contradictions that the LLM calls independence, i.e. the crowd reading assumes more than the sentences say. This is exactly what the logic benchmarks penalise. The agreement pairs are selected by the same rule as the training pairs of drop, which favours drop on them in the same way as the full test sets favour crowd.

Which policy is preferable depends on what the model is for. A model that should reproduce crowd judgements should be trained with crowd and a model that should recover the logical relation should not. Drop would be a compromise. It loses a few points against crowd on the three-way test sets and is the best or close to the best on the agreement pairs and the logic benchmarks. The model we release is therefore the dual head trained under $\mathrm{Set{+}LLM}_{0.3}$ with drop.

\begin{table*}[t]
\centering
\caption{Label policies (in \%). Drop is averaged over three seeds, crowd and replace are one seed. \textit{all} is the accuracy on the whole test set and \textit{agree} on the test pairs of our corpus where the crowd and the LLM agree. For the BCE model $\mathrm{Set{+}LLM}_{0.3}$ means its set loss alone (Set).}
\label{tab:res-policies}
\scriptsize
\setlength{\tabcolsep}{4pt}
\begin{tabular}{l|rr|rrr|rr|rr|rr}
\toprule
\multicolumn{12}{c}{\textbf{Every model under every label policy, $\mathrm{Set{+}LLM}_{0.3}$}} \\
\midrule
 & \multicolumn{2}{c|}{SICK-7 F1} & \multicolumn{3}{c|}{set accuracy} & \multicolumn{6}{c}{three-way accuracy} \\
 & & & & & & \multicolumn{2}{c|}{MNLI-mm} & \multicolumn{2}{c|}{ANLI} & \multicolumn{2}{c}{LingNLI} \\
model & all & ALT & FraCaS & MED & SICCK & all & agree & all & agree & all & agree \\
\midrule
\multicolumn{12}{l}{\emph{replace}} \\
\polrow{dual head}{dual-head/set0.3/replace}
\polrow{single head (linear)}{single-head-linear/set0.3/replace}
\polrow{primitive-only}{primitive-only/set0.3/replace}
\polrow{primitive-only (BCE)}{primitive-only-bce/set/replace}
\midrule
\multicolumn{12}{l}{\emph{crowd}} \\
\polrow{dual head}{dual-head/set0.3/crowd}
\polrow{single head (linear)}{single-head-linear/set0.3/crowd}
\polrow{primitive-only}{primitive-only/set0.3/crowd}
\polrow{primitive-only (BCE)}{primitive-only-bce/set/crowd}
\midrule
\multicolumn{12}{l}{\emph{drop}} \\
\polrow{dual head}{dual-head/set0.3/drop}
\polrow{single head (linear)}{single-head-linear/set0.3/drop}
\polrow{primitive-only}{primitive-only/set0.3/drop}
\polrow{primitive-only (BCE)}{primitive-only-bce/set/drop}
\midrule
test pairs & & & & & & 9{,}832 & 6{,}673 & 3{,}200 & 1{,}751 & 7{,}371 & 4{,}668 \\
\bottomrule
\end{tabular}
\end{table*}

\subsection{Comparison with other models}

Table~\ref{tab:res-ref} compares our dual head with the two reference models, with MacCartney and Manning's NatLog system and with the best constant answer. NatLog is a system that derives the relation by aligning the two sentences into a sequence of edits, projecting the relation of each edit through its monotonicity context and composing them with the join \citep{maccartney_modeling_2008}. The best constant answer is the accuracy of a model that always gives the same answer, namely the one that is correct most often on that benchmark. It shows how much of a benchmark can be solved without reading the sentences at all.

On the three-way test sets the model trained with crowd is on par with \texttt{nli-\allowbreak deberta-\allowbreak v3-\allowbreak large} on MNLI-mm and clearly better on ANLI, WANLI and LingNLI. It stays slightly behind the model of \citet{laurer_deberta-v3-large-mnli-fever-anli-ling-wanli_nodate} on MNLI-mm, ANLI and WANLI and is level with it on LingNLI, although it was trained without FEVER-NLI and answers in seven classes instead of three. On the agreement pairs the model trained with drop is better than both reference models on every source, and the model trained with replace is better on ANLI, WANLI and SICK-test.

On the benchmarks that test logical relations all three of our models are well ahead of both reference models on SICK-7, MED and SICCK. These three are partly favoured by construction, since the reference models can only express five of the seven relations there. FraCaS is three-way and needs no such mapping. There all three of our models are better than both reference models and than NatLog on the single-premise problems, and on all problems they are level with the stronger reference model or ahead of it.

\begin{table*}[t]
\centering
\caption{Comparison with other models (in \%). Our dual head is trained under $\mathrm{Set{+}LLM}_{0.3}$. Drop is averaged over three seeds, crowd and replace are one seed. \textit{all} is three-way accuracy on the whole test set and \textit{agree} on the test pairs of our corpus where the crowd and the LLM agree. The reference models answer three-way and are mapped to relations on SICK-7, MED and SICCK.}
\label{tab:res-ref}
\scriptsize
\setlength{\tabcolsep}{2.8pt}
\begin{tabular}{l|rrrrrrrrr|rr|rrr}
\toprule
\multicolumn{15}{c}{\textbf{Our models against three-way models, NatLog and the best constant answer}} \\
\midrule
 & \multicolumn{9}{c|}{three-way accuracy} & \multicolumn{2}{c|}{FraCaS} & \multicolumn{3}{c}{seven-way and set accuracy} \\
 & \multicolumn{2}{c}{MNLI-mm} & \multicolumn{2}{c}{ANLI} & \multicolumn{2}{c}{WANLI} & \multicolumn{2}{c}{LingNLI} & SICK & & & & & \\
model & all & agree & all & agree & all & agree & all & agree & agree & 1 prem. & all & SICK-7 & MED & SICCK \\
\midrule
best constant & -- & -- & -- & -- & -- & -- & -- & -- & --
  & \res{best-constant}{fracas-single-acc} & \res{best-constant}{fracas-all-acc}
  & \res{best-constant}{sick-test-acc} & \res{best-constant}{med-acc}
  & \res{best-constant}{sicck-acc} \\
NatLog \citep{maccartney_modeling_2008} & -- & -- & -- & -- & -- & -- & -- & -- & -- & 70.5 & -- & -- & -- & -- \\
\refrow{nli-deberta-v3-large}{nli-deberta-v3-large}
\citet{laurer_deberta-v3-large-mnli-fever-anli-ling-wanli_nodate}
  & \best{\res{laurer}{mnli-mm-acc}} & \res{laurer}{agree-mnli-mismatched-acc}
  & \best{\res{laurer}{anli-acc}} & \res{laurer}{agree-anli-test-acc}
  & \best{\res{laurer}{wanli-acc}} & \res{laurer}{agree-wanli-test-acc}
  & \res{laurer}{lingnli-acc} & \res{laurer}{agree-lingnli-dev-acc}
  & \res{laurer}{agree-sick-acc}
  & \res{laurer}{fracas-single-acc} & \res{laurer}{fracas-all-acc}
  & \res{laurer}{sick-test-acc} & \res{laurer}{med-acc} & \res{laurer}{sicck-acc} \\
\midrule
ours, crowd
  & \res{dual-head/set0.3/crowd}{mnli-mm-acc} & \res{dual-head/set0.3/crowd}{agree-mnli-mismatched-acc}
  & \res{dual-head/set0.3/crowd}{anli-acc} & \res{dual-head/set0.3/crowd}{agree-anli-test-acc}
  & \res{dual-head/set0.3/crowd}{wanli-acc} & \res{dual-head/set0.3/crowd}{agree-wanli-test-acc}
  & \best{\res{dual-head/set0.3/crowd}{lingnli-acc}} & \res{dual-head/set0.3/crowd}{agree-lingnli-dev-acc}
  & \res{dual-head/set0.3/crowd}{agree-sick-acc}
  & \res{dual-head/set0.3/crowd}{fracas-single-acc} & \res{dual-head/set0.3/crowd}{fracas-all-acc}
  & \res{dual-head/set0.3/crowd}{sick-test-acc} & \res{dual-head/set0.3/crowd}{med-acc}
  & \res{dual-head/set0.3/crowd}{sicck-acc} \\
ours, drop
  & \res{dual-head/set0.3/drop}{mnli-mm-acc} & \best{\res{dual-head/set0.3/drop}{agree-mnli-mismatched-acc}}
  & \res{dual-head/set0.3/drop}{anli-acc} & \res{dual-head/set0.3/drop}{agree-anli-test-acc}
  & \res{dual-head/set0.3/drop}{wanli-acc} & \res{dual-head/set0.3/drop}{agree-wanli-test-acc}
  & \res{dual-head/set0.3/drop}{lingnli-acc} & \best{\res{dual-head/set0.3/drop}{agree-lingnli-dev-acc}}
  & \best{\res{dual-head/set0.3/drop}{agree-sick-acc}}
  & \best{\res{dual-head/set0.3/drop}{fracas-single-acc}} & \res{dual-head/set0.3/drop}{fracas-all-acc}
  & \best{\res{dual-head/set0.3/drop}{sick-test-acc}} & \res{dual-head/set0.3/drop}{med-acc}
  & \best{\res{dual-head/set0.3/drop}{sicck-acc}} \\
ours, replace
  & \res{dual-head/set0.3/replace}{mnli-mm-acc} & \res{dual-head/set0.3/replace}{agree-mnli-mismatched-acc}
  & \res{dual-head/set0.3/replace}{anli-acc} & \best{\res{dual-head/set0.3/replace}{agree-anli-test-acc}}
  & \res{dual-head/set0.3/replace}{wanli-acc} & \best{\res{dual-head/set0.3/replace}{agree-wanli-test-acc}}
  & \res{dual-head/set0.3/replace}{lingnli-acc} & \res{dual-head/set0.3/replace}{agree-lingnli-dev-acc}
  & \res{dual-head/set0.3/replace}{agree-sick-acc}
  & \res{dual-head/set0.3/replace}{fracas-single-acc} & \best{\res{dual-head/set0.3/replace}{fracas-all-acc}}
  & \res{dual-head/set0.3/replace}{sick-test-acc} & \best{\res{dual-head/set0.3/replace}{med-acc}}
  & \res{dual-head/set0.3/replace}{sicck-acc} \\
\bottomrule
\end{tabular}
\end{table*}

%% file: numbers.tex
\providecommand\nlpickm[6]{\ensuremath{#1}}
\providecommand\nlpicksd[6]{\ensuremath{#2}}
\providecommand\nlpickn[6]{#3}
\providecommand\nlpickpct[6]{\ensuremath{#4}}
\providecommand\nlpickpm[6]{\ensuremath{#5}}
\providecommand\nlpickpctsd[6]{\ensuremath{#6}}
\providecommand\nlgetb[2]{\expandafter#2#1}
\providecommand\nlget[2]{\ifcsname nl:#1\endcsname
  \expandafter\nlgetb\csname nl:#1\expandafter\endcsname\csname nlpick#2\endcsname
  \else\textbf{??}\message{^^JWARNING: number `#1' undefined^^J}\fi}
\providecommand\nlnum[1]{\nlget{#1}{m}}
\providecommand\nlpm[1]{\nlget{#1}{pm}}
\providecommand\nlsd[1]{\nlget{#1}{sd}}
\providecommand\nln[1]{\nlget{#1}{n}}
\providecommand\nlpct[1]{\nlget{#1}{pct}}
\providecommand\nlpctsd[1]{\nlget{#1}{pctsd}}
\providecommand\nlset[7]{\expandafter\def\csname nl:#1\endcsname{{#2}{#3}{#4}{#5}{#6}{#7}}}

\nlset{best-constant/fracas-all-acc}{0.608}{}{1}{60.8}{0.608}{}
\nlset{best-constant/fracas-single-acc}{0.557}{}{1}{55.7}{0.557}{}
\nlset{best-constant/med-acc}{0.503}{}{1}{50.3}{0.503}{}
\nlset{best-constant/sicck-acc}{0.455}{}{1}{45.5}{0.455}{}
\nlset{best-constant/sick-test-acc}{0.482}{}{1}{48.2}{0.482}{}
\nlset{bi-encoder/set0.3/drop/agree-anli-test-acc}{0.535}{}{1}{53.5}{0.535}{}
\nlset{bi-encoder/set0.3/drop/agree-anli-test-n}{1751}{}{1}{1751}{1751}{}
\nlset{bi-encoder/set0.3/drop/agree-lingnli-dev-acc}{0.731}{}{1}{73.1}{0.731}{}
\nlset{bi-encoder/set0.3/drop/agree-lingnli-dev-n}{4668}{}{1}{4668}{4668}{}
\nlset{bi-encoder/set0.3/drop/agree-mnli-mismatched-acc}{0.772}{}{1}{77.2}{0.772}{}
\nlset{bi-encoder/set0.3/drop/agree-mnli-mismatched-n}{6673}{}{1}{6673}{6673}{}
\nlset{bi-encoder/set0.3/drop/agree-sick-acc}{0.681}{}{1}{68.1}{0.681}{}
\nlset{bi-encoder/set0.3/drop/agree-sick-n}{4408}{}{1}{4408}{4408}{}
\nlset{bi-encoder/set0.3/drop/agree-wanli-test-acc}{0.677}{}{1}{67.7}{0.677}{}
\nlset{bi-encoder/set0.3/drop/agree-wanli-test-n}{3744}{}{1}{3744}{3744}{}
\nlset{bi-encoder/set0.3/drop/all-anli-test-acc}{0.493}{}{1}{49.3}{0.493}{}
\nlset{bi-encoder/set0.3/drop/all-anli-test-n}{2426}{}{1}{2426}{2426}{}
\nlset{bi-encoder/set0.3/drop/all-lingnli-dev-acc}{0.678}{}{1}{67.8}{0.678}{}
\nlset{bi-encoder/set0.3/drop/all-lingnli-dev-n}{6994}{}{1}{6994}{6994}{}
\nlset{bi-encoder/set0.3/drop/all-mnli-mismatched-acc}{0.732}{}{1}{73.2}{0.732}{}
\nlset{bi-encoder/set0.3/drop/all-mnli-mismatched-n}{8996}{}{1}{8996}{8996}{}
\nlset{bi-encoder/set0.3/drop/all-sick-acc}{0.658}{}{1}{65.8}{0.658}{}
\nlset{bi-encoder/set0.3/drop/all-sick-n}{4888}{}{1}{4888}{4888}{}
\nlset{bi-encoder/set0.3/drop/all-wanli-test-acc}{0.621}{}{1}{62.1}{0.621}{}
\nlset{bi-encoder/set0.3/drop/all-wanli-test-n}{4845}{}{1}{4845}{4845}{}
\nlset{bi-encoder/set0.3/drop/anli-acc}{0.491}{}{1}{49.1}{0.491}{}
\nlset{bi-encoder/set0.3/drop/checked-terms-acc}{0.214}{}{1}{21.4}{0.214}{}
\nlset{bi-encoder/set0.3/drop/checked-terms-alternation-f1}{0.207}{}{1}{20.7}{0.207}{}
\nlset{bi-encoder/set0.3/drop/checked-terms-cover-f1}{0.143}{}{1}{14.3}{0.143}{}
\nlset{bi-encoder/set0.3/drop/checked-terms-equivalence-f1}{0.146}{}{1}{14.6}{0.146}{}
\nlset{bi-encoder/set0.3/drop/checked-terms-forward-f1}{0.353}{}{1}{35.3}{0.353}{}
\nlset{bi-encoder/set0.3/drop/checked-terms-independence-f1}{0.000}{}{1}{0.0}{0.000}{}
\nlset{bi-encoder/set0.3/drop/checked-terms-negation-f1}{0.311}{}{1}{31.1}{0.311}{}
\nlset{bi-encoder/set0.3/drop/checked-terms-reverse-f1}{0.400}{}{1}{40.0}{0.400}{}
\nlset{bi-encoder/set0.3/drop/checked-theses-acc}{0.629}{}{1}{62.9}{0.629}{}
\nlset{bi-encoder/set0.3/drop/checked-theses-alternation-f1}{0.700}{}{1}{70.0}{0.700}{}
\nlset{bi-encoder/set0.3/drop/checked-theses-cover-f1}{0.667}{}{1}{66.7}{0.667}{}
\nlset{bi-encoder/set0.3/drop/checked-theses-equivalence-f1}{0.441}{}{1}{44.1}{0.441}{}
\nlset{bi-encoder/set0.3/drop/checked-theses-forward-f1}{0.649}{}{1}{64.9}{0.649}{}
\nlset{bi-encoder/set0.3/drop/checked-theses-independence-f1}{0.562}{}{1}{56.2}{0.562}{}
\nlset{bi-encoder/set0.3/drop/checked-theses-negation-f1}{0.773}{}{1}{77.3}{0.773}{}
\nlset{bi-encoder/set0.3/drop/checked-theses-reverse-f1}{0.684}{}{1}{68.4}{0.684}{}
\nlset{bi-encoder/set0.3/drop/far-errors}{0.308}{}{1}{30.8}{0.308}{}
\nlset{bi-encoder/set0.3/drop/fracas-all-acc}{0.644}{}{1}{64.4}{0.644}{}
\nlset{bi-encoder/set0.3/drop/fracas-single-acc}{0.634}{}{1}{63.4}{0.634}{}
\nlset{bi-encoder/set0.3/drop/lingnli-acc}{0.677}{}{1}{67.7}{0.677}{}
\nlset{bi-encoder/set0.3/drop/med-acc}{0.565}{}{1}{56.5}{0.565}{}
\nlset{bi-encoder/set0.3/drop/mnli-mm-acc}{0.725}{}{1}{72.5}{0.725}{}
\nlset{bi-encoder/set0.3/drop/mnli-mm-eq-share}{0.293}{}{1}{29.3}{0.293}{}
\nlset{bi-encoder/set0.3/drop/own-test-ece}{0.121}{}{1}{12.1}{0.121}{}
\nlset{bi-encoder/set0.3/drop/philosophy-test-f1}{0.490}{}{1}{49.0}{0.490}{}
\nlset{bi-encoder/set0.3/drop/philosophy-test-hard-f1}{0.394}{}{1}{39.4}{0.394}{}
\nlset{bi-encoder/set0.3/drop/sicck-acc}{0.365}{}{1}{36.5}{0.365}{}
\nlset{bi-encoder/set0.3/drop/sick-test-acc}{0.520}{}{1}{52.0}{0.520}{}
\nlset{bi-encoder/set0.3/drop/sick7-alternation-f1}{0.442}{}{1}{44.2}{0.442}{}
\nlset{bi-encoder/set0.3/drop/sick7-f1}{0.489}{}{1}{48.9}{0.489}{}
\nlset{bi-encoder/set0.3/drop/sick7-far-errors}{0.399}{}{1}{39.9}{0.399}{}
\nlset{bi-encoder/set0.3/drop/sick7-negation-f1}{0.786}{}{1}{78.6}{0.786}{}
\nlset{bi-encoder/set0.3/drop/wanli-acc}{0.619}{}{1}{61.9}{0.619}{}
\nlset{dual-head-linear/set0.3/drop/agree-anli-test-acc}{0.778}{}{1}{77.8}{0.778}{}
\nlset{dual-head-linear/set0.3/drop/agree-anli-test-n}{1751}{}{1}{1751}{1751}{}
\nlset{dual-head-linear/set0.3/drop/agree-lingnli-dev-acc}{0.939}{}{1}{93.9}{0.939}{}
\nlset{dual-head-linear/set0.3/drop/agree-lingnli-dev-n}{4668}{}{1}{4668}{4668}{}
\nlset{dual-head-linear/set0.3/drop/agree-mnli-mismatched-acc}{0.950}{}{1}{95.0}{0.950}{}
\nlset{dual-head-linear/set0.3/drop/agree-mnli-mismatched-n}{6673}{}{1}{6673}{6673}{}
\nlset{dual-head-linear/set0.3/drop/agree-sick-acc}{0.903}{}{1}{90.3}{0.903}{}
\nlset{dual-head-linear/set0.3/drop/agree-sick-n}{4408}{}{1}{4408}{4408}{}
\nlset{dual-head-linear/set0.3/drop/agree-wanli-test-acc}{0.870}{}{1}{87.0}{0.870}{}
\nlset{dual-head-linear/set0.3/drop/agree-wanli-test-n}{3744}{}{1}{3744}{3744}{}
\nlset{dual-head-linear/set0.3/drop/all-anli-test-acc}{0.663}{}{1}{66.3}{0.663}{}
\nlset{dual-head-linear/set0.3/drop/all-anli-test-n}{2426}{}{1}{2426}{2426}{}
\nlset{dual-head-linear/set0.3/drop/all-lingnli-dev-acc}{0.828}{}{1}{82.8}{0.828}{}
\nlset{dual-head-linear/set0.3/drop/all-lingnli-dev-n}{6994}{}{1}{6994}{6994}{}
\nlset{dual-head-linear/set0.3/drop/all-mnli-mismatched-acc}{0.878}{}{1}{87.8}{0.878}{}
\nlset{dual-head-linear/set0.3/drop/all-mnli-mismatched-n}{8996}{}{1}{8996}{8996}{}
\nlset{dual-head-linear/set0.3/drop/all-sick-acc}{0.863}{}{1}{86.3}{0.863}{}
\nlset{dual-head-linear/set0.3/drop/all-sick-n}{4888}{}{1}{4888}{4888}{}
\nlset{dual-head-linear/set0.3/drop/all-wanli-test-acc}{0.758}{}{1}{75.8}{0.758}{}
\nlset{dual-head-linear/set0.3/drop/all-wanli-test-n}{4845}{}{1}{4845}{4845}{}
\nlset{dual-head-linear/set0.3/drop/anli-acc}{0.649}{}{1}{64.9}{0.649}{}
\nlset{dual-head-linear/set0.3/drop/checked-terms-acc}{0.414}{}{1}{41.4}{0.414}{}
\nlset{dual-head-linear/set0.3/drop/checked-terms-alternation-f1}{0.500}{}{1}{50.0}{0.500}{}
\nlset{dual-head-linear/set0.3/drop/checked-terms-cover-f1}{0.414}{}{1}{41.4}{0.414}{}
\nlset{dual-head-linear/set0.3/drop/checked-terms-equivalence-f1}{0.424}{}{1}{42.4}{0.424}{}
\nlset{dual-head-linear/set0.3/drop/checked-terms-forward-f1}{0.571}{}{1}{57.1}{0.571}{}
\nlset{dual-head-linear/set0.3/drop/checked-terms-independence-f1}{0.265}{}{1}{26.5}{0.265}{}
\nlset{dual-head-linear/set0.3/drop/checked-terms-negation-f1}{0.182}{}{1}{18.2}{0.182}{}
\nlset{dual-head-linear/set0.3/drop/checked-terms-reverse-f1}{0.632}{}{1}{63.2}{0.632}{}
\nlset{dual-head-linear/set0.3/drop/checked-theses-acc}{0.886}{}{1}{88.6}{0.886}{}
\nlset{dual-head-linear/set0.3/drop/checked-theses-alternation-f1}{0.905}{}{1}{90.5}{0.905}{}
\nlset{dual-head-linear/set0.3/drop/checked-theses-cover-f1}{0.974}{}{1}{97.4}{0.974}{}
\nlset{dual-head-linear/set0.3/drop/checked-theses-equivalence-f1}{0.821}{}{1}{82.1}{0.821}{}
\nlset{dual-head-linear/set0.3/drop/checked-theses-forward-f1}{0.757}{}{1}{75.7}{0.757}{}
\nlset{dual-head-linear/set0.3/drop/checked-theses-independence-f1}{0.837}{}{1}{83.7}{0.837}{}
\nlset{dual-head-linear/set0.3/drop/checked-theses-negation-f1}{0.950}{}{1}{95.0}{0.950}{}
\nlset{dual-head-linear/set0.3/drop/checked-theses-reverse-f1}{0.950}{}{1}{95.0}{0.950}{}
\nlset{dual-head-linear/set0.3/drop/far-errors}{0.110}{}{1}{11.0}{0.110}{}
\nlset{dual-head-linear/set0.3/drop/fracas-all-acc}{0.737}{}{1}{73.7}{0.737}{}
\nlset{dual-head-linear/set0.3/drop/fracas-single-acc}{0.798}{}{1}{79.8}{0.798}{}
\nlset{dual-head-linear/set0.3/drop/lingnli-acc}{0.825}{}{1}{82.5}{0.825}{}
\nlset{dual-head-linear/set0.3/drop/med-acc}{0.721}{}{1}{72.1}{0.721}{}
\nlset{dual-head-linear/set0.3/drop/mnli-mm-acc}{0.869}{}{1}{86.9}{0.869}{}
\nlset{dual-head-linear/set0.3/drop/mnli-mm-eq-share}{0.246}{}{1}{24.6}{0.246}{}
\nlset{dual-head-linear/set0.3/drop/own-test-ece}{0.045}{}{1}{4.5}{0.045}{}
\nlset{dual-head-linear/set0.3/drop/philosophy-test-f1}{0.787}{}{1}{78.7}{0.787}{}
\nlset{dual-head-linear/set0.3/drop/philosophy-test-hard-f1}{0.687}{}{1}{68.7}{0.687}{}
\nlset{dual-head-linear/set0.3/drop/sicck-acc}{0.683}{}{1}{68.3}{0.683}{}
\nlset{dual-head-linear/set0.3/drop/sick-test-acc}{0.858}{}{1}{85.8}{0.858}{}
\nlset{dual-head-linear/set0.3/drop/sick7-alternation-f1}{0.745}{}{1}{74.5}{0.745}{}
\nlset{dual-head-linear/set0.3/drop/sick7-f1}{0.791}{}{1}{79.1}{0.791}{}
\nlset{dual-head-linear/set0.3/drop/sick7-far-errors}{0.078}{}{1}{7.8}{0.078}{}
\nlset{dual-head-linear/set0.3/drop/sick7-negation-f1}{0.950}{}{1}{95.0}{0.950}{}
\nlset{dual-head-linear/set0.3/drop/wanli-acc}{0.754}{}{1}{75.4}{0.754}{}
\nlset{dual-head/forced/agree-anli-test-acc}{0.714}{0.011}{3}{71.4}{0.714 \pm 0.011}{1.1}
\nlset{dual-head/forced/agree-anli-test-n}{1751}{0.000}{3}{1751}{1751 \pm 0.000}{}
\nlset{dual-head/forced/agree-lingnli-dev-acc}{0.917}{0.003}{3}{91.7}{0.917 \pm 0.003}{0.3}
\nlset{dual-head/forced/agree-lingnli-dev-n}{4668}{0.000}{3}{4668}{4668 \pm 0.000}{}
\nlset{dual-head/forced/agree-mnli-mismatched-acc}{0.930}{0.001}{3}{93.0}{0.930 \pm 0.001}{0.1}
\nlset{dual-head/forced/agree-mnli-mismatched-n}{6673}{0.000}{3}{6673}{6673 \pm 0.000}{}
\nlset{dual-head/forced/agree-sick-acc}{0.897}{0.005}{3}{89.7}{0.897 \pm 0.005}{0.5}
\nlset{dual-head/forced/agree-sick-n}{4408}{0.000}{3}{4408}{4408 \pm 0.000}{}
\nlset{dual-head/forced/agree-wanli-test-acc}{0.811}{0.006}{3}{81.1}{0.811 \pm 0.006}{0.6}
\nlset{dual-head/forced/agree-wanli-test-n}{3744}{0.000}{3}{3744}{3744 \pm 0.000}{}
\nlset{dual-head/forced/all-anli-test-acc}{0.668}{0.015}{3}{66.8}{0.668 \pm 0.015}{1.5}
\nlset{dual-head/forced/all-anli-test-n}{2426}{0.000}{3}{2426}{2426 \pm 0.000}{}
\nlset{dual-head/forced/all-lingnli-dev-acc}{0.882}{0.001}{3}{88.2}{0.882 \pm 0.001}{0.1}
\nlset{dual-head/forced/all-lingnli-dev-n}{6994}{0.000}{3}{6994}{6994 \pm 0.000}{}
\nlset{dual-head/forced/all-mnli-mismatched-acc}{0.904}{0.001}{3}{90.4}{0.904 \pm 0.001}{0.1}
\nlset{dual-head/forced/all-mnli-mismatched-n}{8996}{0.000}{3}{8996}{8996 \pm 0.000}{}
\nlset{dual-head/forced/all-sick-acc}{0.879}{0.003}{3}{87.9}{0.879 \pm 0.003}{0.3}
\nlset{dual-head/forced/all-sick-n}{4888}{0.000}{3}{4888}{4888 \pm 0.000}{}
\nlset{dual-head/forced/all-wanli-test-acc}{0.754}{0.003}{3}{75.4}{0.754 \pm 0.003}{0.3}
\nlset{dual-head/forced/all-wanli-test-n}{4845}{0.000}{3}{4845}{4845 \pm 0.000}{}
\nlset{dual-head/forced/anli-acc}{0.659}{0.013}{3}{65.9}{0.659 \pm 0.013}{1.3}
\nlset{dual-head/forced/checked-terms-acc}{0.312}{0.025}{3}{31.2}{0.312 \pm 0.025}{2.5}
\nlset{dual-head/forced/checked-terms-alternation-f1}{0.422}{0.094}{3}{42.2}{0.422 \pm 0.094}{9.4}
\nlset{dual-head/forced/checked-terms-cover-f1}{0.030}{0.052}{3}{3.0}{0.030 \pm 0.052}{5.2}
\nlset{dual-head/forced/checked-terms-equivalence-f1}{0.000}{0.000}{3}{0.0}{0.000 \pm 0.000}{0.0}
\nlset{dual-head/forced/checked-terms-forward-f1}{0.500}{0.013}{3}{50.0}{0.500 \pm 0.013}{1.3}
\nlset{dual-head/forced/checked-terms-independence-f1}{0.287}{0.017}{3}{28.7}{0.287 \pm 0.017}{1.7}
\nlset{dual-head/forced/checked-terms-negation-f1}{0.000}{0.000}{3}{0.0}{0.000 \pm 0.000}{0.0}
\nlset{dual-head/forced/checked-terms-reverse-f1}{0.555}{0.063}{3}{55.5}{0.555 \pm 0.063}{6.3}
\nlset{dual-head/forced/checked-theses-acc}{0.505}{0.048}{3}{50.5}{0.505 \pm 0.048}{4.8}
\nlset{dual-head/forced/checked-theses-alternation-f1}{0.588}{0.015}{3}{58.8}{0.588 \pm 0.015}{1.5}
\nlset{dual-head/forced/checked-theses-cover-f1}{0.241}{0.231}{3}{24.1}{0.241 \pm 0.231}{23.1}
\nlset{dual-head/forced/checked-theses-equivalence-f1}{0.000}{0.000}{3}{0.0}{0.000 \pm 0.000}{0.0}
\nlset{dual-head/forced/checked-theses-forward-f1}{0.570}{0.027}{3}{57.0}{0.570 \pm 0.027}{2.7}
\nlset{dual-head/forced/checked-theses-independence-f1}{0.620}{0.092}{3}{62.0}{0.620 \pm 0.092}{9.2}
\nlset{dual-head/forced/checked-theses-negation-f1}{0.143}{0.172}{3}{14.3}{0.143 \pm 0.172}{17.2}
\nlset{dual-head/forced/checked-theses-reverse-f1}{0.690}{0.008}{3}{69.0}{0.690 \pm 0.008}{0.8}
\nlset{dual-head/forced/far-errors}{0.077}{0.003}{3}{7.7}{0.077 \pm 0.003}{0.3}
\nlset{dual-head/forced/fracas-all-acc}{0.676}{0.014}{3}{67.6}{0.676 \pm 0.014}{1.4}
\nlset{dual-head/forced/fracas-single-acc}{0.689}{0.014}{3}{68.9}{0.689 \pm 0.014}{1.4}
\nlset{dual-head/forced/lingnli-acc}{0.879}{0.002}{3}{87.9}{0.879 \pm 0.002}{0.2}
\nlset{dual-head/forced/med-acc}{0.664}{0.005}{3}{66.4}{0.664 \pm 0.005}{0.5}
\nlset{dual-head/forced/mnli-mm-acc}{0.894}{0.001}{3}{89.4}{0.894 \pm 0.001}{0.1}
\nlset{dual-head/forced/mnli-mm-eq-share}{0.001}{0.000}{3}{0.1}{0.001 \pm 0.000}{0.0}
\nlset{dual-head/forced/own-test-ece}{0.039}{0.004}{3}{3.9}{0.039 \pm 0.004}{0.4}
\nlset{dual-head/forced/philosophy-test-f1}{0.387}{0.010}{3}{38.7}{0.387 \pm 0.010}{1.0}
\nlset{dual-head/forced/philosophy-test-hard-f1}{0.344}{0.001}{3}{34.4}{0.344 \pm 0.001}{0.1}
\nlset{dual-head/forced/sicck-acc}{0.664}{0.042}{3}{66.4}{0.664 \pm 0.042}{4.2}
\nlset{dual-head/forced/sick-test-acc}{0.789}{0.005}{3}{78.9}{0.789 \pm 0.005}{0.5}
\nlset{dual-head/forced/sick7-alternation-f1}{0.556}{0.019}{3}{55.6}{0.556 \pm 0.019}{1.9}
\nlset{dual-head/forced/sick7-f1}{0.651}{0.005}{3}{65.1}{0.651 \pm 0.005}{0.5}
\nlset{dual-head/forced/sick7-far-errors}{0.056}{0.007}{3}{5.6}{0.056 \pm 0.007}{0.7}
\nlset{dual-head/forced/sick7-negation-f1}{0.515}{0.004}{3}{51.5}{0.515 \pm 0.004}{0.4}
\nlset{dual-head/forced/wanli-acc}{0.751}{0.002}{3}{75.1}{0.751 \pm 0.002}{0.2}
\nlset{dual-head/llm/crowd/agree-anli-test-acc}{0.712}{}{1}{71.2}{0.712}{}
\nlset{dual-head/llm/crowd/agree-anli-test-n}{1751}{}{1}{1751}{1751}{}
\nlset{dual-head/llm/crowd/agree-lingnli-dev-acc}{0.913}{}{1}{91.3}{0.913}{}
\nlset{dual-head/llm/crowd/agree-lingnli-dev-n}{4668}{}{1}{4668}{4668}{}
\nlset{dual-head/llm/crowd/agree-mnli-mismatched-acc}{0.937}{}{1}{93.7}{0.937}{}
\nlset{dual-head/llm/crowd/agree-mnli-mismatched-n}{6673}{}{1}{6673}{6673}{}
\nlset{dual-head/llm/crowd/agree-sick-acc}{0.899}{}{1}{89.9}{0.899}{}
\nlset{dual-head/llm/crowd/agree-sick-n}{4408}{}{1}{4408}{4408}{}
\nlset{dual-head/llm/crowd/agree-wanli-test-acc}{0.811}{}{1}{81.1}{0.811}{}
\nlset{dual-head/llm/crowd/agree-wanli-test-n}{3744}{}{1}{3744}{3744}{}
\nlset{dual-head/llm/crowd/all-anli-test-acc}{0.668}{}{1}{66.8}{0.668}{}
\nlset{dual-head/llm/crowd/all-anli-test-n}{2426}{}{1}{2426}{2426}{}
\nlset{dual-head/llm/crowd/all-lingnli-dev-acc}{0.879}{}{1}{87.9}{0.879}{}
\nlset{dual-head/llm/crowd/all-lingnli-dev-n}{6994}{}{1}{6994}{6994}{}
\nlset{dual-head/llm/crowd/all-mnli-mismatched-acc}{0.910}{}{1}{91.0}{0.910}{}
\nlset{dual-head/llm/crowd/all-mnli-mismatched-n}{8996}{}{1}{8996}{8996}{}
\nlset{dual-head/llm/crowd/all-sick-acc}{0.877}{}{1}{87.7}{0.877}{}
\nlset{dual-head/llm/crowd/all-sick-n}{4888}{}{1}{4888}{4888}{}
\nlset{dual-head/llm/crowd/all-wanli-test-acc}{0.754}{}{1}{75.4}{0.754}{}
\nlset{dual-head/llm/crowd/all-wanli-test-n}{4845}{}{1}{4845}{4845}{}
\nlset{dual-head/llm/crowd/anli-acc}{0.657}{}{1}{65.8}{0.657}{}
\nlset{dual-head/llm/crowd/checked-terms-acc}{0.321}{}{1}{32.1}{0.321}{}
\nlset{dual-head/llm/crowd/checked-terms-alternation-f1}{0.350}{}{1}{35.0}{0.350}{}
\nlset{dual-head/llm/crowd/checked-terms-cover-f1}{0.240}{}{1}{24.0}{0.240}{}
\nlset{dual-head/llm/crowd/checked-terms-equivalence-f1}{0.095}{}{1}{9.5}{0.095}{}
\nlset{dual-head/llm/crowd/checked-terms-forward-f1}{0.444}{}{1}{44.4}{0.444}{}
\nlset{dual-head/llm/crowd/checked-terms-independence-f1}{0.311}{}{1}{31.1}{0.311}{}
\nlset{dual-head/llm/crowd/checked-terms-negation-f1}{0.000}{}{1}{0.0}{0.000}{}
\nlset{dual-head/llm/crowd/checked-terms-reverse-f1}{0.571}{}{1}{57.1}{0.571}{}
\nlset{dual-head/llm/crowd/checked-theses-acc}{0.821}{}{1}{82.1}{0.821}{}
\nlset{dual-head/llm/crowd/checked-theses-alternation-f1}{0.833}{}{1}{83.3}{0.833}{}
\nlset{dual-head/llm/crowd/checked-theses-cover-f1}{0.889}{}{1}{88.9}{0.889}{}
\nlset{dual-head/llm/crowd/checked-theses-equivalence-f1}{0.750}{}{1}{75.0}{0.750}{}
\nlset{dual-head/llm/crowd/checked-theses-forward-f1}{0.722}{}{1}{72.2}{0.722}{}
\nlset{dual-head/llm/crowd/checked-theses-independence-f1}{0.810}{}{1}{81.0}{0.810}{}
\nlset{dual-head/llm/crowd/checked-theses-negation-f1}{0.950}{}{1}{95.0}{0.950}{}
\nlset{dual-head/llm/crowd/checked-theses-reverse-f1}{0.783}{}{1}{78.3}{0.783}{}
\nlset{dual-head/llm/crowd/far-errors}{0.101}{}{1}{10.1}{0.101}{}
\nlset{dual-head/llm/crowd/fracas-all-acc}{0.722}{}{1}{72.2}{0.722}{}
\nlset{dual-head/llm/crowd/fracas-single-acc}{0.765}{}{1}{76.5}{0.765}{}
\nlset{dual-head/llm/crowd/lingnli-acc}{0.876}{}{1}{87.6}{0.876}{}
\nlset{dual-head/llm/crowd/med-acc}{0.767}{}{1}{76.7}{0.767}{}
\nlset{dual-head/llm/crowd/mnli-mm-acc}{0.903}{}{1}{90.3}{0.903}{}
\nlset{dual-head/llm/crowd/mnli-mm-eq-share}{0.193}{}{1}{19.3}{0.193}{}
\nlset{dual-head/llm/crowd/own-test-ece}{0.039}{}{1}{3.9}{0.039}{}
\nlset{dual-head/llm/crowd/philosophy-test-f1}{0.706}{}{1}{70.6}{0.706}{}
\nlset{dual-head/llm/crowd/philosophy-test-hard-f1}{0.618}{}{1}{61.8}{0.618}{}
\nlset{dual-head/llm/crowd/sicck-acc}{0.636}{}{1}{63.6}{0.636}{}
\nlset{dual-head/llm/crowd/sick-test-acc}{0.856}{}{1}{85.6}{0.856}{}
\nlset{dual-head/llm/crowd/sick7-alternation-f1}{0.711}{}{1}{71.1}{0.711}{}
\nlset{dual-head/llm/crowd/sick7-f1}{0.784}{}{1}{78.4}{0.784}{}
\nlset{dual-head/llm/crowd/sick7-far-errors}{0.082}{}{1}{8.2}{0.082}{}
\nlset{dual-head/llm/crowd/sick7-negation-f1}{0.950}{}{1}{95.0}{0.950}{}
\nlset{dual-head/llm/crowd/wanli-acc}{0.749}{}{1}{74.9}{0.749}{}
\nlset{dual-head/llm/drop/agree-anli-test-acc}{0.766}{0.018}{3}{76.6}{0.766 \pm 0.018}{1.8}
\nlset{dual-head/llm/drop/agree-anli-test-n}{1751}{0.000}{3}{1751}{1751 \pm 0.000}{}
\nlset{dual-head/llm/drop/agree-lingnli-dev-acc}{0.942}{0.002}{3}{94.2}{0.942 \pm 0.002}{0.2}
\nlset{dual-head/llm/drop/agree-lingnli-dev-n}{4668}{0.000}{3}{4668}{4668 \pm 0.000}{}
\nlset{dual-head/llm/drop/agree-mnli-mismatched-acc}{0.949}{0.002}{3}{94.9}{0.949 \pm 0.002}{0.2}
\nlset{dual-head/llm/drop/agree-mnli-mismatched-n}{6673}{0.000}{3}{6673}{6673 \pm 0.000}{}
\nlset{dual-head/llm/drop/agree-sick-acc}{0.905}{0.001}{3}{90.5}{0.905 \pm 0.001}{0.1}
\nlset{dual-head/llm/drop/agree-sick-n}{4408}{0.000}{3}{4408}{4408 \pm 0.000}{}
\nlset{dual-head/llm/drop/agree-wanli-test-acc}{0.881}{0.003}{3}{88.1}{0.881 \pm 0.003}{0.3}
\nlset{dual-head/llm/drop/agree-wanli-test-n}{3744}{0.000}{3}{3744}{3744 \pm 0.000}{}
\nlset{dual-head/llm/drop/all-anli-test-acc}{0.655}{0.013}{3}{65.5}{0.655 \pm 0.013}{1.3}
\nlset{dual-head/llm/drop/all-anli-test-n}{2426}{0.000}{3}{2426}{2426 \pm 0.000}{}
\nlset{dual-head/llm/drop/all-lingnli-dev-acc}{0.820}{0.004}{3}{82.0}{0.820 \pm 0.004}{0.4}
\nlset{dual-head/llm/drop/all-lingnli-dev-n}{6994}{0.000}{3}{6994}{6994 \pm 0.000}{}
\nlset{dual-head/llm/drop/all-mnli-mismatched-acc}{0.869}{0.002}{3}{86.9}{0.869 \pm 0.002}{0.2}
\nlset{dual-head/llm/drop/all-mnli-mismatched-n}{8996}{0.000}{3}{8996}{8996 \pm 0.000}{}
\nlset{dual-head/llm/drop/all-sick-acc}{0.870}{0.002}{3}{87.0}{0.870 \pm 0.002}{0.2}
\nlset{dual-head/llm/drop/all-sick-n}{4888}{0.000}{3}{4888}{4888 \pm 0.000}{}
\nlset{dual-head/llm/drop/all-wanli-test-acc}{0.754}{0.003}{3}{75.4}{0.754 \pm 0.003}{0.3}
\nlset{dual-head/llm/drop/all-wanli-test-n}{4845}{0.000}{3}{4845}{4845 \pm 0.000}{}
\nlset{dual-head/llm/drop/anli-acc}{0.646}{0.015}{3}{64.6}{0.646 \pm 0.015}{1.5}
\nlset{dual-head/llm/drop/checked-terms-acc}{0.331}{0.022}{3}{33.1}{0.331 \pm 0.022}{2.2}
\nlset{dual-head/llm/drop/checked-terms-alternation-f1}{0.295}{0.024}{3}{29.5}{0.295 \pm 0.024}{2.4}
\nlset{dual-head/llm/drop/checked-terms-cover-f1}{0.194}{0.040}{3}{19.4}{0.194 \pm 0.040}{4.0}
\nlset{dual-head/llm/drop/checked-terms-equivalence-f1}{0.371}{0.088}{3}{37.1}{0.371 \pm 0.088}{8.8}
\nlset{dual-head/llm/drop/checked-terms-forward-f1}{0.558}{0.029}{3}{55.8}{0.558 \pm 0.029}{2.9}
\nlset{dual-head/llm/drop/checked-terms-independence-f1}{0.284}{0.035}{3}{28.4}{0.284 \pm 0.035}{3.5}
\nlset{dual-head/llm/drop/checked-terms-negation-f1}{0.032}{0.055}{3}{3.2}{0.032 \pm 0.055}{5.5}
\nlset{dual-head/llm/drop/checked-terms-reverse-f1}{0.516}{0.046}{3}{51.6}{0.516 \pm 0.046}{4.6}
\nlset{dual-head/llm/drop/checked-theses-acc}{0.879}{0.012}{3}{87.9}{0.879 \pm 0.012}{1.2}
\nlset{dual-head/llm/drop/checked-theses-alternation-f1}{0.938}{0.013}{3}{93.8}{0.938 \pm 0.013}{1.3}
\nlset{dual-head/llm/drop/checked-theses-cover-f1}{0.908}{0.046}{3}{90.8}{0.908 \pm 0.046}{4.6}
\nlset{dual-head/llm/drop/checked-theses-equivalence-f1}{0.861}{0.036}{3}{86.1}{0.861 \pm 0.036}{3.6}
\nlset{dual-head/llm/drop/checked-theses-forward-f1}{0.805}{0.042}{3}{80.5}{0.805 \pm 0.042}{4.2}
\nlset{dual-head/llm/drop/checked-theses-independence-f1}{0.775}{0.022}{3}{77.5}{0.775 \pm 0.022}{2.2}
\nlset{dual-head/llm/drop/checked-theses-negation-f1}{0.942}{0.013}{3}{94.2}{0.942 \pm 0.013}{1.3}
\nlset{dual-head/llm/drop/checked-theses-reverse-f1}{0.927}{0.023}{3}{92.7}{0.927 \pm 0.023}{2.3}
\nlset{dual-head/llm/drop/far-errors}{0.114}{0.002}{3}{11.4}{0.114 \pm 0.002}{0.2}
\nlset{dual-head/llm/drop/fracas-all-acc}{0.753}{0.003}{3}{75.3}{0.753 \pm 0.003}{0.3}
\nlset{dual-head/llm/drop/fracas-single-acc}{0.796}{0.003}{3}{79.6}{0.796 \pm 0.003}{0.3}
\nlset{dual-head/llm/drop/lingnli-acc}{0.816}{0.004}{3}{81.6}{0.816 \pm 0.004}{0.4}
\nlset{dual-head/llm/drop/med-acc}{0.772}{0.023}{3}{77.2}{0.772 \pm 0.023}{2.3}
\nlset{dual-head/llm/drop/mnli-mm-acc}{0.859}{0.003}{3}{85.9}{0.859 \pm 0.003}{0.3}
\nlset{dual-head/llm/drop/mnli-mm-eq-share}{0.210}{0.014}{3}{21.0}{0.210 \pm 0.014}{1.4}
\nlset{dual-head/llm/drop/own-test-ece}{0.042}{0.001}{3}{4.2}{0.042 \pm 0.001}{0.1}
\nlset{dual-head/llm/drop/philosophy-test-f1}{0.767}{0.017}{3}{76.7}{0.767 \pm 0.017}{1.7}
\nlset{dual-head/llm/drop/philosophy-test-hard-f1}{0.672}{0.009}{3}{67.2}{0.672 \pm 0.009}{0.9}
\nlset{dual-head/llm/drop/sicck-acc}{0.679}{0.005}{3}{67.9}{0.679 \pm 0.005}{0.5}
\nlset{dual-head/llm/drop/sick-test-acc}{0.860}{0.004}{3}{86.0}{0.860 \pm 0.004}{0.4}
\nlset{dual-head/llm/drop/sick7-alternation-f1}{0.762}{0.004}{3}{76.2}{0.762 \pm 0.004}{0.4}
\nlset{dual-head/llm/drop/sick7-f1}{0.795}{0.005}{3}{79.5}{0.795 \pm 0.005}{0.5}
\nlset{dual-head/llm/drop/sick7-far-errors}{0.083}{0.008}{3}{8.3}{0.083 \pm 0.008}{0.8}
\nlset{dual-head/llm/drop/sick7-negation-f1}{0.952}{0.003}{3}{95.2}{0.952 \pm 0.003}{0.3}
\nlset{dual-head/llm/drop/wanli-acc}{0.751}{0.002}{3}{75.1}{0.751 \pm 0.002}{0.2}
\nlset{dual-head/llm/replace/agree-anli-test-acc}{0.790}{}{1}{79.0}{0.790}{}
\nlset{dual-head/llm/replace/agree-anli-test-n}{1751}{}{1}{1751}{1751}{}
\nlset{dual-head/llm/replace/agree-lingnli-dev-acc}{0.919}{}{1}{91.9}{0.919}{}
\nlset{dual-head/llm/replace/agree-lingnli-dev-n}{4668}{}{1}{4668}{4668}{}
\nlset{dual-head/llm/replace/agree-mnli-mismatched-acc}{0.932}{}{1}{93.2}{0.932}{}
\nlset{dual-head/llm/replace/agree-mnli-mismatched-n}{6673}{}{1}{6673}{6673}{}
\nlset{dual-head/llm/replace/agree-sick-acc}{0.874}{}{1}{87.4}{0.874}{}
\nlset{dual-head/llm/replace/agree-sick-n}{4408}{}{1}{4408}{4408}{}
\nlset{dual-head/llm/replace/agree-wanli-test-acc}{0.891}{}{1}{89.1}{0.891}{}
\nlset{dual-head/llm/replace/agree-wanli-test-n}{3744}{}{1}{3744}{3744}{}
\nlset{dual-head/llm/replace/all-anli-test-acc}{0.635}{}{1}{63.5}{0.635}{}
\nlset{dual-head/llm/replace/all-anli-test-n}{2426}{}{1}{2426}{2426}{}
\nlset{dual-head/llm/replace/all-lingnli-dev-acc}{0.728}{}{1}{72.8}{0.728}{}
\nlset{dual-head/llm/replace/all-lingnli-dev-n}{6994}{}{1}{6994}{6994}{}
\nlset{dual-head/llm/replace/all-mnli-mismatched-acc}{0.806}{}{1}{80.6}{0.806}{}
\nlset{dual-head/llm/replace/all-mnli-mismatched-n}{8996}{}{1}{8996}{8996}{}
\nlset{dual-head/llm/replace/all-sick-acc}{0.812}{}{1}{81.2}{0.812}{}
\nlset{dual-head/llm/replace/all-sick-n}{4888}{}{1}{4888}{4888}{}
\nlset{dual-head/llm/replace/all-wanli-test-acc}{0.752}{}{1}{75.2}{0.752}{}
\nlset{dual-head/llm/replace/all-wanli-test-n}{4845}{}{1}{4845}{4845}{}
\nlset{dual-head/llm/replace/anli-acc}{0.628}{}{1}{62.8}{0.628}{}
\nlset{dual-head/llm/replace/checked-terms-acc}{0.343}{}{1}{34.3}{0.343}{}
\nlset{dual-head/llm/replace/checked-terms-alternation-f1}{0.303}{}{1}{30.3}{0.303}{}
\nlset{dual-head/llm/replace/checked-terms-cover-f1}{0.167}{}{1}{16.7}{0.167}{}
\nlset{dual-head/llm/replace/checked-terms-equivalence-f1}{0.320}{}{1}{32.0}{0.320}{}
\nlset{dual-head/llm/replace/checked-terms-forward-f1}{0.611}{}{1}{61.1}{0.611}{}
\nlset{dual-head/llm/replace/checked-terms-independence-f1}{0.299}{}{1}{29.9}{0.299}{}
\nlset{dual-head/llm/replace/checked-terms-negation-f1}{0.000}{}{1}{0.0}{0.000}{}
\nlset{dual-head/llm/replace/checked-terms-reverse-f1}{0.571}{}{1}{57.1}{0.571}{}
\nlset{dual-head/llm/replace/checked-theses-acc}{0.900}{}{1}{90.0}{0.900}{}
\nlset{dual-head/llm/replace/checked-theses-alternation-f1}{0.950}{}{1}{95.0}{0.950}{}
\nlset{dual-head/llm/replace/checked-theses-cover-f1}{0.895}{}{1}{89.5}{0.895}{}
\nlset{dual-head/llm/replace/checked-theses-equivalence-f1}{0.889}{}{1}{88.9}{0.889}{}
\nlset{dual-head/llm/replace/checked-theses-forward-f1}{0.865}{}{1}{86.5}{0.865}{}
\nlset{dual-head/llm/replace/checked-theses-independence-f1}{0.800}{}{1}{80.0}{0.800}{}
\nlset{dual-head/llm/replace/checked-theses-negation-f1}{0.950}{}{1}{95.0}{0.950}{}
\nlset{dual-head/llm/replace/checked-theses-reverse-f1}{0.974}{}{1}{97.4}{0.974}{}
\nlset{dual-head/llm/replace/far-errors}{0.102}{}{1}{10.2}{0.102}{}
\nlset{dual-head/llm/replace/fracas-all-acc}{0.766}{}{1}{76.6}{0.766}{}
\nlset{dual-head/llm/replace/fracas-single-acc}{0.798}{}{1}{79.8}{0.798}{}
\nlset{dual-head/llm/replace/lingnli-acc}{0.725}{}{1}{72.5}{0.725}{}
\nlset{dual-head/llm/replace/med-acc}{0.804}{}{1}{80.4}{0.804}{}
\nlset{dual-head/llm/replace/mnli-mm-acc}{0.796}{}{1}{79.6}{0.796}{}
\nlset{dual-head/llm/replace/mnli-mm-eq-share}{0.196}{}{1}{19.6}{0.196}{}
\nlset{dual-head/llm/replace/own-test-ece}{0.043}{}{1}{4.3}{0.043}{}
\nlset{dual-head/llm/replace/philosophy-test-f1}{0.769}{}{1}{76.9}{0.769}{}
\nlset{dual-head/llm/replace/philosophy-test-hard-f1}{0.683}{}{1}{68.3}{0.683}{}
\nlset{dual-head/llm/replace/sicck-acc}{0.686}{}{1}{68.6}{0.686}{}
\nlset{dual-head/llm/replace/sick-test-acc}{0.823}{}{1}{82.3}{0.823}{}
\nlset{dual-head/llm/replace/sick7-alternation-f1}{0.669}{}{1}{66.9}{0.669}{}
\nlset{dual-head/llm/replace/sick7-f1}{0.770}{}{1}{77.0}{0.770}{}
\nlset{dual-head/llm/replace/sick7-far-errors}{0.068}{}{1}{6.8}{0.068}{}
\nlset{dual-head/llm/replace/sick7-negation-f1}{0.949}{}{1}{94.9}{0.949}{}
\nlset{dual-head/llm/replace/wanli-acc}{0.748}{}{1}{74.8}{0.748}{}
\nlset{dual-head/set0.1/crowd/agree-anli-test-acc}{0.711}{}{1}{71.1}{0.711}{}
\nlset{dual-head/set0.1/crowd/agree-anli-test-n}{1751}{}{1}{1751}{1751}{}
\nlset{dual-head/set0.1/crowd/agree-lingnli-dev-acc}{0.909}{}{1}{90.9}{0.909}{}
\nlset{dual-head/set0.1/crowd/agree-lingnli-dev-n}{4668}{}{1}{4668}{4668}{}
\nlset{dual-head/set0.1/crowd/agree-mnli-mismatched-acc}{0.934}{}{1}{93.4}{0.934}{}
\nlset{dual-head/set0.1/crowd/agree-mnli-mismatched-n}{6673}{}{1}{6673}{6673}{}
\nlset{dual-head/set0.1/crowd/agree-sick-acc}{0.900}{}{1}{90.0}{0.900}{}
\nlset{dual-head/set0.1/crowd/agree-sick-n}{4408}{}{1}{4408}{4408}{}
\nlset{dual-head/set0.1/crowd/agree-wanli-test-acc}{0.798}{}{1}{79.8}{0.798}{}
\nlset{dual-head/set0.1/crowd/agree-wanli-test-n}{3744}{}{1}{3744}{3744}{}
\nlset{dual-head/set0.1/crowd/all-anli-test-acc}{0.678}{}{1}{67.8}{0.678}{}
\nlset{dual-head/set0.1/crowd/all-anli-test-n}{2426}{}{1}{2426}{2426}{}
\nlset{dual-head/set0.1/crowd/all-lingnli-dev-acc}{0.882}{}{1}{88.2}{0.882}{}
\nlset{dual-head/set0.1/crowd/all-lingnli-dev-n}{6994}{}{1}{6994}{6994}{}
\nlset{dual-head/set0.1/crowd/all-mnli-mismatched-acc}{0.911}{}{1}{91.1}{0.911}{}
\nlset{dual-head/set0.1/crowd/all-mnli-mismatched-n}{8996}{}{1}{8996}{8996}{}
\nlset{dual-head/set0.1/crowd/all-sick-acc}{0.880}{}{1}{88.0}{0.880}{}
\nlset{dual-head/set0.1/crowd/all-sick-n}{4888}{}{1}{4888}{4888}{}
\nlset{dual-head/set0.1/crowd/all-wanli-test-acc}{0.750}{}{1}{75.0}{0.750}{}
\nlset{dual-head/set0.1/crowd/all-wanli-test-n}{4845}{}{1}{4845}{4845}{}
\nlset{dual-head/set0.1/crowd/anli-acc}{0.669}{}{1}{66.9}{0.669}{}
\nlset{dual-head/set0.1/crowd/checked-terms-acc}{0.364}{}{1}{36.4}{0.364}{}
\nlset{dual-head/set0.1/crowd/checked-terms-alternation-f1}{0.273}{}{1}{27.3}{0.273}{}
\nlset{dual-head/set0.1/crowd/checked-terms-cover-f1}{0.370}{}{1}{37.0}{0.370}{}
\nlset{dual-head/set0.1/crowd/checked-terms-equivalence-f1}{0.240}{}{1}{24.0}{0.240}{}
\nlset{dual-head/set0.1/crowd/checked-terms-forward-f1}{0.649}{}{1}{64.9}{0.649}{}
\nlset{dual-head/set0.1/crowd/checked-terms-independence-f1}{0.319}{}{1}{31.9}{0.319}{}
\nlset{dual-head/set0.1/crowd/checked-terms-negation-f1}{0.000}{}{1}{0.0}{0.000}{}
\nlset{dual-head/set0.1/crowd/checked-terms-reverse-f1}{0.606}{}{1}{60.6}{0.606}{}
\nlset{dual-head/set0.1/crowd/checked-theses-acc}{0.821}{}{1}{82.1}{0.821}{}
\nlset{dual-head/set0.1/crowd/checked-theses-alternation-f1}{0.809}{}{1}{80.9}{0.809}{}
\nlset{dual-head/set0.1/crowd/checked-theses-cover-f1}{0.857}{}{1}{85.7}{0.857}{}
\nlset{dual-head/set0.1/crowd/checked-theses-equivalence-f1}{0.780}{}{1}{78.0}{0.780}{}
\nlset{dual-head/set0.1/crowd/checked-theses-forward-f1}{0.722}{}{1}{72.2}{0.722}{}
\nlset{dual-head/set0.1/crowd/checked-theses-independence-f1}{0.800}{}{1}{80.0}{0.800}{}
\nlset{dual-head/set0.1/crowd/checked-theses-negation-f1}{0.905}{}{1}{90.5}{0.905}{}
\nlset{dual-head/set0.1/crowd/checked-theses-reverse-f1}{0.872}{}{1}{87.2}{0.872}{}
\nlset{dual-head/set0.1/crowd/far-errors}{0.095}{}{1}{9.5}{0.095}{}
\nlset{dual-head/set0.1/crowd/fracas-all-acc}{0.743}{}{1}{74.3}{0.743}{}
\nlset{dual-head/set0.1/crowd/fracas-single-acc}{0.776}{}{1}{77.6}{0.776}{}
\nlset{dual-head/set0.1/crowd/lingnli-acc}{0.878}{}{1}{87.8}{0.878}{}
\nlset{dual-head/set0.1/crowd/med-acc}{0.682}{}{1}{68.2}{0.682}{}
\nlset{dual-head/set0.1/crowd/mnli-mm-acc}{0.902}{}{1}{90.2}{0.902}{}
\nlset{dual-head/set0.1/crowd/mnli-mm-eq-share}{0.254}{}{1}{25.4}{0.254}{}
\nlset{dual-head/set0.1/crowd/own-test-ece}{0.042}{}{1}{4.2}{0.042}{}
\nlset{dual-head/set0.1/crowd/philosophy-test-f1}{0.715}{}{1}{71.5}{0.715}{}
\nlset{dual-head/set0.1/crowd/philosophy-test-hard-f1}{0.600}{}{1}{60.0}{0.600}{}
\nlset{dual-head/set0.1/crowd/sicck-acc}{0.657}{}{1}{65.7}{0.657}{}
\nlset{dual-head/set0.1/crowd/sick-test-acc}{0.846}{}{1}{84.6}{0.846}{}
\nlset{dual-head/set0.1/crowd/sick7-alternation-f1}{0.681}{}{1}{68.1}{0.681}{}
\nlset{dual-head/set0.1/crowd/sick7-f1}{0.765}{}{1}{76.5}{0.765}{}
\nlset{dual-head/set0.1/crowd/sick7-far-errors}{0.075}{}{1}{7.5}{0.075}{}
\nlset{dual-head/set0.1/crowd/sick7-negation-f1}{0.942}{}{1}{94.2}{0.942}{}
\nlset{dual-head/set0.1/crowd/wanli-acc}{0.748}{}{1}{74.8}{0.748}{}
\nlset{dual-head/set0.1/drop/agree-anli-test-acc}{0.776}{}{1}{77.6}{0.776}{}
\nlset{dual-head/set0.1/drop/agree-anli-test-n}{1751}{}{1}{1751}{1751}{}
\nlset{dual-head/set0.1/drop/agree-lingnli-dev-acc}{0.943}{}{1}{94.3}{0.943}{}
\nlset{dual-head/set0.1/drop/agree-lingnli-dev-n}{4668}{}{1}{4668}{4668}{}
\nlset{dual-head/set0.1/drop/agree-mnli-mismatched-acc}{0.954}{}{1}{95.4}{0.954}{}
\nlset{dual-head/set0.1/drop/agree-mnli-mismatched-n}{6673}{}{1}{6673}{6673}{}
\nlset{dual-head/set0.1/drop/agree-sick-acc}{0.908}{}{1}{90.8}{0.908}{}
\nlset{dual-head/set0.1/drop/agree-sick-n}{4408}{}{1}{4408}{4408}{}
\nlset{dual-head/set0.1/drop/agree-wanli-test-acc}{0.890}{}{1}{89.0}{0.890}{}
\nlset{dual-head/set0.1/drop/agree-wanli-test-n}{3744}{}{1}{3744}{3744}{}
\nlset{dual-head/set0.1/drop/all-anli-test-acc}{0.665}{}{1}{66.5}{0.665}{}
\nlset{dual-head/set0.1/drop/all-anli-test-n}{2426}{}{1}{2426}{2426}{}
\nlset{dual-head/set0.1/drop/all-lingnli-dev-acc}{0.820}{}{1}{82.0}{0.820}{}
\nlset{dual-head/set0.1/drop/all-lingnli-dev-n}{6994}{}{1}{6994}{6994}{}
\nlset{dual-head/set0.1/drop/all-mnli-mismatched-acc}{0.878}{}{1}{87.8}{0.878}{}
\nlset{dual-head/set0.1/drop/all-mnli-mismatched-n}{8996}{}{1}{8996}{8996}{}
\nlset{dual-head/set0.1/drop/all-sick-acc}{0.872}{}{1}{87.2}{0.872}{}
\nlset{dual-head/set0.1/drop/all-sick-n}{4888}{}{1}{4888}{4888}{}
\nlset{dual-head/set0.1/drop/all-wanli-test-acc}{0.763}{}{1}{76.3}{0.763}{}
\nlset{dual-head/set0.1/drop/all-wanli-test-n}{4845}{}{1}{4845}{4845}{}
\nlset{dual-head/set0.1/drop/anli-acc}{0.660}{}{1}{66.0}{0.660}{}
\nlset{dual-head/set0.1/drop/checked-terms-acc}{0.293}{}{1}{29.3}{0.293}{}
\nlset{dual-head/set0.1/drop/checked-terms-alternation-f1}{0.359}{}{1}{35.9}{0.359}{}
\nlset{dual-head/set0.1/drop/checked-terms-cover-f1}{0.296}{}{1}{29.6}{0.296}{}
\nlset{dual-head/set0.1/drop/checked-terms-equivalence-f1}{0.167}{}{1}{16.7}{0.167}{}
\nlset{dual-head/set0.1/drop/checked-terms-forward-f1}{0.514}{}{1}{51.4}{0.514}{}
\nlset{dual-head/set0.1/drop/checked-terms-independence-f1}{0.260}{}{1}{26.0}{0.260}{}
\nlset{dual-head/set0.1/drop/checked-terms-negation-f1}{0.000}{}{1}{0.0}{0.000}{}
\nlset{dual-head/set0.1/drop/checked-terms-reverse-f1}{0.343}{}{1}{34.3}{0.343}{}
\nlset{dual-head/set0.1/drop/checked-theses-acc}{0.871}{}{1}{87.1}{0.871}{}
\nlset{dual-head/set0.1/drop/checked-theses-alternation-f1}{0.905}{}{1}{90.5}{0.905}{}
\nlset{dual-head/set0.1/drop/checked-theses-cover-f1}{0.919}{}{1}{91.9}{0.919}{}
\nlset{dual-head/set0.1/drop/checked-theses-equivalence-f1}{0.811}{}{1}{81.1}{0.811}{}
\nlset{dual-head/set0.1/drop/checked-theses-forward-f1}{0.757}{}{1}{75.7}{0.757}{}
\nlset{dual-head/set0.1/drop/checked-theses-independence-f1}{0.800}{}{1}{80.0}{0.800}{}
\nlset{dual-head/set0.1/drop/checked-theses-negation-f1}{0.952}{}{1}{95.2}{0.952}{}
\nlset{dual-head/set0.1/drop/checked-theses-reverse-f1}{0.950}{}{1}{95.0}{0.950}{}
\nlset{dual-head/set0.1/drop/far-errors}{0.108}{}{1}{10.8}{0.108}{}
\nlset{dual-head/set0.1/drop/fracas-all-acc}{0.737}{}{1}{73.7}{0.737}{}
\nlset{dual-head/set0.1/drop/fracas-single-acc}{0.787}{}{1}{78.7}{0.787}{}
\nlset{dual-head/set0.1/drop/lingnli-acc}{0.816}{}{1}{81.6}{0.816}{}
\nlset{dual-head/set0.1/drop/med-acc}{0.746}{}{1}{74.6}{0.746}{}
\nlset{dual-head/set0.1/drop/mnli-mm-acc}{0.868}{}{1}{86.8}{0.868}{}
\nlset{dual-head/set0.1/drop/mnli-mm-eq-share}{0.228}{}{1}{22.8}{0.228}{}
\nlset{dual-head/set0.1/drop/own-test-ece}{0.045}{}{1}{4.5}{0.045}{}
\nlset{dual-head/set0.1/drop/philosophy-test-f1}{0.766}{}{1}{76.6}{0.766}{}
\nlset{dual-head/set0.1/drop/philosophy-test-hard-f1}{0.654}{}{1}{65.4}{0.654}{}
\nlset{dual-head/set0.1/drop/sicck-acc}{0.698}{}{1}{69.8}{0.698}{}
\nlset{dual-head/set0.1/drop/sick-test-acc}{0.858}{}{1}{85.8}{0.858}{}
\nlset{dual-head/set0.1/drop/sick7-alternation-f1}{0.770}{}{1}{77.0}{0.770}{}
\nlset{dual-head/set0.1/drop/sick7-f1}{0.787}{}{1}{78.7}{0.787}{}
\nlset{dual-head/set0.1/drop/sick7-far-errors}{0.085}{}{1}{8.5}{0.085}{}
\nlset{dual-head/set0.1/drop/sick7-negation-f1}{0.952}{}{1}{95.2}{0.952}{}
\nlset{dual-head/set0.1/drop/wanli-acc}{0.760}{}{1}{76.0}{0.760}{}
\nlset{dual-head/set0.1/replace/agree-anli-test-acc}{0.797}{}{1}{79.7}{0.797}{}
\nlset{dual-head/set0.1/replace/agree-anli-test-n}{1751}{}{1}{1751}{1751}{}
\nlset{dual-head/set0.1/replace/agree-lingnli-dev-acc}{0.921}{}{1}{92.1}{0.921}{}
\nlset{dual-head/set0.1/replace/agree-lingnli-dev-n}{4668}{}{1}{4668}{4668}{}
\nlset{dual-head/set0.1/replace/agree-mnli-mismatched-acc}{0.935}{}{1}{93.5}{0.935}{}
\nlset{dual-head/set0.1/replace/agree-mnli-mismatched-n}{6673}{}{1}{6673}{6673}{}
\nlset{dual-head/set0.1/replace/agree-sick-acc}{0.879}{}{1}{87.9}{0.879}{}
\nlset{dual-head/set0.1/replace/agree-sick-n}{4408}{}{1}{4408}{4408}{}
\nlset{dual-head/set0.1/replace/agree-wanli-test-acc}{0.894}{}{1}{89.4}{0.894}{}
\nlset{dual-head/set0.1/replace/agree-wanli-test-n}{3744}{}{1}{3744}{3744}{}
\nlset{dual-head/set0.1/replace/all-anli-test-acc}{0.643}{}{1}{64.3}{0.643}{}
\nlset{dual-head/set0.1/replace/all-anli-test-n}{2426}{}{1}{2426}{2426}{}
\nlset{dual-head/set0.1/replace/all-lingnli-dev-acc}{0.734}{}{1}{73.4}{0.734}{}
\nlset{dual-head/set0.1/replace/all-lingnli-dev-n}{6994}{}{1}{6994}{6994}{}
\nlset{dual-head/set0.1/replace/all-mnli-mismatched-acc}{0.808}{}{1}{80.8}{0.808}{}
\nlset{dual-head/set0.1/replace/all-mnli-mismatched-n}{8996}{}{1}{8996}{8996}{}
\nlset{dual-head/set0.1/replace/all-sick-acc}{0.814}{}{1}{81.4}{0.814}{}
\nlset{dual-head/set0.1/replace/all-sick-n}{4888}{}{1}{4888}{4888}{}
\nlset{dual-head/set0.1/replace/all-wanli-test-acc}{0.754}{}{1}{75.4}{0.754}{}
\nlset{dual-head/set0.1/replace/all-wanli-test-n}{4845}{}{1}{4845}{4845}{}
\nlset{dual-head/set0.1/replace/anli-acc}{0.637}{}{1}{63.7}{0.637}{}
\nlset{dual-head/set0.1/replace/checked-terms-acc}{0.364}{}{1}{36.4}{0.364}{}
\nlset{dual-head/set0.1/replace/checked-terms-alternation-f1}{0.303}{}{1}{30.3}{0.303}{}
\nlset{dual-head/set0.1/replace/checked-terms-cover-f1}{0.429}{}{1}{42.9}{0.429}{}
\nlset{dual-head/set0.1/replace/checked-terms-equivalence-f1}{0.385}{}{1}{38.5}{0.385}{}
\nlset{dual-head/set0.1/replace/checked-terms-forward-f1}{0.556}{}{1}{55.6}{0.556}{}
\nlset{dual-head/set0.1/replace/checked-terms-independence-f1}{0.308}{}{1}{30.8}{0.308}{}
\nlset{dual-head/set0.1/replace/checked-terms-negation-f1}{0.095}{}{1}{9.5}{0.095}{}
\nlset{dual-head/set0.1/replace/checked-terms-reverse-f1}{0.500}{}{1}{50.0}{0.500}{}
\nlset{dual-head/set0.1/replace/checked-theses-acc}{0.921}{}{1}{92.1}{0.921}{}
\nlset{dual-head/set0.1/replace/checked-theses-alternation-f1}{0.950}{}{1}{95.0}{0.950}{}
\nlset{dual-head/set0.1/replace/checked-theses-cover-f1}{0.950}{}{1}{95.0}{0.950}{}
\nlset{dual-head/set0.1/replace/checked-theses-equivalence-f1}{0.889}{}{1}{88.9}{0.889}{}
\nlset{dual-head/set0.1/replace/checked-theses-forward-f1}{0.872}{}{1}{87.2}{0.872}{}
\nlset{dual-head/set0.1/replace/checked-theses-independence-f1}{0.851}{}{1}{85.1}{0.851}{}
\nlset{dual-head/set0.1/replace/checked-theses-negation-f1}{0.974}{}{1}{97.4}{0.974}{}
\nlset{dual-head/set0.1/replace/checked-theses-reverse-f1}{0.974}{}{1}{97.4}{0.974}{}
\nlset{dual-head/set0.1/replace/far-errors}{0.096}{}{1}{9.6}{0.096}{}
\nlset{dual-head/set0.1/replace/fracas-all-acc}{0.757}{}{1}{75.7}{0.757}{}
\nlset{dual-head/set0.1/replace/fracas-single-acc}{0.776}{}{1}{77.6}{0.776}{}
\nlset{dual-head/set0.1/replace/lingnli-acc}{0.731}{}{1}{73.1}{0.731}{}
\nlset{dual-head/set0.1/replace/med-acc}{0.802}{}{1}{80.2}{0.802}{}
\nlset{dual-head/set0.1/replace/mnli-mm-acc}{0.798}{}{1}{79.8}{0.798}{}
\nlset{dual-head/set0.1/replace/mnli-mm-eq-share}{0.205}{}{1}{20.5}{0.205}{}
\nlset{dual-head/set0.1/replace/own-test-ece}{0.043}{}{1}{4.3}{0.043}{}
\nlset{dual-head/set0.1/replace/philosophy-test-f1}{0.795}{}{1}{79.5}{0.795}{}
\nlset{dual-head/set0.1/replace/philosophy-test-hard-f1}{0.697}{}{1}{69.7}{0.697}{}
\nlset{dual-head/set0.1/replace/sicck-acc}{0.648}{}{1}{64.8}{0.648}{}
\nlset{dual-head/set0.1/replace/sick-test-acc}{0.821}{}{1}{82.1}{0.821}{}
\nlset{dual-head/set0.1/replace/sick7-alternation-f1}{0.675}{}{1}{67.5}{0.675}{}
\nlset{dual-head/set0.1/replace/sick7-f1}{0.770}{}{1}{77.0}{0.770}{}
\nlset{dual-head/set0.1/replace/sick7-far-errors}{0.072}{}{1}{7.2}{0.072}{}
\nlset{dual-head/set0.1/replace/sick7-negation-f1}{0.951}{}{1}{95.1}{0.951}{}
\nlset{dual-head/set0.1/replace/wanli-acc}{0.750}{}{1}{75.0}{0.750}{}
\nlset{dual-head/set0.3/crowd/agree-anli-test-acc}{0.729}{}{1}{72.9}{0.729}{}
\nlset{dual-head/set0.3/crowd/agree-anli-test-n}{1751}{}{1}{1751}{1751}{}
\nlset{dual-head/set0.3/crowd/agree-lingnli-dev-acc}{0.919}{}{1}{91.9}{0.919}{}
\nlset{dual-head/set0.3/crowd/agree-lingnli-dev-n}{4668}{}{1}{4668}{4668}{}
\nlset{dual-head/set0.3/crowd/agree-mnli-mismatched-acc}{0.939}{}{1}{93.9}{0.939}{}
\nlset{dual-head/set0.3/crowd/agree-mnli-mismatched-n}{6673}{}{1}{6673}{6673}{}
\nlset{dual-head/set0.3/crowd/agree-sick-acc}{0.902}{}{1}{90.2}{0.902}{}
\nlset{dual-head/set0.3/crowd/agree-sick-n}{4408}{}{1}{4408}{4408}{}
\nlset{dual-head/set0.3/crowd/agree-wanli-test-acc}{0.825}{}{1}{82.5}{0.825}{}
\nlset{dual-head/set0.3/crowd/agree-wanli-test-n}{3744}{}{1}{3744}{3744}{}
\nlset{dual-head/set0.3/crowd/all-anli-test-acc}{0.678}{}{1}{67.8}{0.678}{}
\nlset{dual-head/set0.3/crowd/all-anli-test-n}{2426}{}{1}{2426}{2426}{}
\nlset{dual-head/set0.3/crowd/all-lingnli-dev-acc}{0.886}{}{1}{88.6}{0.886}{}
\nlset{dual-head/set0.3/crowd/all-lingnli-dev-n}{6994}{}{1}{6994}{6994}{}
\nlset{dual-head/set0.3/crowd/all-mnli-mismatched-acc}{0.911}{}{1}{91.1}{0.911}{}
\nlset{dual-head/set0.3/crowd/all-mnli-mismatched-n}{8996}{}{1}{8996}{8996}{}
\nlset{dual-head/set0.3/crowd/all-sick-acc}{0.882}{}{1}{88.2}{0.882}{}
\nlset{dual-head/set0.3/crowd/all-sick-n}{4888}{}{1}{4888}{4888}{}
\nlset{dual-head/set0.3/crowd/all-wanli-test-acc}{0.762}{}{1}{76.2}{0.762}{}
\nlset{dual-head/set0.3/crowd/all-wanli-test-n}{4845}{}{1}{4845}{4845}{}
\nlset{dual-head/set0.3/crowd/anli-acc}{0.671}{}{1}{67.1}{0.671}{}
\nlset{dual-head/set0.3/crowd/checked-terms-acc}{0.343}{}{1}{34.3}{0.343}{}
\nlset{dual-head/set0.3/crowd/checked-terms-alternation-f1}{0.356}{}{1}{35.6}{0.356}{}
\nlset{dual-head/set0.3/crowd/checked-terms-cover-f1}{0.370}{}{1}{37.0}{0.370}{}
\nlset{dual-head/set0.3/crowd/checked-terms-equivalence-f1}{0.095}{}{1}{9.5}{0.095}{}
\nlset{dual-head/set0.3/crowd/checked-terms-forward-f1}{0.474}{}{1}{47.4}{0.474}{}
\nlset{dual-head/set0.3/crowd/checked-terms-independence-f1}{0.340}{}{1}{34.0}{0.340}{}
\nlset{dual-head/set0.3/crowd/checked-terms-negation-f1}{0.000}{}{1}{0.0}{0.000}{}
\nlset{dual-head/set0.3/crowd/checked-terms-reverse-f1}{0.514}{}{1}{51.4}{0.514}{}
\nlset{dual-head/set0.3/crowd/checked-theses-acc}{0.829}{}{1}{82.9}{0.829}{}
\nlset{dual-head/set0.3/crowd/checked-theses-alternation-f1}{0.870}{}{1}{87.0}{0.870}{}
\nlset{dual-head/set0.3/crowd/checked-theses-cover-f1}{0.857}{}{1}{85.7}{0.857}{}
\nlset{dual-head/set0.3/crowd/checked-theses-equivalence-f1}{0.765}{}{1}{76.5}{0.765}{}
\nlset{dual-head/set0.3/crowd/checked-theses-forward-f1}{0.757}{}{1}{75.7}{0.757}{}
\nlset{dual-head/set0.3/crowd/checked-theses-independence-f1}{0.791}{}{1}{79.1}{0.791}{}
\nlset{dual-head/set0.3/crowd/checked-theses-negation-f1}{0.905}{}{1}{90.5}{0.905}{}
\nlset{dual-head/set0.3/crowd/checked-theses-reverse-f1}{0.837}{}{1}{83.7}{0.837}{}
\nlset{dual-head/set0.3/crowd/far-errors}{0.089}{}{1}{8.9}{0.089}{}
\nlset{dual-head/set0.3/crowd/fracas-all-acc}{0.740}{}{1}{74.0}{0.740}{}
\nlset{dual-head/set0.3/crowd/fracas-single-acc}{0.776}{}{1}{77.6}{0.776}{}
\nlset{dual-head/set0.3/crowd/lingnli-acc}{0.883}{}{1}{88.3}{0.883}{}
\nlset{dual-head/set0.3/crowd/med-acc}{0.711}{}{1}{71.1}{0.711}{}
\nlset{dual-head/set0.3/crowd/mnli-mm-acc}{0.904}{}{1}{90.4}{0.904}{}
\nlset{dual-head/set0.3/crowd/mnli-mm-eq-share}{0.221}{}{1}{22.1}{0.221}{}
\nlset{dual-head/set0.3/crowd/own-test-ece}{0.043}{}{1}{4.3}{0.043}{}
\nlset{dual-head/set0.3/crowd/philosophy-test-f1}{0.724}{}{1}{72.4}{0.724}{}
\nlset{dual-head/set0.3/crowd/philosophy-test-hard-f1}{0.618}{}{1}{61.8}{0.618}{}
\nlset{dual-head/set0.3/crowd/sicck-acc}{0.670}{}{1}{67.0}{0.670}{}
\nlset{dual-head/set0.3/crowd/sick-test-acc}{0.849}{}{1}{84.9}{0.849}{}
\nlset{dual-head/set0.3/crowd/sick7-alternation-f1}{0.698}{}{1}{69.8}{0.698}{}
\nlset{dual-head/set0.3/crowd/sick7-f1}{0.774}{}{1}{77.4}{0.774}{}
\nlset{dual-head/set0.3/crowd/sick7-far-errors}{0.065}{}{1}{6.5}{0.065}{}
\nlset{dual-head/set0.3/crowd/sick7-negation-f1}{0.941}{}{1}{94.1}{0.941}{}
\nlset{dual-head/set0.3/crowd/wanli-acc}{0.759}{}{1}{75.9}{0.759}{}
\nlset{dual-head/set0.3/drop/agree-anli-test-acc}{0.773}{0.002}{3}{77.3}{0.773 \pm 0.002}{0.2}
\nlset{dual-head/set0.3/drop/agree-anli-test-n}{1751}{0.000}{3}{1751}{1751 \pm 0.000}{}
\nlset{dual-head/set0.3/drop/agree-lingnli-dev-acc}{0.943}{0.002}{3}{94.3}{0.943 \pm 0.002}{0.2}
\nlset{dual-head/set0.3/drop/agree-lingnli-dev-n}{4668}{0.000}{3}{4668}{4668 \pm 0.000}{}
\nlset{dual-head/set0.3/drop/agree-mnli-mismatched-acc}{0.953}{0.001}{3}{95.3}{0.953 \pm 0.001}{0.1}
\nlset{dual-head/set0.3/drop/agree-mnli-mismatched-n}{6673}{0.000}{3}{6673}{6673 \pm 0.000}{}
\nlset{dual-head/set0.3/drop/agree-sick-acc}{0.908}{0.001}{3}{90.8}{0.908 \pm 0.001}{0.1}
\nlset{dual-head/set0.3/drop/agree-sick-n}{4408}{0.000}{3}{4408}{4408 \pm 0.000}{}
\nlset{dual-head/set0.3/drop/agree-wanli-test-acc}{0.886}{0.002}{3}{88.6}{0.886 \pm 0.002}{0.2}
\nlset{dual-head/set0.3/drop/agree-wanli-test-n}{3744}{0.000}{3}{3744}{3744 \pm 0.000}{}
\nlset{dual-head/set0.3/drop/all-anli-test-acc}{0.658}{0.002}{3}{65.8}{0.658 \pm 0.002}{0.2}
\nlset{dual-head/set0.3/drop/all-anli-test-n}{2426}{0.000}{3}{2426}{2426 \pm 0.000}{}
\nlset{dual-head/set0.3/drop/all-lingnli-dev-acc}{0.822}{0.003}{3}{82.2}{0.822 \pm 0.003}{0.3}
\nlset{dual-head/set0.3/drop/all-lingnli-dev-n}{6994}{0.000}{3}{6994}{6994 \pm 0.000}{}
\nlset{dual-head/set0.3/drop/all-mnli-mismatched-acc}{0.878}{0.001}{3}{87.8}{0.878 \pm 0.001}{0.1}
\nlset{dual-head/set0.3/drop/all-mnli-mismatched-n}{8996}{0.000}{3}{8996}{8996 \pm 0.000}{}
\nlset{dual-head/set0.3/drop/all-sick-acc}{0.873}{0.002}{3}{87.3}{0.873 \pm 0.002}{0.2}
\nlset{dual-head/set0.3/drop/all-sick-n}{4888}{0.000}{3}{4888}{4888 \pm 0.000}{}
\nlset{dual-head/set0.3/drop/all-wanli-test-acc}{0.759}{0.002}{3}{75.9}{0.759 \pm 0.002}{0.2}
\nlset{dual-head/set0.3/drop/all-wanli-test-n}{4845}{0.000}{3}{4845}{4845 \pm 0.000}{}
\nlset{dual-head/set0.3/drop/anli-acc}{0.651}{0.002}{3}{65.1}{0.651 \pm 0.002}{0.2}
\nlset{dual-head/set0.3/drop/checked-terms-acc}{0.338}{0.029}{3}{33.8}{0.338 \pm 0.029}{2.9}
\nlset{dual-head/set0.3/drop/checked-terms-alternation-f1}{0.369}{0.067}{3}{36.9}{0.369 \pm 0.067}{6.7}
\nlset{dual-head/set0.3/drop/checked-terms-cover-f1}{0.253}{0.039}{3}{25.3}{0.253 \pm 0.039}{3.9}
\nlset{dual-head/set0.3/drop/checked-terms-equivalence-f1}{0.247}{0.119}{3}{24.7}{0.247 \pm 0.119}{11.9}
\nlset{dual-head/set0.3/drop/checked-terms-forward-f1}{0.539}{0.043}{3}{53.9}{0.539 \pm 0.043}{4.3}
\nlset{dual-head/set0.3/drop/checked-terms-independence-f1}{0.294}{0.003}{3}{29.4}{0.294 \pm 0.003}{0.3}
\nlset{dual-head/set0.3/drop/checked-terms-negation-f1}{0.095}{0.000}{3}{9.5}{0.095 \pm 0.000}{0.0}
\nlset{dual-head/set0.3/drop/checked-terms-reverse-f1}{0.504}{0.043}{3}{50.4}{0.504 \pm 0.043}{4.3}
\nlset{dual-head/set0.3/drop/checked-theses-acc}{0.881}{0.011}{3}{88.1}{0.881 \pm 0.011}{1.1}
\nlset{dual-head/set0.3/drop/checked-theses-alternation-f1}{0.931}{0.022}{3}{93.1}{0.931 \pm 0.022}{2.2}
\nlset{dual-head/set0.3/drop/checked-theses-cover-f1}{0.947}{0.028}{3}{94.7}{0.947 \pm 0.028}{2.8}
\nlset{dual-head/set0.3/drop/checked-theses-equivalence-f1}{0.807}{0.024}{3}{80.7}{0.807 \pm 0.024}{2.4}
\nlset{dual-head/set0.3/drop/checked-theses-forward-f1}{0.796}{0.043}{3}{79.6}{0.796 \pm 0.043}{4.3}
\nlset{dual-head/set0.3/drop/checked-theses-independence-f1}{0.815}{0.013}{3}{81.5}{0.815 \pm 0.013}{1.3}
\nlset{dual-head/set0.3/drop/checked-theses-negation-f1}{0.943}{0.027}{3}{94.3}{0.943 \pm 0.027}{2.7}
\nlset{dual-head/set0.3/drop/checked-theses-reverse-f1}{0.920}{0.034}{3}{92.0}{0.920 \pm 0.034}{3.4}
\nlset{dual-head/set0.3/drop/far-errors}{0.107}{0.002}{3}{10.7}{0.107 \pm 0.002}{0.2}
\nlset{dual-head/set0.3/drop/fracas-all-acc}{0.749}{0.006}{3}{74.9}{0.749 \pm 0.006}{0.6}
\nlset{dual-head/set0.3/drop/fracas-single-acc}{0.780}{0.011}{3}{78.0}{0.780 \pm 0.011}{1.1}
\nlset{dual-head/set0.3/drop/lingnli-acc}{0.818}{0.003}{3}{81.8}{0.818 \pm 0.003}{0.3}
\nlset{dual-head/set0.3/drop/med-acc}{0.758}{0.019}{3}{75.8}{0.758 \pm 0.019}{1.9}
\nlset{dual-head/set0.3/drop/mnli-mm-acc}{0.868}{0.001}{3}{86.8}{0.868 \pm 0.001}{0.1}
\nlset{dual-head/set0.3/drop/mnli-mm-eq-share}{0.222}{0.005}{3}{22.2}{0.222 \pm 0.005}{0.5}
\nlset{dual-head/set0.3/drop/own-test-ece}{0.046}{0.001}{3}{4.6}{0.046 \pm 0.001}{0.1}
\nlset{dual-head/set0.3/drop/philosophy-test-f1}{0.770}{0.007}{3}{77.0}{0.770 \pm 0.007}{0.7}
\nlset{dual-head/set0.3/drop/philosophy-test-hard-f1}{0.669}{0.008}{3}{66.9}{0.669 \pm 0.008}{0.8}
\nlset{dual-head/set0.3/drop/sicck-acc}{0.696}{0.005}{3}{69.6}{0.696 \pm 0.005}{0.5}
\nlset{dual-head/set0.3/drop/sick-test-acc}{0.862}{0.003}{3}{86.2}{0.862 \pm 0.003}{0.3}
\nlset{dual-head/set0.3/drop/sick7-alternation-f1}{0.770}{0.008}{3}{77.0}{0.770 \pm 0.008}{0.8}
\nlset{dual-head/set0.3/drop/sick7-f1}{0.795}{0.007}{3}{79.5}{0.795 \pm 0.007}{0.7}
\nlset{dual-head/set0.3/drop/sick7-far-errors}{0.079}{0.015}{3}{7.9}{0.079 \pm 0.015}{1.5}
\nlset{dual-head/set0.3/drop/sick7-negation-f1}{0.951}{0.003}{3}{95.1}{0.951 \pm 0.003}{0.3}
\nlset{dual-head/set0.3/drop/wanli-acc}{0.756}{0.001}{3}{75.6}{0.756 \pm 0.001}{0.1}
\nlset{dual-head/set0.3/replace/agree-anli-test-acc}{0.797}{}{1}{79.7}{0.797}{}
\nlset{dual-head/set0.3/replace/agree-anli-test-n}{1751}{}{1}{1751}{1751}{}
\nlset{dual-head/set0.3/replace/agree-lingnli-dev-acc}{0.922}{}{1}{92.2}{0.922}{}
\nlset{dual-head/set0.3/replace/agree-lingnli-dev-n}{4668}{}{1}{4668}{4668}{}
\nlset{dual-head/set0.3/replace/agree-mnli-mismatched-acc}{0.935}{}{1}{93.5}{0.935}{}
\nlset{dual-head/set0.3/replace/agree-mnli-mismatched-n}{6673}{}{1}{6673}{6673}{}
\nlset{dual-head/set0.3/replace/agree-sick-acc}{0.880}{}{1}{88.0}{0.880}{}
\nlset{dual-head/set0.3/replace/agree-sick-n}{4408}{}{1}{4408}{4408}{}
\nlset{dual-head/set0.3/replace/agree-wanli-test-acc}{0.891}{}{1}{89.1}{0.891}{}
\nlset{dual-head/set0.3/replace/agree-wanli-test-n}{3744}{}{1}{3744}{3744}{}
\nlset{dual-head/set0.3/replace/all-anli-test-acc}{0.642}{}{1}{64.2}{0.642}{}
\nlset{dual-head/set0.3/replace/all-anli-test-n}{2426}{}{1}{2426}{2426}{}
\nlset{dual-head/set0.3/replace/all-lingnli-dev-acc}{0.740}{}{1}{74.0}{0.740}{}
\nlset{dual-head/set0.3/replace/all-lingnli-dev-n}{6994}{}{1}{6994}{6994}{}
\nlset{dual-head/set0.3/replace/all-mnli-mismatched-acc}{0.808}{}{1}{80.8}{0.808}{}
\nlset{dual-head/set0.3/replace/all-mnli-mismatched-n}{8996}{}{1}{8996}{8996}{}
\nlset{dual-head/set0.3/replace/all-sick-acc}{0.818}{}{1}{81.8}{0.818}{}
\nlset{dual-head/set0.3/replace/all-sick-n}{4888}{}{1}{4888}{4888}{}
\nlset{dual-head/set0.3/replace/all-wanli-test-acc}{0.749}{}{1}{74.9}{0.749}{}
\nlset{dual-head/set0.3/replace/all-wanli-test-n}{4845}{}{1}{4845}{4845}{}
\nlset{dual-head/set0.3/replace/anli-acc}{0.632}{}{1}{63.2}{0.632}{}
\nlset{dual-head/set0.3/replace/checked-terms-acc}{0.364}{}{1}{36.4}{0.364}{}
\nlset{dual-head/set0.3/replace/checked-terms-alternation-f1}{0.364}{}{1}{36.4}{0.364}{}
\nlset{dual-head/set0.3/replace/checked-terms-cover-f1}{0.429}{}{1}{42.9}{0.429}{}
\nlset{dual-head/set0.3/replace/checked-terms-equivalence-f1}{0.320}{}{1}{32.0}{0.320}{}
\nlset{dual-head/set0.3/replace/checked-terms-forward-f1}{0.556}{}{1}{55.6}{0.556}{}
\nlset{dual-head/set0.3/replace/checked-terms-independence-f1}{0.275}{}{1}{27.5}{0.275}{}
\nlset{dual-head/set0.3/replace/checked-terms-negation-f1}{0.182}{}{1}{18.2}{0.182}{}
\nlset{dual-head/set0.3/replace/checked-terms-reverse-f1}{0.529}{}{1}{52.9}{0.529}{}
\nlset{dual-head/set0.3/replace/checked-theses-acc}{0.900}{}{1}{90.0}{0.900}{}
\nlset{dual-head/set0.3/replace/checked-theses-alternation-f1}{0.950}{}{1}{95.0}{0.950}{}
\nlset{dual-head/set0.3/replace/checked-theses-cover-f1}{0.923}{}{1}{92.3}{0.923}{}
\nlset{dual-head/set0.3/replace/checked-theses-equivalence-f1}{0.865}{}{1}{86.5}{0.865}{}
\nlset{dual-head/set0.3/replace/checked-theses-forward-f1}{0.895}{}{1}{89.5}{0.895}{}
\nlset{dual-head/set0.3/replace/checked-theses-independence-f1}{0.826}{}{1}{82.6}{0.826}{}
\nlset{dual-head/set0.3/replace/checked-theses-negation-f1}{0.927}{}{1}{92.7}{0.927}{}
\nlset{dual-head/set0.3/replace/checked-theses-reverse-f1}{0.923}{}{1}{92.3}{0.923}{}
\nlset{dual-head/set0.3/replace/far-errors}{0.106}{}{1}{10.6}{0.106}{}
\nlset{dual-head/set0.3/replace/fracas-all-acc}{0.757}{}{1}{75.7}{0.757}{}
\nlset{dual-head/set0.3/replace/fracas-single-acc}{0.776}{}{1}{77.6}{0.776}{}
\nlset{dual-head/set0.3/replace/lingnli-acc}{0.737}{}{1}{73.7}{0.737}{}
\nlset{dual-head/set0.3/replace/med-acc}{0.804}{}{1}{80.4}{0.804}{}
\nlset{dual-head/set0.3/replace/mnli-mm-acc}{0.800}{}{1}{80.0}{0.800}{}
\nlset{dual-head/set0.3/replace/mnli-mm-eq-share}{0.204}{}{1}{20.4}{0.204}{}
\nlset{dual-head/set0.3/replace/own-test-ece}{0.041}{}{1}{4.1}{0.041}{}
\nlset{dual-head/set0.3/replace/philosophy-test-f1}{0.790}{}{1}{79.0}{0.790}{}
\nlset{dual-head/set0.3/replace/philosophy-test-hard-f1}{0.695}{}{1}{69.5}{0.695}{}
\nlset{dual-head/set0.3/replace/sicck-acc}{0.673}{}{1}{67.3}{0.673}{}
\nlset{dual-head/set0.3/replace/sick-test-acc}{0.829}{}{1}{82.9}{0.829}{}
\nlset{dual-head/set0.3/replace/sick7-alternation-f1}{0.682}{}{1}{68.2}{0.682}{}
\nlset{dual-head/set0.3/replace/sick7-f1}{0.770}{}{1}{77.0}{0.770}{}
\nlset{dual-head/set0.3/replace/sick7-far-errors}{0.080}{}{1}{8.0}{0.080}{}
\nlset{dual-head/set0.3/replace/sick7-negation-f1}{0.949}{}{1}{94.9}{0.949}{}
\nlset{dual-head/set0.3/replace/wanli-acc}{0.745}{}{1}{74.5}{0.745}{}
\nlset{dual-head/set0/crowd/agree-anli-test-acc}{0.697}{}{1}{69.7}{0.697}{}
\nlset{dual-head/set0/crowd/agree-anli-test-n}{1751}{}{1}{1751}{1751}{}
\nlset{dual-head/set0/crowd/agree-lingnli-dev-acc}{0.913}{}{1}{91.3}{0.913}{}
\nlset{dual-head/set0/crowd/agree-lingnli-dev-n}{4668}{}{1}{4668}{4668}{}
\nlset{dual-head/set0/crowd/agree-mnli-mismatched-acc}{0.935}{}{1}{93.5}{0.935}{}
\nlset{dual-head/set0/crowd/agree-mnli-mismatched-n}{6673}{}{1}{6673}{6673}{}
\nlset{dual-head/set0/crowd/agree-sick-acc}{0.897}{}{1}{89.7}{0.897}{}
\nlset{dual-head/set0/crowd/agree-sick-n}{4408}{}{1}{4408}{4408}{}
\nlset{dual-head/set0/crowd/agree-wanli-test-acc}{0.813}{}{1}{81.3}{0.813}{}
\nlset{dual-head/set0/crowd/agree-wanli-test-n}{3744}{}{1}{3744}{3744}{}
\nlset{dual-head/set0/crowd/all-anli-test-acc}{0.665}{}{1}{66.5}{0.665}{}
\nlset{dual-head/set0/crowd/all-anli-test-n}{2426}{}{1}{2426}{2426}{}
\nlset{dual-head/set0/crowd/all-lingnli-dev-acc}{0.880}{}{1}{88.0}{0.880}{}
\nlset{dual-head/set0/crowd/all-lingnli-dev-n}{6994}{}{1}{6994}{6994}{}
\nlset{dual-head/set0/crowd/all-mnli-mismatched-acc}{0.909}{}{1}{90.9}{0.909}{}
\nlset{dual-head/set0/crowd/all-mnli-mismatched-n}{8996}{}{1}{8996}{8996}{}
\nlset{dual-head/set0/crowd/all-sick-acc}{0.876}{}{1}{87.6}{0.876}{}
\nlset{dual-head/set0/crowd/all-sick-n}{4888}{}{1}{4888}{4888}{}
\nlset{dual-head/set0/crowd/all-wanli-test-acc}{0.762}{}{1}{76.2}{0.762}{}
\nlset{dual-head/set0/crowd/all-wanli-test-n}{4845}{}{1}{4845}{4845}{}
\nlset{dual-head/set0/crowd/anli-acc}{0.657}{}{1}{65.7}{0.657}{}
\nlset{dual-head/set0/crowd/checked-terms-acc}{0.307}{}{1}{30.7}{0.307}{}
\nlset{dual-head/set0/crowd/checked-terms-alternation-f1}{0.340}{}{1}{34.0}{0.340}{}
\nlset{dual-head/set0/crowd/checked-terms-cover-f1}{0.320}{}{1}{32.0}{0.320}{}
\nlset{dual-head/set0/crowd/checked-terms-equivalence-f1}{0.242}{}{1}{24.2}{0.242}{}
\nlset{dual-head/set0/crowd/checked-terms-forward-f1}{0.471}{}{1}{47.1}{0.471}{}
\nlset{dual-head/set0/crowd/checked-terms-independence-f1}{0.267}{}{1}{26.7}{0.267}{}
\nlset{dual-head/set0/crowd/checked-terms-negation-f1}{0.000}{}{1}{0.0}{0.000}{}
\nlset{dual-head/set0/crowd/checked-terms-reverse-f1}{0.452}{}{1}{45.2}{0.452}{}
\nlset{dual-head/set0/crowd/checked-theses-acc}{0.764}{}{1}{76.4}{0.764}{}
\nlset{dual-head/set0/crowd/checked-theses-alternation-f1}{0.783}{}{1}{78.3}{0.783}{}
\nlset{dual-head/set0/crowd/checked-theses-cover-f1}{0.919}{}{1}{91.9}{0.919}{}
\nlset{dual-head/set0/crowd/checked-theses-equivalence-f1}{0.667}{}{1}{66.7}{0.667}{}
\nlset{dual-head/set0/crowd/checked-theses-forward-f1}{0.552}{}{1}{55.2}{0.552}{}
\nlset{dual-head/set0/crowd/checked-theses-independence-f1}{0.698}{}{1}{69.8}{0.698}{}
\nlset{dual-head/set0/crowd/checked-theses-negation-f1}{0.927}{}{1}{92.7}{0.927}{}
\nlset{dual-head/set0/crowd/checked-theses-reverse-f1}{0.788}{}{1}{78.8}{0.788}{}
\nlset{dual-head/set0/crowd/far-errors}{0.148}{}{1}{14.8}{0.148}{}
\nlset{dual-head/set0/crowd/fracas-all-acc}{0.751}{}{1}{75.1}{0.751}{}
\nlset{dual-head/set0/crowd/fracas-single-acc}{0.787}{}{1}{78.7}{0.787}{}
\nlset{dual-head/set0/crowd/lingnli-acc}{0.878}{}{1}{87.8}{0.878}{}
\nlset{dual-head/set0/crowd/med-acc}{0.709}{}{1}{70.9}{0.709}{}
\nlset{dual-head/set0/crowd/mnli-mm-acc}{0.901}{}{1}{90.1}{0.901}{}
\nlset{dual-head/set0/crowd/mnli-mm-eq-share}{0.715}{}{1}{71.5}{0.715}{}
\nlset{dual-head/set0/crowd/own-test-ece}{0.085}{}{1}{8.5}{0.085}{}
\nlset{dual-head/set0/crowd/philosophy-test-f1}{0.676}{}{1}{67.6}{0.676}{}
\nlset{dual-head/set0/crowd/philosophy-test-hard-f1}{0.558}{}{1}{55.8}{0.558}{}
\nlset{dual-head/set0/crowd/sicck-acc}{0.617}{}{1}{61.7}{0.617}{}
\nlset{dual-head/set0/crowd/sick-test-acc}{0.825}{}{1}{82.5}{0.825}{}
\nlset{dual-head/set0/crowd/sick7-alternation-f1}{0.639}{}{1}{63.9}{0.639}{}
\nlset{dual-head/set0/crowd/sick7-f1}{0.727}{}{1}{72.7}{0.727}{}
\nlset{dual-head/set0/crowd/sick7-far-errors}{0.079}{}{1}{7.9}{0.079}{}
\nlset{dual-head/set0/crowd/sick7-negation-f1}{0.925}{}{1}{92.5}{0.925}{}
\nlset{dual-head/set0/crowd/wanli-acc}{0.760}{}{1}{76.0}{0.760}{}
\nlset{dual-head/set0/drop/agree-anli-test-acc}{0.772}{0.003}{3}{77.2}{0.772 \pm 0.003}{0.3}
\nlset{dual-head/set0/drop/agree-anli-test-n}{1751}{0.000}{3}{1751}{1751 \pm 0.000}{}
\nlset{dual-head/set0/drop/agree-lingnli-dev-acc}{0.943}{0.001}{3}{94.3}{0.943 \pm 0.001}{0.1}
\nlset{dual-head/set0/drop/agree-lingnli-dev-n}{4668}{0.000}{3}{4668}{4668 \pm 0.000}{}
\nlset{dual-head/set0/drop/agree-mnli-mismatched-acc}{0.953}{0.002}{3}{95.3}{0.953 \pm 0.002}{0.2}
\nlset{dual-head/set0/drop/agree-mnli-mismatched-n}{6673}{0.000}{3}{6673}{6673 \pm 0.000}{}
\nlset{dual-head/set0/drop/agree-sick-acc}{0.909}{0.002}{3}{90.9}{0.909 \pm 0.002}{0.2}
\nlset{dual-head/set0/drop/agree-sick-n}{4408}{0.000}{3}{4408}{4408 \pm 0.000}{}
\nlset{dual-head/set0/drop/agree-wanli-test-acc}{0.890}{0.002}{3}{89.0}{0.890 \pm 0.002}{0.2}
\nlset{dual-head/set0/drop/agree-wanli-test-n}{3744}{0.000}{3}{3744}{3744 \pm 0.000}{}
\nlset{dual-head/set0/drop/all-anli-test-acc}{0.658}{0.006}{3}{65.8}{0.658 \pm 0.006}{0.6}
\nlset{dual-head/set0/drop/all-anli-test-n}{2426}{0.000}{3}{2426}{2426 \pm 0.000}{}
\nlset{dual-head/set0/drop/all-lingnli-dev-acc}{0.824}{0.001}{3}{82.4}{0.824 \pm 0.001}{0.1}
\nlset{dual-head/set0/drop/all-lingnli-dev-n}{6994}{0.000}{3}{6994}{6994 \pm 0.000}{}
\nlset{dual-head/set0/drop/all-mnli-mismatched-acc}{0.879}{0.002}{3}{87.9}{0.879 \pm 0.002}{0.2}
\nlset{dual-head/set0/drop/all-mnli-mismatched-n}{8996}{0.000}{3}{8996}{8996 \pm 0.000}{}
\nlset{dual-head/set0/drop/all-sick-acc}{0.874}{0.001}{3}{87.4}{0.874 \pm 0.001}{0.1}
\nlset{dual-head/set0/drop/all-sick-n}{4888}{0.000}{3}{4888}{4888 \pm 0.000}{}
\nlset{dual-head/set0/drop/all-wanli-test-acc}{0.766}{0.001}{3}{76.6}{0.766 \pm 0.001}{0.1}
\nlset{dual-head/set0/drop/all-wanli-test-n}{4845}{0.000}{3}{4845}{4845 \pm 0.000}{}
\nlset{dual-head/set0/drop/anli-acc}{0.651}{0.005}{3}{65.1}{0.651 \pm 0.005}{0.5}
\nlset{dual-head/set0/drop/checked-terms-acc}{0.338}{0.034}{3}{33.8}{0.338 \pm 0.034}{3.4}
\nlset{dual-head/set0/drop/checked-terms-alternation-f1}{0.323}{0.126}{3}{32.3}{0.323 \pm 0.126}{12.6}
\nlset{dual-head/set0/drop/checked-terms-cover-f1}{0.345}{0.083}{3}{34.5}{0.345 \pm 0.083}{8.3}
\nlset{dual-head/set0/drop/checked-terms-equivalence-f1}{0.261}{0.034}{3}{26.1}{0.261 \pm 0.034}{3.4}
\nlset{dual-head/set0/drop/checked-terms-forward-f1}{0.475}{0.008}{3}{47.5}{0.475 \pm 0.008}{0.8}
\nlset{dual-head/set0/drop/checked-terms-independence-f1}{0.278}{0.016}{3}{27.8}{0.278 \pm 0.016}{1.6}
\nlset{dual-head/set0/drop/checked-terms-negation-f1}{0.198}{0.175}{3}{19.8}{0.198 \pm 0.175}{17.5}
\nlset{dual-head/set0/drop/checked-terms-reverse-f1}{0.546}{0.017}{3}{54.6}{0.546 \pm 0.017}{1.7}
\nlset{dual-head/set0/drop/checked-theses-acc}{0.843}{0.014}{3}{84.3}{0.843 \pm 0.014}{1.4}
\nlset{dual-head/set0/drop/checked-theses-alternation-f1}{0.861}{0.004}{3}{86.1}{0.861 \pm 0.004}{0.4}
\nlset{dual-head/set0/drop/checked-theses-cover-f1}{0.920}{0.002}{3}{92.0}{0.920 \pm 0.002}{0.2}
\nlset{dual-head/set0/drop/checked-theses-equivalence-f1}{0.798}{0.028}{3}{79.8}{0.798 \pm 0.028}{2.8}
\nlset{dual-head/set0/drop/checked-theses-forward-f1}{0.709}{0.042}{3}{70.9}{0.709 \pm 0.042}{4.2}
\nlset{dual-head/set0/drop/checked-theses-independence-f1}{0.809}{0.025}{3}{80.9}{0.809 \pm 0.025}{2.5}
\nlset{dual-head/set0/drop/checked-theses-negation-f1}{0.878}{0.006}{3}{87.8}{0.878 \pm 0.006}{0.6}
\nlset{dual-head/set0/drop/checked-theses-reverse-f1}{0.912}{0.042}{3}{91.2}{0.912 \pm 0.042}{4.2}
\nlset{dual-head/set0/drop/far-errors}{0.104}{0.010}{3}{10.4}{0.104 \pm 0.010}{1.0}
\nlset{dual-head/set0/drop/fracas-all-acc}{0.739}{0.005}{3}{73.9}{0.739 \pm 0.005}{0.5}
\nlset{dual-head/set0/drop/fracas-single-acc}{0.781}{0.009}{3}{78.1}{0.781 \pm 0.009}{0.9}
\nlset{dual-head/set0/drop/lingnli-acc}{0.820}{0.001}{3}{82.0}{0.820 \pm 0.001}{0.1}
\nlset{dual-head/set0/drop/med-acc}{0.735}{0.010}{3}{73.5}{0.735 \pm 0.010}{1.0}
\nlset{dual-head/set0/drop/mnli-mm-acc}{0.869}{0.002}{3}{86.9}{0.869 \pm 0.002}{0.2}
\nlset{dual-head/set0/drop/mnli-mm-eq-share}{0.442}{0.058}{3}{44.2}{0.442 \pm 0.058}{5.8}
\nlset{dual-head/set0/drop/own-test-ece}{0.054}{0.011}{3}{5.4}{0.054 \pm 0.011}{1.1}
\nlset{dual-head/set0/drop/philosophy-test-f1}{0.757}{0.010}{3}{75.7}{0.757 \pm 0.010}{1.0}
\nlset{dual-head/set0/drop/philosophy-test-hard-f1}{0.644}{0.011}{3}{64.4}{0.644 \pm 0.011}{1.1}
\nlset{dual-head/set0/drop/sicck-acc}{0.679}{0.011}{3}{67.9}{0.679 \pm 0.011}{1.1}
\nlset{dual-head/set0/drop/sick-test-acc}{0.855}{0.003}{3}{85.5}{0.855 \pm 0.003}{0.3}
\nlset{dual-head/set0/drop/sick7-alternation-f1}{0.753}{0.012}{3}{75.3}{0.753 \pm 0.012}{1.2}
\nlset{dual-head/set0/drop/sick7-f1}{0.781}{0.007}{3}{78.1}{0.781 \pm 0.007}{0.7}
\nlset{dual-head/set0/drop/sick7-far-errors}{0.075}{0.013}{3}{7.5}{0.075 \pm 0.013}{1.3}
\nlset{dual-head/set0/drop/sick7-negation-f1}{0.937}{0.003}{3}{93.7}{0.937 \pm 0.003}{0.3}
\nlset{dual-head/set0/drop/wanli-acc}{0.762}{0.001}{3}{76.2}{0.762 \pm 0.001}{0.1}
\nlset{dual-head/set0/replace/agree-anli-test-acc}{0.798}{}{1}{79.8}{0.798}{}
\nlset{dual-head/set0/replace/agree-anli-test-n}{1751}{}{1}{1751}{1751}{}
\nlset{dual-head/set0/replace/agree-lingnli-dev-acc}{0.921}{}{1}{92.1}{0.921}{}
\nlset{dual-head/set0/replace/agree-lingnli-dev-n}{4668}{}{1}{4668}{4668}{}
\nlset{dual-head/set0/replace/agree-mnli-mismatched-acc}{0.934}{}{1}{93.4}{0.934}{}
\nlset{dual-head/set0/replace/agree-mnli-mismatched-n}{6673}{}{1}{6673}{6673}{}
\nlset{dual-head/set0/replace/agree-sick-acc}{0.880}{}{1}{88.0}{0.880}{}
\nlset{dual-head/set0/replace/agree-sick-n}{4408}{}{1}{4408}{4408}{}
\nlset{dual-head/set0/replace/agree-wanli-test-acc}{0.894}{}{1}{89.4}{0.894}{}
\nlset{dual-head/set0/replace/agree-wanli-test-n}{3744}{}{1}{3744}{3744}{}
\nlset{dual-head/set0/replace/all-anli-test-acc}{0.639}{}{1}{63.9}{0.639}{}
\nlset{dual-head/set0/replace/all-anli-test-n}{2426}{}{1}{2426}{2426}{}
\nlset{dual-head/set0/replace/all-lingnli-dev-acc}{0.730}{}{1}{73.0}{0.730}{}
\nlset{dual-head/set0/replace/all-lingnli-dev-n}{6994}{}{1}{6994}{6994}{}
\nlset{dual-head/set0/replace/all-mnli-mismatched-acc}{0.808}{}{1}{80.8}{0.808}{}
\nlset{dual-head/set0/replace/all-mnli-mismatched-n}{8996}{}{1}{8996}{8996}{}
\nlset{dual-head/set0/replace/all-sick-acc}{0.816}{}{1}{81.6}{0.816}{}
\nlset{dual-head/set0/replace/all-sick-n}{4888}{}{1}{4888}{4888}{}
\nlset{dual-head/set0/replace/all-wanli-test-acc}{0.753}{}{1}{75.3}{0.753}{}
\nlset{dual-head/set0/replace/all-wanli-test-n}{4845}{}{1}{4845}{4845}{}
\nlset{dual-head/set0/replace/anli-acc}{0.632}{}{1}{63.2}{0.632}{}
\nlset{dual-head/set0/replace/checked-terms-acc}{0.386}{}{1}{38.6}{0.386}{}
\nlset{dual-head/set0/replace/checked-terms-alternation-f1}{0.303}{}{1}{30.3}{0.303}{}
\nlset{dual-head/set0/replace/checked-terms-cover-f1}{0.483}{}{1}{48.3}{0.483}{}
\nlset{dual-head/set0/replace/checked-terms-equivalence-f1}{0.500}{}{1}{50.0}{0.500}{}
\nlset{dual-head/set0/replace/checked-terms-forward-f1}{0.588}{}{1}{58.8}{0.588}{}
\nlset{dual-head/set0/replace/checked-terms-independence-f1}{0.317}{}{1}{31.7}{0.317}{}
\nlset{dual-head/set0/replace/checked-terms-negation-f1}{0.000}{}{1}{0.0}{0.000}{}
\nlset{dual-head/set0/replace/checked-terms-reverse-f1}{0.514}{}{1}{51.4}{0.514}{}
\nlset{dual-head/set0/replace/checked-theses-acc}{0.886}{}{1}{88.6}{0.886}{}
\nlset{dual-head/set0/replace/checked-theses-alternation-f1}{0.900}{}{1}{90.0}{0.900}{}
\nlset{dual-head/set0/replace/checked-theses-cover-f1}{0.923}{}{1}{92.3}{0.923}{}
\nlset{dual-head/set0/replace/checked-theses-equivalence-f1}{0.872}{}{1}{87.2}{0.872}{}
\nlset{dual-head/set0/replace/checked-theses-forward-f1}{0.811}{}{1}{81.1}{0.811}{}
\nlset{dual-head/set0/replace/checked-theses-independence-f1}{0.851}{}{1}{85.1}{0.851}{}
\nlset{dual-head/set0/replace/checked-theses-negation-f1}{0.900}{}{1}{90.0}{0.900}{}
\nlset{dual-head/set0/replace/checked-theses-reverse-f1}{0.947}{}{1}{94.7}{0.947}{}
\nlset{dual-head/set0/replace/far-errors}{0.096}{}{1}{9.6}{0.096}{}
\nlset{dual-head/set0/replace/fracas-all-acc}{0.757}{}{1}{75.7}{0.757}{}
\nlset{dual-head/set0/replace/fracas-single-acc}{0.781}{}{1}{78.1}{0.781}{}
\nlset{dual-head/set0/replace/lingnli-acc}{0.727}{}{1}{72.7}{0.727}{}
\nlset{dual-head/set0/replace/med-acc}{0.810}{}{1}{81.0}{0.810}{}
\nlset{dual-head/set0/replace/mnli-mm-acc}{0.797}{}{1}{79.7}{0.797}{}
\nlset{dual-head/set0/replace/mnli-mm-eq-share}{0.222}{}{1}{22.2}{0.222}{}
\nlset{dual-head/set0/replace/own-test-ece}{0.042}{}{1}{4.2}{0.042}{}
\nlset{dual-head/set0/replace/philosophy-test-f1}{0.791}{}{1}{79.1}{0.791}{}
\nlset{dual-head/set0/replace/philosophy-test-hard-f1}{0.689}{}{1}{68.9}{0.689}{}
\nlset{dual-head/set0/replace/sicck-acc}{0.657}{}{1}{65.7}{0.657}{}
\nlset{dual-head/set0/replace/sick-test-acc}{0.825}{}{1}{82.5}{0.825}{}
\nlset{dual-head/set0/replace/sick7-alternation-f1}{0.677}{}{1}{67.7}{0.677}{}
\nlset{dual-head/set0/replace/sick7-f1}{0.768}{}{1}{76.8}{0.768}{}
\nlset{dual-head/set0/replace/sick7-far-errors}{0.067}{}{1}{6.7}{0.067}{}
\nlset{dual-head/set0/replace/sick7-negation-f1}{0.946}{}{1}{94.6}{0.946}{}
\nlset{dual-head/set0/replace/wanli-acc}{0.749}{}{1}{74.9}{0.749}{}
\nlset{dual-head/set1/crowd/agree-anli-test-acc}{0.735}{}{1}{73.5}{0.735}{}
\nlset{dual-head/set1/crowd/agree-anli-test-n}{1751}{}{1}{1751}{1751}{}
\nlset{dual-head/set1/crowd/agree-lingnli-dev-acc}{0.918}{}{1}{91.8}{0.918}{}
\nlset{dual-head/set1/crowd/agree-lingnli-dev-n}{4668}{}{1}{4668}{4668}{}
\nlset{dual-head/set1/crowd/agree-mnli-mismatched-acc}{0.938}{}{1}{93.8}{0.938}{}
\nlset{dual-head/set1/crowd/agree-mnli-mismatched-n}{6673}{}{1}{6673}{6673}{}
\nlset{dual-head/set1/crowd/agree-sick-acc}{0.899}{}{1}{89.9}{0.899}{}
\nlset{dual-head/set1/crowd/agree-sick-n}{4408}{}{1}{4408}{4408}{}
\nlset{dual-head/set1/crowd/agree-wanli-test-acc}{0.822}{}{1}{82.2}{0.822}{}
\nlset{dual-head/set1/crowd/agree-wanli-test-n}{3744}{}{1}{3744}{3744}{}
\nlset{dual-head/set1/crowd/all-anli-test-acc}{0.681}{}{1}{68.1}{0.681}{}
\nlset{dual-head/set1/crowd/all-anli-test-n}{2426}{}{1}{2426}{2426}{}
\nlset{dual-head/set1/crowd/all-lingnli-dev-acc}{0.884}{}{1}{88.4}{0.884}{}
\nlset{dual-head/set1/crowd/all-lingnli-dev-n}{6994}{}{1}{6994}{6994}{}
\nlset{dual-head/set1/crowd/all-mnli-mismatched-acc}{0.911}{}{1}{91.1}{0.911}{}
\nlset{dual-head/set1/crowd/all-mnli-mismatched-n}{8996}{}{1}{8996}{8996}{}
\nlset{dual-head/set1/crowd/all-sick-acc}{0.879}{}{1}{87.9}{0.879}{}
\nlset{dual-head/set1/crowd/all-sick-n}{4888}{}{1}{4888}{4888}{}
\nlset{dual-head/set1/crowd/all-wanli-test-acc}{0.759}{}{1}{75.9}{0.759}{}
\nlset{dual-head/set1/crowd/all-wanli-test-n}{4845}{}{1}{4845}{4845}{}
\nlset{dual-head/set1/crowd/anli-acc}{0.669}{}{1}{66.9}{0.669}{}
\nlset{dual-head/set1/crowd/checked-terms-acc}{0.357}{}{1}{35.7}{0.357}{}
\nlset{dual-head/set1/crowd/checked-terms-alternation-f1}{0.364}{}{1}{36.4}{0.364}{}
\nlset{dual-head/set1/crowd/checked-terms-cover-f1}{0.174}{}{1}{17.4}{0.174}{}
\nlset{dual-head/set1/crowd/checked-terms-equivalence-f1}{0.250}{}{1}{25.0}{0.250}{}
\nlset{dual-head/set1/crowd/checked-terms-forward-f1}{0.585}{}{1}{58.5}{0.585}{}
\nlset{dual-head/set1/crowd/checked-terms-independence-f1}{0.319}{}{1}{31.9}{0.319}{}
\nlset{dual-head/set1/crowd/checked-terms-negation-f1}{0.000}{}{1}{0.0}{0.000}{}
\nlset{dual-head/set1/crowd/checked-terms-reverse-f1}{0.588}{}{1}{58.8}{0.588}{}
\nlset{dual-head/set1/crowd/checked-theses-acc}{0.850}{}{1}{85.0}{0.850}{}
\nlset{dual-head/set1/crowd/checked-theses-alternation-f1}{0.870}{}{1}{87.0}{0.870}{}
\nlset{dual-head/set1/crowd/checked-theses-cover-f1}{0.889}{}{1}{88.9}{0.889}{}
\nlset{dual-head/set1/crowd/checked-theses-equivalence-f1}{0.833}{}{1}{83.3}{0.833}{}
\nlset{dual-head/set1/crowd/checked-theses-forward-f1}{0.778}{}{1}{77.8}{0.778}{}
\nlset{dual-head/set1/crowd/checked-theses-independence-f1}{0.791}{}{1}{79.1}{0.791}{}
\nlset{dual-head/set1/crowd/checked-theses-negation-f1}{0.927}{}{1}{92.7}{0.927}{}
\nlset{dual-head/set1/crowd/checked-theses-reverse-f1}{0.857}{}{1}{85.7}{0.857}{}
\nlset{dual-head/set1/crowd/far-errors}{0.091}{}{1}{9.1}{0.091}{}
\nlset{dual-head/set1/crowd/fracas-all-acc}{0.734}{}{1}{73.4}{0.734}{}
\nlset{dual-head/set1/crowd/fracas-single-acc}{0.760}{}{1}{76.0}{0.760}{}
\nlset{dual-head/set1/crowd/lingnli-acc}{0.880}{}{1}{88.0}{0.880}{}
\nlset{dual-head/set1/crowd/med-acc}{0.738}{}{1}{73.8}{0.738}{}
\nlset{dual-head/set1/crowd/mnli-mm-acc}{0.902}{}{1}{90.2}{0.902}{}
\nlset{dual-head/set1/crowd/mnli-mm-eq-share}{0.202}{}{1}{20.2}{0.202}{}
\nlset{dual-head/set1/crowd/own-test-ece}{0.039}{}{1}{3.9}{0.039}{}
\nlset{dual-head/set1/crowd/philosophy-test-f1}{0.717}{}{1}{71.7}{0.717}{}
\nlset{dual-head/set1/crowd/philosophy-test-hard-f1}{0.617}{}{1}{61.7}{0.617}{}
\nlset{dual-head/set1/crowd/sicck-acc}{0.648}{}{1}{64.8}{0.648}{}
\nlset{dual-head/set1/crowd/sick-test-acc}{0.853}{}{1}{85.3}{0.853}{}
\nlset{dual-head/set1/crowd/sick7-alternation-f1}{0.698}{}{1}{69.8}{0.698}{}
\nlset{dual-head/set1/crowd/sick7-f1}{0.780}{}{1}{78.0}{0.780}{}
\nlset{dual-head/set1/crowd/sick7-far-errors}{0.062}{}{1}{6.2}{0.062}{}
\nlset{dual-head/set1/crowd/sick7-negation-f1}{0.947}{}{1}{94.7}{0.947}{}
\nlset{dual-head/set1/crowd/wanli-acc}{0.757}{}{1}{75.7}{0.757}{}
\nlset{dual-head/set1/drop/agree-anli-test-acc}{0.769}{}{1}{76.9}{0.769}{}
\nlset{dual-head/set1/drop/agree-anli-test-n}{1751}{}{1}{1751}{1751}{}
\nlset{dual-head/set1/drop/agree-lingnli-dev-acc}{0.945}{}{1}{94.5}{0.945}{}
\nlset{dual-head/set1/drop/agree-lingnli-dev-n}{4668}{}{1}{4668}{4668}{}
\nlset{dual-head/set1/drop/agree-mnli-mismatched-acc}{0.951}{}{1}{95.1}{0.951}{}
\nlset{dual-head/set1/drop/agree-mnli-mismatched-n}{6673}{}{1}{6673}{6673}{}
\nlset{dual-head/set1/drop/agree-sick-acc}{0.908}{}{1}{90.8}{0.908}{}
\nlset{dual-head/set1/drop/agree-sick-n}{4408}{}{1}{4408}{4408}{}
\nlset{dual-head/set1/drop/agree-wanli-test-acc}{0.887}{}{1}{88.7}{0.887}{}
\nlset{dual-head/set1/drop/agree-wanli-test-n}{3744}{}{1}{3744}{3744}{}
\nlset{dual-head/set1/drop/all-anli-test-acc}{0.652}{}{1}{65.2}{0.652}{}
\nlset{dual-head/set1/drop/all-anli-test-n}{2426}{}{1}{2426}{2426}{}
\nlset{dual-head/set1/drop/all-lingnli-dev-acc}{0.822}{}{1}{82.2}{0.822}{}
\nlset{dual-head/set1/drop/all-lingnli-dev-n}{6994}{}{1}{6994}{6994}{}
\nlset{dual-head/set1/drop/all-mnli-mismatched-acc}{0.875}{}{1}{87.5}{0.875}{}
\nlset{dual-head/set1/drop/all-mnli-mismatched-n}{8996}{}{1}{8996}{8996}{}
\nlset{dual-head/set1/drop/all-sick-acc}{0.873}{}{1}{87.3}{0.873}{}
\nlset{dual-head/set1/drop/all-sick-n}{4888}{}{1}{4888}{4888}{}
\nlset{dual-head/set1/drop/all-wanli-test-acc}{0.759}{}{1}{75.9}{0.759}{}
\nlset{dual-head/set1/drop/all-wanli-test-n}{4845}{}{1}{4845}{4845}{}
\nlset{dual-head/set1/drop/anli-acc}{0.648}{}{1}{64.8}{0.648}{}
\nlset{dual-head/set1/drop/checked-terms-acc}{0.329}{}{1}{32.9}{0.329}{}
\nlset{dual-head/set1/drop/checked-terms-alternation-f1}{0.333}{}{1}{33.3}{0.333}{}
\nlset{dual-head/set1/drop/checked-terms-cover-f1}{0.167}{}{1}{16.7}{0.167}{}
\nlset{dual-head/set1/drop/checked-terms-equivalence-f1}{0.240}{}{1}{24.0}{0.240}{}
\nlset{dual-head/set1/drop/checked-terms-forward-f1}{0.556}{}{1}{55.6}{0.556}{}
\nlset{dual-head/set1/drop/checked-terms-independence-f1}{0.275}{}{1}{27.5}{0.275}{}
\nlset{dual-head/set1/drop/checked-terms-negation-f1}{0.095}{}{1}{9.5}{0.095}{}
\nlset{dual-head/set1/drop/checked-terms-reverse-f1}{0.556}{}{1}{55.6}{0.556}{}
\nlset{dual-head/set1/drop/checked-theses-acc}{0.864}{}{1}{86.4}{0.864}{}
\nlset{dual-head/set1/drop/checked-theses-alternation-f1}{0.909}{}{1}{90.9}{0.909}{}
\nlset{dual-head/set1/drop/checked-theses-cover-f1}{0.889}{}{1}{88.9}{0.889}{}
\nlset{dual-head/set1/drop/checked-theses-equivalence-f1}{0.788}{}{1}{78.8}{0.788}{}
\nlset{dual-head/set1/drop/checked-theses-forward-f1}{0.769}{}{1}{76.9}{0.769}{}
\nlset{dual-head/set1/drop/checked-theses-independence-f1}{0.864}{}{1}{86.4}{0.864}{}
\nlset{dual-head/set1/drop/checked-theses-negation-f1}{0.927}{}{1}{92.7}{0.927}{}
\nlset{dual-head/set1/drop/checked-theses-reverse-f1}{0.884}{}{1}{88.4}{0.884}{}
\nlset{dual-head/set1/drop/far-errors}{0.112}{}{1}{11.2}{0.112}{}
\nlset{dual-head/set1/drop/fracas-all-acc}{0.763}{}{1}{76.3}{0.763}{}
\nlset{dual-head/set1/drop/fracas-single-acc}{0.798}{}{1}{79.8}{0.798}{}
\nlset{dual-head/set1/drop/lingnli-acc}{0.818}{}{1}{81.8}{0.818}{}
\nlset{dual-head/set1/drop/med-acc}{0.762}{}{1}{76.2}{0.762}{}
\nlset{dual-head/set1/drop/mnli-mm-acc}{0.865}{}{1}{86.5}{0.865}{}
\nlset{dual-head/set1/drop/mnli-mm-eq-share}{0.213}{}{1}{21.3}{0.213}{}
\nlset{dual-head/set1/drop/own-test-ece}{0.043}{}{1}{4.3}{0.043}{}
\nlset{dual-head/set1/drop/philosophy-test-f1}{0.764}{}{1}{76.4}{0.764}{}
\nlset{dual-head/set1/drop/philosophy-test-hard-f1}{0.665}{}{1}{66.5}{0.665}{}
\nlset{dual-head/set1/drop/sicck-acc}{0.706}{}{1}{70.6}{0.706}{}
\nlset{dual-head/set1/drop/sick-test-acc}{0.866}{}{1}{86.6}{0.866}{}
\nlset{dual-head/set1/drop/sick7-alternation-f1}{0.764}{}{1}{76.4}{0.764}{}
\nlset{dual-head/set1/drop/sick7-f1}{0.797}{}{1}{79.7}{0.797}{}
\nlset{dual-head/set1/drop/sick7-far-errors}{0.083}{}{1}{8.3}{0.083}{}
\nlset{dual-head/set1/drop/sick7-negation-f1}{0.953}{}{1}{95.3}{0.953}{}
\nlset{dual-head/set1/drop/wanli-acc}{0.756}{}{1}{75.6}{0.756}{}
\nlset{dual-head/set1/replace/agree-anli-test-acc}{0.791}{}{1}{79.1}{0.791}{}
\nlset{dual-head/set1/replace/agree-anli-test-n}{1751}{}{1}{1751}{1751}{}
\nlset{dual-head/set1/replace/agree-lingnli-dev-acc}{0.928}{}{1}{92.8}{0.928}{}
\nlset{dual-head/set1/replace/agree-lingnli-dev-n}{4668}{}{1}{4668}{4668}{}
\nlset{dual-head/set1/replace/agree-mnli-mismatched-acc}{0.940}{}{1}{94.0}{0.940}{}
\nlset{dual-head/set1/replace/agree-mnli-mismatched-n}{6673}{}{1}{6673}{6673}{}
\nlset{dual-head/set1/replace/agree-sick-acc}{0.883}{}{1}{88.3}{0.883}{}
\nlset{dual-head/set1/replace/agree-sick-n}{4408}{}{1}{4408}{4408}{}
\nlset{dual-head/set1/replace/agree-wanli-test-acc}{0.894}{}{1}{89.4}{0.894}{}
\nlset{dual-head/set1/replace/agree-wanli-test-n}{3744}{}{1}{3744}{3744}{}
\nlset{dual-head/set1/replace/all-anli-test-acc}{0.641}{}{1}{64.1}{0.641}{}
\nlset{dual-head/set1/replace/all-anli-test-n}{2426}{}{1}{2426}{2426}{}
\nlset{dual-head/set1/replace/all-lingnli-dev-acc}{0.750}{}{1}{75.0}{0.750}{}
\nlset{dual-head/set1/replace/all-lingnli-dev-n}{6994}{}{1}{6994}{6994}{}
\nlset{dual-head/set1/replace/all-mnli-mismatched-acc}{0.819}{}{1}{81.9}{0.819}{}
\nlset{dual-head/set1/replace/all-mnli-mismatched-n}{8996}{}{1}{8996}{8996}{}
\nlset{dual-head/set1/replace/all-sick-acc}{0.822}{}{1}{82.2}{0.822}{}
\nlset{dual-head/set1/replace/all-sick-n}{4888}{}{1}{4888}{4888}{}
\nlset{dual-head/set1/replace/all-wanli-test-acc}{0.755}{}{1}{75.5}{0.755}{}
\nlset{dual-head/set1/replace/all-wanli-test-n}{4845}{}{1}{4845}{4845}{}
\nlset{dual-head/set1/replace/anli-acc}{0.632}{}{1}{63.2}{0.632}{}
\nlset{dual-head/set1/replace/checked-terms-acc}{0.364}{}{1}{36.4}{0.364}{}
\nlset{dual-head/set1/replace/checked-terms-alternation-f1}{0.312}{}{1}{31.2}{0.312}{}
\nlset{dual-head/set1/replace/checked-terms-cover-f1}{0.308}{}{1}{30.8}{0.308}{}
\nlset{dual-head/set1/replace/checked-terms-equivalence-f1}{0.370}{}{1}{37.0}{0.370}{}
\nlset{dual-head/set1/replace/checked-terms-forward-f1}{0.595}{}{1}{59.5}{0.595}{}
\nlset{dual-head/set1/replace/checked-terms-independence-f1}{0.297}{}{1}{29.7}{0.297}{}
\nlset{dual-head/set1/replace/checked-terms-negation-f1}{0.095}{}{1}{9.5}{0.095}{}
\nlset{dual-head/set1/replace/checked-terms-reverse-f1}{0.556}{}{1}{55.6}{0.556}{}
\nlset{dual-head/set1/replace/checked-theses-acc}{0.893}{}{1}{89.3}{0.893}{}
\nlset{dual-head/set1/replace/checked-theses-alternation-f1}{0.927}{}{1}{92.7}{0.927}{}
\nlset{dual-head/set1/replace/checked-theses-cover-f1}{0.919}{}{1}{91.9}{0.919}{}
\nlset{dual-head/set1/replace/checked-theses-equivalence-f1}{0.865}{}{1}{86.5}{0.865}{}
\nlset{dual-head/set1/replace/checked-theses-forward-f1}{0.895}{}{1}{89.5}{0.895}{}
\nlset{dual-head/set1/replace/checked-theses-independence-f1}{0.766}{}{1}{76.6}{0.766}{}
\nlset{dual-head/set1/replace/checked-theses-negation-f1}{0.950}{}{1}{95.0}{0.950}{}
\nlset{dual-head/set1/replace/checked-theses-reverse-f1}{0.950}{}{1}{95.0}{0.950}{}
\nlset{dual-head/set1/replace/far-errors}{0.102}{}{1}{10.2}{0.102}{}
\nlset{dual-head/set1/replace/fracas-all-acc}{0.775}{}{1}{77.5}{0.775}{}
\nlset{dual-head/set1/replace/fracas-single-acc}{0.792}{}{1}{79.2}{0.792}{}
\nlset{dual-head/set1/replace/lingnli-acc}{0.746}{}{1}{74.6}{0.746}{}
\nlset{dual-head/set1/replace/med-acc}{0.797}{}{1}{79.7}{0.797}{}
\nlset{dual-head/set1/replace/mnli-mm-acc}{0.809}{}{1}{80.9}{0.809}{}
\nlset{dual-head/set1/replace/mnli-mm-eq-share}{0.202}{}{1}{20.2}{0.202}{}
\nlset{dual-head/set1/replace/own-test-ece}{0.042}{}{1}{4.2}{0.042}{}
\nlset{dual-head/set1/replace/philosophy-test-f1}{0.774}{}{1}{77.4}{0.774}{}
\nlset{dual-head/set1/replace/philosophy-test-hard-f1}{0.686}{}{1}{68.6}{0.686}{}
\nlset{dual-head/set1/replace/sicck-acc}{0.704}{}{1}{70.4}{0.704}{}
\nlset{dual-head/set1/replace/sick-test-acc}{0.835}{}{1}{83.5}{0.835}{}
\nlset{dual-head/set1/replace/sick7-alternation-f1}{0.701}{}{1}{70.1}{0.701}{}
\nlset{dual-head/set1/replace/sick7-f1}{0.782}{}{1}{78.2}{0.782}{}
\nlset{dual-head/set1/replace/sick7-far-errors}{0.069}{}{1}{6.9}{0.069}{}
\nlset{dual-head/set1/replace/sick7-negation-f1}{0.954}{}{1}{95.4}{0.954}{}
\nlset{dual-head/set1/replace/wanli-acc}{0.752}{}{1}{75.2}{0.752}{}
\nlset{dual-head/set3/crowd/agree-anli-test-acc}{0.733}{}{1}{73.3}{0.733}{}
\nlset{dual-head/set3/crowd/agree-anli-test-n}{1751}{}{1}{1751}{1751}{}
\nlset{dual-head/set3/crowd/agree-lingnli-dev-acc}{0.919}{}{1}{91.9}{0.919}{}
\nlset{dual-head/set3/crowd/agree-lingnli-dev-n}{4668}{}{1}{4668}{4668}{}
\nlset{dual-head/set3/crowd/agree-mnli-mismatched-acc}{0.936}{}{1}{93.6}{0.936}{}
\nlset{dual-head/set3/crowd/agree-mnli-mismatched-n}{6673}{}{1}{6673}{6673}{}
\nlset{dual-head/set3/crowd/agree-sick-acc}{0.900}{}{1}{90.0}{0.900}{}
\nlset{dual-head/set3/crowd/agree-sick-n}{4408}{}{1}{4408}{4408}{}
\nlset{dual-head/set3/crowd/agree-wanli-test-acc}{0.822}{}{1}{82.2}{0.822}{}
\nlset{dual-head/set3/crowd/agree-wanli-test-n}{3744}{}{1}{3744}{3744}{}
\nlset{dual-head/set3/crowd/all-anli-test-acc}{0.679}{}{1}{67.9}{0.679}{}
\nlset{dual-head/set3/crowd/all-anli-test-n}{2426}{}{1}{2426}{2426}{}
\nlset{dual-head/set3/crowd/all-lingnli-dev-acc}{0.884}{}{1}{88.4}{0.884}{}
\nlset{dual-head/set3/crowd/all-lingnli-dev-n}{6994}{}{1}{6994}{6994}{}
\nlset{dual-head/set3/crowd/all-mnli-mismatched-acc}{0.909}{}{1}{90.9}{0.909}{}
\nlset{dual-head/set3/crowd/all-mnli-mismatched-n}{8996}{}{1}{8996}{8996}{}
\nlset{dual-head/set3/crowd/all-sick-acc}{0.879}{}{1}{87.9}{0.879}{}
\nlset{dual-head/set3/crowd/all-sick-n}{4888}{}{1}{4888}{4888}{}
\nlset{dual-head/set3/crowd/all-wanli-test-acc}{0.757}{}{1}{75.7}{0.757}{}
\nlset{dual-head/set3/crowd/all-wanli-test-n}{4845}{}{1}{4845}{4845}{}
\nlset{dual-head/set3/crowd/anli-acc}{0.667}{}{1}{66.7}{0.667}{}
\nlset{dual-head/set3/crowd/checked-terms-acc}{0.314}{}{1}{31.4}{0.314}{}
\nlset{dual-head/set3/crowd/checked-terms-alternation-f1}{0.341}{}{1}{34.1}{0.341}{}
\nlset{dual-head/set3/crowd/checked-terms-cover-f1}{0.174}{}{1}{17.4}{0.174}{}
\nlset{dual-head/set3/crowd/checked-terms-equivalence-f1}{0.095}{}{1}{9.5}{0.095}{}
\nlset{dual-head/set3/crowd/checked-terms-forward-f1}{0.486}{}{1}{48.6}{0.486}{}
\nlset{dual-head/set3/crowd/checked-terms-independence-f1}{0.291}{}{1}{29.1}{0.291}{}
\nlset{dual-head/set3/crowd/checked-terms-negation-f1}{0.000}{}{1}{0.0}{0.000}{}
\nlset{dual-head/set3/crowd/checked-terms-reverse-f1}{0.571}{}{1}{57.1}{0.571}{}
\nlset{dual-head/set3/crowd/checked-theses-acc}{0.814}{}{1}{81.4}{0.814}{}
\nlset{dual-head/set3/crowd/checked-theses-alternation-f1}{0.816}{}{1}{81.6}{0.816}{}
\nlset{dual-head/set3/crowd/checked-theses-cover-f1}{0.824}{}{1}{82.4}{0.824}{}
\nlset{dual-head/set3/crowd/checked-theses-equivalence-f1}{0.800}{}{1}{80.0}{0.800}{}
\nlset{dual-head/set3/crowd/checked-theses-forward-f1}{0.722}{}{1}{72.2}{0.722}{}
\nlset{dual-head/set3/crowd/checked-theses-independence-f1}{0.780}{}{1}{78.0}{0.780}{}
\nlset{dual-head/set3/crowd/checked-theses-negation-f1}{0.927}{}{1}{92.7}{0.927}{}
\nlset{dual-head/set3/crowd/checked-theses-reverse-f1}{0.818}{}{1}{81.8}{0.818}{}
\nlset{dual-head/set3/crowd/far-errors}{0.098}{}{1}{9.8}{0.098}{}
\nlset{dual-head/set3/crowd/fracas-all-acc}{0.716}{}{1}{71.6}{0.716}{}
\nlset{dual-head/set3/crowd/fracas-single-acc}{0.749}{}{1}{74.9}{0.749}{}
\nlset{dual-head/set3/crowd/lingnli-acc}{0.880}{}{1}{88.0}{0.880}{}
\nlset{dual-head/set3/crowd/med-acc}{0.736}{}{1}{73.6}{0.736}{}
\nlset{dual-head/set3/crowd/mnli-mm-acc}{0.902}{}{1}{90.2}{0.902}{}
\nlset{dual-head/set3/crowd/mnli-mm-eq-share}{0.190}{}{1}{19.0}{0.190}{}
\nlset{dual-head/set3/crowd/own-test-ece}{0.038}{}{1}{3.8}{0.038}{}
\nlset{dual-head/set3/crowd/philosophy-test-f1}{0.703}{}{1}{70.3}{0.703}{}
\nlset{dual-head/set3/crowd/philosophy-test-hard-f1}{0.611}{}{1}{61.1}{0.611}{}
\nlset{dual-head/set3/crowd/sicck-acc}{0.621}{}{1}{62.1}{0.621}{}
\nlset{dual-head/set3/crowd/sick-test-acc}{0.860}{}{1}{86.0}{0.860}{}
\nlset{dual-head/set3/crowd/sick7-alternation-f1}{0.713}{}{1}{71.3}{0.713}{}
\nlset{dual-head/set3/crowd/sick7-f1}{0.792}{}{1}{79.2}{0.792}{}
\nlset{dual-head/set3/crowd/sick7-far-errors}{0.081}{}{1}{8.1}{0.081}{}
\nlset{dual-head/set3/crowd/sick7-negation-f1}{0.947}{}{1}{94.7}{0.947}{}
\nlset{dual-head/set3/crowd/wanli-acc}{0.755}{}{1}{75.5}{0.755}{}
\nlset{dual-head/set3/drop/agree-anli-test-acc}{0.777}{}{1}{77.7}{0.777}{}
\nlset{dual-head/set3/drop/agree-anli-test-n}{1751}{}{1}{1751}{1751}{}
\nlset{dual-head/set3/drop/agree-lingnli-dev-acc}{0.944}{}{1}{94.4}{0.944}{}
\nlset{dual-head/set3/drop/agree-lingnli-dev-n}{4668}{}{1}{4668}{4668}{}
\nlset{dual-head/set3/drop/agree-mnli-mismatched-acc}{0.950}{}{1}{95.0}{0.950}{}
\nlset{dual-head/set3/drop/agree-mnli-mismatched-n}{6673}{}{1}{6673}{6673}{}
\nlset{dual-head/set3/drop/agree-sick-acc}{0.908}{}{1}{90.8}{0.908}{}
\nlset{dual-head/set3/drop/agree-sick-n}{4408}{}{1}{4408}{4408}{}
\nlset{dual-head/set3/drop/agree-wanli-test-acc}{0.886}{}{1}{88.6}{0.886}{}
\nlset{dual-head/set3/drop/agree-wanli-test-n}{3744}{}{1}{3744}{3744}{}
\nlset{dual-head/set3/drop/all-anli-test-acc}{0.664}{}{1}{66.4}{0.664}{}
\nlset{dual-head/set3/drop/all-anli-test-n}{2426}{}{1}{2426}{2426}{}
\nlset{dual-head/set3/drop/all-lingnli-dev-acc}{0.822}{}{1}{82.2}{0.822}{}
\nlset{dual-head/set3/drop/all-lingnli-dev-n}{6994}{}{1}{6994}{6994}{}
\nlset{dual-head/set3/drop/all-mnli-mismatched-acc}{0.874}{}{1}{87.4}{0.874}{}
\nlset{dual-head/set3/drop/all-mnli-mismatched-n}{8996}{}{1}{8996}{8996}{}
\nlset{dual-head/set3/drop/all-sick-acc}{0.870}{}{1}{87.0}{0.870}{}
\nlset{dual-head/set3/drop/all-sick-n}{4888}{}{1}{4888}{4888}{}
\nlset{dual-head/set3/drop/all-wanli-test-acc}{0.760}{}{1}{76.0}{0.760}{}
\nlset{dual-head/set3/drop/all-wanli-test-n}{4845}{}{1}{4845}{4845}{}
\nlset{dual-head/set3/drop/anli-acc}{0.658}{}{1}{65.8}{0.658}{}
\nlset{dual-head/set3/drop/checked-terms-acc}{0.300}{}{1}{30.0}{0.300}{}
\nlset{dual-head/set3/drop/checked-terms-alternation-f1}{0.378}{}{1}{37.8}{0.378}{}
\nlset{dual-head/set3/drop/checked-terms-cover-f1}{0.167}{}{1}{16.7}{0.167}{}
\nlset{dual-head/set3/drop/checked-terms-equivalence-f1}{0.167}{}{1}{16.7}{0.167}{}
\nlset{dual-head/set3/drop/checked-terms-forward-f1}{0.500}{}{1}{50.0}{0.500}{}
\nlset{dual-head/set3/drop/checked-terms-independence-f1}{0.269}{}{1}{26.9}{0.269}{}
\nlset{dual-head/set3/drop/checked-terms-negation-f1}{0.000}{}{1}{0.0}{0.000}{}
\nlset{dual-head/set3/drop/checked-terms-reverse-f1}{0.457}{}{1}{45.7}{0.457}{}
\nlset{dual-head/set3/drop/checked-theses-acc}{0.850}{}{1}{85.0}{0.850}{}
\nlset{dual-head/set3/drop/checked-theses-alternation-f1}{0.930}{}{1}{93.0}{0.930}{}
\nlset{dual-head/set3/drop/checked-theses-cover-f1}{0.889}{}{1}{88.9}{0.889}{}
\nlset{dual-head/set3/drop/checked-theses-equivalence-f1}{0.710}{}{1}{71.0}{0.710}{}
\nlset{dual-head/set3/drop/checked-theses-forward-f1}{0.811}{}{1}{81.1}{0.811}{}
\nlset{dual-head/set3/drop/checked-theses-independence-f1}{0.792}{}{1}{79.2}{0.792}{}
\nlset{dual-head/set3/drop/checked-theses-negation-f1}{0.974}{}{1}{97.4}{0.974}{}
\nlset{dual-head/set3/drop/checked-theses-reverse-f1}{0.826}{}{1}{82.6}{0.826}{}
\nlset{dual-head/set3/drop/far-errors}{0.115}{}{1}{11.5}{0.115}{}
\nlset{dual-head/set3/drop/fracas-all-acc}{0.754}{}{1}{75.4}{0.754}{}
\nlset{dual-head/set3/drop/fracas-single-acc}{0.798}{}{1}{79.8}{0.798}{}
\nlset{dual-head/set3/drop/lingnli-acc}{0.818}{}{1}{81.8}{0.818}{}
\nlset{dual-head/set3/drop/med-acc}{0.760}{}{1}{76.0}{0.760}{}
\nlset{dual-head/set3/drop/mnli-mm-acc}{0.865}{}{1}{86.5}{0.865}{}
\nlset{dual-head/set3/drop/mnli-mm-eq-share}{0.211}{}{1}{21.1}{0.211}{}
\nlset{dual-head/set3/drop/own-test-ece}{0.041}{}{1}{4.1}{0.041}{}
\nlset{dual-head/set3/drop/philosophy-test-f1}{0.754}{}{1}{75.4}{0.754}{}
\nlset{dual-head/set3/drop/philosophy-test-hard-f1}{0.678}{}{1}{67.8}{0.678}{}
\nlset{dual-head/set3/drop/sicck-acc}{0.693}{}{1}{69.3}{0.693}{}
\nlset{dual-head/set3/drop/sick-test-acc}{0.871}{}{1}{87.1}{0.871}{}
\nlset{dual-head/set3/drop/sick7-alternation-f1}{0.772}{}{1}{77.2}{0.772}{}
\nlset{dual-head/set3/drop/sick7-f1}{0.806}{}{1}{80.6}{0.806}{}
\nlset{dual-head/set3/drop/sick7-far-errors}{0.077}{}{1}{7.7}{0.077}{}
\nlset{dual-head/set3/drop/sick7-negation-f1}{0.956}{}{1}{95.6}{0.956}{}
\nlset{dual-head/set3/drop/wanli-acc}{0.756}{}{1}{75.6}{0.756}{}
\nlset{dual-head/set3/replace/agree-anli-test-acc}{0.794}{}{1}{79.4}{0.794}{}
\nlset{dual-head/set3/replace/agree-anli-test-n}{1751}{}{1}{1751}{1751}{}
\nlset{dual-head/set3/replace/agree-lingnli-dev-acc}{0.934}{}{1}{93.4}{0.934}{}
\nlset{dual-head/set3/replace/agree-lingnli-dev-n}{4668}{}{1}{4668}{4668}{}
\nlset{dual-head/set3/replace/agree-mnli-mismatched-acc}{0.945}{}{1}{94.5}{0.945}{}
\nlset{dual-head/set3/replace/agree-mnli-mismatched-n}{6673}{}{1}{6673}{6673}{}
\nlset{dual-head/set3/replace/agree-sick-acc}{0.895}{}{1}{89.5}{0.895}{}
\nlset{dual-head/set3/replace/agree-sick-n}{4408}{}{1}{4408}{4408}{}
\nlset{dual-head/set3/replace/agree-wanli-test-acc}{0.893}{}{1}{89.3}{0.893}{}
\nlset{dual-head/set3/replace/agree-wanli-test-n}{3744}{}{1}{3744}{3744}{}
\nlset{dual-head/set3/replace/all-anli-test-acc}{0.657}{}{1}{65.7}{0.657}{}
\nlset{dual-head/set3/replace/all-anli-test-n}{2426}{}{1}{2426}{2426}{}
\nlset{dual-head/set3/replace/all-lingnli-dev-acc}{0.772}{}{1}{77.2}{0.772}{}
\nlset{dual-head/set3/replace/all-lingnli-dev-n}{6994}{}{1}{6994}{6994}{}
\nlset{dual-head/set3/replace/all-mnli-mismatched-acc}{0.836}{}{1}{83.6}{0.836}{}
\nlset{dual-head/set3/replace/all-mnli-mismatched-n}{8996}{}{1}{8996}{8996}{}
\nlset{dual-head/set3/replace/all-sick-acc}{0.836}{}{1}{83.6}{0.836}{}
\nlset{dual-head/set3/replace/all-sick-n}{4888}{}{1}{4888}{4888}{}
\nlset{dual-head/set3/replace/all-wanli-test-acc}{0.758}{}{1}{75.8}{0.758}{}
\nlset{dual-head/set3/replace/all-wanli-test-n}{4845}{}{1}{4845}{4845}{}
\nlset{dual-head/set3/replace/anli-acc}{0.652}{}{1}{65.2}{0.652}{}
\nlset{dual-head/set3/replace/checked-terms-acc}{0.371}{}{1}{37.1}{0.371}{}
\nlset{dual-head/set3/replace/checked-terms-alternation-f1}{0.400}{}{1}{40.0}{0.400}{}
\nlset{dual-head/set3/replace/checked-terms-cover-f1}{0.250}{}{1}{25.0}{0.250}{}
\nlset{dual-head/set3/replace/checked-terms-equivalence-f1}{0.414}{}{1}{41.4}{0.414}{}
\nlset{dual-head/set3/replace/checked-terms-forward-f1}{0.571}{}{1}{57.1}{0.571}{}
\nlset{dual-head/set3/replace/checked-terms-independence-f1}{0.283}{}{1}{28.3}{0.283}{}
\nlset{dual-head/set3/replace/checked-terms-negation-f1}{0.095}{}{1}{9.5}{0.095}{}
\nlset{dual-head/set3/replace/checked-terms-reverse-f1}{0.595}{}{1}{59.5}{0.595}{}
\nlset{dual-head/set3/replace/checked-theses-acc}{0.893}{}{1}{89.3}{0.893}{}
\nlset{dual-head/set3/replace/checked-theses-alternation-f1}{0.950}{}{1}{95.0}{0.950}{}
\nlset{dual-head/set3/replace/checked-theses-cover-f1}{0.947}{}{1}{94.7}{0.947}{}
\nlset{dual-head/set3/replace/checked-theses-equivalence-f1}{0.800}{}{1}{80.0}{0.800}{}
\nlset{dual-head/set3/replace/checked-theses-forward-f1}{0.872}{}{1}{87.2}{0.872}{}
\nlset{dual-head/set3/replace/checked-theses-independence-f1}{0.826}{}{1}{82.6}{0.826}{}
\nlset{dual-head/set3/replace/checked-theses-negation-f1}{0.950}{}{1}{95.0}{0.950}{}
\nlset{dual-head/set3/replace/checked-theses-reverse-f1}{0.905}{}{1}{90.5}{0.905}{}
\nlset{dual-head/set3/replace/far-errors}{0.105}{}{1}{10.5}{0.105}{}
\nlset{dual-head/set3/replace/fracas-all-acc}{0.760}{}{1}{76.0}{0.760}{}
\nlset{dual-head/set3/replace/fracas-single-acc}{0.787}{}{1}{78.7}{0.787}{}
\nlset{dual-head/set3/replace/lingnli-acc}{0.768}{}{1}{76.8}{0.768}{}
\nlset{dual-head/set3/replace/med-acc}{0.789}{}{1}{78.9}{0.789}{}
\nlset{dual-head/set3/replace/mnli-mm-acc}{0.827}{}{1}{82.7}{0.827}{}
\nlset{dual-head/set3/replace/mnli-mm-eq-share}{0.196}{}{1}{19.6}{0.196}{}
\nlset{dual-head/set3/replace/own-test-ece}{0.042}{}{1}{4.2}{0.042}{}
\nlset{dual-head/set3/replace/philosophy-test-f1}{0.779}{}{1}{77.9}{0.779}{}
\nlset{dual-head/set3/replace/philosophy-test-hard-f1}{0.682}{}{1}{68.2}{0.682}{}
\nlset{dual-head/set3/replace/sicck-acc}{0.702}{}{1}{70.2}{0.702}{}
\nlset{dual-head/set3/replace/sick-test-acc}{0.853}{}{1}{85.3}{0.853}{}
\nlset{dual-head/set3/replace/sick7-alternation-f1}{0.724}{}{1}{72.4}{0.724}{}
\nlset{dual-head/set3/replace/sick7-f1}{0.795}{}{1}{79.5}{0.795}{}
\nlset{dual-head/set3/replace/sick7-far-errors}{0.071}{}{1}{7.1}{0.071}{}
\nlset{dual-head/set3/replace/sick7-negation-f1}{0.952}{}{1}{95.2}{0.952}{}
\nlset{dual-head/set3/replace/wanli-acc}{0.754}{}{1}{75.4}{0.754}{}
\nlset{frozen-probe/forced/agree-anli-test-acc}{0.340}{}{1}{34.0}{0.340}{}
\nlset{frozen-probe/forced/agree-anli-test-n}{1751}{}{1}{1751}{1751}{}
\nlset{frozen-probe/forced/agree-lingnli-dev-acc}{0.496}{}{1}{49.6}{0.496}{}
\nlset{frozen-probe/forced/agree-lingnli-dev-n}{4668}{}{1}{4668}{4668}{}
\nlset{frozen-probe/forced/agree-mnli-mismatched-acc}{0.519}{}{1}{51.9}{0.519}{}
\nlset{frozen-probe/forced/agree-mnli-mismatched-n}{6673}{}{1}{6673}{6673}{}
\nlset{frozen-probe/forced/agree-sick-acc}{0.512}{}{1}{51.2}{0.512}{}
\nlset{frozen-probe/forced/agree-sick-n}{4408}{}{1}{4408}{4408}{}
\nlset{frozen-probe/forced/agree-wanli-test-acc}{0.412}{}{1}{41.2}{0.412}{}
\nlset{frozen-probe/forced/agree-wanli-test-n}{3744}{}{1}{3744}{3744}{}
\nlset{frozen-probe/forced/all-anli-test-acc}{0.333}{}{1}{33.3}{0.333}{}
\nlset{frozen-probe/forced/all-anli-test-n}{2426}{}{1}{2426}{2426}{}
\nlset{frozen-probe/forced/all-lingnli-dev-acc}{0.445}{}{1}{44.5}{0.445}{}
\nlset{frozen-probe/forced/all-lingnli-dev-n}{6994}{}{1}{6994}{6994}{}
\nlset{frozen-probe/forced/all-mnli-mismatched-acc}{0.483}{}{1}{48.3}{0.483}{}
\nlset{frozen-probe/forced/all-mnli-mismatched-n}{8996}{}{1}{8996}{8996}{}
\nlset{frozen-probe/forced/all-sick-acc}{0.515}{}{1}{51.5}{0.515}{}
\nlset{frozen-probe/forced/all-sick-n}{4888}{}{1}{4888}{4888}{}
\nlset{frozen-probe/forced/all-wanli-test-acc}{0.427}{}{1}{42.7}{0.427}{}
\nlset{frozen-probe/forced/all-wanli-test-n}{4845}{}{1}{4845}{4845}{}
\nlset{frozen-probe/forced/anli-acc}{0.331}{}{1}{33.1}{0.331}{}
\nlset{frozen-probe/forced/checked-terms-acc}{0.157}{}{1}{15.7}{0.157}{}
\nlset{frozen-probe/forced/checked-terms-alternation-f1}{0.105}{}{1}{10.5}{0.105}{}
\nlset{frozen-probe/forced/checked-terms-cover-f1}{0.277}{}{1}{27.7}{0.277}{}
\nlset{frozen-probe/forced/checked-terms-equivalence-f1}{0.000}{}{1}{0.0}{0.000}{}
\nlset{frozen-probe/forced/checked-terms-forward-f1}{0.214}{}{1}{21.4}{0.214}{}
\nlset{frozen-probe/forced/checked-terms-independence-f1}{0.120}{}{1}{12.0}{0.120}{}
\nlset{frozen-probe/forced/checked-terms-negation-f1}{0.145}{}{1}{14.5}{0.145}{}
\nlset{frozen-probe/forced/checked-terms-reverse-f1}{0.080}{}{1}{8.0}{0.080}{}
\nlset{frozen-probe/forced/checked-theses-acc}{0.279}{}{1}{27.9}{0.279}{}
\nlset{frozen-probe/forced/checked-theses-alternation-f1}{0.129}{}{1}{12.9}{0.129}{}
\nlset{frozen-probe/forced/checked-theses-cover-f1}{0.280}{}{1}{28.0}{0.280}{}
\nlset{frozen-probe/forced/checked-theses-equivalence-f1}{0.074}{}{1}{7.4}{0.074}{}
\nlset{frozen-probe/forced/checked-theses-forward-f1}{0.194}{}{1}{19.4}{0.194}{}
\nlset{frozen-probe/forced/checked-theses-independence-f1}{0.481}{}{1}{48.1}{0.481}{}
\nlset{frozen-probe/forced/checked-theses-negation-f1}{0.327}{}{1}{32.7}{0.327}{}
\nlset{frozen-probe/forced/checked-theses-reverse-f1}{0.250}{}{1}{25.0}{0.250}{}
\nlset{frozen-probe/forced/far-errors}{0.418}{}{1}{41.8}{0.418}{}
\nlset{frozen-probe/forced/fracas-all-acc}{0.332}{}{1}{33.2}{0.332}{}
\nlset{frozen-probe/forced/fracas-single-acc}{0.301}{}{1}{30.1}{0.301}{}
\nlset{frozen-probe/forced/lingnli-acc}{0.442}{}{1}{44.2}{0.442}{}
\nlset{frozen-probe/forced/med-acc}{0.512}{}{1}{51.2}{0.512}{}
\nlset{frozen-probe/forced/mnli-mm-acc}{0.478}{}{1}{47.8}{0.478}{}
\nlset{frozen-probe/forced/mnli-mm-eq-share}{0.031}{}{1}{3.1}{0.031}{}
\nlset{frozen-probe/forced/own-test-ece}{0.142}{}{1}{14.2}{0.142}{}
\nlset{frozen-probe/forced/philosophy-test-f1}{0.241}{}{1}{24.1}{0.241}{}
\nlset{frozen-probe/forced/philosophy-test-hard-f1}{0.224}{}{1}{22.4}{0.224}{}
\nlset{frozen-probe/forced/sicck-acc}{0.022}{}{1}{2.2}{0.022}{}
\nlset{frozen-probe/forced/sick-test-acc}{0.161}{}{1}{16.1}{0.161}{}
\nlset{frozen-probe/forced/sick7-alternation-f1}{0.050}{}{1}{5.0}{0.050}{}
\nlset{frozen-probe/forced/sick7-f1}{0.188}{}{1}{18.8}{0.188}{}
\nlset{frozen-probe/forced/sick7-far-errors}{0.293}{}{1}{29.3}{0.293}{}
\nlset{frozen-probe/forced/sick7-negation-f1}{0.224}{}{1}{22.4}{0.224}{}
\nlset{frozen-probe/forced/wanli-acc}{0.427}{}{1}{42.7}{0.427}{}
\nlset{hierarchical/set0.3/drop/agree-anli-test-acc}{0.788}{}{1}{78.8}{0.788}{}
\nlset{hierarchical/set0.3/drop/agree-anli-test-n}{1751}{}{1}{1751}{1751}{}
\nlset{hierarchical/set0.3/drop/agree-lingnli-dev-acc}{0.946}{}{1}{94.6}{0.946}{}
\nlset{hierarchical/set0.3/drop/agree-lingnli-dev-n}{4668}{}{1}{4668}{4668}{}
\nlset{hierarchical/set0.3/drop/agree-mnli-mismatched-acc}{0.952}{}{1}{95.2}{0.952}{}
\nlset{hierarchical/set0.3/drop/agree-mnli-mismatched-n}{6673}{}{1}{6673}{6673}{}
\nlset{hierarchical/set0.3/drop/agree-sick-acc}{0.909}{}{1}{90.9}{0.909}{}
\nlset{hierarchical/set0.3/drop/agree-sick-n}{4408}{}{1}{4408}{4408}{}
\nlset{hierarchical/set0.3/drop/agree-wanli-test-acc}{0.890}{}{1}{89.0}{0.890}{}
\nlset{hierarchical/set0.3/drop/agree-wanli-test-n}{3744}{}{1}{3744}{3744}{}
\nlset{hierarchical/set0.3/drop/all-anli-test-acc}{0.664}{}{1}{66.4}{0.664}{}
\nlset{hierarchical/set0.3/drop/all-anli-test-n}{2426}{}{1}{2426}{2426}{}
\nlset{hierarchical/set0.3/drop/all-lingnli-dev-acc}{0.819}{}{1}{81.9}{0.819}{}
\nlset{hierarchical/set0.3/drop/all-lingnli-dev-n}{6994}{}{1}{6994}{6994}{}
\nlset{hierarchical/set0.3/drop/all-mnli-mismatched-acc}{0.873}{}{1}{87.3}{0.873}{}
\nlset{hierarchical/set0.3/drop/all-mnli-mismatched-n}{8996}{}{1}{8996}{8996}{}
\nlset{hierarchical/set0.3/drop/all-sick-acc}{0.877}{}{1}{87.7}{0.877}{}
\nlset{hierarchical/set0.3/drop/all-sick-n}{4888}{}{1}{4888}{4888}{}
\nlset{hierarchical/set0.3/drop/all-wanli-test-acc}{0.765}{}{1}{76.5}{0.765}{}
\nlset{hierarchical/set0.3/drop/all-wanli-test-n}{4845}{}{1}{4845}{4845}{}
\nlset{hierarchical/set0.3/drop/anli-acc}{0.657}{}{1}{65.8}{0.657}{}
\nlset{hierarchical/set0.3/drop/checked-terms-acc}{0.350}{}{1}{35.0}{0.350}{}
\nlset{hierarchical/set0.3/drop/checked-terms-alternation-f1}{0.294}{}{1}{29.4}{0.294}{}
\nlset{hierarchical/set0.3/drop/checked-terms-cover-f1}{0.370}{}{1}{37.0}{0.370}{}
\nlset{hierarchical/set0.3/drop/checked-terms-equivalence-f1}{0.357}{}{1}{35.7}{0.357}{}
\nlset{hierarchical/set0.3/drop/checked-terms-forward-f1}{0.562}{}{1}{56.2}{0.562}{}
\nlset{hierarchical/set0.3/drop/checked-terms-independence-f1}{0.302}{}{1}{30.2}{0.302}{}
\nlset{hierarchical/set0.3/drop/checked-terms-negation-f1}{0.095}{}{1}{9.5}{0.095}{}
\nlset{hierarchical/set0.3/drop/checked-terms-reverse-f1}{0.500}{}{1}{50.0}{0.500}{}
\nlset{hierarchical/set0.3/drop/checked-theses-acc}{0.879}{}{1}{87.9}{0.879}{}
\nlset{hierarchical/set0.3/drop/checked-theses-alternation-f1}{0.952}{}{1}{95.2}{0.952}{}
\nlset{hierarchical/set0.3/drop/checked-theses-cover-f1}{0.947}{}{1}{94.7}{0.947}{}
\nlset{hierarchical/set0.3/drop/checked-theses-equivalence-f1}{0.765}{}{1}{76.5}{0.765}{}
\nlset{hierarchical/set0.3/drop/checked-theses-forward-f1}{0.811}{}{1}{81.1}{0.811}{}
\nlset{hierarchical/set0.3/drop/checked-theses-independence-f1}{0.809}{}{1}{80.9}{0.809}{}
\nlset{hierarchical/set0.3/drop/checked-theses-negation-f1}{0.950}{}{1}{95.0}{0.950}{}
\nlset{hierarchical/set0.3/drop/checked-theses-reverse-f1}{0.905}{}{1}{90.5}{0.905}{}
\nlset{hierarchical/set0.3/drop/far-errors}{0.100}{}{1}{10.0}{0.100}{}
\nlset{hierarchical/set0.3/drop/fracas-all-acc}{0.749}{}{1}{74.9}{0.749}{}
\nlset{hierarchical/set0.3/drop/fracas-single-acc}{0.781}{}{1}{78.1}{0.781}{}
\nlset{hierarchical/set0.3/drop/lingnli-acc}{0.817}{}{1}{81.7}{0.817}{}
\nlset{hierarchical/set0.3/drop/med-acc}{0.752}{}{1}{75.2}{0.752}{}
\nlset{hierarchical/set0.3/drop/mnli-mm-acc}{0.864}{}{1}{86.4}{0.864}{}
\nlset{hierarchical/set0.3/drop/mnli-mm-eq-share}{0.219}{}{1}{21.9}{0.219}{}
\nlset{hierarchical/set0.3/drop/own-test-ece}{0.044}{}{1}{4.4}{0.044}{}
\nlset{hierarchical/set0.3/drop/philosophy-test-f1}{0.766}{}{1}{76.6}{0.766}{}
\nlset{hierarchical/set0.3/drop/philosophy-test-hard-f1}{0.679}{}{1}{67.9}{0.679}{}
\nlset{hierarchical/set0.3/drop/sicck-acc}{0.692}{}{1}{69.2}{0.692}{}
\nlset{hierarchical/set0.3/drop/sick-test-acc}{0.865}{}{1}{86.5}{0.865}{}
\nlset{hierarchical/set0.3/drop/sick7-alternation-f1}{0.766}{}{1}{76.6}{0.766}{}
\nlset{hierarchical/set0.3/drop/sick7-f1}{0.791}{}{1}{79.1}{0.791}{}
\nlset{hierarchical/set0.3/drop/sick7-far-errors}{0.073}{}{1}{7.3}{0.073}{}
\nlset{hierarchical/set0.3/drop/sick7-negation-f1}{0.952}{}{1}{95.2}{0.952}{}
\nlset{hierarchical/set0.3/drop/wanli-acc}{0.760}{}{1}{76.0}{0.760}{}
\nlset{laurer/agree-anli-test-acc}{0.759}{}{1}{75.9}{0.759}{}
\nlset{laurer/agree-anli-test-n}{1751}{}{1}{1751}{1751}{}
\nlset{laurer/agree-lingnli-dev-acc}{0.927}{}{1}{92.7}{0.927}{}
\nlset{laurer/agree-lingnli-dev-n}{4668}{}{1}{4668}{4668}{}
\nlset{laurer/agree-mnli-mismatched-acc}{0.944}{}{1}{94.4}{0.944}{}
\nlset{laurer/agree-mnli-mismatched-n}{6673}{}{1}{6673}{6673}{}
\nlset{laurer/agree-sick-acc}{0.730}{}{1}{73.0}{0.730}{}
\nlset{laurer/agree-sick-n}{4408}{}{1}{4408}{4408}{}
\nlset{laurer/agree-wanli-test-acc}{0.854}{}{1}{85.4}{0.854}{}
\nlset{laurer/agree-wanli-test-n}{3744}{}{1}{3744}{3744}{}
\nlset{laurer/all-anli-test-acc}{0.702}{}{1}{70.2}{0.702}{}
\nlset{laurer/all-anli-test-n}{2426}{}{1}{2426}{2426}{}
\nlset{laurer/all-lingnli-dev-acc}{0.884}{}{1}{88.4}{0.884}{}
\nlset{laurer/all-lingnli-dev-n}{6994}{}{1}{6994}{6994}{}
\nlset{laurer/all-mnli-mismatched-acc}{0.912}{}{1}{91.2}{0.912}{}
\nlset{laurer/all-mnli-mismatched-n}{8996}{}{1}{8996}{8996}{}
\nlset{laurer/all-sick-acc}{0.695}{}{1}{69.5}{0.695}{}
\nlset{laurer/all-sick-n}{4888}{}{1}{4888}{4888}{}
\nlset{laurer/all-wanli-test-acc}{0.774}{}{1}{77.4}{0.774}{}
\nlset{laurer/all-wanli-test-n}{4845}{}{1}{4845}{4845}{}
\nlset{laurer/anli-acc}{0.679}{}{1}{67.9}{0.679}{}
\nlset{laurer/fracas-all-acc}{0.737}{}{1}{73.7}{0.737}{}
\nlset{laurer/fracas-single-acc}{0.749}{}{1}{74.9}{0.749}{}
\nlset{laurer/lingnli-acc}{0.881}{}{1}{88.1}{0.881}{}
\nlset{laurer/med-acc}{0.558}{}{1}{55.8}{0.558}{}
\nlset{laurer/mnli-mm-acc}{0.907}{}{1}{90.7}{0.907}{}
\nlset{laurer/sicck-acc}{0.582}{}{1}{58.2}{0.582}{}
\nlset{laurer/sick-test-acc}{0.551}{}{1}{55.1}{0.551}{}
\nlset{laurer/sick7-alternation-f1}{0.341}{}{1}{34.1}{0.341}{}
\nlset{laurer/sick7-f1}{0.432}{}{1}{43.2}{0.432}{}
\nlset{laurer/sick7-negation-f1}{0.000}{}{1}{0.0}{0.000}{}
\nlset{laurer/wanli-acc}{0.770}{}{1}{77.0}{0.770}{}
\nlset{llm/claude-haiku-5-5/checked-terms-acc}{0.857}{}{1}{85.7}{0.857}{}
\nlset{llm/claude-haiku-5-5/checked-terms-alternation-f1}{0.851}{}{1}{85.1}{0.851}{}
\nlset{llm/claude-haiku-5-5/checked-terms-cover-f1}{0.872}{}{1}{87.2}{0.872}{}
\nlset{llm/claude-haiku-5-5/checked-terms-equivalence-f1}{1.000}{}{1}{100.0}{1.000}{}
\nlset{llm/claude-haiku-5-5/checked-terms-forward-f1}{0.792}{}{1}{79.2}{0.792}{}
\nlset{llm/claude-haiku-5-5/checked-terms-independence-f1}{0.842}{}{1}{84.2}{0.842}{}
\nlset{llm/claude-haiku-5-5/checked-terms-negation-f1}{0.857}{}{1}{85.7}{0.857}{}
\nlset{llm/claude-haiku-5-5/checked-terms-reverse-f1}{0.800}{}{1}{80.0}{0.800}{}
\nlset{llm/claude-haiku-5-5/checked-theses-acc}{0.971}{}{1}{97.1}{0.971}{}
\nlset{llm/claude-haiku-5-5/checked-theses-alternation-f1}{1.000}{}{1}{100.0}{1.000}{}
\nlset{llm/claude-haiku-5-5/checked-theses-cover-f1}{0.974}{}{1}{97.4}{0.974}{}
\nlset{llm/claude-haiku-5-5/checked-theses-equivalence-f1}{0.974}{}{1}{97.4}{0.974}{}
\nlset{llm/claude-haiku-5-5/checked-theses-forward-f1}{0.976}{}{1}{97.6}{0.976}{}
\nlset{llm/claude-haiku-5-5/checked-theses-independence-f1}{0.952}{}{1}{95.2}{0.952}{}
\nlset{llm/claude-haiku-5-5/checked-theses-negation-f1}{1.000}{}{1}{100.0}{1.000}{}
\nlset{llm/claude-haiku-5-5/checked-theses-reverse-f1}{0.923}{}{1}{92.3}{0.923}{}
\nlset{llm/claude-opus-5-5/checked-terms-acc}{0.979}{}{1}{97.9}{0.979}{}
\nlset{llm/claude-opus-5-5/checked-terms-alternation-f1}{0.974}{}{1}{97.4}{0.974}{}
\nlset{llm/claude-opus-5-5/checked-terms-cover-f1}{1.000}{}{1}{100.0}{1.000}{}
\nlset{llm/claude-opus-5-5/checked-terms-equivalence-f1}{0.974}{}{1}{97.4}{0.974}{}
\nlset{llm/claude-opus-5-5/checked-terms-forward-f1}{0.952}{}{1}{95.2}{0.952}{}
\nlset{llm/claude-opus-5-5/checked-terms-independence-f1}{0.973}{}{1}{97.3}{0.973}{}
\nlset{llm/claude-opus-5-5/checked-terms-negation-f1}{0.976}{}{1}{97.6}{0.976}{}
\nlset{llm/claude-opus-5-5/checked-terms-reverse-f1}{1.000}{}{1}{100.0}{1.000}{}
\nlset{llm/claude-opus-5-5/checked-theses-acc}{0.993}{}{1}{99.3}{0.993}{}
\nlset{llm/claude-opus-5-5/checked-theses-alternation-f1}{1.000}{}{1}{100.0}{1.000}{}
\nlset{llm/claude-opus-5-5/checked-theses-cover-f1}{0.974}{}{1}{97.4}{0.974}{}
\nlset{llm/claude-opus-5-5/checked-theses-equivalence-f1}{1.000}{}{1}{100.0}{1.000}{}
\nlset{llm/claude-opus-5-5/checked-theses-forward-f1}{1.000}{}{1}{100.0}{1.000}{}
\nlset{llm/claude-opus-5-5/checked-theses-independence-f1}{0.976}{}{1}{97.6}{0.976}{}
\nlset{llm/claude-opus-5-5/checked-theses-negation-f1}{1.000}{}{1}{100.0}{1.000}{}
\nlset{llm/claude-opus-5-5/checked-theses-reverse-f1}{1.000}{}{1}{100.0}{1.000}{}
\nlset{llm/claude-sonnet-5-5/checked-terms-acc}{0.686}{}{1}{68.6}{0.686}{}
\nlset{llm/claude-sonnet-5-5/checked-terms-alternation-f1}{0.690}{}{1}{69.0}{0.690}{}
\nlset{llm/claude-sonnet-5-5/checked-terms-cover-f1}{0.444}{}{1}{44.4}{0.444}{}
\nlset{llm/claude-sonnet-5-5/checked-terms-equivalence-f1}{0.824}{}{1}{82.4}{0.824}{}
\nlset{llm/claude-sonnet-5-5/checked-terms-forward-f1}{0.762}{}{1}{76.2}{0.762}{}
\nlset{llm/claude-sonnet-5-5/checked-terms-independence-f1}{0.679}{}{1}{67.9}{0.679}{}
\nlset{llm/claude-sonnet-5-5/checked-terms-negation-f1}{0.400}{}{1}{40.0}{0.400}{}
\nlset{llm/claude-sonnet-5-5/checked-terms-reverse-f1}{0.850}{}{1}{85.0}{0.850}{}
\nlset{llm/claude-sonnet-5-5/checked-theses-acc}{0.843}{}{1}{84.3}{0.843}{}
\nlset{llm/claude-sonnet-5-5/checked-theses-alternation-f1}{0.870}{}{1}{87.0}{0.870}{}
\nlset{llm/claude-sonnet-5-5/checked-theses-cover-f1}{0.750}{}{1}{75.0}{0.750}{}
\nlset{llm/claude-sonnet-5-5/checked-theses-equivalence-f1}{0.974}{}{1}{97.4}{0.974}{}
\nlset{llm/claude-sonnet-5-5/checked-theses-forward-f1}{0.821}{}{1}{82.1}{0.821}{}
\nlset{llm/claude-sonnet-5-5/checked-theses-independence-f1}{0.776}{}{1}{77.6}{0.776}{}
\nlset{llm/claude-sonnet-5-5/checked-theses-negation-f1}{0.857}{}{1}{85.7}{0.857}{}
\nlset{llm/claude-sonnet-5-5/checked-theses-reverse-f1}{0.850}{}{1}{85.0}{0.850}{}
\nlset{llm/gpt-6-luna/checked-terms-acc}{0.879}{}{1}{87.9}{0.879}{}
\nlset{llm/gpt-6-luna/checked-terms-alternation-f1}{0.870}{}{1}{87.0}{0.870}{}
\nlset{llm/gpt-6-luna/checked-terms-cover-f1}{0.811}{}{1}{81.1}{0.811}{}
\nlset{llm/gpt-6-luna/checked-terms-equivalence-f1}{0.974}{}{1}{97.4}{0.974}{}
\nlset{llm/gpt-6-luna/checked-terms-forward-f1}{0.889}{}{1}{88.9}{0.889}{}
\nlset{llm/gpt-6-luna/checked-terms-independence-f1}{0.850}{}{1}{85.0}{0.850}{}
\nlset{llm/gpt-6-luna/checked-terms-negation-f1}{0.824}{}{1}{82.4}{0.824}{}
\nlset{llm/gpt-6-luna/checked-terms-reverse-f1}{0.923}{}{1}{92.3}{0.923}{}
\nlset{llm/gpt-6-luna/checked-theses-acc}{0.914}{}{1}{91.4}{0.914}{}
\nlset{llm/gpt-6-luna/checked-theses-alternation-f1}{1.000}{}{1}{100.0}{1.000}{}
\nlset{llm/gpt-6-luna/checked-theses-cover-f1}{0.919}{}{1}{91.9}{0.919}{}
\nlset{llm/gpt-6-luna/checked-theses-equivalence-f1}{0.974}{}{1}{97.4}{0.974}{}
\nlset{llm/gpt-6-luna/checked-theses-forward-f1}{0.837}{}{1}{83.7}{0.837}{}
\nlset{llm/gpt-6-luna/checked-theses-independence-f1}{0.905}{}{1}{90.5}{0.905}{}
\nlset{llm/gpt-6-luna/checked-theses-negation-f1}{1.000}{}{1}{100.0}{1.000}{}
\nlset{llm/gpt-6-luna/checked-theses-reverse-f1}{0.769}{}{1}{76.9}{0.769}{}
\nlset{llm/gpt-6.1-sol/checked-terms-acc}{0.964}{}{1}{96.4}{0.964}{}
\nlset{llm/gpt-6.1-sol/checked-terms-alternation-f1}{1.000}{}{1}{100.0}{1.000}{}
\nlset{llm/gpt-6.1-sol/checked-terms-cover-f1}{0.930}{}{1}{93.0}{0.930}{}
\nlset{llm/gpt-6.1-sol/checked-terms-equivalence-f1}{1.000}{}{1}{100.0}{1.000}{}
\nlset{llm/gpt-6.1-sol/checked-terms-forward-f1}{0.950}{}{1}{95.0}{0.950}{}
\nlset{llm/gpt-6.1-sol/checked-terms-independence-f1}{0.927}{}{1}{92.7}{0.927}{}
\nlset{llm/gpt-6.1-sol/checked-terms-negation-f1}{0.974}{}{1}{97.4}{0.974}{}
\nlset{llm/gpt-6.1-sol/checked-terms-reverse-f1}{0.974}{}{1}{97.4}{0.974}{}
\nlset{llm/gpt-6.1-sol/checked-theses-acc}{0.943}{}{1}{94.3}{0.943}{}
\nlset{llm/gpt-6.1-sol/checked-theses-alternation-f1}{0.947}{}{1}{94.7}{0.947}{}
\nlset{llm/gpt-6.1-sol/checked-theses-cover-f1}{0.919}{}{1}{91.9}{0.919}{}
\nlset{llm/gpt-6.1-sol/checked-theses-equivalence-f1}{0.974}{}{1}{97.4}{0.974}{}
\nlset{llm/gpt-6.1-sol/checked-theses-forward-f1}{0.976}{}{1}{97.6}{0.976}{}
\nlset{llm/gpt-6.1-sol/checked-theses-independence-f1}{0.844}{}{1}{84.4}{0.844}{}
\nlset{llm/gpt-6.1-sol/checked-theses-negation-f1}{1.000}{}{1}{100.0}{1.000}{}
\nlset{llm/gpt-6.1-sol/checked-theses-reverse-f1}{0.950}{}{1}{95.0}{0.950}{}
\nlset{llm/gpt-6.1-terra/checked-terms-acc}{0.921}{}{1}{92.1}{0.921}{}
\nlset{llm/gpt-6.1-terra/checked-terms-alternation-f1}{0.950}{}{1}{95.0}{0.950}{}
\nlset{llm/gpt-6.1-terra/checked-terms-cover-f1}{0.905}{}{1}{90.5}{0.905}{}
\nlset{llm/gpt-6.1-terra/checked-terms-equivalence-f1}{0.973}{}{1}{97.3}{0.973}{}
\nlset{llm/gpt-6.1-terra/checked-terms-forward-f1}{0.923}{}{1}{92.3}{0.923}{}
\nlset{llm/gpt-6.1-terra/checked-terms-independence-f1}{0.844}{}{1}{84.4}{0.844}{}
\nlset{llm/gpt-6.1-terra/checked-terms-negation-f1}{0.947}{}{1}{94.7}{0.947}{}
\nlset{llm/gpt-6.1-terra/checked-terms-reverse-f1}{0.923}{}{1}{92.3}{0.923}{}
\nlset{llm/gpt-6.1-terra/checked-theses-acc}{0.857}{}{1}{85.7}{0.857}{}
\nlset{llm/gpt-6.1-terra/checked-theses-alternation-f1}{0.811}{}{1}{81.1}{0.811}{}
\nlset{llm/gpt-6.1-terra/checked-theses-cover-f1}{0.857}{}{1}{85.7}{0.857}{}
\nlset{llm/gpt-6.1-terra/checked-theses-equivalence-f1}{0.865}{}{1}{86.5}{0.865}{}
\nlset{llm/gpt-6.1-terra/checked-theses-forward-f1}{0.952}{}{1}{95.2}{0.952}{}
\nlset{llm/gpt-6.1-terra/checked-theses-independence-f1}{0.745}{}{1}{74.5}{0.745}{}
\nlset{llm/gpt-6.1-terra/checked-theses-negation-f1}{0.947}{}{1}{94.7}{0.947}{}
\nlset{llm/gpt-6.1-terra/checked-theses-reverse-f1}{0.850}{}{1}{85.0}{0.850}{}
\nlset{llm/gpt-6.2-astra/checked-terms-acc}{1.000}{}{1}{100.0}{1.000}{}
\nlset{llm/gpt-6.2-astra/checked-terms-alternation-f1}{1.000}{}{1}{100.0}{1.000}{}
\nlset{llm/gpt-6.2-astra/checked-terms-cover-f1}{1.000}{}{1}{100.0}{1.000}{}
\nlset{llm/gpt-6.2-astra/checked-terms-equivalence-f1}{1.000}{}{1}{100.0}{1.000}{}
\nlset{llm/gpt-6.2-astra/checked-terms-forward-f1}{1.000}{}{1}{100.0}{1.000}{}
\nlset{llm/gpt-6.2-astra/checked-terms-independence-f1}{1.000}{}{1}{100.0}{1.000}{}
\nlset{llm/gpt-6.2-astra/checked-terms-negation-f1}{1.000}{}{1}{100.0}{1.000}{}
\nlset{llm/gpt-6.2-astra/checked-terms-reverse-f1}{1.000}{}{1}{100.0}{1.000}{}
\nlset{llm/gpt-6.2-astra/checked-theses-acc}{0.971}{}{1}{97.1}{0.971}{}
\nlset{llm/gpt-6.2-astra/checked-theses-alternation-f1}{1.000}{}{1}{100.0}{1.000}{}
\nlset{llm/gpt-6.2-astra/checked-theses-cover-f1}{0.947}{}{1}{94.7}{0.947}{}
\nlset{llm/gpt-6.2-astra/checked-theses-equivalence-f1}{0.947}{}{1}{94.7}{0.947}{}
\nlset{llm/gpt-6.2-astra/checked-theses-forward-f1}{0.976}{}{1}{97.6}{0.976}{}
\nlset{llm/gpt-6.2-astra/checked-theses-independence-f1}{0.952}{}{1}{95.2}{0.952}{}
\nlset{llm/gpt-6.2-astra/checked-theses-negation-f1}{1.000}{}{1}{100.0}{1.000}{}
\nlset{llm/gpt-6.2-astra/checked-theses-reverse-f1}{0.976}{}{1}{97.6}{0.976}{}
\nlset{llm/gpt-6.2-sol/checked-terms-acc}{0.957}{}{1}{95.7}{0.957}{}
\nlset{llm/gpt-6.2-sol/checked-terms-alternation-f1}{0.952}{}{1}{95.2}{0.952}{}
\nlset{llm/gpt-6.2-sol/checked-terms-cover-f1}{0.950}{}{1}{95.0}{0.950}{}
\nlset{llm/gpt-6.2-sol/checked-terms-equivalence-f1}{1.000}{}{1}{100.0}{1.000}{}
\nlset{llm/gpt-6.2-sol/checked-terms-forward-f1}{0.976}{}{1}{97.6}{0.976}{}
\nlset{llm/gpt-6.2-sol/checked-terms-independence-f1}{0.878}{}{1}{87.8}{0.878}{}
\nlset{llm/gpt-6.2-sol/checked-terms-negation-f1}{0.974}{}{1}{97.4}{0.974}{}
\nlset{llm/gpt-6.2-sol/checked-terms-reverse-f1}{0.974}{}{1}{97.4}{0.974}{}
\nlset{llm/gpt-6.2-sol/checked-theses-acc}{0.929}{}{1}{92.9}{0.929}{}
\nlset{llm/gpt-6.2-sol/checked-theses-alternation-f1}{0.923}{}{1}{92.3}{0.923}{}
\nlset{llm/gpt-6.2-sol/checked-theses-cover-f1}{0.919}{}{1}{91.9}{0.919}{}
\nlset{llm/gpt-6.2-sol/checked-theses-equivalence-f1}{0.919}{}{1}{91.9}{0.919}{}
\nlset{llm/gpt-6.2-sol/checked-theses-forward-f1}{0.952}{}{1}{95.2}{0.952}{}
\nlset{llm/gpt-6.2-sol/checked-theses-independence-f1}{0.870}{}{1}{87.0}{0.870}{}
\nlset{llm/gpt-6.2-sol/checked-theses-negation-f1}{0.974}{}{1}{97.4}{0.974}{}
\nlset{llm/gpt-6.2-sol/checked-theses-reverse-f1}{0.950}{}{1}{95.0}{0.950}{}
\nlset{nli-deberta-v3-large/agree-anli-test-acc}{0.477}{}{1}{47.7}{0.477}{}
\nlset{nli-deberta-v3-large/agree-anli-test-n}{1751}{}{1}{1751}{1751}{}
\nlset{nli-deberta-v3-large/agree-lingnli-dev-acc}{0.896}{}{1}{89.6}{0.896}{}
\nlset{nli-deberta-v3-large/agree-lingnli-dev-n}{4668}{}{1}{4668}{4668}{}
\nlset{nli-deberta-v3-large/agree-mnli-mismatched-acc}{0.935}{}{1}{93.5}{0.935}{}
\nlset{nli-deberta-v3-large/agree-mnli-mismatched-n}{6673}{}{1}{6673}{6673}{}
\nlset{nli-deberta-v3-large/agree-sick-acc}{0.677}{}{1}{67.7}{0.677}{}
\nlset{nli-deberta-v3-large/agree-sick-n}{4408}{}{1}{4408}{4408}{}
\nlset{nli-deberta-v3-large/agree-wanli-test-acc}{0.660}{}{1}{66.0}{0.660}{}
\nlset{nli-deberta-v3-large/agree-wanli-test-n}{3744}{}{1}{3744}{3744}{}
\nlset{nli-deberta-v3-large/all-anli-test-acc}{0.434}{}{1}{43.4}{0.434}{}
\nlset{nli-deberta-v3-large/all-anli-test-n}{2426}{}{1}{2426}{2426}{}
\nlset{nli-deberta-v3-large/all-lingnli-dev-acc}{0.848}{}{1}{84.8}{0.848}{}
\nlset{nli-deberta-v3-large/all-lingnli-dev-n}{6994}{}{1}{6994}{6994}{}
\nlset{nli-deberta-v3-large/all-mnli-mismatched-acc}{0.908}{}{1}{90.8}{0.908}{}
\nlset{nli-deberta-v3-large/all-mnli-mismatched-n}{8996}{}{1}{8996}{8996}{}
\nlset{nli-deberta-v3-large/all-sick-acc}{0.643}{}{1}{64.3}{0.643}{}
\nlset{nli-deberta-v3-large/all-sick-n}{4888}{}{1}{4888}{4888}{}
\nlset{nli-deberta-v3-large/all-wanli-test-acc}{0.656}{}{1}{65.6}{0.656}{}
\nlset{nli-deberta-v3-large/all-wanli-test-n}{4845}{}{1}{4845}{4845}{}
\nlset{nli-deberta-v3-large/anli-acc}{0.427}{}{1}{42.8}{0.427}{}
\nlset{nli-deberta-v3-large/fracas-all-acc}{0.629}{}{1}{62.9}{0.629}{}
\nlset{nli-deberta-v3-large/fracas-single-acc}{0.672}{}{1}{67.2}{0.672}{}
\nlset{nli-deberta-v3-large/lingnli-acc}{0.846}{}{1}{84.6}{0.846}{}
\nlset{nli-deberta-v3-large/med-acc}{0.474}{}{1}{47.4}{0.474}{}
\nlset{nli-deberta-v3-large/mnli-mm-acc}{0.904}{}{1}{90.4}{0.904}{}
\nlset{nli-deberta-v3-large/sicck-acc}{0.545}{}{1}{54.5}{0.545}{}
\nlset{nli-deberta-v3-large/sick-test-acc}{0.495}{}{1}{49.5}{0.495}{}
\nlset{nli-deberta-v3-large/sick7-alternation-f1}{0.313}{}{1}{31.3}{0.313}{}
\nlset{nli-deberta-v3-large/sick7-f1}{0.401}{}{1}{40.1}{0.401}{}
\nlset{nli-deberta-v3-large/sick7-negation-f1}{0.000}{}{1}{0.0}{0.000}{}
\nlset{nli-deberta-v3-large/wanli-acc}{0.655}{}{1}{65.5}{0.655}{}
\nlset{philosophy/dual-head/agree-anli-test-acc}{0.773}{0.005}{3}{77.3}{0.773 \pm 0.005}{0.5}
\nlset{philosophy/dual-head/agree-anli-test-n}{1751}{0.000}{3}{1751}{1751 \pm 0.000}{}
\nlset{philosophy/dual-head/agree-lingnli-dev-acc}{0.938}{0.002}{3}{93.8}{0.938 \pm 0.002}{0.2}
\nlset{philosophy/dual-head/agree-lingnli-dev-n}{4668}{0.000}{3}{4668}{4668 \pm 0.000}{}
\nlset{philosophy/dual-head/agree-mnli-mismatched-acc}{0.948}{0.001}{3}{94.8}{0.948 \pm 0.001}{0.1}
\nlset{philosophy/dual-head/agree-mnli-mismatched-n}{6673}{0.000}{3}{6673}{6673 \pm 0.000}{}
\nlset{philosophy/dual-head/agree-sick-acc}{0.908}{0.003}{3}{90.8}{0.908 \pm 0.003}{0.3}
\nlset{philosophy/dual-head/agree-sick-n}{4408}{0.000}{3}{4408}{4408 \pm 0.000}{}
\nlset{philosophy/dual-head/agree-wanli-test-acc}{0.886}{0.001}{3}{88.6}{0.886 \pm 0.001}{0.1}
\nlset{philosophy/dual-head/agree-wanli-test-n}{3744}{0.000}{3}{3744}{3744 \pm 0.000}{}
\nlset{philosophy/dual-head/all-anli-test-acc}{0.647}{0.005}{3}{64.7}{0.647 \pm 0.005}{0.5}
\nlset{philosophy/dual-head/all-anli-test-n}{2426}{0.000}{3}{2426}{2426 \pm 0.000}{}
\nlset{philosophy/dual-head/all-lingnli-dev-acc}{0.805}{0.002}{3}{80.5}{0.805 \pm 0.002}{0.2}
\nlset{philosophy/dual-head/all-lingnli-dev-n}{6994}{0.000}{3}{6994}{6994 \pm 0.000}{}
\nlset{philosophy/dual-head/all-mnli-mismatched-acc}{0.862}{0.002}{3}{86.2}{0.862 \pm 0.002}{0.2}
\nlset{philosophy/dual-head/all-mnli-mismatched-n}{8996}{0.000}{3}{8996}{8996 \pm 0.000}{}
\nlset{philosophy/dual-head/all-sick-acc}{0.877}{0.003}{3}{87.7}{0.877 \pm 0.003}{0.3}
\nlset{philosophy/dual-head/all-sick-n}{4888}{0.000}{3}{4888}{4888 \pm 0.000}{}
\nlset{philosophy/dual-head/all-wanli-test-acc}{0.751}{0.002}{3}{75.1}{0.751 \pm 0.002}{0.2}
\nlset{philosophy/dual-head/all-wanli-test-n}{4845}{0.000}{3}{4845}{4845 \pm 0.000}{}
\nlset{philosophy/dual-head/anli-acc}{0.638}{0.004}{3}{63.8}{0.638 \pm 0.004}{0.4}
\nlset{philosophy/dual-head/checked-terms-acc}{0.902}{0.008}{3}{90.2}{0.902 \pm 0.008}{0.8}
\nlset{philosophy/dual-head/checked-terms-alternation-f1}{0.811}{0.047}{3}{81.1}{0.811 \pm 0.047}{4.7}
\nlset{philosophy/dual-head/checked-terms-cover-f1}{0.960}{0.013}{3}{96.0}{0.960 \pm 0.013}{1.3}
\nlset{philosophy/dual-head/checked-terms-equivalence-f1}{0.852}{0.019}{3}{85.2}{0.852 \pm 0.019}{1.9}
\nlset{philosophy/dual-head/checked-terms-forward-f1}{0.913}{0.016}{3}{91.3}{0.913 \pm 0.016}{1.6}
\nlset{philosophy/dual-head/checked-terms-independence-f1}{0.872}{0.026}{3}{87.2}{0.872 \pm 0.026}{2.6}
\nlset{philosophy/dual-head/checked-terms-negation-f1}{0.930}{0.020}{3}{93.0}{0.930 \pm 0.020}{2.0}
\nlset{philosophy/dual-head/checked-terms-reverse-f1}{0.966}{0.016}{3}{96.6}{0.966 \pm 0.016}{1.6}
\nlset{philosophy/dual-head/checked-theses-acc}{0.967}{0.008}{3}{96.7}{0.967 \pm 0.008}{0.8}
\nlset{philosophy/dual-head/checked-theses-alternation-f1}{0.968}{0.013}{3}{96.8}{0.968 \pm 0.013}{1.3}
\nlset{philosophy/dual-head/checked-theses-cover-f1}{0.991}{0.015}{3}{99.1}{0.991 \pm 0.015}{1.5}
\nlset{philosophy/dual-head/checked-theses-equivalence-f1}{0.952}{0.024}{3}{95.2}{0.952 \pm 0.024}{2.4}
\nlset{philosophy/dual-head/checked-theses-forward-f1}{0.991}{0.015}{3}{99.1}{0.991 \pm 0.015}{1.5}
\nlset{philosophy/dual-head/checked-theses-independence-f1}{0.909}{0.017}{3}{90.9}{0.909 \pm 0.017}{1.7}
\nlset{philosophy/dual-head/checked-theses-negation-f1}{0.968}{0.013}{3}{96.8}{0.968 \pm 0.013}{1.3}
\nlset{philosophy/dual-head/checked-theses-reverse-f1}{0.983}{0.029}{3}{98.3}{0.983 \pm 0.029}{2.9}
\nlset{philosophy/dual-head/far-errors}{0.113}{0.002}{3}{11.3}{0.113 \pm 0.002}{0.2}
\nlset{philosophy/dual-head/fracas-all-acc}{0.764}{0.009}{3}{76.4}{0.764 \pm 0.009}{0.9}
\nlset{philosophy/dual-head/fracas-single-acc}{0.770}{0.000}{3}{77.0}{0.770 \pm 0.000}{0.0}
\nlset{philosophy/dual-head/lingnli-acc}{0.801}{0.002}{3}{80.1}{0.801 \pm 0.002}{0.2}
\nlset{philosophy/dual-head/med-acc}{0.749}{0.010}{3}{74.9}{0.749 \pm 0.010}{1.0}
\nlset{philosophy/dual-head/mnli-mm-acc}{0.852}{0.001}{3}{85.2}{0.852 \pm 0.001}{0.1}
\nlset{philosophy/dual-head/mnli-mm-eq-share}{0.211}{0.011}{3}{21.1}{0.211 \pm 0.011}{1.1}
\nlset{philosophy/dual-head/own-test-ece}{0.049}{0.001}{3}{4.9}{0.049 \pm 0.001}{0.1}
\nlset{philosophy/dual-head/philosophy-test-f1}{0.929}{0.001}{3}{92.9}{0.929 \pm 0.001}{0.1}
\nlset{philosophy/dual-head/philosophy-test-hard-f1}{0.853}{0.004}{3}{85.3}{0.853 \pm 0.004}{0.4}
\nlset{philosophy/dual-head/sicck-acc}{0.701}{0.010}{3}{70.1}{0.701 \pm 0.010}{1.0}
\nlset{philosophy/dual-head/sick-test-acc}{0.866}{0.003}{3}{86.6}{0.866 \pm 0.003}{0.3}
\nlset{philosophy/dual-head/sick7-alternation-f1}{0.775}{0.011}{3}{77.5}{0.775 \pm 0.011}{1.1}
\nlset{philosophy/dual-head/sick7-f1}{0.809}{0.006}{3}{80.9}{0.809 \pm 0.006}{0.6}
\nlset{philosophy/dual-head/sick7-far-errors}{0.077}{0.012}{3}{7.7}{0.077 \pm 0.012}{1.2}
\nlset{philosophy/dual-head/sick7-negation-f1}{0.955}{0.002}{3}{95.5}{0.955 \pm 0.002}{0.2}
\nlset{philosophy/dual-head/wanli-acc}{0.748}{0.002}{3}{74.8}{0.748 \pm 0.002}{0.2}
\nlset{primitive-only-bce/forced/agree-anli-test-acc}{0.707}{0.011}{3}{70.7}{0.707 \pm 0.011}{1.1}
\nlset{primitive-only-bce/forced/agree-anli-test-n}{1751}{0.000}{3}{1751}{1751 \pm 0.000}{}
\nlset{primitive-only-bce/forced/agree-lingnli-dev-acc}{0.912}{0.004}{3}{91.2}{0.912 \pm 0.004}{0.4}
\nlset{primitive-only-bce/forced/agree-lingnli-dev-n}{4668}{0.000}{3}{4668}{4668 \pm 0.000}{}
\nlset{primitive-only-bce/forced/agree-mnli-mismatched-acc}{0.926}{0.004}{3}{92.6}{0.926 \pm 0.004}{0.4}
\nlset{primitive-only-bce/forced/agree-mnli-mismatched-n}{6673}{0.000}{3}{6673}{6673 \pm 0.000}{}
\nlset{primitive-only-bce/forced/agree-sick-acc}{0.896}{0.001}{3}{89.6}{0.896 \pm 0.001}{0.1}
\nlset{primitive-only-bce/forced/agree-sick-n}{4408}{0.000}{3}{4408}{4408 \pm 0.000}{}
\nlset{primitive-only-bce/forced/agree-wanli-test-acc}{0.807}{0.004}{3}{80.7}{0.807 \pm 0.004}{0.4}
\nlset{primitive-only-bce/forced/agree-wanli-test-n}{3744}{0.000}{3}{3744}{3744 \pm 0.000}{}
\nlset{primitive-only-bce/forced/all-anli-test-acc}{0.663}{0.005}{3}{66.3}{0.663 \pm 0.005}{0.5}
\nlset{primitive-only-bce/forced/all-anli-test-n}{2426}{0.000}{3}{2426}{2426 \pm 0.000}{}
\nlset{primitive-only-bce/forced/all-lingnli-dev-acc}{0.881}{0.004}{3}{88.1}{0.881 \pm 0.004}{0.4}
\nlset{primitive-only-bce/forced/all-lingnli-dev-n}{6994}{0.000}{3}{6994}{6994 \pm 0.000}{}
\nlset{primitive-only-bce/forced/all-mnli-mismatched-acc}{0.900}{0.004}{3}{90.0}{0.900 \pm 0.004}{0.4}
\nlset{primitive-only-bce/forced/all-mnli-mismatched-n}{8996}{0.000}{3}{8996}{8996 \pm 0.000}{}
\nlset{primitive-only-bce/forced/all-sick-acc}{0.881}{0.001}{3}{88.1}{0.881 \pm 0.001}{0.1}
\nlset{primitive-only-bce/forced/all-sick-n}{4888}{0.000}{3}{4888}{4888 \pm 0.000}{}
\nlset{primitive-only-bce/forced/all-wanli-test-acc}{0.751}{0.004}{3}{75.1}{0.751 \pm 0.004}{0.4}
\nlset{primitive-only-bce/forced/all-wanli-test-n}{4845}{0.000}{3}{4845}{4845 \pm 0.000}{}
\nlset{primitive-only-bce/forced/anli-acc}{0.649}{0.004}{3}{64.9}{0.649 \pm 0.004}{0.4}
\nlset{primitive-only-bce/forced/checked-terms-acc}{0.314}{0.026}{3}{31.4}{0.314 \pm 0.026}{2.6}
\nlset{primitive-only-bce/forced/checked-terms-alternation-f1}{0.399}{0.063}{3}{39.9}{0.399 \pm 0.063}{6.3}
\nlset{primitive-only-bce/forced/checked-terms-cover-f1}{0.088}{0.087}{3}{8.8}{0.088 \pm 0.087}{8.7}
\nlset{primitive-only-bce/forced/checked-terms-equivalence-f1}{0.000}{0.000}{3}{0.0}{0.000 \pm 0.000}{0.0}
\nlset{primitive-only-bce/forced/checked-terms-forward-f1}{0.500}{0.025}{3}{50.0}{0.500 \pm 0.025}{2.5}
\nlset{primitive-only-bce/forced/checked-terms-independence-f1}{0.301}{0.010}{3}{30.1}{0.301 \pm 0.010}{1.0}
\nlset{primitive-only-bce/forced/checked-terms-negation-f1}{0.000}{0.000}{3}{0.0}{0.000 \pm 0.000}{0.0}
\nlset{primitive-only-bce/forced/checked-terms-reverse-f1}{0.593}{0.048}{3}{59.3}{0.593 \pm 0.048}{4.8}
\nlset{primitive-only-bce/forced/checked-theses-acc}{0.550}{0.047}{3}{55.0}{0.550 \pm 0.047}{4.7}
\nlset{primitive-only-bce/forced/checked-theses-alternation-f1}{0.660}{0.017}{3}{66.0}{0.660 \pm 0.017}{1.7}
\nlset{primitive-only-bce/forced/checked-theses-cover-f1}{0.361}{0.322}{3}{36.1}{0.361 \pm 0.322}{32.2}
\nlset{primitive-only-bce/forced/checked-theses-equivalence-f1}{0.000}{0.000}{3}{0.0}{0.000 \pm 0.000}{0.0}
\nlset{primitive-only-bce/forced/checked-theses-forward-f1}{0.578}{0.027}{3}{57.8}{0.578 \pm 0.027}{2.7}
\nlset{primitive-only-bce/forced/checked-theses-independence-f1}{0.591}{0.057}{3}{59.1}{0.591 \pm 0.057}{5.7}
\nlset{primitive-only-bce/forced/checked-theses-negation-f1}{0.515}{0.092}{3}{51.5}{0.515 \pm 0.092}{9.2}
\nlset{primitive-only-bce/forced/checked-theses-reverse-f1}{0.672}{0.009}{3}{67.2}{0.672 \pm 0.009}{0.9}
\nlset{primitive-only-bce/forced/far-errors}{0.074}{0.005}{3}{7.4}{0.074 \pm 0.005}{0.5}
\nlset{primitive-only-bce/forced/fracas-all-acc}{0.694}{0.007}{3}{69.4}{0.694 \pm 0.007}{0.7}
\nlset{primitive-only-bce/forced/fracas-single-acc}{0.698}{0.017}{3}{69.8}{0.698 \pm 0.017}{1.7}
\nlset{primitive-only-bce/forced/lingnli-acc}{0.877}{0.004}{3}{87.7}{0.877 \pm 0.004}{0.4}
\nlset{primitive-only-bce/forced/med-acc}{0.679}{0.002}{3}{67.9}{0.679 \pm 0.002}{0.2}
\nlset{primitive-only-bce/forced/mnli-mm-acc}{0.890}{0.005}{3}{89.0}{0.890 \pm 0.005}{0.5}
\nlset{primitive-only-bce/forced/mnli-mm-eq-share}{0.002}{0.001}{3}{0.2}{0.002 \pm 0.001}{0.1}
\nlset{primitive-only-bce/forced/own-test-ece}{0.034}{0.001}{3}{3.4}{0.034 \pm 0.001}{0.1}
\nlset{primitive-only-bce/forced/philosophy-test-f1}{0.435}{0.042}{3}{43.5}{0.435 \pm 0.042}{4.2}
\nlset{primitive-only-bce/forced/philosophy-test-hard-f1}{0.364}{0.027}{3}{36.4}{0.364 \pm 0.027}{2.7}
\nlset{primitive-only-bce/forced/sicck-acc}{0.646}{0.025}{3}{64.6}{0.646 \pm 0.025}{2.5}
\nlset{primitive-only-bce/forced/sick-test-acc}{0.786}{0.006}{3}{78.6}{0.786 \pm 0.006}{0.6}
\nlset{primitive-only-bce/forced/sick7-alternation-f1}{0.542}{0.006}{3}{54.2}{0.542 \pm 0.006}{0.6}
\nlset{primitive-only-bce/forced/sick7-f1}{0.651}{0.007}{3}{65.1}{0.651 \pm 0.007}{0.7}
\nlset{primitive-only-bce/forced/sick7-far-errors}{0.054}{0.005}{3}{5.4}{0.054 \pm 0.005}{0.5}
\nlset{primitive-only-bce/forced/sick7-negation-f1}{0.524}{0.011}{3}{52.4}{0.524 \pm 0.011}{1.1}
\nlset{primitive-only-bce/forced/wanli-acc}{0.748}{0.004}{3}{74.8}{0.748 \pm 0.004}{0.4}
\nlset{primitive-only-bce/llm/crowd/agree-anli-test-acc}{0.730}{}{1}{73.0}{0.730}{}
\nlset{primitive-only-bce/llm/crowd/agree-anli-test-n}{1751}{}{1}{1751}{1751}{}
\nlset{primitive-only-bce/llm/crowd/agree-lingnli-dev-acc}{0.916}{}{1}{91.6}{0.916}{}
\nlset{primitive-only-bce/llm/crowd/agree-lingnli-dev-n}{4668}{}{1}{4668}{4668}{}
\nlset{primitive-only-bce/llm/crowd/agree-mnli-mismatched-acc}{0.933}{}{1}{93.3}{0.933}{}
\nlset{primitive-only-bce/llm/crowd/agree-mnli-mismatched-n}{6673}{}{1}{6673}{6673}{}
\nlset{primitive-only-bce/llm/crowd/agree-sick-acc}{0.894}{}{1}{89.4}{0.894}{}
\nlset{primitive-only-bce/llm/crowd/agree-sick-n}{4408}{}{1}{4408}{4408}{}
\nlset{primitive-only-bce/llm/crowd/agree-wanli-test-acc}{0.816}{}{1}{81.6}{0.816}{}
\nlset{primitive-only-bce/llm/crowd/agree-wanli-test-n}{3744}{}{1}{3744}{3744}{}
\nlset{primitive-only-bce/llm/crowd/all-anli-test-acc}{0.681}{}{1}{68.1}{0.681}{}
\nlset{primitive-only-bce/llm/crowd/all-anli-test-n}{2426}{}{1}{2426}{2426}{}
\nlset{primitive-only-bce/llm/crowd/all-lingnli-dev-acc}{0.882}{}{1}{88.2}{0.882}{}
\nlset{primitive-only-bce/llm/crowd/all-lingnli-dev-n}{6994}{}{1}{6994}{6994}{}
\nlset{primitive-only-bce/llm/crowd/all-mnli-mismatched-acc}{0.906}{}{1}{90.6}{0.906}{}
\nlset{primitive-only-bce/llm/crowd/all-mnli-mismatched-n}{8996}{}{1}{8996}{8996}{}
\nlset{primitive-only-bce/llm/crowd/all-sick-acc}{0.875}{}{1}{87.5}{0.875}{}
\nlset{primitive-only-bce/llm/crowd/all-sick-n}{4888}{}{1}{4888}{4888}{}
\nlset{primitive-only-bce/llm/crowd/all-wanli-test-acc}{0.754}{}{1}{75.4}{0.754}{}
\nlset{primitive-only-bce/llm/crowd/all-wanli-test-n}{4845}{}{1}{4845}{4845}{}
\nlset{primitive-only-bce/llm/crowd/anli-acc}{0.659}{}{1}{65.9}{0.659}{}
\nlset{primitive-only-bce/llm/crowd/checked-terms-acc}{0.321}{}{1}{32.1}{0.321}{}
\nlset{primitive-only-bce/llm/crowd/checked-terms-alternation-f1}{0.333}{}{1}{33.3}{0.333}{}
\nlset{primitive-only-bce/llm/crowd/checked-terms-cover-f1}{0.174}{}{1}{17.4}{0.174}{}
\nlset{primitive-only-bce/llm/crowd/checked-terms-equivalence-f1}{0.182}{}{1}{18.2}{0.182}{}
\nlset{primitive-only-bce/llm/crowd/checked-terms-forward-f1}{0.457}{}{1}{45.7}{0.457}{}
\nlset{primitive-only-bce/llm/crowd/checked-terms-independence-f1}{0.315}{}{1}{31.5}{0.315}{}
\nlset{primitive-only-bce/llm/crowd/checked-terms-negation-f1}{0.000}{}{1}{0.0}{0.000}{}
\nlset{primitive-only-bce/llm/crowd/checked-terms-reverse-f1}{0.556}{}{1}{55.6}{0.556}{}
\nlset{primitive-only-bce/llm/crowd/checked-theses-acc}{0.857}{}{1}{85.7}{0.857}{}
\nlset{primitive-only-bce/llm/crowd/checked-theses-alternation-f1}{0.889}{}{1}{88.9}{0.889}{}
\nlset{primitive-only-bce/llm/crowd/checked-theses-cover-f1}{0.919}{}{1}{91.9}{0.919}{}
\nlset{primitive-only-bce/llm/crowd/checked-theses-equivalence-f1}{0.824}{}{1}{82.4}{0.824}{}
\nlset{primitive-only-bce/llm/crowd/checked-theses-forward-f1}{0.718}{}{1}{71.8}{0.718}{}
\nlset{primitive-only-bce/llm/crowd/checked-theses-independence-f1}{0.783}{}{1}{78.3}{0.783}{}
\nlset{primitive-only-bce/llm/crowd/checked-theses-negation-f1}{0.974}{}{1}{97.4}{0.974}{}
\nlset{primitive-only-bce/llm/crowd/checked-theses-reverse-f1}{0.900}{}{1}{90.0}{0.900}{}
\nlset{primitive-only-bce/llm/crowd/far-errors}{0.084}{}{1}{8.4}{0.084}{}
\nlset{primitive-only-bce/llm/crowd/fracas-all-acc}{0.751}{}{1}{75.1}{0.751}{}
\nlset{primitive-only-bce/llm/crowd/fracas-single-acc}{0.792}{}{1}{79.2}{0.792}{}
\nlset{primitive-only-bce/llm/crowd/lingnli-acc}{0.880}{}{1}{88.0}{0.880}{}
\nlset{primitive-only-bce/llm/crowd/med-acc}{0.752}{}{1}{75.2}{0.752}{}
\nlset{primitive-only-bce/llm/crowd/mnli-mm-acc}{0.898}{}{1}{89.8}{0.898}{}
\nlset{primitive-only-bce/llm/crowd/mnli-mm-eq-share}{0.206}{}{1}{20.6}{0.206}{}
\nlset{primitive-only-bce/llm/crowd/own-test-ece}{0.037}{}{1}{3.7}{0.037}{}
\nlset{primitive-only-bce/llm/crowd/philosophy-test-f1}{0.726}{}{1}{72.6}{0.726}{}
\nlset{primitive-only-bce/llm/crowd/philosophy-test-hard-f1}{0.631}{}{1}{63.1}{0.631}{}
\nlset{primitive-only-bce/llm/crowd/sicck-acc}{0.647}{}{1}{64.7}{0.647}{}
\nlset{primitive-only-bce/llm/crowd/sick-test-acc}{0.846}{}{1}{84.6}{0.846}{}
\nlset{primitive-only-bce/llm/crowd/sick7-alternation-f1}{0.679}{}{1}{67.9}{0.679}{}
\nlset{primitive-only-bce/llm/crowd/sick7-f1}{0.779}{}{1}{77.9}{0.779}{}
\nlset{primitive-only-bce/llm/crowd/sick7-far-errors}{0.060}{}{1}{6.0}{0.060}{}
\nlset{primitive-only-bce/llm/crowd/sick7-negation-f1}{0.945}{}{1}{94.5}{0.945}{}
\nlset{primitive-only-bce/llm/crowd/wanli-acc}{0.749}{}{1}{74.9}{0.749}{}
\nlset{primitive-only-bce/llm/drop/agree-anli-test-acc}{0.776}{0.007}{3}{77.6}{0.776 \pm 0.007}{0.7}
\nlset{primitive-only-bce/llm/drop/agree-anli-test-n}{1751}{0.000}{3}{1751}{1751 \pm 0.000}{}
\nlset{primitive-only-bce/llm/drop/agree-lingnli-dev-acc}{0.940}{0.002}{3}{94.0}{0.940 \pm 0.002}{0.2}
\nlset{primitive-only-bce/llm/drop/agree-lingnli-dev-n}{4668}{0.000}{3}{4668}{4668 \pm 0.000}{}
\nlset{primitive-only-bce/llm/drop/agree-mnli-mismatched-acc}{0.950}{0.000}{3}{95.0}{0.950 \pm 0.000}{0.0}
\nlset{primitive-only-bce/llm/drop/agree-mnli-mismatched-n}{6673}{0.000}{3}{6673}{6673 \pm 0.000}{}
\nlset{primitive-only-bce/llm/drop/agree-sick-acc}{0.905}{0.002}{3}{90.5}{0.905 \pm 0.002}{0.2}
\nlset{primitive-only-bce/llm/drop/agree-sick-n}{4408}{0.000}{3}{4408}{4408 \pm 0.000}{}
\nlset{primitive-only-bce/llm/drop/agree-wanli-test-acc}{0.883}{0.001}{3}{88.3}{0.883 \pm 0.001}{0.1}
\nlset{primitive-only-bce/llm/drop/agree-wanli-test-n}{3744}{0.000}{3}{3744}{3744 \pm 0.000}{}
\nlset{primitive-only-bce/llm/drop/all-anli-test-acc}{0.658}{0.005}{3}{65.8}{0.658 \pm 0.005}{0.5}
\nlset{primitive-only-bce/llm/drop/all-anli-test-n}{2426}{0.000}{3}{2426}{2426 \pm 0.000}{}
\nlset{primitive-only-bce/llm/drop/all-lingnli-dev-acc}{0.819}{0.000}{3}{81.9}{0.819 \pm 0.000}{0.0}
\nlset{primitive-only-bce/llm/drop/all-lingnli-dev-n}{6994}{0.000}{3}{6994}{6994 \pm 0.000}{}
\nlset{primitive-only-bce/llm/drop/all-mnli-mismatched-acc}{0.874}{0.002}{3}{87.4}{0.874 \pm 0.002}{0.2}
\nlset{primitive-only-bce/llm/drop/all-mnli-mismatched-n}{8996}{0.000}{3}{8996}{8996 \pm 0.000}{}
\nlset{primitive-only-bce/llm/drop/all-sick-acc}{0.869}{0.002}{3}{86.9}{0.869 \pm 0.002}{0.2}
\nlset{primitive-only-bce/llm/drop/all-sick-n}{4888}{0.000}{3}{4888}{4888 \pm 0.000}{}
\nlset{primitive-only-bce/llm/drop/all-wanli-test-acc}{0.762}{0.002}{3}{76.2}{0.762 \pm 0.002}{0.2}
\nlset{primitive-only-bce/llm/drop/all-wanli-test-n}{4845}{0.000}{3}{4845}{4845 \pm 0.000}{}
\nlset{primitive-only-bce/llm/drop/anli-acc}{0.650}{0.004}{3}{65.0}{0.650 \pm 0.004}{0.4}
\nlset{primitive-only-bce/llm/drop/checked-terms-acc}{0.350}{0.007}{3}{35.0}{0.350 \pm 0.007}{0.7}
\nlset{primitive-only-bce/llm/drop/checked-terms-alternation-f1}{0.361}{0.015}{3}{36.1}{0.361 \pm 0.015}{1.5}
\nlset{primitive-only-bce/llm/drop/checked-terms-cover-f1}{0.288}{0.033}{3}{28.8}{0.288 \pm 0.033}{3.3}
\nlset{primitive-only-bce/llm/drop/checked-terms-equivalence-f1}{0.297}{0.040}{3}{29.7}{0.297 \pm 0.040}{4.0}
\nlset{primitive-only-bce/llm/drop/checked-terms-forward-f1}{0.564}{0.046}{3}{56.4}{0.564 \pm 0.046}{4.6}
\nlset{primitive-only-bce/llm/drop/checked-terms-independence-f1}{0.296}{0.011}{3}{29.6}{0.296 \pm 0.011}{1.1}
\nlset{primitive-only-bce/llm/drop/checked-terms-negation-f1}{0.063}{0.055}{3}{6.3}{0.063 \pm 0.055}{5.5}
\nlset{primitive-only-bce/llm/drop/checked-terms-reverse-f1}{0.550}{0.045}{3}{55.0}{0.550 \pm 0.045}{4.5}
\nlset{primitive-only-bce/llm/drop/checked-theses-acc}{0.869}{0.015}{3}{86.9}{0.869 \pm 0.015}{1.5}
\nlset{primitive-only-bce/llm/drop/checked-theses-alternation-f1}{0.915}{0.014}{3}{91.5}{0.915 \pm 0.014}{1.4}
\nlset{primitive-only-bce/llm/drop/checked-theses-cover-f1}{0.908}{0.046}{3}{90.8}{0.908 \pm 0.046}{4.6}
\nlset{primitive-only-bce/llm/drop/checked-theses-equivalence-f1}{0.804}{0.034}{3}{80.4}{0.804 \pm 0.034}{3.4}
\nlset{primitive-only-bce/llm/drop/checked-theses-forward-f1}{0.803}{0.034}{3}{80.3}{0.803 \pm 0.034}{3.4}
\nlset{primitive-only-bce/llm/drop/checked-theses-independence-f1}{0.818}{0.039}{3}{81.8}{0.818 \pm 0.039}{3.9}
\nlset{primitive-only-bce/llm/drop/checked-theses-negation-f1}{0.942}{0.013}{3}{94.2}{0.942 \pm 0.013}{1.3}
\nlset{primitive-only-bce/llm/drop/checked-theses-reverse-f1}{0.884}{0.000}{3}{88.4}{0.884 \pm 0.000}{0.0}
\nlset{primitive-only-bce/llm/drop/far-errors}{0.103}{0.003}{3}{10.3}{0.103 \pm 0.003}{0.3}
\nlset{primitive-only-bce/llm/drop/fracas-all-acc}{0.753}{0.005}{3}{75.3}{0.753 \pm 0.005}{0.5}
\nlset{primitive-only-bce/llm/drop/fracas-single-acc}{0.794}{0.008}{3}{79.4}{0.794 \pm 0.008}{0.8}
\nlset{primitive-only-bce/llm/drop/lingnli-acc}{0.816}{0.001}{3}{81.6}{0.816 \pm 0.001}{0.1}
\nlset{primitive-only-bce/llm/drop/med-acc}{0.758}{0.004}{3}{75.8}{0.758 \pm 0.004}{0.4}
\nlset{primitive-only-bce/llm/drop/mnli-mm-acc}{0.864}{0.002}{3}{86.4}{0.864 \pm 0.002}{0.2}
\nlset{primitive-only-bce/llm/drop/mnli-mm-eq-share}{0.211}{0.002}{3}{21.1}{0.211 \pm 0.002}{0.2}
\nlset{primitive-only-bce/llm/drop/own-test-ece}{0.037}{0.001}{3}{3.7}{0.037 \pm 0.001}{0.1}
\nlset{primitive-only-bce/llm/drop/philosophy-test-f1}{0.766}{0.007}{3}{76.6}{0.766 \pm 0.007}{0.7}
\nlset{primitive-only-bce/llm/drop/philosophy-test-hard-f1}{0.674}{0.006}{3}{67.4}{0.674 \pm 0.006}{0.6}
\nlset{primitive-only-bce/llm/drop/sicck-acc}{0.689}{0.026}{3}{68.9}{0.689 \pm 0.026}{2.6}
\nlset{primitive-only-bce/llm/drop/sick-test-acc}{0.859}{0.002}{3}{85.9}{0.859 \pm 0.002}{0.2}
\nlset{primitive-only-bce/llm/drop/sick7-alternation-f1}{0.757}{0.006}{3}{75.7}{0.757 \pm 0.006}{0.6}
\nlset{primitive-only-bce/llm/drop/sick7-f1}{0.800}{0.005}{3}{80.0}{0.800 \pm 0.005}{0.5}
\nlset{primitive-only-bce/llm/drop/sick7-far-errors}{0.079}{0.009}{3}{7.9}{0.079 \pm 0.009}{0.9}
\nlset{primitive-only-bce/llm/drop/sick7-negation-f1}{0.949}{0.002}{3}{94.9}{0.949 \pm 0.002}{0.2}
\nlset{primitive-only-bce/llm/drop/wanli-acc}{0.758}{0.002}{3}{75.8}{0.758 \pm 0.002}{0.2}
\nlset{primitive-only-bce/llm/replace/agree-anli-test-acc}{0.791}{}{1}{79.1}{0.791}{}
\nlset{primitive-only-bce/llm/replace/agree-anli-test-n}{1751}{}{1}{1751}{1751}{}
\nlset{primitive-only-bce/llm/replace/agree-lingnli-dev-acc}{0.923}{}{1}{92.3}{0.923}{}
\nlset{primitive-only-bce/llm/replace/agree-lingnli-dev-n}{4668}{}{1}{4668}{4668}{}
\nlset{primitive-only-bce/llm/replace/agree-mnli-mismatched-acc}{0.935}{}{1}{93.5}{0.935}{}
\nlset{primitive-only-bce/llm/replace/agree-mnli-mismatched-n}{6673}{}{1}{6673}{6673}{}
\nlset{primitive-only-bce/llm/replace/agree-sick-acc}{0.871}{}{1}{87.1}{0.871}{}
\nlset{primitive-only-bce/llm/replace/agree-sick-n}{4408}{}{1}{4408}{4408}{}
\nlset{primitive-only-bce/llm/replace/agree-wanli-test-acc}{0.894}{}{1}{89.4}{0.894}{}
\nlset{primitive-only-bce/llm/replace/agree-wanli-test-n}{3744}{}{1}{3744}{3744}{}
\nlset{primitive-only-bce/llm/replace/all-anli-test-acc}{0.639}{}{1}{63.9}{0.639}{}
\nlset{primitive-only-bce/llm/replace/all-anli-test-n}{2426}{}{1}{2426}{2426}{}
\nlset{primitive-only-bce/llm/replace/all-lingnli-dev-acc}{0.740}{}{1}{74.0}{0.740}{}
\nlset{primitive-only-bce/llm/replace/all-lingnli-dev-n}{6994}{}{1}{6994}{6994}{}
\nlset{primitive-only-bce/llm/replace/all-mnli-mismatched-acc}{0.809}{}{1}{80.9}{0.809}{}
\nlset{primitive-only-bce/llm/replace/all-mnli-mismatched-n}{8996}{}{1}{8996}{8996}{}
\nlset{primitive-only-bce/llm/replace/all-sick-acc}{0.807}{}{1}{80.7}{0.807}{}
\nlset{primitive-only-bce/llm/replace/all-sick-n}{4888}{}{1}{4888}{4888}{}
\nlset{primitive-only-bce/llm/replace/all-wanli-test-acc}{0.754}{}{1}{75.4}{0.754}{}
\nlset{primitive-only-bce/llm/replace/all-wanli-test-n}{4845}{}{1}{4845}{4845}{}
\nlset{primitive-only-bce/llm/replace/anli-acc}{0.629}{}{1}{62.9}{0.629}{}
\nlset{primitive-only-bce/llm/replace/checked-terms-acc}{0.379}{}{1}{37.9}{0.379}{}
\nlset{primitive-only-bce/llm/replace/checked-terms-alternation-f1}{0.323}{}{1}{32.3}{0.323}{}
\nlset{primitive-only-bce/llm/replace/checked-terms-cover-f1}{0.429}{}{1}{42.9}{0.429}{}
\nlset{primitive-only-bce/llm/replace/checked-terms-equivalence-f1}{0.400}{}{1}{40.0}{0.400}{}
\nlset{primitive-only-bce/llm/replace/checked-terms-forward-f1}{0.588}{}{1}{58.8}{0.588}{}
\nlset{primitive-only-bce/llm/replace/checked-terms-independence-f1}{0.305}{}{1}{30.5}{0.305}{}
\nlset{primitive-only-bce/llm/replace/checked-terms-negation-f1}{0.095}{}{1}{9.5}{0.095}{}
\nlset{primitive-only-bce/llm/replace/checked-terms-reverse-f1}{0.556}{}{1}{55.6}{0.556}{}
\nlset{primitive-only-bce/llm/replace/checked-theses-acc}{0.893}{}{1}{89.3}{0.893}{}
\nlset{primitive-only-bce/llm/replace/checked-theses-alternation-f1}{0.905}{}{1}{90.5}{0.905}{}
\nlset{primitive-only-bce/llm/replace/checked-theses-cover-f1}{0.974}{}{1}{97.4}{0.974}{}
\nlset{primitive-only-bce/llm/replace/checked-theses-equivalence-f1}{0.824}{}{1}{82.4}{0.824}{}
\nlset{primitive-only-bce/llm/replace/checked-theses-forward-f1}{0.842}{}{1}{84.2}{0.842}{}
\nlset{primitive-only-bce/llm/replace/checked-theses-independence-f1}{0.826}{}{1}{82.6}{0.826}{}
\nlset{primitive-only-bce/llm/replace/checked-theses-negation-f1}{0.974}{}{1}{97.4}{0.974}{}
\nlset{primitive-only-bce/llm/replace/checked-theses-reverse-f1}{0.905}{}{1}{90.5}{0.905}{}
\nlset{primitive-only-bce/llm/replace/far-errors}{0.095}{}{1}{9.5}{0.095}{}
\nlset{primitive-only-bce/llm/replace/fracas-all-acc}{0.734}{}{1}{73.4}{0.734}{}
\nlset{primitive-only-bce/llm/replace/fracas-single-acc}{0.770}{}{1}{77.0}{0.770}{}
\nlset{primitive-only-bce/llm/replace/lingnli-acc}{0.738}{}{1}{73.8}{0.738}{}
\nlset{primitive-only-bce/llm/replace/med-acc}{0.803}{}{1}{80.3}{0.803}{}
\nlset{primitive-only-bce/llm/replace/mnli-mm-acc}{0.799}{}{1}{79.9}{0.799}{}
\nlset{primitive-only-bce/llm/replace/mnli-mm-eq-share}{0.194}{}{1}{19.4}{0.194}{}
\nlset{primitive-only-bce/llm/replace/own-test-ece}{0.038}{}{1}{3.8}{0.038}{}
\nlset{primitive-only-bce/llm/replace/philosophy-test-f1}{0.776}{}{1}{77.6}{0.776}{}
\nlset{primitive-only-bce/llm/replace/philosophy-test-hard-f1}{0.696}{}{1}{69.6}{0.696}{}
\nlset{primitive-only-bce/llm/replace/sicck-acc}{0.674}{}{1}{67.4}{0.674}{}
\nlset{primitive-only-bce/llm/replace/sick-test-acc}{0.825}{}{1}{82.5}{0.825}{}
\nlset{primitive-only-bce/llm/replace/sick7-alternation-f1}{0.662}{}{1}{66.2}{0.662}{}
\nlset{primitive-only-bce/llm/replace/sick7-f1}{0.777}{}{1}{77.7}{0.777}{}
\nlset{primitive-only-bce/llm/replace/sick7-far-errors}{0.072}{}{1}{7.2}{0.072}{}
\nlset{primitive-only-bce/llm/replace/sick7-negation-f1}{0.954}{}{1}{95.4}{0.954}{}
\nlset{primitive-only-bce/llm/replace/wanli-acc}{0.751}{}{1}{75.1}{0.751}{}
\nlset{primitive-only-bce/set/crowd/agree-anli-test-acc}{0.713}{}{1}{71.3}{0.713}{}
\nlset{primitive-only-bce/set/crowd/agree-anli-test-n}{1751}{}{1}{1751}{1751}{}
\nlset{primitive-only-bce/set/crowd/agree-lingnli-dev-acc}{0.918}{}{1}{91.8}{0.918}{}
\nlset{primitive-only-bce/set/crowd/agree-lingnli-dev-n}{4668}{}{1}{4668}{4668}{}
\nlset{primitive-only-bce/set/crowd/agree-mnli-mismatched-acc}{0.937}{}{1}{93.7}{0.937}{}
\nlset{primitive-only-bce/set/crowd/agree-mnli-mismatched-n}{6673}{}{1}{6673}{6673}{}
\nlset{primitive-only-bce/set/crowd/agree-sick-acc}{0.898}{}{1}{89.8}{0.898}{}
\nlset{primitive-only-bce/set/crowd/agree-sick-n}{4408}{}{1}{4408}{4408}{}
\nlset{primitive-only-bce/set/crowd/agree-wanli-test-acc}{0.824}{}{1}{82.4}{0.824}{}
\nlset{primitive-only-bce/set/crowd/agree-wanli-test-n}{3744}{}{1}{3744}{3744}{}
\nlset{primitive-only-bce/set/crowd/all-anli-test-acc}{0.670}{}{1}{67.0}{0.670}{}
\nlset{primitive-only-bce/set/crowd/all-anli-test-n}{2426}{}{1}{2426}{2426}{}
\nlset{primitive-only-bce/set/crowd/all-lingnli-dev-acc}{0.886}{}{1}{88.6}{0.886}{}
\nlset{primitive-only-bce/set/crowd/all-lingnli-dev-n}{6994}{}{1}{6994}{6994}{}
\nlset{primitive-only-bce/set/crowd/all-mnli-mismatched-acc}{0.909}{}{1}{90.9}{0.909}{}
\nlset{primitive-only-bce/set/crowd/all-mnli-mismatched-n}{8996}{}{1}{8996}{8996}{}
\nlset{primitive-only-bce/set/crowd/all-sick-acc}{0.879}{}{1}{87.9}{0.879}{}
\nlset{primitive-only-bce/set/crowd/all-sick-n}{4888}{}{1}{4888}{4888}{}
\nlset{primitive-only-bce/set/crowd/all-wanli-test-acc}{0.762}{}{1}{76.2}{0.762}{}
\nlset{primitive-only-bce/set/crowd/all-wanli-test-n}{4845}{}{1}{4845}{4845}{}
\nlset{primitive-only-bce/set/crowd/anli-acc}{0.656}{}{1}{65.6}{0.656}{}
\nlset{primitive-only-bce/set/crowd/checked-terms-acc}{0.286}{}{1}{28.6}{0.286}{}
\nlset{primitive-only-bce/set/crowd/checked-terms-alternation-f1}{0.273}{}{1}{27.3}{0.273}{}
\nlset{primitive-only-bce/set/crowd/checked-terms-cover-f1}{0.091}{}{1}{9.1}{0.091}{}
\nlset{primitive-only-bce/set/crowd/checked-terms-equivalence-f1}{0.188}{}{1}{18.8}{0.188}{}
\nlset{primitive-only-bce/set/crowd/checked-terms-forward-f1}{0.485}{}{1}{48.5}{0.485}{}
\nlset{primitive-only-bce/set/crowd/checked-terms-independence-f1}{0.286}{}{1}{28.6}{0.286}{}
\nlset{primitive-only-bce/set/crowd/checked-terms-negation-f1}{0.000}{}{1}{0.0}{0.000}{}
\nlset{primitive-only-bce/set/crowd/checked-terms-reverse-f1}{0.516}{}{1}{51.6}{0.516}{}
\nlset{primitive-only-bce/set/crowd/checked-theses-acc}{0.764}{}{1}{76.4}{0.764}{}
\nlset{primitive-only-bce/set/crowd/checked-theses-alternation-f1}{0.760}{}{1}{76.0}{0.760}{}
\nlset{primitive-only-bce/set/crowd/checked-theses-cover-f1}{0.750}{}{1}{75.0}{0.750}{}
\nlset{primitive-only-bce/set/crowd/checked-theses-equivalence-f1}{0.810}{}{1}{81.0}{0.810}{}
\nlset{primitive-only-bce/set/crowd/checked-theses-forward-f1}{0.611}{}{1}{61.1}{0.611}{}
\nlset{primitive-only-bce/set/crowd/checked-theses-independence-f1}{0.711}{}{1}{71.1}{0.711}{}
\nlset{primitive-only-bce/set/crowd/checked-theses-negation-f1}{0.833}{}{1}{83.3}{0.833}{}
\nlset{primitive-only-bce/set/crowd/checked-theses-reverse-f1}{0.872}{}{1}{87.2}{0.872}{}
\nlset{primitive-only-bce/set/crowd/far-errors}{0.092}{}{1}{9.2}{0.092}{}
\nlset{primitive-only-bce/set/crowd/fracas-all-acc}{0.740}{}{1}{74.0}{0.740}{}
\nlset{primitive-only-bce/set/crowd/fracas-single-acc}{0.760}{}{1}{76.0}{0.760}{}
\nlset{primitive-only-bce/set/crowd/lingnli-acc}{0.883}{}{1}{88.3}{0.883}{}
\nlset{primitive-only-bce/set/crowd/med-acc}{0.684}{}{1}{68.4}{0.684}{}
\nlset{primitive-only-bce/set/crowd/mnli-mm-acc}{0.903}{}{1}{90.3}{0.903}{}
\nlset{primitive-only-bce/set/crowd/mnli-mm-eq-share}{0.327}{}{1}{32.7}{0.327}{}
\nlset{primitive-only-bce/set/crowd/own-test-ece}{0.039}{}{1}{3.9}{0.039}{}
\nlset{primitive-only-bce/set/crowd/philosophy-test-f1}{0.664}{}{1}{66.4}{0.664}{}
\nlset{primitive-only-bce/set/crowd/philosophy-test-hard-f1}{0.552}{}{1}{55.2}{0.552}{}
\nlset{primitive-only-bce/set/crowd/sicck-acc}{0.635}{}{1}{63.5}{0.635}{}
\nlset{primitive-only-bce/set/crowd/sick-test-acc}{0.848}{}{1}{84.8}{0.848}{}
\nlset{primitive-only-bce/set/crowd/sick7-alternation-f1}{0.661}{}{1}{66.1}{0.661}{}
\nlset{primitive-only-bce/set/crowd/sick7-f1}{0.777}{}{1}{77.7}{0.777}{}
\nlset{primitive-only-bce/set/crowd/sick7-far-errors}{0.068}{}{1}{6.8}{0.068}{}
\nlset{primitive-only-bce/set/crowd/sick7-negation-f1}{0.935}{}{1}{93.5}{0.935}{}
\nlset{primitive-only-bce/set/crowd/wanli-acc}{0.759}{}{1}{75.9}{0.759}{}
\nlset{primitive-only-bce/set/drop/agree-anli-test-acc}{0.780}{0.010}{3}{78.0}{0.780 \pm 0.010}{1.0}
\nlset{primitive-only-bce/set/drop/agree-anli-test-n}{1751}{0.000}{3}{1751}{1751 \pm 0.000}{}
\nlset{primitive-only-bce/set/drop/agree-lingnli-dev-acc}{0.942}{0.002}{3}{94.2}{0.942 \pm 0.002}{0.2}
\nlset{primitive-only-bce/set/drop/agree-lingnli-dev-n}{4668}{0.000}{3}{4668}{4668 \pm 0.000}{}
\nlset{primitive-only-bce/set/drop/agree-mnli-mismatched-acc}{0.954}{0.001}{3}{95.4}{0.954 \pm 0.001}{0.1}
\nlset{primitive-only-bce/set/drop/agree-mnli-mismatched-n}{6673}{0.000}{3}{6673}{6673 \pm 0.000}{}
\nlset{primitive-only-bce/set/drop/agree-sick-acc}{0.909}{0.004}{3}{90.9}{0.909 \pm 0.004}{0.4}
\nlset{primitive-only-bce/set/drop/agree-sick-n}{4408}{0.000}{3}{4408}{4408 \pm 0.000}{}
\nlset{primitive-only-bce/set/drop/agree-wanli-test-acc}{0.890}{0.001}{3}{89.0}{0.890 \pm 0.001}{0.1}
\nlset{primitive-only-bce/set/drop/agree-wanli-test-n}{3744}{0.000}{3}{3744}{3744 \pm 0.000}{}
\nlset{primitive-only-bce/set/drop/all-anli-test-acc}{0.665}{0.009}{3}{66.5}{0.665 \pm 0.009}{0.9}
\nlset{primitive-only-bce/set/drop/all-anli-test-n}{2426}{0.000}{3}{2426}{2426 \pm 0.000}{}
\nlset{primitive-only-bce/set/drop/all-lingnli-dev-acc}{0.825}{0.005}{3}{82.5}{0.825 \pm 0.005}{0.5}
\nlset{primitive-only-bce/set/drop/all-lingnli-dev-n}{6994}{0.000}{3}{6994}{6994 \pm 0.000}{}
\nlset{primitive-only-bce/set/drop/all-mnli-mismatched-acc}{0.880}{0.002}{3}{88.0}{0.880 \pm 0.002}{0.2}
\nlset{primitive-only-bce/set/drop/all-mnli-mismatched-n}{8996}{0.000}{3}{8996}{8996 \pm 0.000}{}
\nlset{primitive-only-bce/set/drop/all-sick-acc}{0.875}{0.006}{3}{87.5}{0.875 \pm 0.006}{0.6}
\nlset{primitive-only-bce/set/drop/all-sick-n}{4888}{0.000}{3}{4888}{4888 \pm 0.000}{}
\nlset{primitive-only-bce/set/drop/all-wanli-test-acc}{0.767}{0.002}{3}{76.7}{0.767 \pm 0.002}{0.2}
\nlset{primitive-only-bce/set/drop/all-wanli-test-n}{4845}{0.000}{3}{4845}{4845 \pm 0.000}{}
\nlset{primitive-only-bce/set/drop/anli-acc}{0.660}{0.007}{3}{66.0}{0.660 \pm 0.007}{0.7}
\nlset{primitive-only-bce/set/drop/checked-terms-acc}{0.333}{0.008}{3}{33.3}{0.333 \pm 0.008}{0.8}
\nlset{primitive-only-bce/set/drop/checked-terms-alternation-f1}{0.343}{0.010}{3}{34.3}{0.343 \pm 0.010}{1.0}
\nlset{primitive-only-bce/set/drop/checked-terms-cover-f1}{0.270}{0.107}{3}{27.0}{0.270 \pm 0.107}{10.7}
\nlset{primitive-only-bce/set/drop/checked-terms-equivalence-f1}{0.243}{0.006}{3}{24.3}{0.243 \pm 0.006}{0.6}
\nlset{primitive-only-bce/set/drop/checked-terms-forward-f1}{0.510}{0.034}{3}{51.0}{0.510 \pm 0.034}{3.4}
\nlset{primitive-only-bce/set/drop/checked-terms-independence-f1}{0.287}{0.002}{3}{28.7}{0.287 \pm 0.002}{0.2}
\nlset{primitive-only-bce/set/drop/checked-terms-negation-f1}{0.176}{0.078}{3}{17.6}{0.176 \pm 0.078}{7.8}
\nlset{primitive-only-bce/set/drop/checked-terms-reverse-f1}{0.509}{0.040}{3}{50.9}{0.509 \pm 0.040}{4.0}
\nlset{primitive-only-bce/set/drop/checked-theses-acc}{0.855}{0.011}{3}{85.5}{0.855 \pm 0.011}{1.1}
\nlset{primitive-only-bce/set/drop/checked-theses-alternation-f1}{0.864}{0.020}{3}{86.4}{0.864 \pm 0.020}{2.0}
\nlset{primitive-only-bce/set/drop/checked-theses-cover-f1}{0.928}{0.034}{3}{92.8}{0.928 \pm 0.034}{3.4}
\nlset{primitive-only-bce/set/drop/checked-theses-equivalence-f1}{0.832}{0.005}{3}{83.2}{0.832 \pm 0.005}{0.5}
\nlset{primitive-only-bce/set/drop/checked-theses-forward-f1}{0.712}{0.028}{3}{71.2}{0.712 \pm 0.028}{2.8}
\nlset{primitive-only-bce/set/drop/checked-theses-independence-f1}{0.803}{0.005}{3}{80.3}{0.803 \pm 0.005}{0.5}
\nlset{primitive-only-bce/set/drop/checked-theses-negation-f1}{0.891}{0.039}{3}{89.1}{0.891 \pm 0.039}{3.9}
\nlset{primitive-only-bce/set/drop/checked-theses-reverse-f1}{0.947}{0.000}{3}{94.7}{0.947 \pm 0.000}{0.0}
\nlset{primitive-only-bce/set/drop/far-errors}{0.094}{0.004}{3}{9.4}{0.094 \pm 0.004}{0.4}
\nlset{primitive-only-bce/set/drop/fracas-all-acc}{0.750}{0.012}{3}{75.0}{0.750 \pm 0.012}{1.2}
\nlset{primitive-only-bce/set/drop/fracas-single-acc}{0.794}{0.022}{3}{79.4}{0.794 \pm 0.022}{2.2}
\nlset{primitive-only-bce/set/drop/lingnli-acc}{0.821}{0.004}{3}{82.1}{0.821 \pm 0.004}{0.4}
\nlset{primitive-only-bce/set/drop/med-acc}{0.728}{0.008}{3}{72.8}{0.728 \pm 0.008}{0.8}
\nlset{primitive-only-bce/set/drop/mnli-mm-acc}{0.870}{0.002}{3}{87.0}{0.870 \pm 0.002}{0.2}
\nlset{primitive-only-bce/set/drop/mnli-mm-eq-share}{0.290}{0.014}{3}{29.0}{0.290 \pm 0.014}{1.4}
\nlset{primitive-only-bce/set/drop/own-test-ece}{0.038}{0.001}{3}{3.8}{0.038 \pm 0.001}{0.1}
\nlset{primitive-only-bce/set/drop/philosophy-test-f1}{0.761}{0.005}{3}{76.1}{0.761 \pm 0.005}{0.5}
\nlset{primitive-only-bce/set/drop/philosophy-test-hard-f1}{0.648}{0.017}{3}{64.8}{0.648 \pm 0.017}{1.7}
\nlset{primitive-only-bce/set/drop/sicck-acc}{0.695}{0.008}{3}{69.5}{0.695 \pm 0.008}{0.8}
\nlset{primitive-only-bce/set/drop/sick-test-acc}{0.860}{0.007}{3}{86.0}{0.860 \pm 0.007}{0.7}
\nlset{primitive-only-bce/set/drop/sick7-alternation-f1}{0.753}{0.016}{3}{75.3}{0.753 \pm 0.016}{1.6}
\nlset{primitive-only-bce/set/drop/sick7-f1}{0.789}{0.009}{3}{78.9}{0.789 \pm 0.009}{0.9}
\nlset{primitive-only-bce/set/drop/sick7-far-errors}{0.073}{0.004}{3}{7.3}{0.073 \pm 0.004}{0.4}
\nlset{primitive-only-bce/set/drop/sick7-negation-f1}{0.943}{0.004}{3}{94.3}{0.943 \pm 0.004}{0.4}
\nlset{primitive-only-bce/set/drop/wanli-acc}{0.764}{0.001}{3}{76.4}{0.764 \pm 0.001}{0.1}
\nlset{primitive-only-bce/set/replace/agree-anli-test-acc}{0.789}{}{1}{78.9}{0.789}{}
\nlset{primitive-only-bce/set/replace/agree-anli-test-n}{1751}{}{1}{1751}{1751}{}
\nlset{primitive-only-bce/set/replace/agree-lingnli-dev-acc}{0.919}{}{1}{91.9}{0.919}{}
\nlset{primitive-only-bce/set/replace/agree-lingnli-dev-n}{4668}{}{1}{4668}{4668}{}
\nlset{primitive-only-bce/set/replace/agree-mnli-mismatched-acc}{0.936}{}{1}{93.6}{0.936}{}
\nlset{primitive-only-bce/set/replace/agree-mnli-mismatched-n}{6673}{}{1}{6673}{6673}{}
\nlset{primitive-only-bce/set/replace/agree-sick-acc}{0.870}{}{1}{87.0}{0.870}{}
\nlset{primitive-only-bce/set/replace/agree-sick-n}{4408}{}{1}{4408}{4408}{}
\nlset{primitive-only-bce/set/replace/agree-wanli-test-acc}{0.896}{}{1}{89.6}{0.896}{}
\nlset{primitive-only-bce/set/replace/agree-wanli-test-n}{3744}{}{1}{3744}{3744}{}
\nlset{primitive-only-bce/set/replace/all-anli-test-acc}{0.634}{}{1}{63.4}{0.634}{}
\nlset{primitive-only-bce/set/replace/all-anli-test-n}{2426}{}{1}{2426}{2426}{}
\nlset{primitive-only-bce/set/replace/all-lingnli-dev-acc}{0.735}{}{1}{73.5}{0.735}{}
\nlset{primitive-only-bce/set/replace/all-lingnli-dev-n}{6994}{}{1}{6994}{6994}{}
\nlset{primitive-only-bce/set/replace/all-mnli-mismatched-acc}{0.810}{}{1}{81.0}{0.810}{}
\nlset{primitive-only-bce/set/replace/all-mnli-mismatched-n}{8996}{}{1}{8996}{8996}{}
\nlset{primitive-only-bce/set/replace/all-sick-acc}{0.808}{}{1}{80.8}{0.808}{}
\nlset{primitive-only-bce/set/replace/all-sick-n}{4888}{}{1}{4888}{4888}{}
\nlset{primitive-only-bce/set/replace/all-wanli-test-acc}{0.758}{}{1}{75.8}{0.758}{}
\nlset{primitive-only-bce/set/replace/all-wanli-test-n}{4845}{}{1}{4845}{4845}{}
\nlset{primitive-only-bce/set/replace/anli-acc}{0.623}{}{1}{62.3}{0.623}{}
\nlset{primitive-only-bce/set/replace/checked-terms-acc}{0.386}{}{1}{38.6}{0.386}{}
\nlset{primitive-only-bce/set/replace/checked-terms-alternation-f1}{0.294}{}{1}{29.4}{0.294}{}
\nlset{primitive-only-bce/set/replace/checked-terms-cover-f1}{0.444}{}{1}{44.4}{0.444}{}
\nlset{primitive-only-bce/set/replace/checked-terms-equivalence-f1}{0.348}{}{1}{34.8}{0.348}{}
\nlset{primitive-only-bce/set/replace/checked-terms-forward-f1}{0.564}{}{1}{56.4}{0.564}{}
\nlset{primitive-only-bce/set/replace/checked-terms-independence-f1}{0.337}{}{1}{33.7}{0.337}{}
\nlset{primitive-only-bce/set/replace/checked-terms-negation-f1}{0.000}{}{1}{0.0}{0.000}{}
\nlset{primitive-only-bce/set/replace/checked-terms-reverse-f1}{0.611}{}{1}{61.1}{0.611}{}
\nlset{primitive-only-bce/set/replace/checked-theses-acc}{0.871}{}{1}{87.1}{0.871}{}
\nlset{primitive-only-bce/set/replace/checked-theses-alternation-f1}{0.857}{}{1}{85.7}{0.857}{}
\nlset{primitive-only-bce/set/replace/checked-theses-cover-f1}{0.919}{}{1}{91.9}{0.919}{}
\nlset{primitive-only-bce/set/replace/checked-theses-equivalence-f1}{0.865}{}{1}{86.5}{0.865}{}
\nlset{primitive-only-bce/set/replace/checked-theses-forward-f1}{0.842}{}{1}{84.2}{0.842}{}
\nlset{primitive-only-bce/set/replace/checked-theses-independence-f1}{0.809}{}{1}{80.9}{0.809}{}
\nlset{primitive-only-bce/set/replace/checked-theses-negation-f1}{0.872}{}{1}{87.2}{0.872}{}
\nlset{primitive-only-bce/set/replace/checked-theses-reverse-f1}{0.950}{}{1}{95.0}{0.950}{}
\nlset{primitive-only-bce/set/replace/far-errors}{0.086}{}{1}{8.6}{0.086}{}
\nlset{primitive-only-bce/set/replace/fracas-all-acc}{0.754}{}{1}{75.4}{0.754}{}
\nlset{primitive-only-bce/set/replace/fracas-single-acc}{0.798}{}{1}{79.8}{0.798}{}
\nlset{primitive-only-bce/set/replace/lingnli-acc}{0.732}{}{1}{73.2}{0.732}{}
\nlset{primitive-only-bce/set/replace/med-acc}{0.817}{}{1}{81.7}{0.817}{}
\nlset{primitive-only-bce/set/replace/mnli-mm-acc}{0.800}{}{1}{80.0}{0.800}{}
\nlset{primitive-only-bce/set/replace/mnli-mm-eq-share}{0.201}{}{1}{20.1}{0.201}{}
\nlset{primitive-only-bce/set/replace/own-test-ece}{0.036}{}{1}{3.6}{0.036}{}
\nlset{primitive-only-bce/set/replace/philosophy-test-f1}{0.771}{}{1}{77.1}{0.771}{}
\nlset{primitive-only-bce/set/replace/philosophy-test-hard-f1}{0.663}{}{1}{66.3}{0.663}{}
\nlset{primitive-only-bce/set/replace/sicck-acc}{0.696}{}{1}{69.6}{0.696}{}
\nlset{primitive-only-bce/set/replace/sick-test-acc}{0.815}{}{1}{81.5}{0.815}{}
\nlset{primitive-only-bce/set/replace/sick7-alternation-f1}{0.658}{}{1}{65.8}{0.658}{}
\nlset{primitive-only-bce/set/replace/sick7-f1}{0.763}{}{1}{76.3}{0.763}{}
\nlset{primitive-only-bce/set/replace/sick7-far-errors}{0.053}{}{1}{5.3}{0.053}{}
\nlset{primitive-only-bce/set/replace/sick7-negation-f1}{0.941}{}{1}{94.1}{0.941}{}
\nlset{primitive-only-bce/set/replace/wanli-acc}{0.755}{}{1}{75.5}{0.755}{}
\nlset{primitive-only/forced/agree-anli-test-acc}{0.721}{0.011}{3}{72.1}{0.721 \pm 0.011}{1.1}
\nlset{primitive-only/forced/agree-anli-test-n}{1751}{0.000}{3}{1751}{1751 \pm 0.000}{}
\nlset{primitive-only/forced/agree-lingnli-dev-acc}{0.914}{0.001}{3}{91.4}{0.914 \pm 0.001}{0.1}
\nlset{primitive-only/forced/agree-lingnli-dev-n}{4668}{0.000}{3}{4668}{4668 \pm 0.000}{}
\nlset{primitive-only/forced/agree-mnli-mismatched-acc}{0.929}{0.002}{3}{92.9}{0.929 \pm 0.002}{0.2}
\nlset{primitive-only/forced/agree-mnli-mismatched-n}{6673}{0.000}{3}{6673}{6673 \pm 0.000}{}
\nlset{primitive-only/forced/agree-sick-acc}{0.896}{0.002}{3}{89.6}{0.896 \pm 0.002}{0.2}
\nlset{primitive-only/forced/agree-sick-n}{4408}{0.000}{3}{4408}{4408 \pm 0.000}{}
\nlset{primitive-only/forced/agree-wanli-test-acc}{0.811}{0.004}{3}{81.1}{0.811 \pm 0.004}{0.4}
\nlset{primitive-only/forced/agree-wanli-test-n}{3744}{0.000}{3}{3744}{3744 \pm 0.000}{}
\nlset{primitive-only/forced/all-anli-test-acc}{0.674}{0.011}{3}{67.4}{0.674 \pm 0.011}{1.1}
\nlset{primitive-only/forced/all-anli-test-n}{2426}{0.000}{3}{2426}{2426 \pm 0.000}{}
\nlset{primitive-only/forced/all-lingnli-dev-acc}{0.884}{0.000}{3}{88.4}{0.884 \pm 0.000}{0.0}
\nlset{primitive-only/forced/all-lingnli-dev-n}{6994}{0.000}{3}{6994}{6994 \pm 0.000}{}
\nlset{primitive-only/forced/all-mnli-mismatched-acc}{0.902}{0.002}{3}{90.2}{0.902 \pm 0.002}{0.2}
\nlset{primitive-only/forced/all-mnli-mismatched-n}{8996}{0.000}{3}{8996}{8996 \pm 0.000}{}
\nlset{primitive-only/forced/all-sick-acc}{0.882}{0.003}{3}{88.2}{0.882 \pm 0.003}{0.3}
\nlset{primitive-only/forced/all-sick-n}{4888}{0.000}{3}{4888}{4888 \pm 0.000}{}
\nlset{primitive-only/forced/all-wanli-test-acc}{0.754}{0.001}{3}{75.4}{0.754 \pm 0.001}{0.1}
\nlset{primitive-only/forced/all-wanli-test-n}{4845}{0.000}{3}{4845}{4845 \pm 0.000}{}
\nlset{primitive-only/forced/anli-acc}{0.663}{0.010}{3}{66.3}{0.663 \pm 0.010}{1.0}
\nlset{primitive-only/forced/checked-terms-acc}{0.288}{0.016}{3}{28.8}{0.288 \pm 0.016}{1.6}
\nlset{primitive-only/forced/checked-terms-alternation-f1}{0.357}{0.052}{3}{35.7}{0.357 \pm 0.052}{5.2}
\nlset{primitive-only/forced/checked-terms-cover-f1}{0.000}{0.000}{3}{0.0}{0.000 \pm 0.000}{0.0}
\nlset{primitive-only/forced/checked-terms-equivalence-f1}{0.000}{0.000}{3}{0.0}{0.000 \pm 0.000}{0.0}
\nlset{primitive-only/forced/checked-terms-forward-f1}{0.454}{0.028}{3}{45.4}{0.454 \pm 0.028}{2.8}
\nlset{primitive-only/forced/checked-terms-independence-f1}{0.286}{0.010}{3}{28.6}{0.286 \pm 0.010}{1.0}
\nlset{primitive-only/forced/checked-terms-negation-f1}{0.000}{0.000}{3}{0.0}{0.000 \pm 0.000}{0.0}
\nlset{primitive-only/forced/checked-terms-reverse-f1}{0.548}{0.084}{3}{54.8}{0.548 \pm 0.084}{8.4}
\nlset{primitive-only/forced/checked-theses-acc}{0.519}{0.011}{3}{51.9}{0.519 \pm 0.011}{1.1}
\nlset{primitive-only/forced/checked-theses-alternation-f1}{0.635}{0.018}{3}{63.5}{0.635 \pm 0.018}{1.8}
\nlset{primitive-only/forced/checked-theses-cover-f1}{0.259}{0.076}{3}{25.9}{0.259 \pm 0.076}{7.6}
\nlset{primitive-only/forced/checked-theses-equivalence-f1}{0.000}{0.000}{3}{0.0}{0.000 \pm 0.000}{0.0}
\nlset{primitive-only/forced/checked-theses-forward-f1}{0.595}{0.027}{3}{59.5}{0.595 \pm 0.027}{2.7}
\nlset{primitive-only/forced/checked-theses-independence-f1}{0.584}{0.057}{3}{58.4}{0.584 \pm 0.057}{5.7}
\nlset{primitive-only/forced/checked-theses-negation-f1}{0.301}{0.144}{3}{30.1}{0.301 \pm 0.144}{14.4}
\nlset{primitive-only/forced/checked-theses-reverse-f1}{0.662}{0.032}{3}{66.2}{0.662 \pm 0.032}{3.2}
\nlset{primitive-only/forced/far-errors}{0.076}{0.000}{3}{7.6}{0.076 \pm 0.000}{0.0}
\nlset{primitive-only/forced/fracas-all-acc}{0.686}{0.021}{3}{68.6}{0.686 \pm 0.021}{2.1}
\nlset{primitive-only/forced/fracas-single-acc}{0.698}{0.025}{3}{69.8}{0.698 \pm 0.025}{2.5}
\nlset{primitive-only/forced/lingnli-acc}{0.882}{0.001}{3}{88.2}{0.882 \pm 0.001}{0.1}
\nlset{primitive-only/forced/med-acc}{0.671}{0.002}{3}{67.1}{0.671 \pm 0.002}{0.2}
\nlset{primitive-only/forced/mnli-mm-acc}{0.892}{0.002}{3}{89.2}{0.892 \pm 0.002}{0.2}
\nlset{primitive-only/forced/mnli-mm-eq-share}{0.001}{0.000}{3}{0.1}{0.001 \pm 0.000}{0.0}
\nlset{primitive-only/forced/own-test-ece}{0.041}{0.002}{3}{4.1}{0.041 \pm 0.002}{0.2}
\nlset{primitive-only/forced/philosophy-test-f1}{0.396}{0.004}{3}{39.6}{0.396 \pm 0.004}{0.4}
\nlset{primitive-only/forced/philosophy-test-hard-f1}{0.347}{0.003}{3}{34.7}{0.347 \pm 0.003}{0.3}
\nlset{primitive-only/forced/sicck-acc}{0.644}{0.021}{3}{64.4}{0.644 \pm 0.021}{2.1}
\nlset{primitive-only/forced/sick-test-acc}{0.788}{0.004}{3}{78.8}{0.788 \pm 0.004}{0.4}
\nlset{primitive-only/forced/sick7-alternation-f1}{0.536}{0.010}{3}{53.6}{0.536 \pm 0.010}{1.0}
\nlset{primitive-only/forced/sick7-f1}{0.638}{0.011}{3}{63.8}{0.638 \pm 0.011}{1.1}
\nlset{primitive-only/forced/sick7-far-errors}{0.053}{0.003}{3}{5.3}{0.053 \pm 0.003}{0.3}
\nlset{primitive-only/forced/sick7-negation-f1}{0.516}{0.002}{3}{51.6}{0.516 \pm 0.002}{0.2}
\nlset{primitive-only/forced/wanli-acc}{0.751}{0.001}{3}{75.1}{0.751 \pm 0.001}{0.1}
\nlset{primitive-only/llm/crowd/agree-anli-test-acc}{0.724}{}{1}{72.4}{0.724}{}
\nlset{primitive-only/llm/crowd/agree-anli-test-n}{1751}{}{1}{1751}{1751}{}
\nlset{primitive-only/llm/crowd/agree-lingnli-dev-acc}{0.921}{}{1}{92.1}{0.921}{}
\nlset{primitive-only/llm/crowd/agree-lingnli-dev-n}{4668}{}{1}{4668}{4668}{}
\nlset{primitive-only/llm/crowd/agree-mnli-mismatched-acc}{0.937}{}{1}{93.7}{0.937}{}
\nlset{primitive-only/llm/crowd/agree-mnli-mismatched-n}{6673}{}{1}{6673}{6673}{}
\nlset{primitive-only/llm/crowd/agree-sick-acc}{0.895}{}{1}{89.5}{0.895}{}
\nlset{primitive-only/llm/crowd/agree-sick-n}{4408}{}{1}{4408}{4408}{}
\nlset{primitive-only/llm/crowd/agree-wanli-test-acc}{0.817}{}{1}{81.7}{0.817}{}
\nlset{primitive-only/llm/crowd/agree-wanli-test-n}{3744}{}{1}{3744}{3744}{}
\nlset{primitive-only/llm/crowd/all-anli-test-acc}{0.683}{}{1}{68.3}{0.683}{}
\nlset{primitive-only/llm/crowd/all-anli-test-n}{2426}{}{1}{2426}{2426}{}
\nlset{primitive-only/llm/crowd/all-lingnli-dev-acc}{0.885}{}{1}{88.5}{0.885}{}
\nlset{primitive-only/llm/crowd/all-lingnli-dev-n}{6994}{}{1}{6994}{6994}{}
\nlset{primitive-only/llm/crowd/all-mnli-mismatched-acc}{0.906}{}{1}{90.6}{0.906}{}
\nlset{primitive-only/llm/crowd/all-mnli-mismatched-n}{8996}{}{1}{8996}{8996}{}
\nlset{primitive-only/llm/crowd/all-sick-acc}{0.876}{}{1}{87.6}{0.876}{}
\nlset{primitive-only/llm/crowd/all-sick-n}{4888}{}{1}{4888}{4888}{}
\nlset{primitive-only/llm/crowd/all-wanli-test-acc}{0.754}{}{1}{75.4}{0.754}{}
\nlset{primitive-only/llm/crowd/all-wanli-test-n}{4845}{}{1}{4845}{4845}{}
\nlset{primitive-only/llm/crowd/anli-acc}{0.667}{}{1}{66.7}{0.667}{}
\nlset{primitive-only/llm/crowd/checked-terms-acc}{0.321}{}{1}{32.1}{0.321}{}
\nlset{primitive-only/llm/crowd/checked-terms-alternation-f1}{0.341}{}{1}{34.1}{0.341}{}
\nlset{primitive-only/llm/crowd/checked-terms-cover-f1}{0.174}{}{1}{17.4}{0.174}{}
\nlset{primitive-only/llm/crowd/checked-terms-equivalence-f1}{0.182}{}{1}{18.2}{0.182}{}
\nlset{primitive-only/llm/crowd/checked-terms-forward-f1}{0.432}{}{1}{43.2}{0.432}{}
\nlset{primitive-only/llm/crowd/checked-terms-independence-f1}{0.302}{}{1}{30.2}{0.302}{}
\nlset{primitive-only/llm/crowd/checked-terms-negation-f1}{0.000}{}{1}{0.0}{0.000}{}
\nlset{primitive-only/llm/crowd/checked-terms-reverse-f1}{0.645}{}{1}{64.5}{0.645}{}
\nlset{primitive-only/llm/crowd/checked-theses-acc}{0.843}{}{1}{84.3}{0.843}{}
\nlset{primitive-only/llm/crowd/checked-theses-alternation-f1}{0.833}{}{1}{83.3}{0.833}{}
\nlset{primitive-only/llm/crowd/checked-theses-cover-f1}{0.919}{}{1}{91.9}{0.919}{}
\nlset{primitive-only/llm/crowd/checked-theses-equivalence-f1}{0.788}{}{1}{78.8}{0.788}{}
\nlset{primitive-only/llm/crowd/checked-theses-forward-f1}{0.703}{}{1}{70.3}{0.703}{}
\nlset{primitive-only/llm/crowd/checked-theses-independence-f1}{0.800}{}{1}{80.0}{0.800}{}
\nlset{primitive-only/llm/crowd/checked-theses-negation-f1}{0.974}{}{1}{97.4}{0.974}{}
\nlset{primitive-only/llm/crowd/checked-theses-reverse-f1}{0.878}{}{1}{87.8}{0.878}{}
\nlset{primitive-only/llm/crowd/far-errors}{0.092}{}{1}{9.2}{0.092}{}
\nlset{primitive-only/llm/crowd/fracas-all-acc}{0.716}{}{1}{71.6}{0.716}{}
\nlset{primitive-only/llm/crowd/fracas-single-acc}{0.765}{}{1}{76.5}{0.765}{}
\nlset{primitive-only/llm/crowd/lingnli-acc}{0.882}{}{1}{88.2}{0.882}{}
\nlset{primitive-only/llm/crowd/med-acc}{0.755}{}{1}{75.5}{0.755}{}
\nlset{primitive-only/llm/crowd/mnli-mm-acc}{0.898}{}{1}{89.8}{0.898}{}
\nlset{primitive-only/llm/crowd/mnli-mm-eq-share}{0.200}{}{1}{20.0}{0.200}{}
\nlset{primitive-only/llm/crowd/own-test-ece}{0.041}{}{1}{4.1}{0.041}{}
\nlset{primitive-only/llm/crowd/philosophy-test-f1}{0.730}{}{1}{73.0}{0.730}{}
\nlset{primitive-only/llm/crowd/philosophy-test-hard-f1}{0.637}{}{1}{63.7}{0.637}{}
\nlset{primitive-only/llm/crowd/sicck-acc}{0.648}{}{1}{64.8}{0.648}{}
\nlset{primitive-only/llm/crowd/sick-test-acc}{0.846}{}{1}{84.6}{0.846}{}
\nlset{primitive-only/llm/crowd/sick7-alternation-f1}{0.676}{}{1}{67.6}{0.676}{}
\nlset{primitive-only/llm/crowd/sick7-f1}{0.779}{}{1}{77.9}{0.779}{}
\nlset{primitive-only/llm/crowd/sick7-far-errors}{0.063}{}{1}{6.3}{0.063}{}
\nlset{primitive-only/llm/crowd/sick7-negation-f1}{0.951}{}{1}{95.1}{0.951}{}
\nlset{primitive-only/llm/crowd/wanli-acc}{0.750}{}{1}{75.0}{0.750}{}
\nlset{primitive-only/llm/drop/agree-anli-test-acc}{0.778}{0.007}{3}{77.8}{0.778 \pm 0.007}{0.7}
\nlset{primitive-only/llm/drop/agree-anli-test-n}{1751}{0.000}{3}{1751}{1751 \pm 0.000}{}
\nlset{primitive-only/llm/drop/agree-lingnli-dev-acc}{0.939}{0.002}{3}{93.9}{0.939 \pm 0.002}{0.2}
\nlset{primitive-only/llm/drop/agree-lingnli-dev-n}{4668}{0.000}{3}{4668}{4668 \pm 0.000}{}
\nlset{primitive-only/llm/drop/agree-mnli-mismatched-acc}{0.950}{0.001}{3}{95.0}{0.950 \pm 0.001}{0.1}
\nlset{primitive-only/llm/drop/agree-mnli-mismatched-n}{6673}{0.000}{3}{6673}{6673 \pm 0.000}{}
\nlset{primitive-only/llm/drop/agree-sick-acc}{0.907}{0.002}{3}{90.7}{0.907 \pm 0.002}{0.2}
\nlset{primitive-only/llm/drop/agree-sick-n}{4408}{0.000}{3}{4408}{4408 \pm 0.000}{}
\nlset{primitive-only/llm/drop/agree-wanli-test-acc}{0.885}{0.000}{3}{88.5}{0.885 \pm 0.000}{0.0}
\nlset{primitive-only/llm/drop/agree-wanli-test-n}{3744}{0.000}{3}{3744}{3744 \pm 0.000}{}
\nlset{primitive-only/llm/drop/all-anli-test-acc}{0.662}{0.007}{3}{66.2}{0.662 \pm 0.007}{0.7}
\nlset{primitive-only/llm/drop/all-anli-test-n}{2426}{0.000}{3}{2426}{2426 \pm 0.000}{}
\nlset{primitive-only/llm/drop/all-lingnli-dev-acc}{0.818}{0.001}{3}{81.8}{0.818 \pm 0.001}{0.1}
\nlset{primitive-only/llm/drop/all-lingnli-dev-n}{6994}{0.000}{3}{6994}{6994 \pm 0.000}{}
\nlset{primitive-only/llm/drop/all-mnli-mismatched-acc}{0.873}{0.002}{3}{87.3}{0.873 \pm 0.002}{0.2}
\nlset{primitive-only/llm/drop/all-mnli-mismatched-n}{8996}{0.000}{3}{8996}{8996 \pm 0.000}{}
\nlset{primitive-only/llm/drop/all-sick-acc}{0.873}{0.003}{3}{87.3}{0.873 \pm 0.003}{0.3}
\nlset{primitive-only/llm/drop/all-sick-n}{4888}{0.000}{3}{4888}{4888 \pm 0.000}{}
\nlset{primitive-only/llm/drop/all-wanli-test-acc}{0.762}{0.003}{3}{76.2}{0.762 \pm 0.003}{0.3}
\nlset{primitive-only/llm/drop/all-wanli-test-n}{4845}{0.000}{3}{4845}{4845 \pm 0.000}{}
\nlset{primitive-only/llm/drop/anli-acc}{0.655}{0.004}{3}{65.5}{0.655 \pm 0.004}{0.4}
\nlset{primitive-only/llm/drop/checked-terms-acc}{0.333}{0.011}{3}{33.3}{0.333 \pm 0.011}{1.1}
\nlset{primitive-only/llm/drop/checked-terms-alternation-f1}{0.389}{0.028}{3}{38.9}{0.389 \pm 0.028}{2.8}
\nlset{primitive-only/llm/drop/checked-terms-cover-f1}{0.194}{0.040}{3}{19.4}{0.194 \pm 0.040}{4.0}
\nlset{primitive-only/llm/drop/checked-terms-equivalence-f1}{0.239}{0.074}{3}{23.9}{0.239 \pm 0.074}{7.4}
\nlset{primitive-only/llm/drop/checked-terms-forward-f1}{0.551}{0.009}{3}{55.1}{0.551 \pm 0.009}{0.9}
\nlset{primitive-only/llm/drop/checked-terms-independence-f1}{0.281}{0.010}{3}{28.1}{0.281 \pm 0.010}{1.0}
\nlset{primitive-only/llm/drop/checked-terms-negation-f1}{0.032}{0.055}{3}{3.2}{0.032 \pm 0.055}{5.5}
\nlset{primitive-only/llm/drop/checked-terms-reverse-f1}{0.538}{0.008}{3}{53.8}{0.538 \pm 0.008}{0.8}
\nlset{primitive-only/llm/drop/checked-theses-acc}{0.883}{0.004}{3}{88.3}{0.883 \pm 0.004}{0.4}
\nlset{primitive-only/llm/drop/checked-theses-alternation-f1}{0.916}{0.012}{3}{91.6}{0.916 \pm 0.012}{1.2}
\nlset{primitive-only/llm/drop/checked-theses-cover-f1}{0.928}{0.016}{3}{92.8}{0.928 \pm 0.016}{1.6}
\nlset{primitive-only/llm/drop/checked-theses-equivalence-f1}{0.838}{0.017}{3}{83.8}{0.838 \pm 0.017}{1.7}
\nlset{primitive-only/llm/drop/checked-theses-forward-f1}{0.829}{0.038}{3}{82.9}{0.829 \pm 0.038}{3.8}
\nlset{primitive-only/llm/drop/checked-theses-independence-f1}{0.821}{0.015}{3}{82.1}{0.821 \pm 0.015}{1.5}
\nlset{primitive-only/llm/drop/checked-theses-negation-f1}{0.942}{0.013}{3}{94.2}{0.942 \pm 0.013}{1.3}
\nlset{primitive-only/llm/drop/checked-theses-reverse-f1}{0.905}{0.000}{3}{90.5}{0.905 \pm 0.000}{0.0}
\nlset{primitive-only/llm/drop/far-errors}{0.107}{0.001}{3}{10.7}{0.107 \pm 0.001}{0.1}
\nlset{primitive-only/llm/drop/fracas-all-acc}{0.750}{0.010}{3}{75.0}{0.750 \pm 0.010}{1.0}
\nlset{primitive-only/llm/drop/fracas-single-acc}{0.791}{0.021}{3}{79.1}{0.791 \pm 0.021}{2.1}
\nlset{primitive-only/llm/drop/lingnli-acc}{0.814}{0.001}{3}{81.4}{0.814 \pm 0.001}{0.1}
\nlset{primitive-only/llm/drop/med-acc}{0.768}{0.006}{3}{76.8}{0.768 \pm 0.006}{0.6}
\nlset{primitive-only/llm/drop/mnli-mm-acc}{0.863}{0.002}{3}{86.3}{0.863 \pm 0.002}{0.2}
\nlset{primitive-only/llm/drop/mnli-mm-eq-share}{0.209}{0.002}{3}{20.9}{0.209 \pm 0.002}{0.2}
\nlset{primitive-only/llm/drop/own-test-ece}{0.042}{0.001}{3}{4.2}{0.042 \pm 0.001}{0.1}
\nlset{primitive-only/llm/drop/philosophy-test-f1}{0.764}{0.002}{3}{76.4}{0.764 \pm 0.002}{0.2}
\nlset{primitive-only/llm/drop/philosophy-test-hard-f1}{0.672}{0.003}{3}{67.2}{0.672 \pm 0.003}{0.3}
\nlset{primitive-only/llm/drop/sicck-acc}{0.696}{0.018}{3}{69.6}{0.696 \pm 0.018}{1.8}
\nlset{primitive-only/llm/drop/sick-test-acc}{0.861}{0.002}{3}{86.1}{0.861 \pm 0.002}{0.2}
\nlset{primitive-only/llm/drop/sick7-alternation-f1}{0.771}{0.013}{3}{77.1}{0.771 \pm 0.013}{1.3}
\nlset{primitive-only/llm/drop/sick7-f1}{0.797}{0.005}{3}{79.7}{0.797 \pm 0.005}{0.5}
\nlset{primitive-only/llm/drop/sick7-far-errors}{0.080}{0.006}{3}{8.0}{0.080 \pm 0.006}{0.6}
\nlset{primitive-only/llm/drop/sick7-negation-f1}{0.953}{0.005}{3}{95.3}{0.953 \pm 0.005}{0.5}
\nlset{primitive-only/llm/drop/wanli-acc}{0.759}{0.002}{3}{75.9}{0.759 \pm 0.002}{0.2}
\nlset{primitive-only/llm/replace/agree-anli-test-acc}{0.789}{}{1}{78.9}{0.789}{}
\nlset{primitive-only/llm/replace/agree-anli-test-n}{1751}{}{1}{1751}{1751}{}
\nlset{primitive-only/llm/replace/agree-lingnli-dev-acc}{0.919}{}{1}{91.9}{0.919}{}
\nlset{primitive-only/llm/replace/agree-lingnli-dev-n}{4668}{}{1}{4668}{4668}{}
\nlset{primitive-only/llm/replace/agree-mnli-mismatched-acc}{0.932}{}{1}{93.2}{0.932}{}
\nlset{primitive-only/llm/replace/agree-mnli-mismatched-n}{6673}{}{1}{6673}{6673}{}
\nlset{primitive-only/llm/replace/agree-sick-acc}{0.868}{}{1}{86.8}{0.868}{}
\nlset{primitive-only/llm/replace/agree-sick-n}{4408}{}{1}{4408}{4408}{}
\nlset{primitive-only/llm/replace/agree-wanli-test-acc}{0.890}{}{1}{89.0}{0.890}{}
\nlset{primitive-only/llm/replace/agree-wanli-test-n}{3744}{}{1}{3744}{3744}{}
\nlset{primitive-only/llm/replace/all-anli-test-acc}{0.635}{}{1}{63.5}{0.635}{}
\nlset{primitive-only/llm/replace/all-anli-test-n}{2426}{}{1}{2426}{2426}{}
\nlset{primitive-only/llm/replace/all-lingnli-dev-acc}{0.733}{}{1}{73.3}{0.733}{}
\nlset{primitive-only/llm/replace/all-lingnli-dev-n}{6994}{}{1}{6994}{6994}{}
\nlset{primitive-only/llm/replace/all-mnli-mismatched-acc}{0.805}{}{1}{80.5}{0.805}{}
\nlset{primitive-only/llm/replace/all-mnli-mismatched-n}{8996}{}{1}{8996}{8996}{}
\nlset{primitive-only/llm/replace/all-sick-acc}{0.805}{}{1}{80.5}{0.805}{}
\nlset{primitive-only/llm/replace/all-sick-n}{4888}{}{1}{4888}{4888}{}
\nlset{primitive-only/llm/replace/all-wanli-test-acc}{0.751}{}{1}{75.1}{0.751}{}
\nlset{primitive-only/llm/replace/all-wanli-test-n}{4845}{}{1}{4845}{4845}{}
\nlset{primitive-only/llm/replace/anli-acc}{0.627}{}{1}{62.7}{0.627}{}
\nlset{primitive-only/llm/replace/checked-terms-acc}{0.357}{}{1}{35.7}{0.357}{}
\nlset{primitive-only/llm/replace/checked-terms-alternation-f1}{0.343}{}{1}{34.3}{0.343}{}
\nlset{primitive-only/llm/replace/checked-terms-cover-f1}{0.296}{}{1}{29.6}{0.296}{}
\nlset{primitive-only/llm/replace/checked-terms-equivalence-f1}{0.385}{}{1}{38.5}{0.385}{}
\nlset{primitive-only/llm/replace/checked-terms-forward-f1}{0.526}{}{1}{52.6}{0.526}{}
\nlset{primitive-only/llm/replace/checked-terms-independence-f1}{0.300}{}{1}{30.0}{0.300}{}
\nlset{primitive-only/llm/replace/checked-terms-negation-f1}{0.000}{}{1}{0.0}{0.000}{}
\nlset{primitive-only/llm/replace/checked-terms-reverse-f1}{0.588}{}{1}{58.8}{0.588}{}
\nlset{primitive-only/llm/replace/checked-theses-acc}{0.886}{}{1}{88.6}{0.886}{}
\nlset{primitive-only/llm/replace/checked-theses-alternation-f1}{0.927}{}{1}{92.7}{0.927}{}
\nlset{primitive-only/llm/replace/checked-theses-cover-f1}{0.947}{}{1}{94.7}{0.947}{}
\nlset{primitive-only/llm/replace/checked-theses-equivalence-f1}{0.833}{}{1}{83.3}{0.833}{}
\nlset{primitive-only/llm/replace/checked-theses-forward-f1}{0.833}{}{1}{83.3}{0.833}{}
\nlset{primitive-only/llm/replace/checked-theses-independence-f1}{0.792}{}{1}{79.2}{0.792}{}
\nlset{primitive-only/llm/replace/checked-theses-negation-f1}{0.974}{}{1}{97.4}{0.974}{}
\nlset{primitive-only/llm/replace/checked-theses-reverse-f1}{0.905}{}{1}{90.5}{0.905}{}
\nlset{primitive-only/llm/replace/far-errors}{0.096}{}{1}{9.6}{0.096}{}
\nlset{primitive-only/llm/replace/fracas-all-acc}{0.743}{}{1}{74.3}{0.743}{}
\nlset{primitive-only/llm/replace/fracas-single-acc}{0.781}{}{1}{78.1}{0.781}{}
\nlset{primitive-only/llm/replace/lingnli-acc}{0.730}{}{1}{73.0}{0.730}{}
\nlset{primitive-only/llm/replace/med-acc}{0.811}{}{1}{81.1}{0.811}{}
\nlset{primitive-only/llm/replace/mnli-mm-acc}{0.796}{}{1}{79.6}{0.796}{}
\nlset{primitive-only/llm/replace/mnli-mm-eq-share}{0.191}{}{1}{19.1}{0.191}{}
\nlset{primitive-only/llm/replace/own-test-ece}{0.040}{}{1}{4.0}{0.040}{}
\nlset{primitive-only/llm/replace/philosophy-test-f1}{0.778}{}{1}{77.8}{0.778}{}
\nlset{primitive-only/llm/replace/philosophy-test-hard-f1}{0.696}{}{1}{69.6}{0.696}{}
\nlset{primitive-only/llm/replace/sicck-acc}{0.673}{}{1}{67.3}{0.673}{}
\nlset{primitive-only/llm/replace/sick-test-acc}{0.818}{}{1}{81.8}{0.818}{}
\nlset{primitive-only/llm/replace/sick7-alternation-f1}{0.667}{}{1}{66.7}{0.667}{}
\nlset{primitive-only/llm/replace/sick7-f1}{0.769}{}{1}{76.9}{0.769}{}
\nlset{primitive-only/llm/replace/sick7-far-errors}{0.065}{}{1}{6.5}{0.065}{}
\nlset{primitive-only/llm/replace/sick7-negation-f1}{0.950}{}{1}{95.0}{0.950}{}
\nlset{primitive-only/llm/replace/wanli-acc}{0.749}{}{1}{74.9}{0.749}{}
\nlset{primitive-only/set0.1/crowd/agree-anli-test-acc}{0.729}{}{1}{72.9}{0.729}{}
\nlset{primitive-only/set0.1/crowd/agree-anli-test-n}{1751}{}{1}{1751}{1751}{}
\nlset{primitive-only/set0.1/crowd/agree-lingnli-dev-acc}{0.920}{}{1}{92.0}{0.920}{}
\nlset{primitive-only/set0.1/crowd/agree-lingnli-dev-n}{4668}{}{1}{4668}{4668}{}
\nlset{primitive-only/set0.1/crowd/agree-mnli-mismatched-acc}{0.939}{}{1}{93.9}{0.939}{}
\nlset{primitive-only/set0.1/crowd/agree-mnli-mismatched-n}{6673}{}{1}{6673}{6673}{}
\nlset{primitive-only/set0.1/crowd/agree-sick-acc}{0.897}{}{1}{89.7}{0.897}{}
\nlset{primitive-only/set0.1/crowd/agree-sick-n}{4408}{}{1}{4408}{4408}{}
\nlset{primitive-only/set0.1/crowd/agree-wanli-test-acc}{0.821}{}{1}{82.1}{0.821}{}
\nlset{primitive-only/set0.1/crowd/agree-wanli-test-n}{3744}{}{1}{3744}{3744}{}
\nlset{primitive-only/set0.1/crowd/all-anli-test-acc}{0.682}{}{1}{68.2}{0.682}{}
\nlset{primitive-only/set0.1/crowd/all-anli-test-n}{2426}{}{1}{2426}{2426}{}
\nlset{primitive-only/set0.1/crowd/all-lingnli-dev-acc}{0.887}{}{1}{88.7}{0.887}{}
\nlset{primitive-only/set0.1/crowd/all-lingnli-dev-n}{6994}{}{1}{6994}{6994}{}
\nlset{primitive-only/set0.1/crowd/all-mnli-mismatched-acc}{0.912}{}{1}{91.2}{0.912}{}
\nlset{primitive-only/set0.1/crowd/all-mnli-mismatched-n}{8996}{}{1}{8996}{8996}{}
\nlset{primitive-only/set0.1/crowd/all-sick-acc}{0.877}{}{1}{87.7}{0.877}{}
\nlset{primitive-only/set0.1/crowd/all-sick-n}{4888}{}{1}{4888}{4888}{}
\nlset{primitive-only/set0.1/crowd/all-wanli-test-acc}{0.760}{}{1}{76.0}{0.760}{}
\nlset{primitive-only/set0.1/crowd/all-wanli-test-n}{4845}{}{1}{4845}{4845}{}
\nlset{primitive-only/set0.1/crowd/anli-acc}{0.663}{}{1}{66.3}{0.663}{}
\nlset{primitive-only/set0.1/crowd/checked-terms-acc}{0.329}{}{1}{32.9}{0.329}{}
\nlset{primitive-only/set0.1/crowd/checked-terms-alternation-f1}{0.333}{}{1}{33.3}{0.333}{}
\nlset{primitive-only/set0.1/crowd/checked-terms-cover-f1}{0.385}{}{1}{38.5}{0.385}{}
\nlset{primitive-only/set0.1/crowd/checked-terms-equivalence-f1}{0.174}{}{1}{17.4}{0.174}{}
\nlset{primitive-only/set0.1/crowd/checked-terms-forward-f1}{0.486}{}{1}{48.6}{0.486}{}
\nlset{primitive-only/set0.1/crowd/checked-terms-independence-f1}{0.272}{}{1}{27.2}{0.272}{}
\nlset{primitive-only/set0.1/crowd/checked-terms-negation-f1}{0.095}{}{1}{9.5}{0.095}{}
\nlset{primitive-only/set0.1/crowd/checked-terms-reverse-f1}{0.529}{}{1}{52.9}{0.529}{}
\nlset{primitive-only/set0.1/crowd/checked-theses-acc}{0.843}{}{1}{84.3}{0.843}{}
\nlset{primitive-only/set0.1/crowd/checked-theses-alternation-f1}{0.809}{}{1}{80.9}{0.809}{}
\nlset{primitive-only/set0.1/crowd/checked-theses-cover-f1}{0.919}{}{1}{91.9}{0.919}{}
\nlset{primitive-only/set0.1/crowd/checked-theses-equivalence-f1}{0.800}{}{1}{80.0}{0.800}{}
\nlset{primitive-only/set0.1/crowd/checked-theses-forward-f1}{0.757}{}{1}{75.7}{0.757}{}
\nlset{primitive-only/set0.1/crowd/checked-theses-independence-f1}{0.810}{}{1}{81.0}{0.810}{}
\nlset{primitive-only/set0.1/crowd/checked-theses-negation-f1}{0.927}{}{1}{92.7}{0.927}{}
\nlset{primitive-only/set0.1/crowd/checked-theses-reverse-f1}{0.878}{}{1}{87.8}{0.878}{}
\nlset{primitive-only/set0.1/crowd/far-errors}{0.096}{}{1}{9.6}{0.096}{}
\nlset{primitive-only/set0.1/crowd/fracas-all-acc}{0.734}{}{1}{73.4}{0.734}{}
\nlset{primitive-only/set0.1/crowd/fracas-single-acc}{0.776}{}{1}{77.6}{0.776}{}
\nlset{primitive-only/set0.1/crowd/lingnli-acc}{0.885}{}{1}{88.5}{0.885}{}
\nlset{primitive-only/set0.1/crowd/med-acc}{0.711}{}{1}{71.1}{0.711}{}
\nlset{primitive-only/set0.1/crowd/mnli-mm-acc}{0.905}{}{1}{90.5}{0.905}{}
\nlset{primitive-only/set0.1/crowd/mnli-mm-eq-share}{0.243}{}{1}{24.3}{0.243}{}
\nlset{primitive-only/set0.1/crowd/own-test-ece}{0.041}{}{1}{4.1}{0.041}{}
\nlset{primitive-only/set0.1/crowd/philosophy-test-f1}{0.728}{}{1}{72.8}{0.728}{}
\nlset{primitive-only/set0.1/crowd/philosophy-test-hard-f1}{0.622}{}{1}{62.2}{0.622}{}
\nlset{primitive-only/set0.1/crowd/sicck-acc}{0.656}{}{1}{65.6}{0.656}{}
\nlset{primitive-only/set0.1/crowd/sick-test-acc}{0.848}{}{1}{84.8}{0.848}{}
\nlset{primitive-only/set0.1/crowd/sick7-alternation-f1}{0.666}{}{1}{66.6}{0.666}{}
\nlset{primitive-only/set0.1/crowd/sick7-f1}{0.781}{}{1}{78.1}{0.781}{}
\nlset{primitive-only/set0.1/crowd/sick7-far-errors}{0.070}{}{1}{7.0}{0.070}{}
\nlset{primitive-only/set0.1/crowd/sick7-negation-f1}{0.941}{}{1}{94.1}{0.941}{}
\nlset{primitive-only/set0.1/crowd/wanli-acc}{0.757}{}{1}{75.7}{0.757}{}
\nlset{primitive-only/set0.1/drop/agree-anli-test-acc}{0.777}{}{1}{77.7}{0.777}{}
\nlset{primitive-only/set0.1/drop/agree-anli-test-n}{1751}{}{1}{1751}{1751}{}
\nlset{primitive-only/set0.1/drop/agree-lingnli-dev-acc}{0.946}{}{1}{94.6}{0.946}{}
\nlset{primitive-only/set0.1/drop/agree-lingnli-dev-n}{4668}{}{1}{4668}{4668}{}
\nlset{primitive-only/set0.1/drop/agree-mnli-mismatched-acc}{0.953}{}{1}{95.3}{0.953}{}
\nlset{primitive-only/set0.1/drop/agree-mnli-mismatched-n}{6673}{}{1}{6673}{6673}{}
\nlset{primitive-only/set0.1/drop/agree-sick-acc}{0.908}{}{1}{90.8}{0.908}{}
\nlset{primitive-only/set0.1/drop/agree-sick-n}{4408}{}{1}{4408}{4408}{}
\nlset{primitive-only/set0.1/drop/agree-wanli-test-acc}{0.882}{}{1}{88.2}{0.882}{}
\nlset{primitive-only/set0.1/drop/agree-wanli-test-n}{3744}{}{1}{3744}{3744}{}
\nlset{primitive-only/set0.1/drop/all-anli-test-acc}{0.666}{}{1}{66.6}{0.666}{}
\nlset{primitive-only/set0.1/drop/all-anli-test-n}{2426}{}{1}{2426}{2426}{}
\nlset{primitive-only/set0.1/drop/all-lingnli-dev-acc}{0.828}{}{1}{82.8}{0.828}{}
\nlset{primitive-only/set0.1/drop/all-lingnli-dev-n}{6994}{}{1}{6994}{6994}{}
\nlset{primitive-only/set0.1/drop/all-mnli-mismatched-acc}{0.878}{}{1}{87.8}{0.878}{}
\nlset{primitive-only/set0.1/drop/all-mnli-mismatched-n}{8996}{}{1}{8996}{8996}{}
\nlset{primitive-only/set0.1/drop/all-sick-acc}{0.876}{}{1}{87.6}{0.876}{}
\nlset{primitive-only/set0.1/drop/all-sick-n}{4888}{}{1}{4888}{4888}{}
\nlset{primitive-only/set0.1/drop/all-wanli-test-acc}{0.759}{}{1}{75.9}{0.759}{}
\nlset{primitive-only/set0.1/drop/all-wanli-test-n}{4845}{}{1}{4845}{4845}{}
\nlset{primitive-only/set0.1/drop/anli-acc}{0.657}{}{1}{65.7}{0.657}{}
\nlset{primitive-only/set0.1/drop/checked-terms-acc}{0.321}{}{1}{32.1}{0.321}{}
\nlset{primitive-only/set0.1/drop/checked-terms-alternation-f1}{0.343}{}{1}{34.3}{0.343}{}
\nlset{primitive-only/set0.1/drop/checked-terms-cover-f1}{0.308}{}{1}{30.8}{0.308}{}
\nlset{primitive-only/set0.1/drop/checked-terms-equivalence-f1}{0.240}{}{1}{24.0}{0.240}{}
\nlset{primitive-only/set0.1/drop/checked-terms-forward-f1}{0.529}{}{1}{52.9}{0.529}{}
\nlset{primitive-only/set0.1/drop/checked-terms-independence-f1}{0.272}{}{1}{27.2}{0.272}{}
\nlset{primitive-only/set0.1/drop/checked-terms-negation-f1}{0.095}{}{1}{9.5}{0.095}{}
\nlset{primitive-only/set0.1/drop/checked-terms-reverse-f1}{0.444}{}{1}{44.4}{0.444}{}
\nlset{primitive-only/set0.1/drop/checked-theses-acc}{0.893}{}{1}{89.3}{0.893}{}
\nlset{primitive-only/set0.1/drop/checked-theses-alternation-f1}{0.927}{}{1}{92.7}{0.927}{}
\nlset{primitive-only/set0.1/drop/checked-theses-cover-f1}{0.947}{}{1}{94.7}{0.947}{}
\nlset{primitive-only/set0.1/drop/checked-theses-equivalence-f1}{0.895}{}{1}{89.5}{0.895}{}
\nlset{primitive-only/set0.1/drop/checked-theses-forward-f1}{0.800}{}{1}{80.0}{0.800}{}
\nlset{primitive-only/set0.1/drop/checked-theses-independence-f1}{0.826}{}{1}{82.6}{0.826}{}
\nlset{primitive-only/set0.1/drop/checked-theses-negation-f1}{0.952}{}{1}{95.2}{0.952}{}
\nlset{primitive-only/set0.1/drop/checked-theses-reverse-f1}{0.900}{}{1}{90.0}{0.900}{}
\nlset{primitive-only/set0.1/drop/far-errors}{0.106}{}{1}{10.6}{0.106}{}
\nlset{primitive-only/set0.1/drop/fracas-all-acc}{0.751}{}{1}{75.1}{0.751}{}
\nlset{primitive-only/set0.1/drop/fracas-single-acc}{0.792}{}{1}{79.2}{0.792}{}
\nlset{primitive-only/set0.1/drop/lingnli-acc}{0.823}{}{1}{82.3}{0.823}{}
\nlset{primitive-only/set0.1/drop/med-acc}{0.736}{}{1}{73.6}{0.736}{}
\nlset{primitive-only/set0.1/drop/mnli-mm-acc}{0.869}{}{1}{86.9}{0.869}{}
\nlset{primitive-only/set0.1/drop/mnli-mm-eq-share}{0.230}{}{1}{23.0}{0.230}{}
\nlset{primitive-only/set0.1/drop/own-test-ece}{0.044}{}{1}{4.4}{0.044}{}
\nlset{primitive-only/set0.1/drop/philosophy-test-f1}{0.782}{}{1}{78.2}{0.782}{}
\nlset{primitive-only/set0.1/drop/philosophy-test-hard-f1}{0.686}{}{1}{68.6}{0.686}{}
\nlset{primitive-only/set0.1/drop/sicck-acc}{0.702}{}{1}{70.2}{0.702}{}
\nlset{primitive-only/set0.1/drop/sick-test-acc}{0.862}{}{1}{86.2}{0.862}{}
\nlset{primitive-only/set0.1/drop/sick7-alternation-f1}{0.764}{}{1}{76.4}{0.764}{}
\nlset{primitive-only/set0.1/drop/sick7-f1}{0.798}{}{1}{79.8}{0.798}{}
\nlset{primitive-only/set0.1/drop/sick7-far-errors}{0.084}{}{1}{8.4}{0.084}{}
\nlset{primitive-only/set0.1/drop/sick7-negation-f1}{0.950}{}{1}{95.0}{0.950}{}
\nlset{primitive-only/set0.1/drop/wanli-acc}{0.757}{}{1}{75.7}{0.757}{}
\nlset{primitive-only/set0.1/replace/agree-anli-test-acc}{0.801}{}{1}{80.1}{0.801}{}
\nlset{primitive-only/set0.1/replace/agree-anli-test-n}{1751}{}{1}{1751}{1751}{}
\nlset{primitive-only/set0.1/replace/agree-lingnli-dev-acc}{0.923}{}{1}{92.3}{0.923}{}
\nlset{primitive-only/set0.1/replace/agree-lingnli-dev-n}{4668}{}{1}{4668}{4668}{}
\nlset{primitive-only/set0.1/replace/agree-mnli-mismatched-acc}{0.938}{}{1}{93.8}{0.938}{}
\nlset{primitive-only/set0.1/replace/agree-mnli-mismatched-n}{6673}{}{1}{6673}{6673}{}
\nlset{primitive-only/set0.1/replace/agree-sick-acc}{0.871}{}{1}{87.1}{0.871}{}
\nlset{primitive-only/set0.1/replace/agree-sick-n}{4408}{}{1}{4408}{4408}{}
\nlset{primitive-only/set0.1/replace/agree-wanli-test-acc}{0.899}{}{1}{89.9}{0.899}{}
\nlset{primitive-only/set0.1/replace/agree-wanli-test-n}{3744}{}{1}{3744}{3744}{}
\nlset{primitive-only/set0.1/replace/all-anli-test-acc}{0.641}{}{1}{64.1}{0.641}{}
\nlset{primitive-only/set0.1/replace/all-anli-test-n}{2426}{}{1}{2426}{2426}{}
\nlset{primitive-only/set0.1/replace/all-lingnli-dev-acc}{0.737}{}{1}{73.7}{0.737}{}
\nlset{primitive-only/set0.1/replace/all-lingnli-dev-n}{6994}{}{1}{6994}{6994}{}
\nlset{primitive-only/set0.1/replace/all-mnli-mismatched-acc}{0.811}{}{1}{81.1}{0.811}{}
\nlset{primitive-only/set0.1/replace/all-mnli-mismatched-n}{8996}{}{1}{8996}{8996}{}
\nlset{primitive-only/set0.1/replace/all-sick-acc}{0.809}{}{1}{80.9}{0.809}{}
\nlset{primitive-only/set0.1/replace/all-sick-n}{4888}{}{1}{4888}{4888}{}
\nlset{primitive-only/set0.1/replace/all-wanli-test-acc}{0.755}{}{1}{75.5}{0.755}{}
\nlset{primitive-only/set0.1/replace/all-wanli-test-n}{4845}{}{1}{4845}{4845}{}
\nlset{primitive-only/set0.1/replace/anli-acc}{0.634}{}{1}{63.4}{0.634}{}
\nlset{primitive-only/set0.1/replace/checked-terms-acc}{0.336}{}{1}{33.6}{0.336}{}
\nlset{primitive-only/set0.1/replace/checked-terms-alternation-f1}{0.250}{}{1}{25.0}{0.250}{}
\nlset{primitive-only/set0.1/replace/checked-terms-cover-f1}{0.370}{}{1}{37.0}{0.370}{}
\nlset{primitive-only/set0.1/replace/checked-terms-equivalence-f1}{0.261}{}{1}{26.1}{0.261}{}
\nlset{primitive-only/set0.1/replace/checked-terms-forward-f1}{0.474}{}{1}{47.4}{0.474}{}
\nlset{primitive-only/set0.1/replace/checked-terms-independence-f1}{0.294}{}{1}{29.4}{0.294}{}
\nlset{primitive-only/set0.1/replace/checked-terms-negation-f1}{0.000}{}{1}{0.0}{0.000}{}
\nlset{primitive-only/set0.1/replace/checked-terms-reverse-f1}{0.579}{}{1}{57.9}{0.579}{}
\nlset{primitive-only/set0.1/replace/checked-theses-acc}{0.879}{}{1}{87.9}{0.879}{}
\nlset{primitive-only/set0.1/replace/checked-theses-alternation-f1}{0.930}{}{1}{93.0}{0.930}{}
\nlset{primitive-only/set0.1/replace/checked-theses-cover-f1}{0.919}{}{1}{91.9}{0.919}{}
\nlset{primitive-only/set0.1/replace/checked-theses-equivalence-f1}{0.824}{}{1}{82.4}{0.824}{}
\nlset{primitive-only/set0.1/replace/checked-theses-forward-f1}{0.789}{}{1}{78.9}{0.789}{}
\nlset{primitive-only/set0.1/replace/checked-theses-independence-f1}{0.792}{}{1}{79.2}{0.792}{}
\nlset{primitive-only/set0.1/replace/checked-theses-negation-f1}{0.974}{}{1}{97.4}{0.974}{}
\nlset{primitive-only/set0.1/replace/checked-theses-reverse-f1}{0.927}{}{1}{92.7}{0.927}{}
\nlset{primitive-only/set0.1/replace/far-errors}{0.094}{}{1}{9.4}{0.094}{}
\nlset{primitive-only/set0.1/replace/fracas-all-acc}{0.757}{}{1}{75.7}{0.757}{}
\nlset{primitive-only/set0.1/replace/fracas-single-acc}{0.798}{}{1}{79.8}{0.798}{}
\nlset{primitive-only/set0.1/replace/lingnli-acc}{0.734}{}{1}{73.4}{0.734}{}
\nlset{primitive-only/set0.1/replace/med-acc}{0.826}{}{1}{82.6}{0.826}{}
\nlset{primitive-only/set0.1/replace/mnli-mm-acc}{0.802}{}{1}{80.2}{0.802}{}
\nlset{primitive-only/set0.1/replace/mnli-mm-eq-share}{0.201}{}{1}{20.1}{0.201}{}
\nlset{primitive-only/set0.1/replace/own-test-ece}{0.043}{}{1}{4.3}{0.043}{}
\nlset{primitive-only/set0.1/replace/philosophy-test-f1}{0.779}{}{1}{77.9}{0.779}{}
\nlset{primitive-only/set0.1/replace/philosophy-test-hard-f1}{0.690}{}{1}{69.0}{0.690}{}
\nlset{primitive-only/set0.1/replace/sicck-acc}{0.679}{}{1}{67.9}{0.679}{}
\nlset{primitive-only/set0.1/replace/sick-test-acc}{0.822}{}{1}{82.2}{0.822}{}
\nlset{primitive-only/set0.1/replace/sick7-alternation-f1}{0.667}{}{1}{66.7}{0.667}{}
\nlset{primitive-only/set0.1/replace/sick7-f1}{0.774}{}{1}{77.4}{0.774}{}
\nlset{primitive-only/set0.1/replace/sick7-far-errors}{0.068}{}{1}{6.8}{0.068}{}
\nlset{primitive-only/set0.1/replace/sick7-negation-f1}{0.955}{}{1}{95.5}{0.955}{}
\nlset{primitive-only/set0.1/replace/wanli-acc}{0.752}{}{1}{75.2}{0.752}{}
\nlset{primitive-only/set0.3/crowd/agree-anli-test-acc}{0.724}{}{1}{72.4}{0.724}{}
\nlset{primitive-only/set0.3/crowd/agree-anli-test-n}{1751}{}{1}{1751}{1751}{}
\nlset{primitive-only/set0.3/crowd/agree-lingnli-dev-acc}{0.920}{}{1}{92.0}{0.920}{}
\nlset{primitive-only/set0.3/crowd/agree-lingnli-dev-n}{4668}{}{1}{4668}{4668}{}
\nlset{primitive-only/set0.3/crowd/agree-mnli-mismatched-acc}{0.940}{}{1}{94.0}{0.940}{}
\nlset{primitive-only/set0.3/crowd/agree-mnli-mismatched-n}{6673}{}{1}{6673}{6673}{}
\nlset{primitive-only/set0.3/crowd/agree-sick-acc}{0.897}{}{1}{89.7}{0.897}{}
\nlset{primitive-only/set0.3/crowd/agree-sick-n}{4408}{}{1}{4408}{4408}{}
\nlset{primitive-only/set0.3/crowd/agree-wanli-test-acc}{0.825}{}{1}{82.5}{0.825}{}
\nlset{primitive-only/set0.3/crowd/agree-wanli-test-n}{3744}{}{1}{3744}{3744}{}
\nlset{primitive-only/set0.3/crowd/all-anli-test-acc}{0.679}{}{1}{67.9}{0.679}{}
\nlset{primitive-only/set0.3/crowd/all-anli-test-n}{2426}{}{1}{2426}{2426}{}
\nlset{primitive-only/set0.3/crowd/all-lingnli-dev-acc}{0.887}{}{1}{88.7}{0.887}{}
\nlset{primitive-only/set0.3/crowd/all-lingnli-dev-n}{6994}{}{1}{6994}{6994}{}
\nlset{primitive-only/set0.3/crowd/all-mnli-mismatched-acc}{0.911}{}{1}{91.1}{0.911}{}
\nlset{primitive-only/set0.3/crowd/all-mnli-mismatched-n}{8996}{}{1}{8996}{8996}{}
\nlset{primitive-only/set0.3/crowd/all-sick-acc}{0.879}{}{1}{87.9}{0.879}{}
\nlset{primitive-only/set0.3/crowd/all-sick-n}{4888}{}{1}{4888}{4888}{}
\nlset{primitive-only/set0.3/crowd/all-wanli-test-acc}{0.761}{}{1}{76.1}{0.761}{}
\nlset{primitive-only/set0.3/crowd/all-wanli-test-n}{4845}{}{1}{4845}{4845}{}
\nlset{primitive-only/set0.3/crowd/anli-acc}{0.665}{}{1}{66.5}{0.665}{}
\nlset{primitive-only/set0.3/crowd/checked-terms-acc}{0.307}{}{1}{30.7}{0.307}{}
\nlset{primitive-only/set0.3/crowd/checked-terms-alternation-f1}{0.333}{}{1}{33.3}{0.333}{}
\nlset{primitive-only/set0.3/crowd/checked-terms-cover-f1}{0.174}{}{1}{17.4}{0.174}{}
\nlset{primitive-only/set0.3/crowd/checked-terms-equivalence-f1}{0.190}{}{1}{19.0}{0.190}{}
\nlset{primitive-only/set0.3/crowd/checked-terms-forward-f1}{0.444}{}{1}{44.4}{0.444}{}
\nlset{primitive-only/set0.3/crowd/checked-terms-independence-f1}{0.306}{}{1}{30.6}{0.306}{}
\nlset{primitive-only/set0.3/crowd/checked-terms-negation-f1}{0.000}{}{1}{0.0}{0.000}{}
\nlset{primitive-only/set0.3/crowd/checked-terms-reverse-f1}{0.485}{}{1}{48.5}{0.485}{}
\nlset{primitive-only/set0.3/crowd/checked-theses-acc}{0.836}{}{1}{83.6}{0.836}{}
\nlset{primitive-only/set0.3/crowd/checked-theses-alternation-f1}{0.844}{}{1}{84.4}{0.844}{}
\nlset{primitive-only/set0.3/crowd/checked-theses-cover-f1}{0.919}{}{1}{91.9}{0.919}{}
\nlset{primitive-only/set0.3/crowd/checked-theses-equivalence-f1}{0.765}{}{1}{76.5}{0.765}{}
\nlset{primitive-only/set0.3/crowd/checked-theses-forward-f1}{0.722}{}{1}{72.2}{0.722}{}
\nlset{primitive-only/set0.3/crowd/checked-theses-independence-f1}{0.800}{}{1}{80.0}{0.800}{}
\nlset{primitive-only/set0.3/crowd/checked-theses-negation-f1}{0.950}{}{1}{95.0}{0.950}{}
\nlset{primitive-only/set0.3/crowd/checked-theses-reverse-f1}{0.837}{}{1}{83.7}{0.837}{}
\nlset{primitive-only/set0.3/crowd/far-errors}{0.093}{}{1}{9.3}{0.093}{}
\nlset{primitive-only/set0.3/crowd/fracas-all-acc}{0.728}{}{1}{72.8}{0.728}{}
\nlset{primitive-only/set0.3/crowd/fracas-single-acc}{0.765}{}{1}{76.5}{0.765}{}
\nlset{primitive-only/set0.3/crowd/lingnli-acc}{0.884}{}{1}{88.4}{0.884}{}
\nlset{primitive-only/set0.3/crowd/med-acc}{0.705}{}{1}{70.5}{0.705}{}
\nlset{primitive-only/set0.3/crowd/mnli-mm-acc}{0.904}{}{1}{90.4}{0.904}{}
\nlset{primitive-only/set0.3/crowd/mnli-mm-eq-share}{0.233}{}{1}{23.3}{0.233}{}
\nlset{primitive-only/set0.3/crowd/own-test-ece}{0.041}{}{1}{4.1}{0.041}{}
\nlset{primitive-only/set0.3/crowd/philosophy-test-f1}{0.730}{}{1}{73.0}{0.730}{}
\nlset{primitive-only/set0.3/crowd/philosophy-test-hard-f1}{0.628}{}{1}{62.8}{0.628}{}
\nlset{primitive-only/set0.3/crowd/sicck-acc}{0.653}{}{1}{65.3}{0.653}{}
\nlset{primitive-only/set0.3/crowd/sick-test-acc}{0.847}{}{1}{84.7}{0.847}{}
\nlset{primitive-only/set0.3/crowd/sick7-alternation-f1}{0.665}{}{1}{66.5}{0.665}{}
\nlset{primitive-only/set0.3/crowd/sick7-f1}{0.783}{}{1}{78.3}{0.783}{}
\nlset{primitive-only/set0.3/crowd/sick7-far-errors}{0.073}{}{1}{7.3}{0.073}{}
\nlset{primitive-only/set0.3/crowd/sick7-negation-f1}{0.941}{}{1}{94.1}{0.941}{}
\nlset{primitive-only/set0.3/crowd/wanli-acc}{0.757}{}{1}{75.7}{0.757}{}
\nlset{primitive-only/set0.3/drop/agree-anli-test-acc}{0.775}{0.004}{3}{77.5}{0.775 \pm 0.004}{0.4}
\nlset{primitive-only/set0.3/drop/agree-anli-test-n}{1751}{0.000}{3}{1751}{1751 \pm 0.000}{}
\nlset{primitive-only/set0.3/drop/agree-lingnli-dev-acc}{0.943}{0.000}{3}{94.3}{0.943 \pm 0.000}{0.0}
\nlset{primitive-only/set0.3/drop/agree-lingnli-dev-n}{4668}{0.000}{3}{4668}{4668 \pm 0.000}{}
\nlset{primitive-only/set0.3/drop/agree-mnli-mismatched-acc}{0.952}{0.001}{3}{95.2}{0.952 \pm 0.001}{0.1}
\nlset{primitive-only/set0.3/drop/agree-mnli-mismatched-n}{6673}{0.000}{3}{6673}{6673 \pm 0.000}{}
\nlset{primitive-only/set0.3/drop/agree-sick-acc}{0.908}{0.001}{3}{90.8}{0.908 \pm 0.001}{0.1}
\nlset{primitive-only/set0.3/drop/agree-sick-n}{4408}{0.000}{3}{4408}{4408 \pm 0.000}{}
\nlset{primitive-only/set0.3/drop/agree-wanli-test-acc}{0.889}{0.002}{3}{88.9}{0.889 \pm 0.002}{0.2}
\nlset{primitive-only/set0.3/drop/agree-wanli-test-n}{3744}{0.000}{3}{3744}{3744 \pm 0.000}{}
\nlset{primitive-only/set0.3/drop/all-anli-test-acc}{0.659}{0.005}{3}{65.9}{0.659 \pm 0.005}{0.5}
\nlset{primitive-only/set0.3/drop/all-anli-test-n}{2426}{0.000}{3}{2426}{2426 \pm 0.000}{}
\nlset{primitive-only/set0.3/drop/all-lingnli-dev-acc}{0.822}{0.001}{3}{82.2}{0.822 \pm 0.001}{0.1}
\nlset{primitive-only/set0.3/drop/all-lingnli-dev-n}{6994}{0.000}{3}{6994}{6994 \pm 0.000}{}
\nlset{primitive-only/set0.3/drop/all-mnli-mismatched-acc}{0.875}{0.001}{3}{87.5}{0.875 \pm 0.001}{0.1}
\nlset{primitive-only/set0.3/drop/all-mnli-mismatched-n}{8996}{0.000}{3}{8996}{8996 \pm 0.000}{}
\nlset{primitive-only/set0.3/drop/all-sick-acc}{0.876}{0.003}{3}{87.6}{0.876 \pm 0.003}{0.3}
\nlset{primitive-only/set0.3/drop/all-sick-n}{4888}{0.000}{3}{4888}{4888 \pm 0.000}{}
\nlset{primitive-only/set0.3/drop/all-wanli-test-acc}{0.764}{0.002}{3}{76.4}{0.764 \pm 0.002}{0.2}
\nlset{primitive-only/set0.3/drop/all-wanli-test-n}{4845}{0.000}{3}{4845}{4845 \pm 0.000}{}
\nlset{primitive-only/set0.3/drop/anli-acc}{0.651}{0.004}{3}{65.1}{0.651 \pm 0.004}{0.4}
\nlset{primitive-only/set0.3/drop/checked-terms-acc}{0.331}{0.011}{3}{33.1}{0.331 \pm 0.011}{1.1}
\nlset{primitive-only/set0.3/drop/checked-terms-alternation-f1}{0.364}{0.019}{3}{36.4}{0.364 \pm 0.019}{1.9}
\nlset{primitive-only/set0.3/drop/checked-terms-cover-f1}{0.276}{0.070}{3}{27.6}{0.276 \pm 0.070}{7.0}
\nlset{primitive-only/set0.3/drop/checked-terms-equivalence-f1}{0.225}{0.044}{3}{22.5}{0.225 \pm 0.044}{4.4}
\nlset{primitive-only/set0.3/drop/checked-terms-forward-f1}{0.504}{0.017}{3}{50.4}{0.504 \pm 0.017}{1.7}
\nlset{primitive-only/set0.3/drop/checked-terms-independence-f1}{0.298}{0.019}{3}{29.8}{0.298 \pm 0.019}{1.9}
\nlset{primitive-only/set0.3/drop/checked-terms-negation-f1}{0.124}{0.050}{3}{12.4}{0.124 \pm 0.050}{5.0}
\nlset{primitive-only/set0.3/drop/checked-terms-reverse-f1}{0.471}{0.014}{3}{47.1}{0.471 \pm 0.014}{1.4}
\nlset{primitive-only/set0.3/drop/checked-theses-acc}{0.876}{0.004}{3}{87.6}{0.876 \pm 0.004}{0.4}
\nlset{primitive-only/set0.3/drop/checked-theses-alternation-f1}{0.916}{0.012}{3}{91.6}{0.916 \pm 0.012}{1.2}
\nlset{primitive-only/set0.3/drop/checked-theses-cover-f1}{0.928}{0.016}{3}{92.8}{0.928 \pm 0.016}{1.6}
\nlset{primitive-only/set0.3/drop/checked-theses-equivalence-f1}{0.799}{0.037}{3}{79.9}{0.799 \pm 0.037}{3.7}
\nlset{primitive-only/set0.3/drop/checked-theses-forward-f1}{0.785}{0.049}{3}{78.5}{0.785 \pm 0.049}{4.9}
\nlset{primitive-only/set0.3/drop/checked-theses-independence-f1}{0.812}{0.036}{3}{81.2}{0.812 \pm 0.036}{3.6}
\nlset{primitive-only/set0.3/drop/checked-theses-negation-f1}{0.942}{0.013}{3}{94.2}{0.942 \pm 0.013}{1.3}
\nlset{primitive-only/set0.3/drop/checked-theses-reverse-f1}{0.943}{0.027}{3}{94.3}{0.943 \pm 0.027}{2.7}
\nlset{primitive-only/set0.3/drop/far-errors}{0.108}{0.009}{3}{10.8}{0.108 \pm 0.009}{0.9}
\nlset{primitive-only/set0.3/drop/fracas-all-acc}{0.737}{0.006}{3}{73.7}{0.737 \pm 0.006}{0.6}
\nlset{primitive-only/set0.3/drop/fracas-single-acc}{0.781}{0.005}{3}{78.1}{0.781 \pm 0.005}{0.5}
\nlset{primitive-only/set0.3/drop/lingnli-acc}{0.818}{0.001}{3}{81.8}{0.818 \pm 0.001}{0.1}
\nlset{primitive-only/set0.3/drop/med-acc}{0.743}{0.008}{3}{74.3}{0.743 \pm 0.008}{0.8}
\nlset{primitive-only/set0.3/drop/mnli-mm-acc}{0.865}{0.002}{3}{86.5}{0.865 \pm 0.002}{0.2}
\nlset{primitive-only/set0.3/drop/mnli-mm-eq-share}{0.220}{0.002}{3}{22.0}{0.220 \pm 0.002}{0.2}
\nlset{primitive-only/set0.3/drop/own-test-ece}{0.046}{0.001}{3}{4.6}{0.046 \pm 0.001}{0.1}
\nlset{primitive-only/set0.3/drop/philosophy-test-f1}{0.772}{0.001}{3}{77.2}{0.772 \pm 0.001}{0.1}
\nlset{primitive-only/set0.3/drop/philosophy-test-hard-f1}{0.677}{0.006}{3}{67.7}{0.677 \pm 0.006}{0.6}
\nlset{primitive-only/set0.3/drop/sicck-acc}{0.699}{0.005}{3}{69.9}{0.699 \pm 0.005}{0.5}
\nlset{primitive-only/set0.3/drop/sick-test-acc}{0.862}{0.003}{3}{86.2}{0.862 \pm 0.003}{0.3}
\nlset{primitive-only/set0.3/drop/sick7-alternation-f1}{0.772}{0.003}{3}{77.2}{0.772 \pm 0.003}{0.3}
\nlset{primitive-only/set0.3/drop/sick7-f1}{0.797}{0.005}{3}{79.7}{0.797 \pm 0.005}{0.5}
\nlset{primitive-only/set0.3/drop/sick7-far-errors}{0.084}{0.013}{3}{8.4}{0.084 \pm 0.013}{1.3}
\nlset{primitive-only/set0.3/drop/sick7-negation-f1}{0.954}{0.001}{3}{95.4}{0.954 \pm 0.001}{0.1}
\nlset{primitive-only/set0.3/drop/wanli-acc}{0.761}{0.002}{3}{76.1}{0.761 \pm 0.002}{0.2}
\nlset{primitive-only/set0.3/replace/agree-anli-test-acc}{0.779}{}{1}{77.9}{0.779}{}
\nlset{primitive-only/set0.3/replace/agree-anli-test-n}{1751}{}{1}{1751}{1751}{}
\nlset{primitive-only/set0.3/replace/agree-lingnli-dev-acc}{0.927}{}{1}{92.7}{0.927}{}
\nlset{primitive-only/set0.3/replace/agree-lingnli-dev-n}{4668}{}{1}{4668}{4668}{}
\nlset{primitive-only/set0.3/replace/agree-mnli-mismatched-acc}{0.934}{}{1}{93.4}{0.934}{}
\nlset{primitive-only/set0.3/replace/agree-mnli-mismatched-n}{6673}{}{1}{6673}{6673}{}
\nlset{primitive-only/set0.3/replace/agree-sick-acc}{0.858}{}{1}{85.8}{0.858}{}
\nlset{primitive-only/set0.3/replace/agree-sick-n}{4408}{}{1}{4408}{4408}{}
\nlset{primitive-only/set0.3/replace/agree-wanli-test-acc}{0.888}{}{1}{88.8}{0.888}{}
\nlset{primitive-only/set0.3/replace/agree-wanli-test-n}{3744}{}{1}{3744}{3744}{}
\nlset{primitive-only/set0.3/replace/all-anli-test-acc}{0.642}{}{1}{64.2}{0.642}{}
\nlset{primitive-only/set0.3/replace/all-anli-test-n}{2426}{}{1}{2426}{2426}{}
\nlset{primitive-only/set0.3/replace/all-lingnli-dev-acc}{0.747}{}{1}{74.7}{0.747}{}
\nlset{primitive-only/set0.3/replace/all-lingnli-dev-n}{6994}{}{1}{6994}{6994}{}
\nlset{primitive-only/set0.3/replace/all-mnli-mismatched-acc}{0.813}{}{1}{81.3}{0.813}{}
\nlset{primitive-only/set0.3/replace/all-mnli-mismatched-n}{8996}{}{1}{8996}{8996}{}
\nlset{primitive-only/set0.3/replace/all-sick-acc}{0.795}{}{1}{79.5}{0.795}{}
\nlset{primitive-only/set0.3/replace/all-sick-n}{4888}{}{1}{4888}{4888}{}
\nlset{primitive-only/set0.3/replace/all-wanli-test-acc}{0.753}{}{1}{75.3}{0.753}{}
\nlset{primitive-only/set0.3/replace/all-wanli-test-n}{4845}{}{1}{4845}{4845}{}
\nlset{primitive-only/set0.3/replace/anli-acc}{0.637}{}{1}{63.7}{0.637}{}
\nlset{primitive-only/set0.3/replace/checked-terms-acc}{0.336}{}{1}{33.6}{0.336}{}
\nlset{primitive-only/set0.3/replace/checked-terms-alternation-f1}{0.364}{}{1}{36.4}{0.364}{}
\nlset{primitive-only/set0.3/replace/checked-terms-cover-f1}{0.414}{}{1}{41.4}{0.414}{}
\nlset{primitive-only/set0.3/replace/checked-terms-equivalence-f1}{0.174}{}{1}{17.4}{0.174}{}
\nlset{primitive-only/set0.3/replace/checked-terms-forward-f1}{0.474}{}{1}{47.4}{0.474}{}
\nlset{primitive-only/set0.3/replace/checked-terms-independence-f1}{0.280}{}{1}{28.0}{0.280}{}
\nlset{primitive-only/set0.3/replace/checked-terms-negation-f1}{0.000}{}{1}{0.0}{0.000}{}
\nlset{primitive-only/set0.3/replace/checked-terms-reverse-f1}{0.541}{}{1}{54.1}{0.541}{}
\nlset{primitive-only/set0.3/replace/checked-theses-acc}{0.914}{}{1}{91.4}{0.914}{}
\nlset{primitive-only/set0.3/replace/checked-theses-alternation-f1}{0.952}{}{1}{95.2}{0.952}{}
\nlset{primitive-only/set0.3/replace/checked-theses-cover-f1}{0.974}{}{1}{97.4}{0.974}{}
\nlset{primitive-only/set0.3/replace/checked-theses-equivalence-f1}{0.865}{}{1}{86.5}{0.865}{}
\nlset{primitive-only/set0.3/replace/checked-theses-forward-f1}{0.842}{}{1}{84.2}{0.842}{}
\nlset{primitive-only/set0.3/replace/checked-theses-independence-f1}{0.818}{}{1}{81.8}{0.818}{}
\nlset{primitive-only/set0.3/replace/checked-theses-negation-f1}{1.000}{}{1}{100.0}{1.000}{}
\nlset{primitive-only/set0.3/replace/checked-theses-reverse-f1}{0.950}{}{1}{95.0}{0.950}{}
\nlset{primitive-only/set0.3/replace/far-errors}{0.096}{}{1}{9.6}{0.096}{}
\nlset{primitive-only/set0.3/replace/fracas-all-acc}{0.763}{}{1}{76.3}{0.763}{}
\nlset{primitive-only/set0.3/replace/fracas-single-acc}{0.803}{}{1}{80.3}{0.803}{}
\nlset{primitive-only/set0.3/replace/lingnli-acc}{0.744}{}{1}{74.4}{0.744}{}
\nlset{primitive-only/set0.3/replace/med-acc}{0.825}{}{1}{82.5}{0.825}{}
\nlset{primitive-only/set0.3/replace/mnli-mm-acc}{0.805}{}{1}{80.5}{0.805}{}
\nlset{primitive-only/set0.3/replace/mnli-mm-eq-share}{0.189}{}{1}{18.9}{0.189}{}
\nlset{primitive-only/set0.3/replace/own-test-ece}{0.039}{}{1}{3.9}{0.039}{}
\nlset{primitive-only/set0.3/replace/philosophy-test-f1}{0.790}{}{1}{79.0}{0.790}{}
\nlset{primitive-only/set0.3/replace/philosophy-test-hard-f1}{0.706}{}{1}{70.6}{0.706}{}
\nlset{primitive-only/set0.3/replace/sicck-acc}{0.694}{}{1}{69.4}{0.694}{}
\nlset{primitive-only/set0.3/replace/sick-test-acc}{0.808}{}{1}{80.8}{0.808}{}
\nlset{primitive-only/set0.3/replace/sick7-alternation-f1}{0.630}{}{1}{63.0}{0.630}{}
\nlset{primitive-only/set0.3/replace/sick7-f1}{0.766}{}{1}{76.6}{0.766}{}
\nlset{primitive-only/set0.3/replace/sick7-far-errors}{0.066}{}{1}{6.6}{0.066}{}
\nlset{primitive-only/set0.3/replace/sick7-negation-f1}{0.956}{}{1}{95.6}{0.956}{}
\nlset{primitive-only/set0.3/replace/wanli-acc}{0.749}{}{1}{74.9}{0.749}{}
\nlset{primitive-only/set0/crowd/agree-anli-test-acc}{0.731}{}{1}{73.1}{0.731}{}
\nlset{primitive-only/set0/crowd/agree-anli-test-n}{1751}{}{1}{1751}{1751}{}
\nlset{primitive-only/set0/crowd/agree-lingnli-dev-acc}{0.919}{}{1}{91.9}{0.919}{}
\nlset{primitive-only/set0/crowd/agree-lingnli-dev-n}{4668}{}{1}{4668}{4668}{}
\nlset{primitive-only/set0/crowd/agree-mnli-mismatched-acc}{0.938}{}{1}{93.8}{0.938}{}
\nlset{primitive-only/set0/crowd/agree-mnli-mismatched-n}{6673}{}{1}{6673}{6673}{}
\nlset{primitive-only/set0/crowd/agree-sick-acc}{0.899}{}{1}{89.9}{0.899}{}
\nlset{primitive-only/set0/crowd/agree-sick-n}{4408}{}{1}{4408}{4408}{}
\nlset{primitive-only/set0/crowd/agree-wanli-test-acc}{0.825}{}{1}{82.5}{0.825}{}
\nlset{primitive-only/set0/crowd/agree-wanli-test-n}{3744}{}{1}{3744}{3744}{}
\nlset{primitive-only/set0/crowd/all-anli-test-acc}{0.690}{}{1}{69.0}{0.690}{}
\nlset{primitive-only/set0/crowd/all-anli-test-n}{2426}{}{1}{2426}{2426}{}
\nlset{primitive-only/set0/crowd/all-lingnli-dev-acc}{0.888}{}{1}{88.8}{0.888}{}
\nlset{primitive-only/set0/crowd/all-lingnli-dev-n}{6994}{}{1}{6994}{6994}{}
\nlset{primitive-only/set0/crowd/all-mnli-mismatched-acc}{0.910}{}{1}{91.0}{0.910}{}
\nlset{primitive-only/set0/crowd/all-mnli-mismatched-n}{8996}{}{1}{8996}{8996}{}
\nlset{primitive-only/set0/crowd/all-sick-acc}{0.881}{}{1}{88.1}{0.881}{}
\nlset{primitive-only/set0/crowd/all-sick-n}{4888}{}{1}{4888}{4888}{}
\nlset{primitive-only/set0/crowd/all-wanli-test-acc}{0.766}{}{1}{76.6}{0.766}{}
\nlset{primitive-only/set0/crowd/all-wanli-test-n}{4845}{}{1}{4845}{4845}{}
\nlset{primitive-only/set0/crowd/anli-acc}{0.676}{}{1}{67.6}{0.676}{}
\nlset{primitive-only/set0/crowd/checked-terms-acc}{0.321}{}{1}{32.1}{0.321}{}
\nlset{primitive-only/set0/crowd/checked-terms-alternation-f1}{0.391}{}{1}{39.1}{0.391}{}
\nlset{primitive-only/set0/crowd/checked-terms-cover-f1}{0.250}{}{1}{25.0}{0.250}{}
\nlset{primitive-only/set0/crowd/checked-terms-equivalence-f1}{0.207}{}{1}{20.7}{0.207}{}
\nlset{primitive-only/set0/crowd/checked-terms-forward-f1}{0.432}{}{1}{43.2}{0.432}{}
\nlset{primitive-only/set0/crowd/checked-terms-independence-f1}{0.286}{}{1}{28.6}{0.286}{}
\nlset{primitive-only/set0/crowd/checked-terms-negation-f1}{0.095}{}{1}{9.5}{0.095}{}
\nlset{primitive-only/set0/crowd/checked-terms-reverse-f1}{0.500}{}{1}{50.0}{0.500}{}
\nlset{primitive-only/set0/crowd/checked-theses-acc}{0.764}{}{1}{76.4}{0.764}{}
\nlset{primitive-only/set0/crowd/checked-theses-alternation-f1}{0.760}{}{1}{76.0}{0.760}{}
\nlset{primitive-only/set0/crowd/checked-theses-cover-f1}{0.857}{}{1}{85.7}{0.857}{}
\nlset{primitive-only/set0/crowd/checked-theses-equivalence-f1}{0.708}{}{1}{70.8}{0.708}{}
\nlset{primitive-only/set0/crowd/checked-theses-forward-f1}{0.600}{}{1}{60.0}{0.600}{}
\nlset{primitive-only/set0/crowd/checked-theses-independence-f1}{0.714}{}{1}{71.4}{0.714}{}
\nlset{primitive-only/set0/crowd/checked-theses-negation-f1}{0.842}{}{1}{84.2}{0.842}{}
\nlset{primitive-only/set0/crowd/checked-theses-reverse-f1}{0.865}{}{1}{86.5}{0.865}{}
\nlset{primitive-only/set0/crowd/far-errors}{0.125}{}{1}{12.5}{0.125}{}
\nlset{primitive-only/set0/crowd/fracas-all-acc}{0.731}{}{1}{73.1}{0.731}{}
\nlset{primitive-only/set0/crowd/fracas-single-acc}{0.770}{}{1}{77.0}{0.770}{}
\nlset{primitive-only/set0/crowd/lingnli-acc}{0.885}{}{1}{88.5}{0.885}{}
\nlset{primitive-only/set0/crowd/med-acc}{0.713}{}{1}{71.3}{0.713}{}
\nlset{primitive-only/set0/crowd/mnli-mm-acc}{0.904}{}{1}{90.4}{0.904}{}
\nlset{primitive-only/set0/crowd/mnli-mm-eq-share}{0.505}{}{1}{50.5}{0.505}{}
\nlset{primitive-only/set0/crowd/own-test-ece}{0.055}{}{1}{5.5}{0.055}{}
\nlset{primitive-only/set0/crowd/philosophy-test-f1}{0.680}{}{1}{68.0}{0.680}{}
\nlset{primitive-only/set0/crowd/philosophy-test-hard-f1}{0.561}{}{1}{56.1}{0.561}{}
\nlset{primitive-only/set0/crowd/sicck-acc}{0.632}{}{1}{63.2}{0.632}{}
\nlset{primitive-only/set0/crowd/sick-test-acc}{0.846}{}{1}{84.6}{0.846}{}
\nlset{primitive-only/set0/crowd/sick7-alternation-f1}{0.648}{}{1}{64.8}{0.648}{}
\nlset{primitive-only/set0/crowd/sick7-f1}{0.763}{}{1}{76.3}{0.763}{}
\nlset{primitive-only/set0/crowd/sick7-far-errors}{0.075}{}{1}{7.5}{0.075}{}
\nlset{primitive-only/set0/crowd/sick7-negation-f1}{0.930}{}{1}{93.0}{0.930}{}
\nlset{primitive-only/set0/crowd/wanli-acc}{0.763}{}{1}{76.3}{0.763}{}
\nlset{primitive-only/set0/drop/agree-anli-test-acc}{0.778}{0.001}{3}{77.8}{0.778 \pm 0.001}{0.1}
\nlset{primitive-only/set0/drop/agree-anli-test-n}{1751}{0.000}{3}{1751}{1751 \pm 0.000}{}
\nlset{primitive-only/set0/drop/agree-lingnli-dev-acc}{0.942}{0.002}{3}{94.2}{0.942 \pm 0.002}{0.2}
\nlset{primitive-only/set0/drop/agree-lingnli-dev-n}{4668}{0.000}{3}{4668}{4668 \pm 0.000}{}
\nlset{primitive-only/set0/drop/agree-mnli-mismatched-acc}{0.954}{0.002}{3}{95.4}{0.954 \pm 0.002}{0.2}
\nlset{primitive-only/set0/drop/agree-mnli-mismatched-n}{6673}{0.000}{3}{6673}{6673 \pm 0.000}{}
\nlset{primitive-only/set0/drop/agree-sick-acc}{0.907}{0.005}{3}{90.7}{0.907 \pm 0.005}{0.5}
\nlset{primitive-only/set0/drop/agree-sick-n}{4408}{0.000}{3}{4408}{4408 \pm 0.000}{}
\nlset{primitive-only/set0/drop/agree-wanli-test-acc}{0.891}{0.001}{3}{89.1}{0.891 \pm 0.001}{0.1}
\nlset{primitive-only/set0/drop/agree-wanli-test-n}{3744}{0.000}{3}{3744}{3744 \pm 0.000}{}
\nlset{primitive-only/set0/drop/all-anli-test-acc}{0.665}{0.002}{3}{66.5}{0.665 \pm 0.002}{0.2}
\nlset{primitive-only/set0/drop/all-anli-test-n}{2426}{0.000}{3}{2426}{2426 \pm 0.000}{}
\nlset{primitive-only/set0/drop/all-lingnli-dev-acc}{0.822}{0.004}{3}{82.2}{0.822 \pm 0.004}{0.4}
\nlset{primitive-only/set0/drop/all-lingnli-dev-n}{6994}{0.000}{3}{6994}{6994 \pm 0.000}{}
\nlset{primitive-only/set0/drop/all-mnli-mismatched-acc}{0.879}{0.001}{3}{87.9}{0.879 \pm 0.001}{0.1}
\nlset{primitive-only/set0/drop/all-mnli-mismatched-n}{8996}{0.000}{3}{8996}{8996 \pm 0.000}{}
\nlset{primitive-only/set0/drop/all-sick-acc}{0.874}{0.008}{3}{87.4}{0.874 \pm 0.008}{0.8}
\nlset{primitive-only/set0/drop/all-sick-n}{4888}{0.000}{3}{4888}{4888 \pm 0.000}{}
\nlset{primitive-only/set0/drop/all-wanli-test-acc}{0.767}{0.002}{3}{76.7}{0.767 \pm 0.002}{0.2}
\nlset{primitive-only/set0/drop/all-wanli-test-n}{4845}{0.000}{3}{4845}{4845 \pm 0.000}{}
\nlset{primitive-only/set0/drop/anli-acc}{0.657}{0.003}{3}{65.7}{0.657 \pm 0.003}{0.3}
\nlset{primitive-only/set0/drop/checked-terms-acc}{0.305}{0.022}{3}{30.5}{0.305 \pm 0.022}{2.2}
\nlset{primitive-only/set0/drop/checked-terms-alternation-f1}{0.347}{0.038}{3}{34.7}{0.347 \pm 0.038}{3.8}
\nlset{primitive-only/set0/drop/checked-terms-cover-f1}{0.315}{0.072}{3}{31.5}{0.315 \pm 0.072}{7.2}
\nlset{primitive-only/set0/drop/checked-terms-equivalence-f1}{0.203}{0.056}{3}{20.3}{0.203 \pm 0.056}{5.6}
\nlset{primitive-only/set0/drop/checked-terms-forward-f1}{0.449}{0.014}{3}{44.9}{0.449 \pm 0.014}{1.4}
\nlset{primitive-only/set0/drop/checked-terms-independence-f1}{0.251}{0.027}{3}{25.1}{0.251 \pm 0.027}{2.7}
\nlset{primitive-only/set0/drop/checked-terms-negation-f1}{0.095}{0.000}{3}{9.5}{0.095 \pm 0.000}{0.0}
\nlset{primitive-only/set0/drop/checked-terms-reverse-f1}{0.478}{0.096}{3}{47.8}{0.478 \pm 0.096}{9.6}
\nlset{primitive-only/set0/drop/checked-theses-acc}{0.862}{0.011}{3}{86.2}{0.862 \pm 0.011}{1.1}
\nlset{primitive-only/set0/drop/checked-theses-alternation-f1}{0.871}{0.023}{3}{87.1}{0.871 \pm 0.023}{2.3}
\nlset{primitive-only/set0/drop/checked-theses-cover-f1}{0.947}{0.000}{3}{94.7}{0.947 \pm 0.000}{0.0}
\nlset{primitive-only/set0/drop/checked-theses-equivalence-f1}{0.816}{0.011}{3}{81.6}{0.816 \pm 0.011}{1.1}
\nlset{primitive-only/set0/drop/checked-theses-forward-f1}{0.731}{0.067}{3}{73.1}{0.731 \pm 0.067}{6.7}
\nlset{primitive-only/set0/drop/checked-theses-independence-f1}{0.818}{0.019}{3}{81.8}{0.818 \pm 0.019}{1.9}
\nlset{primitive-only/set0/drop/checked-theses-negation-f1}{0.899}{0.049}{3}{89.9}{0.899 \pm 0.049}{4.9}
\nlset{primitive-only/set0/drop/checked-theses-reverse-f1}{0.940}{0.041}{3}{94.0}{0.940 \pm 0.041}{4.1}
\nlset{primitive-only/set0/drop/far-errors}{0.112}{0.003}{3}{11.2}{0.112 \pm 0.003}{0.3}
\nlset{primitive-only/set0/drop/fracas-all-acc}{0.748}{0.005}{3}{74.8}{0.748 \pm 0.005}{0.5}
\nlset{primitive-only/set0/drop/fracas-single-acc}{0.791}{0.006}{3}{79.1}{0.791 \pm 0.006}{0.6}
\nlset{primitive-only/set0/drop/lingnli-acc}{0.819}{0.003}{3}{81.9}{0.819 \pm 0.003}{0.3}
\nlset{primitive-only/set0/drop/med-acc}{0.725}{0.020}{3}{72.5}{0.725 \pm 0.020}{2.0}
\nlset{primitive-only/set0/drop/mnli-mm-acc}{0.869}{0.001}{3}{86.9}{0.869 \pm 0.001}{0.1}
\nlset{primitive-only/set0/drop/mnli-mm-eq-share}{0.355}{0.028}{3}{35.5}{0.355 \pm 0.028}{2.8}
\nlset{primitive-only/set0/drop/own-test-ece}{0.043}{0.003}{3}{4.3}{0.043 \pm 0.003}{0.3}
\nlset{primitive-only/set0/drop/philosophy-test-f1}{0.766}{0.007}{3}{76.6}{0.766 \pm 0.007}{0.7}
\nlset{primitive-only/set0/drop/philosophy-test-hard-f1}{0.655}{0.008}{3}{65.5}{0.655 \pm 0.008}{0.8}
\nlset{primitive-only/set0/drop/sicck-acc}{0.692}{0.013}{3}{69.2}{0.692 \pm 0.013}{1.3}
\nlset{primitive-only/set0/drop/sick-test-acc}{0.857}{0.006}{3}{85.7}{0.857 \pm 0.006}{0.6}
\nlset{primitive-only/set0/drop/sick7-alternation-f1}{0.752}{0.006}{3}{75.2}{0.752 \pm 0.006}{0.6}
\nlset{primitive-only/set0/drop/sick7-f1}{0.786}{0.005}{3}{78.6}{0.786 \pm 0.005}{0.5}
\nlset{primitive-only/set0/drop/sick7-far-errors}{0.083}{0.013}{3}{8.3}{0.083 \pm 0.013}{1.3}
\nlset{primitive-only/set0/drop/sick7-negation-f1}{0.943}{0.001}{3}{94.3}{0.943 \pm 0.001}{0.1}
\nlset{primitive-only/set0/drop/wanli-acc}{0.765}{0.002}{3}{76.5}{0.765 \pm 0.002}{0.2}
\nlset{primitive-only/set0/replace/agree-anli-test-acc}{0.793}{}{1}{79.3}{0.793}{}
\nlset{primitive-only/set0/replace/agree-anli-test-n}{1751}{}{1}{1751}{1751}{}
\nlset{primitive-only/set0/replace/agree-lingnli-dev-acc}{0.924}{}{1}{92.4}{0.924}{}
\nlset{primitive-only/set0/replace/agree-lingnli-dev-n}{4668}{}{1}{4668}{4668}{}
\nlset{primitive-only/set0/replace/agree-mnli-mismatched-acc}{0.936}{}{1}{93.6}{0.936}{}
\nlset{primitive-only/set0/replace/agree-mnli-mismatched-n}{6673}{}{1}{6673}{6673}{}
\nlset{primitive-only/set0/replace/agree-sick-acc}{0.868}{}{1}{86.8}{0.868}{}
\nlset{primitive-only/set0/replace/agree-sick-n}{4408}{}{1}{4408}{4408}{}
\nlset{primitive-only/set0/replace/agree-wanli-test-acc}{0.895}{}{1}{89.5}{0.895}{}
\nlset{primitive-only/set0/replace/agree-wanli-test-n}{3744}{}{1}{3744}{3744}{}
\nlset{primitive-only/set0/replace/all-anli-test-acc}{0.640}{}{1}{64.0}{0.640}{}
\nlset{primitive-only/set0/replace/all-anli-test-n}{2426}{}{1}{2426}{2426}{}
\nlset{primitive-only/set0/replace/all-lingnli-dev-acc}{0.736}{}{1}{73.6}{0.736}{}
\nlset{primitive-only/set0/replace/all-lingnli-dev-n}{6994}{}{1}{6994}{6994}{}
\nlset{primitive-only/set0/replace/all-mnli-mismatched-acc}{0.807}{}{1}{80.7}{0.807}{}
\nlset{primitive-only/set0/replace/all-mnli-mismatched-n}{8996}{}{1}{8996}{8996}{}
\nlset{primitive-only/set0/replace/all-sick-acc}{0.805}{}{1}{80.5}{0.805}{}
\nlset{primitive-only/set0/replace/all-sick-n}{4888}{}{1}{4888}{4888}{}
\nlset{primitive-only/set0/replace/all-wanli-test-acc}{0.753}{}{1}{75.3}{0.753}{}
\nlset{primitive-only/set0/replace/all-wanli-test-n}{4845}{}{1}{4845}{4845}{}
\nlset{primitive-only/set0/replace/anli-acc}{0.631}{}{1}{63.1}{0.631}{}
\nlset{primitive-only/set0/replace/checked-terms-acc}{0.350}{}{1}{35.0}{0.350}{}
\nlset{primitive-only/set0/replace/checked-terms-alternation-f1}{0.364}{}{1}{36.4}{0.364}{}
\nlset{primitive-only/set0/replace/checked-terms-cover-f1}{0.385}{}{1}{38.5}{0.385}{}
\nlset{primitive-only/set0/replace/checked-terms-equivalence-f1}{0.182}{}{1}{18.2}{0.182}{}
\nlset{primitive-only/set0/replace/checked-terms-forward-f1}{0.526}{}{1}{52.6}{0.526}{}
\nlset{primitive-only/set0/replace/checked-terms-independence-f1}{0.318}{}{1}{31.8}{0.318}{}
\nlset{primitive-only/set0/replace/checked-terms-negation-f1}{0.000}{}{1}{0.0}{0.000}{}
\nlset{primitive-only/set0/replace/checked-terms-reverse-f1}{0.529}{}{1}{52.9}{0.529}{}
\nlset{primitive-only/set0/replace/checked-theses-acc}{0.850}{}{1}{85.0}{0.850}{}
\nlset{primitive-only/set0/replace/checked-theses-alternation-f1}{0.864}{}{1}{86.4}{0.864}{}
\nlset{primitive-only/set0/replace/checked-theses-cover-f1}{0.919}{}{1}{91.9}{0.919}{}
\nlset{primitive-only/set0/replace/checked-theses-equivalence-f1}{0.811}{}{1}{81.1}{0.811}{}
\nlset{primitive-only/set0/replace/checked-theses-forward-f1}{0.757}{}{1}{75.7}{0.757}{}
\nlset{primitive-only/set0/replace/checked-theses-independence-f1}{0.766}{}{1}{76.6}{0.766}{}
\nlset{primitive-only/set0/replace/checked-theses-negation-f1}{0.895}{}{1}{89.5}{0.895}{}
\nlset{primitive-only/set0/replace/checked-theses-reverse-f1}{0.950}{}{1}{95.0}{0.950}{}
\nlset{primitive-only/set0/replace/far-errors}{0.093}{}{1}{9.3}{0.093}{}
\nlset{primitive-only/set0/replace/fracas-all-acc}{0.746}{}{1}{74.6}{0.746}{}
\nlset{primitive-only/set0/replace/fracas-single-acc}{0.787}{}{1}{78.7}{0.787}{}
\nlset{primitive-only/set0/replace/lingnli-acc}{0.733}{}{1}{73.3}{0.733}{}
\nlset{primitive-only/set0/replace/med-acc}{0.816}{}{1}{81.6}{0.816}{}
\nlset{primitive-only/set0/replace/mnli-mm-acc}{0.797}{}{1}{79.7}{0.797}{}
\nlset{primitive-only/set0/replace/mnli-mm-eq-share}{0.209}{}{1}{20.9}{0.209}{}
\nlset{primitive-only/set0/replace/own-test-ece}{0.043}{}{1}{4.3}{0.043}{}
\nlset{primitive-only/set0/replace/philosophy-test-f1}{0.761}{}{1}{76.1}{0.761}{}
\nlset{primitive-only/set0/replace/philosophy-test-hard-f1}{0.654}{}{1}{65.4}{0.654}{}
\nlset{primitive-only/set0/replace/sicck-acc}{0.653}{}{1}{65.3}{0.653}{}
\nlset{primitive-only/set0/replace/sick-test-acc}{0.814}{}{1}{81.4}{0.814}{}
\nlset{primitive-only/set0/replace/sick7-alternation-f1}{0.650}{}{1}{65.0}{0.650}{}
\nlset{primitive-only/set0/replace/sick7-f1}{0.762}{}{1}{76.2}{0.762}{}
\nlset{primitive-only/set0/replace/sick7-far-errors}{0.059}{}{1}{5.9}{0.059}{}
\nlset{primitive-only/set0/replace/sick7-negation-f1}{0.949}{}{1}{94.9}{0.949}{}
\nlset{primitive-only/set0/replace/wanli-acc}{0.749}{}{1}{74.9}{0.749}{}
\nlset{primitive-only/set1/crowd/agree-anli-test-acc}{0.736}{}{1}{73.6}{0.736}{}
\nlset{primitive-only/set1/crowd/agree-anli-test-n}{1751}{}{1}{1751}{1751}{}
\nlset{primitive-only/set1/crowd/agree-lingnli-dev-acc}{0.920}{}{1}{92.0}{0.920}{}
\nlset{primitive-only/set1/crowd/agree-lingnli-dev-n}{4668}{}{1}{4668}{4668}{}
\nlset{primitive-only/set1/crowd/agree-mnli-mismatched-acc}{0.938}{}{1}{93.8}{0.938}{}
\nlset{primitive-only/set1/crowd/agree-mnli-mismatched-n}{6673}{}{1}{6673}{6673}{}
\nlset{primitive-only/set1/crowd/agree-sick-acc}{0.897}{}{1}{89.7}{0.897}{}
\nlset{primitive-only/set1/crowd/agree-sick-n}{4408}{}{1}{4408}{4408}{}
\nlset{primitive-only/set1/crowd/agree-wanli-test-acc}{0.817}{}{1}{81.7}{0.817}{}
\nlset{primitive-only/set1/crowd/agree-wanli-test-n}{3744}{}{1}{3744}{3744}{}
\nlset{primitive-only/set1/crowd/all-anli-test-acc}{0.687}{}{1}{68.7}{0.687}{}
\nlset{primitive-only/set1/crowd/all-anli-test-n}{2426}{}{1}{2426}{2426}{}
\nlset{primitive-only/set1/crowd/all-lingnli-dev-acc}{0.885}{}{1}{88.5}{0.885}{}
\nlset{primitive-only/set1/crowd/all-lingnli-dev-n}{6994}{}{1}{6994}{6994}{}
\nlset{primitive-only/set1/crowd/all-mnli-mismatched-acc}{0.908}{}{1}{90.8}{0.908}{}
\nlset{primitive-only/set1/crowd/all-mnli-mismatched-n}{8996}{}{1}{8996}{8996}{}
\nlset{primitive-only/set1/crowd/all-sick-acc}{0.877}{}{1}{87.7}{0.877}{}
\nlset{primitive-only/set1/crowd/all-sick-n}{4888}{}{1}{4888}{4888}{}
\nlset{primitive-only/set1/crowd/all-wanli-test-acc}{0.755}{}{1}{75.5}{0.755}{}
\nlset{primitive-only/set1/crowd/all-wanli-test-n}{4845}{}{1}{4845}{4845}{}
\nlset{primitive-only/set1/crowd/anli-acc}{0.668}{}{1}{66.8}{0.668}{}
\nlset{primitive-only/set1/crowd/checked-terms-acc}{0.307}{}{1}{30.7}{0.307}{}
\nlset{primitive-only/set1/crowd/checked-terms-alternation-f1}{0.308}{}{1}{30.8}{0.308}{}
\nlset{primitive-only/set1/crowd/checked-terms-cover-f1}{0.000}{}{1}{0.0}{0.000}{}
\nlset{primitive-only/set1/crowd/checked-terms-equivalence-f1}{0.348}{}{1}{34.8}{0.348}{}
\nlset{primitive-only/set1/crowd/checked-terms-forward-f1}{0.486}{}{1}{48.6}{0.486}{}
\nlset{primitive-only/set1/crowd/checked-terms-independence-f1}{0.283}{}{1}{28.3}{0.283}{}
\nlset{primitive-only/set1/crowd/checked-terms-negation-f1}{0.000}{}{1}{0.0}{0.000}{}
\nlset{primitive-only/set1/crowd/checked-terms-reverse-f1}{0.529}{}{1}{52.9}{0.529}{}
\nlset{primitive-only/set1/crowd/checked-theses-acc}{0.850}{}{1}{85.0}{0.850}{}
\nlset{primitive-only/set1/crowd/checked-theses-alternation-f1}{0.870}{}{1}{87.0}{0.870}{}
\nlset{primitive-only/set1/crowd/checked-theses-cover-f1}{0.919}{}{1}{91.9}{0.919}{}
\nlset{primitive-only/set1/crowd/checked-theses-equivalence-f1}{0.765}{}{1}{76.5}{0.765}{}
\nlset{primitive-only/set1/crowd/checked-theses-forward-f1}{0.757}{}{1}{75.7}{0.757}{}
\nlset{primitive-only/set1/crowd/checked-theses-independence-f1}{0.837}{}{1}{83.7}{0.837}{}
\nlset{primitive-only/set1/crowd/checked-theses-negation-f1}{0.950}{}{1}{95.0}{0.950}{}
\nlset{primitive-only/set1/crowd/checked-theses-reverse-f1}{0.837}{}{1}{83.7}{0.837}{}
\nlset{primitive-only/set1/crowd/far-errors}{0.093}{}{1}{9.3}{0.093}{}
\nlset{primitive-only/set1/crowd/fracas-all-acc}{0.716}{}{1}{71.6}{0.716}{}
\nlset{primitive-only/set1/crowd/fracas-single-acc}{0.770}{}{1}{77.0}{0.770}{}
\nlset{primitive-only/set1/crowd/lingnli-acc}{0.882}{}{1}{88.2}{0.882}{}
\nlset{primitive-only/set1/crowd/med-acc}{0.728}{}{1}{72.8}{0.728}{}
\nlset{primitive-only/set1/crowd/mnli-mm-acc}{0.901}{}{1}{90.1}{0.901}{}
\nlset{primitive-only/set1/crowd/mnli-mm-eq-share}{0.218}{}{1}{21.8}{0.218}{}
\nlset{primitive-only/set1/crowd/own-test-ece}{0.038}{}{1}{3.8}{0.038}{}
\nlset{primitive-only/set1/crowd/philosophy-test-f1}{0.721}{}{1}{72.1}{0.721}{}
\nlset{primitive-only/set1/crowd/philosophy-test-hard-f1}{0.627}{}{1}{62.7}{0.627}{}
\nlset{primitive-only/set1/crowd/sicck-acc}{0.640}{}{1}{64.0}{0.640}{}
\nlset{primitive-only/set1/crowd/sick-test-acc}{0.850}{}{1}{85.0}{0.850}{}
\nlset{primitive-only/set1/crowd/sick7-alternation-f1}{0.700}{}{1}{70.0}{0.700}{}
\nlset{primitive-only/set1/crowd/sick7-f1}{0.787}{}{1}{78.7}{0.787}{}
\nlset{primitive-only/set1/crowd/sick7-far-errors}{0.071}{}{1}{7.1}{0.071}{}
\nlset{primitive-only/set1/crowd/sick7-negation-f1}{0.948}{}{1}{94.8}{0.948}{}
\nlset{primitive-only/set1/crowd/wanli-acc}{0.751}{}{1}{75.1}{0.751}{}
\nlset{primitive-only/set1/drop/agree-anli-test-acc}{0.765}{}{1}{76.5}{0.765}{}
\nlset{primitive-only/set1/drop/agree-anli-test-n}{1751}{}{1}{1751}{1751}{}
\nlset{primitive-only/set1/drop/agree-lingnli-dev-acc}{0.940}{}{1}{94.0}{0.940}{}
\nlset{primitive-only/set1/drop/agree-lingnli-dev-n}{4668}{}{1}{4668}{4668}{}
\nlset{primitive-only/set1/drop/agree-mnli-mismatched-acc}{0.954}{}{1}{95.4}{0.954}{}
\nlset{primitive-only/set1/drop/agree-mnli-mismatched-n}{6673}{}{1}{6673}{6673}{}
\nlset{primitive-only/set1/drop/agree-sick-acc}{0.905}{}{1}{90.5}{0.905}{}
\nlset{primitive-only/set1/drop/agree-sick-n}{4408}{}{1}{4408}{4408}{}
\nlset{primitive-only/set1/drop/agree-wanli-test-acc}{0.879}{}{1}{87.9}{0.879}{}
\nlset{primitive-only/set1/drop/agree-wanli-test-n}{3744}{}{1}{3744}{3744}{}
\nlset{primitive-only/set1/drop/all-anli-test-acc}{0.655}{}{1}{65.5}{0.655}{}
\nlset{primitive-only/set1/drop/all-anli-test-n}{2426}{}{1}{2426}{2426}{}
\nlset{primitive-only/set1/drop/all-lingnli-dev-acc}{0.826}{}{1}{82.6}{0.826}{}
\nlset{primitive-only/set1/drop/all-lingnli-dev-n}{6994}{}{1}{6994}{6994}{}
\nlset{primitive-only/set1/drop/all-mnli-mismatched-acc}{0.882}{}{1}{88.2}{0.882}{}
\nlset{primitive-only/set1/drop/all-mnli-mismatched-n}{8996}{}{1}{8996}{8996}{}
\nlset{primitive-only/set1/drop/all-sick-acc}{0.866}{}{1}{86.6}{0.866}{}
\nlset{primitive-only/set1/drop/all-sick-n}{4888}{}{1}{4888}{4888}{}
\nlset{primitive-only/set1/drop/all-wanli-test-acc}{0.760}{}{1}{76.0}{0.760}{}
\nlset{primitive-only/set1/drop/all-wanli-test-n}{4845}{}{1}{4845}{4845}{}
\nlset{primitive-only/set1/drop/anli-acc}{0.644}{}{1}{64.4}{0.644}{}
\nlset{primitive-only/set1/drop/checked-terms-acc}{0.314}{}{1}{31.4}{0.314}{}
\nlset{primitive-only/set1/drop/checked-terms-alternation-f1}{0.400}{}{1}{40.0}{0.400}{}
\nlset{primitive-only/set1/drop/checked-terms-cover-f1}{0.370}{}{1}{37.0}{0.370}{}
\nlset{primitive-only/set1/drop/checked-terms-equivalence-f1}{0.000}{}{1}{0.0}{0.000}{}
\nlset{primitive-only/set1/drop/checked-terms-forward-f1}{0.514}{}{1}{51.4}{0.514}{}
\nlset{primitive-only/set1/drop/checked-terms-independence-f1}{0.263}{}{1}{26.3}{0.263}{}
\nlset{primitive-only/set1/drop/checked-terms-negation-f1}{0.000}{}{1}{0.0}{0.000}{}
\nlset{primitive-only/set1/drop/checked-terms-reverse-f1}{0.500}{}{1}{50.0}{0.500}{}
\nlset{primitive-only/set1/drop/checked-theses-acc}{0.857}{}{1}{85.7}{0.857}{}
\nlset{primitive-only/set1/drop/checked-theses-alternation-f1}{0.909}{}{1}{90.9}{0.909}{}
\nlset{primitive-only/set1/drop/checked-theses-cover-f1}{0.919}{}{1}{91.9}{0.919}{}
\nlset{primitive-only/set1/drop/checked-theses-equivalence-f1}{0.727}{}{1}{72.7}{0.727}{}
\nlset{primitive-only/set1/drop/checked-theses-forward-f1}{0.789}{}{1}{78.9}{0.789}{}
\nlset{primitive-only/set1/drop/checked-theses-independence-f1}{0.837}{}{1}{83.7}{0.837}{}
\nlset{primitive-only/set1/drop/checked-theses-negation-f1}{0.927}{}{1}{92.7}{0.927}{}
\nlset{primitive-only/set1/drop/checked-theses-reverse-f1}{0.864}{}{1}{86.4}{0.864}{}
\nlset{primitive-only/set1/drop/far-errors}{0.109}{}{1}{10.9}{0.109}{}
\nlset{primitive-only/set1/drop/fracas-all-acc}{0.740}{}{1}{74.0}{0.740}{}
\nlset{primitive-only/set1/drop/fracas-single-acc}{0.776}{}{1}{77.6}{0.776}{}
\nlset{primitive-only/set1/drop/lingnli-acc}{0.823}{}{1}{82.3}{0.823}{}
\nlset{primitive-only/set1/drop/med-acc}{0.741}{}{1}{74.1}{0.741}{}
\nlset{primitive-only/set1/drop/mnli-mm-acc}{0.873}{}{1}{87.3}{0.873}{}
\nlset{primitive-only/set1/drop/mnli-mm-eq-share}{0.226}{}{1}{22.6}{0.226}{}
\nlset{primitive-only/set1/drop/own-test-ece}{0.043}{}{1}{4.3}{0.043}{}
\nlset{primitive-only/set1/drop/philosophy-test-f1}{0.776}{}{1}{77.6}{0.776}{}
\nlset{primitive-only/set1/drop/philosophy-test-hard-f1}{0.682}{}{1}{68.2}{0.682}{}
\nlset{primitive-only/set1/drop/sicck-acc}{0.689}{}{1}{68.9}{0.689}{}
\nlset{primitive-only/set1/drop/sick-test-acc}{0.857}{}{1}{85.7}{0.857}{}
\nlset{primitive-only/set1/drop/sick7-alternation-f1}{0.764}{}{1}{76.4}{0.764}{}
\nlset{primitive-only/set1/drop/sick7-f1}{0.788}{}{1}{78.8}{0.788}{}
\nlset{primitive-only/set1/drop/sick7-far-errors}{0.097}{}{1}{9.7}{0.097}{}
\nlset{primitive-only/set1/drop/sick7-negation-f1}{0.955}{}{1}{95.5}{0.955}{}
\nlset{primitive-only/set1/drop/wanli-acc}{0.757}{}{1}{75.7}{0.757}{}
\nlset{primitive-only/set1/replace/agree-anli-test-acc}{0.798}{}{1}{79.8}{0.798}{}
\nlset{primitive-only/set1/replace/agree-anli-test-n}{1751}{}{1}{1751}{1751}{}
\nlset{primitive-only/set1/replace/agree-lingnli-dev-acc}{0.929}{}{1}{92.9}{0.929}{}
\nlset{primitive-only/set1/replace/agree-lingnli-dev-n}{4668}{}{1}{4668}{4668}{}
\nlset{primitive-only/set1/replace/agree-mnli-mismatched-acc}{0.944}{}{1}{94.4}{0.944}{}
\nlset{primitive-only/set1/replace/agree-mnli-mismatched-n}{6673}{}{1}{6673}{6673}{}
\nlset{primitive-only/set1/replace/agree-sick-acc}{0.880}{}{1}{88.0}{0.880}{}
\nlset{primitive-only/set1/replace/agree-sick-n}{4408}{}{1}{4408}{4408}{}
\nlset{primitive-only/set1/replace/agree-wanli-test-acc}{0.892}{}{1}{89.2}{0.892}{}
\nlset{primitive-only/set1/replace/agree-wanli-test-n}{3744}{}{1}{3744}{3744}{}
\nlset{primitive-only/set1/replace/all-anli-test-acc}{0.653}{}{1}{65.3}{0.653}{}
\nlset{primitive-only/set1/replace/all-anli-test-n}{2426}{}{1}{2426}{2426}{}
\nlset{primitive-only/set1/replace/all-lingnli-dev-acc}{0.752}{}{1}{75.2}{0.752}{}
\nlset{primitive-only/set1/replace/all-lingnli-dev-n}{6994}{}{1}{6994}{6994}{}
\nlset{primitive-only/set1/replace/all-mnli-mismatched-acc}{0.822}{}{1}{82.2}{0.822}{}
\nlset{primitive-only/set1/replace/all-mnli-mismatched-n}{8996}{}{1}{8996}{8996}{}
\nlset{primitive-only/set1/replace/all-sick-acc}{0.819}{}{1}{81.9}{0.819}{}
\nlset{primitive-only/set1/replace/all-sick-n}{4888}{}{1}{4888}{4888}{}
\nlset{primitive-only/set1/replace/all-wanli-test-acc}{0.754}{}{1}{75.4}{0.754}{}
\nlset{primitive-only/set1/replace/all-wanli-test-n}{4845}{}{1}{4845}{4845}{}
\nlset{primitive-only/set1/replace/anli-acc}{0.647}{}{1}{64.7}{0.647}{}
\nlset{primitive-only/set1/replace/checked-terms-acc}{0.343}{}{1}{34.3}{0.343}{}
\nlset{primitive-only/set1/replace/checked-terms-alternation-f1}{0.378}{}{1}{37.8}{0.378}{}
\nlset{primitive-only/set1/replace/checked-terms-cover-f1}{0.296}{}{1}{29.6}{0.296}{}
\nlset{primitive-only/set1/replace/checked-terms-equivalence-f1}{0.174}{}{1}{17.4}{0.174}{}
\nlset{primitive-only/set1/replace/checked-terms-forward-f1}{0.486}{}{1}{48.6}{0.486}{}
\nlset{primitive-only/set1/replace/checked-terms-independence-f1}{0.292}{}{1}{29.2}{0.292}{}
\nlset{primitive-only/set1/replace/checked-terms-negation-f1}{0.000}{}{1}{0.0}{0.000}{}
\nlset{primitive-only/set1/replace/checked-terms-reverse-f1}{0.600}{}{1}{60.0}{0.600}{}
\nlset{primitive-only/set1/replace/checked-theses-acc}{0.907}{}{1}{90.7}{0.907}{}
\nlset{primitive-only/set1/replace/checked-theses-alternation-f1}{0.905}{}{1}{90.5}{0.905}{}
\nlset{primitive-only/set1/replace/checked-theses-cover-f1}{1.000}{}{1}{100.0}{1.000}{}
\nlset{primitive-only/set1/replace/checked-theses-equivalence-f1}{0.865}{}{1}{86.5}{0.865}{}
\nlset{primitive-only/set1/replace/checked-theses-forward-f1}{0.865}{}{1}{86.5}{0.865}{}
\nlset{primitive-only/set1/replace/checked-theses-independence-f1}{0.818}{}{1}{81.8}{0.818}{}
\nlset{primitive-only/set1/replace/checked-theses-negation-f1}{0.974}{}{1}{97.4}{0.974}{}
\nlset{primitive-only/set1/replace/checked-theses-reverse-f1}{0.927}{}{1}{92.7}{0.927}{}
\nlset{primitive-only/set1/replace/far-errors}{0.098}{}{1}{9.8}{0.098}{}
\nlset{primitive-only/set1/replace/fracas-all-acc}{0.757}{}{1}{75.7}{0.757}{}
\nlset{primitive-only/set1/replace/fracas-single-acc}{0.781}{}{1}{78.1}{0.781}{}
\nlset{primitive-only/set1/replace/lingnli-acc}{0.750}{}{1}{75.0}{0.750}{}
\nlset{primitive-only/set1/replace/med-acc}{0.819}{}{1}{81.9}{0.819}{}
\nlset{primitive-only/set1/replace/mnli-mm-acc}{0.814}{}{1}{81.4}{0.814}{}
\nlset{primitive-only/set1/replace/mnli-mm-eq-share}{0.200}{}{1}{20.0}{0.200}{}
\nlset{primitive-only/set1/replace/own-test-ece}{0.041}{}{1}{4.1}{0.041}{}
\nlset{primitive-only/set1/replace/philosophy-test-f1}{0.779}{}{1}{77.9}{0.779}{}
\nlset{primitive-only/set1/replace/philosophy-test-hard-f1}{0.689}{}{1}{68.9}{0.689}{}
\nlset{primitive-only/set1/replace/sicck-acc}{0.684}{}{1}{68.4}{0.684}{}
\nlset{primitive-only/set1/replace/sick-test-acc}{0.831}{}{1}{83.1}{0.831}{}
\nlset{primitive-only/set1/replace/sick7-alternation-f1}{0.680}{}{1}{68.0}{0.680}{}
\nlset{primitive-only/set1/replace/sick7-f1}{0.771}{}{1}{77.1}{0.771}{}
\nlset{primitive-only/set1/replace/sick7-far-errors}{0.066}{}{1}{6.6}{0.066}{}
\nlset{primitive-only/set1/replace/sick7-negation-f1}{0.950}{}{1}{95.0}{0.950}{}
\nlset{primitive-only/set1/replace/wanli-acc}{0.752}{}{1}{75.2}{0.752}{}
\nlset{primitive-only/set3/crowd/agree-anli-test-acc}{0.733}{}{1}{73.3}{0.733}{}
\nlset{primitive-only/set3/crowd/agree-anli-test-n}{1751}{}{1}{1751}{1751}{}
\nlset{primitive-only/set3/crowd/agree-lingnli-dev-acc}{0.919}{}{1}{91.9}{0.919}{}
\nlset{primitive-only/set3/crowd/agree-lingnli-dev-n}{4668}{}{1}{4668}{4668}{}
\nlset{primitive-only/set3/crowd/agree-mnli-mismatched-acc}{0.938}{}{1}{93.8}{0.938}{}
\nlset{primitive-only/set3/crowd/agree-mnli-mismatched-n}{6673}{}{1}{6673}{6673}{}
\nlset{primitive-only/set3/crowd/agree-sick-acc}{0.899}{}{1}{89.9}{0.899}{}
\nlset{primitive-only/set3/crowd/agree-sick-n}{4408}{}{1}{4408}{4408}{}
\nlset{primitive-only/set3/crowd/agree-wanli-test-acc}{0.819}{}{1}{81.9}{0.819}{}
\nlset{primitive-only/set3/crowd/agree-wanli-test-n}{3744}{}{1}{3744}{3744}{}
\nlset{primitive-only/set3/crowd/all-anli-test-acc}{0.690}{}{1}{69.0}{0.690}{}
\nlset{primitive-only/set3/crowd/all-anli-test-n}{2426}{}{1}{2426}{2426}{}
\nlset{primitive-only/set3/crowd/all-lingnli-dev-acc}{0.883}{}{1}{88.3}{0.883}{}
\nlset{primitive-only/set3/crowd/all-lingnli-dev-n}{6994}{}{1}{6994}{6994}{}
\nlset{primitive-only/set3/crowd/all-mnli-mismatched-acc}{0.909}{}{1}{90.9}{0.909}{}
\nlset{primitive-only/set3/crowd/all-mnli-mismatched-n}{8996}{}{1}{8996}{8996}{}
\nlset{primitive-only/set3/crowd/all-sick-acc}{0.880}{}{1}{88.0}{0.880}{}
\nlset{primitive-only/set3/crowd/all-sick-n}{4888}{}{1}{4888}{4888}{}
\nlset{primitive-only/set3/crowd/all-wanli-test-acc}{0.755}{}{1}{75.5}{0.755}{}
\nlset{primitive-only/set3/crowd/all-wanli-test-n}{4845}{}{1}{4845}{4845}{}
\nlset{primitive-only/set3/crowd/anli-acc}{0.677}{}{1}{67.7}{0.677}{}
\nlset{primitive-only/set3/crowd/checked-terms-acc}{0.307}{}{1}{30.7}{0.307}{}
\nlset{primitive-only/set3/crowd/checked-terms-alternation-f1}{0.324}{}{1}{32.4}{0.324}{}
\nlset{primitive-only/set3/crowd/checked-terms-cover-f1}{0.174}{}{1}{17.4}{0.174}{}
\nlset{primitive-only/set3/crowd/checked-terms-equivalence-f1}{0.190}{}{1}{19.0}{0.190}{}
\nlset{primitive-only/set3/crowd/checked-terms-forward-f1}{0.432}{}{1}{43.2}{0.432}{}
\nlset{primitive-only/set3/crowd/checked-terms-independence-f1}{0.291}{}{1}{29.1}{0.291}{}
\nlset{primitive-only/set3/crowd/checked-terms-negation-f1}{0.000}{}{1}{0.0}{0.000}{}
\nlset{primitive-only/set3/crowd/checked-terms-reverse-f1}{0.562}{}{1}{56.2}{0.562}{}
\nlset{primitive-only/set3/crowd/checked-theses-acc}{0.843}{}{1}{84.3}{0.843}{}
\nlset{primitive-only/set3/crowd/checked-theses-alternation-f1}{0.870}{}{1}{87.0}{0.870}{}
\nlset{primitive-only/set3/crowd/checked-theses-cover-f1}{0.857}{}{1}{85.7}{0.857}{}
\nlset{primitive-only/set3/crowd/checked-theses-equivalence-f1}{0.824}{}{1}{82.4}{0.824}{}
\nlset{primitive-only/set3/crowd/checked-theses-forward-f1}{0.778}{}{1}{77.8}{0.778}{}
\nlset{primitive-only/set3/crowd/checked-theses-independence-f1}{0.783}{}{1}{78.3}{0.783}{}
\nlset{primitive-only/set3/crowd/checked-theses-negation-f1}{0.927}{}{1}{92.7}{0.927}{}
\nlset{primitive-only/set3/crowd/checked-theses-reverse-f1}{0.857}{}{1}{85.7}{0.857}{}
\nlset{primitive-only/set3/crowd/far-errors}{0.087}{}{1}{8.7}{0.087}{}
\nlset{primitive-only/set3/crowd/fracas-all-acc}{0.713}{}{1}{71.3}{0.713}{}
\nlset{primitive-only/set3/crowd/fracas-single-acc}{0.743}{}{1}{74.3}{0.743}{}
\nlset{primitive-only/set3/crowd/lingnli-acc}{0.880}{}{1}{88.0}{0.880}{}
\nlset{primitive-only/set3/crowd/med-acc}{0.741}{}{1}{74.1}{0.741}{}
\nlset{primitive-only/set3/crowd/mnli-mm-acc}{0.901}{}{1}{90.1}{0.901}{}
\nlset{primitive-only/set3/crowd/mnli-mm-eq-share}{0.208}{}{1}{20.8}{0.208}{}
\nlset{primitive-only/set3/crowd/own-test-ece}{0.038}{}{1}{3.8}{0.038}{}
\nlset{primitive-only/set3/crowd/philosophy-test-f1}{0.718}{}{1}{71.8}{0.718}{}
\nlset{primitive-only/set3/crowd/philosophy-test-hard-f1}{0.626}{}{1}{62.6}{0.626}{}
\nlset{primitive-only/set3/crowd/sicck-acc}{0.668}{}{1}{66.8}{0.668}{}
\nlset{primitive-only/set3/crowd/sick-test-acc}{0.858}{}{1}{85.8}{0.858}{}
\nlset{primitive-only/set3/crowd/sick7-alternation-f1}{0.706}{}{1}{70.6}{0.706}{}
\nlset{primitive-only/set3/crowd/sick7-f1}{0.799}{}{1}{79.9}{0.799}{}
\nlset{primitive-only/set3/crowd/sick7-far-errors}{0.070}{}{1}{7.0}{0.070}{}
\nlset{primitive-only/set3/crowd/sick7-negation-f1}{0.945}{}{1}{94.5}{0.945}{}
\nlset{primitive-only/set3/crowd/wanli-acc}{0.752}{}{1}{75.2}{0.752}{}
\nlset{primitive-only/set3/drop/agree-anli-test-acc}{0.769}{}{1}{76.9}{0.769}{}
\nlset{primitive-only/set3/drop/agree-anli-test-n}{1751}{}{1}{1751}{1751}{}
\nlset{primitive-only/set3/drop/agree-lingnli-dev-acc}{0.942}{}{1}{94.2}{0.942}{}
\nlset{primitive-only/set3/drop/agree-lingnli-dev-n}{4668}{}{1}{4668}{4668}{}
\nlset{primitive-only/set3/drop/agree-mnli-mismatched-acc}{0.950}{}{1}{95.0}{0.950}{}
\nlset{primitive-only/set3/drop/agree-mnli-mismatched-n}{6673}{}{1}{6673}{6673}{}
\nlset{primitive-only/set3/drop/agree-sick-acc}{0.911}{}{1}{91.1}{0.911}{}
\nlset{primitive-only/set3/drop/agree-sick-n}{4408}{}{1}{4408}{4408}{}
\nlset{primitive-only/set3/drop/agree-wanli-test-acc}{0.885}{}{1}{88.5}{0.885}{}
\nlset{primitive-only/set3/drop/agree-wanli-test-n}{3744}{}{1}{3744}{3744}{}
\nlset{primitive-only/set3/drop/all-anli-test-acc}{0.652}{}{1}{65.2}{0.652}{}
\nlset{primitive-only/set3/drop/all-anli-test-n}{2426}{}{1}{2426}{2426}{}
\nlset{primitive-only/set3/drop/all-lingnli-dev-acc}{0.816}{}{1}{81.6}{0.816}{}
\nlset{primitive-only/set3/drop/all-lingnli-dev-n}{6994}{}{1}{6994}{6994}{}
\nlset{primitive-only/set3/drop/all-mnli-mismatched-acc}{0.872}{}{1}{87.2}{0.872}{}
\nlset{primitive-only/set3/drop/all-mnli-mismatched-n}{8996}{}{1}{8996}{8996}{}
\nlset{primitive-only/set3/drop/all-sick-acc}{0.875}{}{1}{87.5}{0.875}{}
\nlset{primitive-only/set3/drop/all-sick-n}{4888}{}{1}{4888}{4888}{}
\nlset{primitive-only/set3/drop/all-wanli-test-acc}{0.758}{}{1}{75.8}{0.758}{}
\nlset{primitive-only/set3/drop/all-wanli-test-n}{4845}{}{1}{4845}{4845}{}
\nlset{primitive-only/set3/drop/anli-acc}{0.646}{}{1}{64.6}{0.646}{}
\nlset{primitive-only/set3/drop/checked-terms-acc}{0.300}{}{1}{30.0}{0.300}{}
\nlset{primitive-only/set3/drop/checked-terms-alternation-f1}{0.324}{}{1}{32.4}{0.324}{}
\nlset{primitive-only/set3/drop/checked-terms-cover-f1}{0.240}{}{1}{24.0}{0.240}{}
\nlset{primitive-only/set3/drop/checked-terms-equivalence-f1}{0.231}{}{1}{23.1}{0.231}{}
\nlset{primitive-only/set3/drop/checked-terms-forward-f1}{0.529}{}{1}{52.9}{0.529}{}
\nlset{primitive-only/set3/drop/checked-terms-independence-f1}{0.250}{}{1}{25.0}{0.250}{}
\nlset{primitive-only/set3/drop/checked-terms-negation-f1}{0.000}{}{1}{0.0}{0.000}{}
\nlset{primitive-only/set3/drop/checked-terms-reverse-f1}{0.471}{}{1}{47.1}{0.471}{}
\nlset{primitive-only/set3/drop/checked-theses-acc}{0.864}{}{1}{86.4}{0.864}{}
\nlset{primitive-only/set3/drop/checked-theses-alternation-f1}{0.884}{}{1}{88.4}{0.884}{}
\nlset{primitive-only/set3/drop/checked-theses-cover-f1}{0.919}{}{1}{91.9}{0.919}{}
\nlset{primitive-only/set3/drop/checked-theses-equivalence-f1}{0.824}{}{1}{82.4}{0.824}{}
\nlset{primitive-only/set3/drop/checked-theses-forward-f1}{0.789}{}{1}{78.9}{0.789}{}
\nlset{primitive-only/set3/drop/checked-theses-independence-f1}{0.783}{}{1}{78.3}{0.783}{}
\nlset{primitive-only/set3/drop/checked-theses-negation-f1}{0.927}{}{1}{92.7}{0.927}{}
\nlset{primitive-only/set3/drop/checked-theses-reverse-f1}{0.927}{}{1}{92.7}{0.927}{}
\nlset{primitive-only/set3/drop/far-errors}{0.106}{}{1}{10.6}{0.106}{}
\nlset{primitive-only/set3/drop/fracas-all-acc}{0.763}{}{1}{76.3}{0.763}{}
\nlset{primitive-only/set3/drop/fracas-single-acc}{0.798}{}{1}{79.8}{0.798}{}
\nlset{primitive-only/set3/drop/lingnli-acc}{0.813}{}{1}{81.3}{0.813}{}
\nlset{primitive-only/set3/drop/med-acc}{0.762}{}{1}{76.2}{0.762}{}
\nlset{primitive-only/set3/drop/mnli-mm-acc}{0.862}{}{1}{86.2}{0.862}{}
\nlset{primitive-only/set3/drop/mnli-mm-eq-share}{0.209}{}{1}{20.9}{0.209}{}
\nlset{primitive-only/set3/drop/own-test-ece}{0.042}{}{1}{4.2}{0.042}{}
\nlset{primitive-only/set3/drop/philosophy-test-f1}{0.775}{}{1}{77.5}{0.775}{}
\nlset{primitive-only/set3/drop/philosophy-test-hard-f1}{0.672}{}{1}{67.2}{0.672}{}
\nlset{primitive-only/set3/drop/sicck-acc}{0.712}{}{1}{71.2}{0.712}{}
\nlset{primitive-only/set3/drop/sick-test-acc}{0.872}{}{1}{87.2}{0.872}{}
\nlset{primitive-only/set3/drop/sick7-alternation-f1}{0.776}{}{1}{77.6}{0.776}{}
\nlset{primitive-only/set3/drop/sick7-f1}{0.809}{}{1}{80.9}{0.809}{}
\nlset{primitive-only/set3/drop/sick7-far-errors}{0.081}{}{1}{8.1}{0.081}{}
\nlset{primitive-only/set3/drop/sick7-negation-f1}{0.955}{}{1}{95.5}{0.955}{}
\nlset{primitive-only/set3/drop/wanli-acc}{0.755}{}{1}{75.5}{0.755}{}
\nlset{primitive-only/set3/replace/agree-anli-test-acc}{0.797}{}{1}{79.7}{0.797}{}
\nlset{primitive-only/set3/replace/agree-anli-test-n}{1751}{}{1}{1751}{1751}{}
\nlset{primitive-only/set3/replace/agree-lingnli-dev-acc}{0.935}{}{1}{93.5}{0.935}{}
\nlset{primitive-only/set3/replace/agree-lingnli-dev-n}{4668}{}{1}{4668}{4668}{}
\nlset{primitive-only/set3/replace/agree-mnli-mismatched-acc}{0.944}{}{1}{94.4}{0.944}{}
\nlset{primitive-only/set3/replace/agree-mnli-mismatched-n}{6673}{}{1}{6673}{6673}{}
\nlset{primitive-only/set3/replace/agree-sick-acc}{0.885}{}{1}{88.5}{0.885}{}
\nlset{primitive-only/set3/replace/agree-sick-n}{4408}{}{1}{4408}{4408}{}
\nlset{primitive-only/set3/replace/agree-wanli-test-acc}{0.893}{}{1}{89.3}{0.893}{}
\nlset{primitive-only/set3/replace/agree-wanli-test-n}{3744}{}{1}{3744}{3744}{}
\nlset{primitive-only/set3/replace/all-anli-test-acc}{0.657}{}{1}{65.7}{0.657}{}
\nlset{primitive-only/set3/replace/all-anli-test-n}{2426}{}{1}{2426}{2426}{}
\nlset{primitive-only/set3/replace/all-lingnli-dev-acc}{0.773}{}{1}{77.3}{0.773}{}
\nlset{primitive-only/set3/replace/all-lingnli-dev-n}{6994}{}{1}{6994}{6994}{}
\nlset{primitive-only/set3/replace/all-mnli-mismatched-acc}{0.835}{}{1}{83.5}{0.835}{}
\nlset{primitive-only/set3/replace/all-mnli-mismatched-n}{8996}{}{1}{8996}{8996}{}
\nlset{primitive-only/set3/replace/all-sick-acc}{0.828}{}{1}{82.8}{0.828}{}
\nlset{primitive-only/set3/replace/all-sick-n}{4888}{}{1}{4888}{4888}{}
\nlset{primitive-only/set3/replace/all-wanli-test-acc}{0.757}{}{1}{75.7}{0.757}{}
\nlset{primitive-only/set3/replace/all-wanli-test-n}{4845}{}{1}{4845}{4845}{}
\nlset{primitive-only/set3/replace/anli-acc}{0.650}{}{1}{65.0}{0.650}{}
\nlset{primitive-only/set3/replace/checked-terms-acc}{0.364}{}{1}{36.4}{0.364}{}
\nlset{primitive-only/set3/replace/checked-terms-alternation-f1}{0.444}{}{1}{44.4}{0.444}{}
\nlset{primitive-only/set3/replace/checked-terms-cover-f1}{0.429}{}{1}{42.9}{0.429}{}
\nlset{primitive-only/set3/replace/checked-terms-equivalence-f1}{0.167}{}{1}{16.7}{0.167}{}
\nlset{primitive-only/set3/replace/checked-terms-forward-f1}{0.514}{}{1}{51.4}{0.514}{}
\nlset{primitive-only/set3/replace/checked-terms-independence-f1}{0.286}{}{1}{28.6}{0.286}{}
\nlset{primitive-only/set3/replace/checked-terms-negation-f1}{0.095}{}{1}{9.5}{0.095}{}
\nlset{primitive-only/set3/replace/checked-terms-reverse-f1}{0.579}{}{1}{57.9}{0.579}{}
\nlset{primitive-only/set3/replace/checked-theses-acc}{0.900}{}{1}{90.0}{0.900}{}
\nlset{primitive-only/set3/replace/checked-theses-alternation-f1}{0.952}{}{1}{95.2}{0.952}{}
\nlset{primitive-only/set3/replace/checked-theses-cover-f1}{1.000}{}{1}{100.0}{1.000}{}
\nlset{primitive-only/set3/replace/checked-theses-equivalence-f1}{0.788}{}{1}{78.8}{0.788}{}
\nlset{primitive-only/set3/replace/checked-theses-forward-f1}{0.850}{}{1}{85.0}{0.850}{}
\nlset{primitive-only/set3/replace/checked-theses-independence-f1}{0.818}{}{1}{81.8}{0.818}{}
\nlset{primitive-only/set3/replace/checked-theses-negation-f1}{0.974}{}{1}{97.4}{0.974}{}
\nlset{primitive-only/set3/replace/checked-theses-reverse-f1}{0.905}{}{1}{90.5}{0.905}{}
\nlset{primitive-only/set3/replace/far-errors}{0.099}{}{1}{9.9}{0.099}{}
\nlset{primitive-only/set3/replace/fracas-all-acc}{0.754}{}{1}{75.4}{0.754}{}
\nlset{primitive-only/set3/replace/fracas-single-acc}{0.803}{}{1}{80.3}{0.803}{}
\nlset{primitive-only/set3/replace/lingnli-acc}{0.771}{}{1}{77.1}{0.771}{}
\nlset{primitive-only/set3/replace/med-acc}{0.812}{}{1}{81.2}{0.812}{}
\nlset{primitive-only/set3/replace/mnli-mm-acc}{0.826}{}{1}{82.6}{0.826}{}
\nlset{primitive-only/set3/replace/mnli-mm-eq-share}{0.198}{}{1}{19.8}{0.198}{}
\nlset{primitive-only/set3/replace/own-test-ece}{0.040}{}{1}{4.0}{0.040}{}
\nlset{primitive-only/set3/replace/philosophy-test-f1}{0.786}{}{1}{78.6}{0.786}{}
\nlset{primitive-only/set3/replace/philosophy-test-hard-f1}{0.694}{}{1}{69.4}{0.694}{}
\nlset{primitive-only/set3/replace/sicck-acc}{0.685}{}{1}{68.5}{0.685}{}
\nlset{primitive-only/set3/replace/sick-test-acc}{0.843}{}{1}{84.3}{0.843}{}
\nlset{primitive-only/set3/replace/sick7-alternation-f1}{0.704}{}{1}{70.4}{0.704}{}
\nlset{primitive-only/set3/replace/sick7-f1}{0.791}{}{1}{79.1}{0.791}{}
\nlset{primitive-only/set3/replace/sick7-far-errors}{0.065}{}{1}{6.5}{0.065}{}
\nlset{primitive-only/set3/replace/sick7-negation-f1}{0.951}{}{1}{95.1}{0.951}{}
\nlset{primitive-only/set3/replace/wanli-acc}{0.753}{}{1}{75.3}{0.753}{}
\nlset{single-head-linear/forced/agree-anli-test-acc}{0.728}{0.012}{3}{72.8}{0.728 \pm 0.012}{1.2}
\nlset{single-head-linear/forced/agree-anli-test-n}{1751}{0.000}{3}{1751}{1751 \pm 0.000}{}
\nlset{single-head-linear/forced/agree-lingnli-dev-acc}{0.915}{0.003}{3}{91.5}{0.915 \pm 0.003}{0.3}
\nlset{single-head-linear/forced/agree-lingnli-dev-n}{4668}{0.000}{3}{4668}{4668 \pm 0.000}{}
\nlset{single-head-linear/forced/agree-mnli-mismatched-acc}{0.928}{0.002}{3}{92.8}{0.928 \pm 0.002}{0.2}
\nlset{single-head-linear/forced/agree-mnli-mismatched-n}{6673}{0.000}{3}{6673}{6673 \pm 0.000}{}
\nlset{single-head-linear/forced/agree-sick-acc}{0.898}{0.001}{3}{89.8}{0.898 \pm 0.001}{0.1}
\nlset{single-head-linear/forced/agree-sick-n}{4408}{0.000}{3}{4408}{4408 \pm 0.000}{}
\nlset{single-head-linear/forced/agree-wanli-test-acc}{0.811}{0.003}{3}{81.1}{0.811 \pm 0.003}{0.3}
\nlset{single-head-linear/forced/agree-wanli-test-n}{3744}{0.000}{3}{3744}{3744 \pm 0.000}{}
\nlset{single-head-linear/forced/all-anli-test-acc}{0.681}{0.011}{3}{68.1}{0.681 \pm 0.011}{1.1}
\nlset{single-head-linear/forced/all-anli-test-n}{2426}{0.000}{3}{2426}{2426 \pm 0.000}{}
\nlset{single-head-linear/forced/all-lingnli-dev-acc}{0.884}{0.004}{3}{88.4}{0.884 \pm 0.004}{0.4}
\nlset{single-head-linear/forced/all-lingnli-dev-n}{6994}{0.000}{3}{6994}{6994 \pm 0.000}{}
\nlset{single-head-linear/forced/all-mnli-mismatched-acc}{0.902}{0.002}{3}{90.2}{0.902 \pm 0.002}{0.2}
\nlset{single-head-linear/forced/all-mnli-mismatched-n}{8996}{0.000}{3}{8996}{8996 \pm 0.000}{}
\nlset{single-head-linear/forced/all-sick-acc}{0.880}{0.001}{3}{88.0}{0.880 \pm 0.001}{0.1}
\nlset{single-head-linear/forced/all-sick-n}{4888}{0.000}{3}{4888}{4888 \pm 0.000}{}
\nlset{single-head-linear/forced/all-wanli-test-acc}{0.754}{0.001}{3}{75.4}{0.754 \pm 0.001}{0.1}
\nlset{single-head-linear/forced/all-wanli-test-n}{4845}{0.000}{3}{4845}{4845 \pm 0.000}{}
\nlset{single-head-linear/forced/anli-acc}{0.669}{0.012}{3}{66.9}{0.669 \pm 0.012}{1.2}
\nlset{single-head-linear/forced/checked-terms-acc}{0.290}{0.016}{3}{29.0}{0.290 \pm 0.016}{1.6}
\nlset{single-head-linear/forced/checked-terms-alternation-f1}{0.346}{0.049}{3}{34.6}{0.346 \pm 0.049}{4.9}
\nlset{single-head-linear/forced/checked-terms-cover-f1}{0.030}{0.052}{3}{3.0}{0.030 \pm 0.052}{5.2}
\nlset{single-head-linear/forced/checked-terms-equivalence-f1}{0.000}{0.000}{3}{0.0}{0.000 \pm 0.000}{0.0}
\nlset{single-head-linear/forced/checked-terms-forward-f1}{0.453}{0.037}{3}{45.3}{0.453 \pm 0.037}{3.7}
\nlset{single-head-linear/forced/checked-terms-independence-f1}{0.282}{0.013}{3}{28.2}{0.282 \pm 0.013}{1.3}
\nlset{single-head-linear/forced/checked-terms-negation-f1}{0.000}{0.000}{3}{0.0}{0.000 \pm 0.000}{0.0}
\nlset{single-head-linear/forced/checked-terms-reverse-f1}{0.575}{0.010}{3}{57.5}{0.575 \pm 0.010}{1.0}
\nlset{single-head-linear/forced/checked-theses-acc}{0.521}{0.031}{3}{52.1}{0.521 \pm 0.031}{3.1}
\nlset{single-head-linear/forced/checked-theses-alternation-f1}{0.619}{0.020}{3}{61.9}{0.619 \pm 0.020}{2.0}
\nlset{single-head-linear/forced/checked-theses-cover-f1}{0.298}{0.176}{3}{29.8}{0.298 \pm 0.176}{17.6}
\nlset{single-head-linear/forced/checked-theses-equivalence-f1}{0.000}{0.000}{3}{0.0}{0.000 \pm 0.000}{0.0}
\nlset{single-head-linear/forced/checked-theses-forward-f1}{0.560}{0.011}{3}{56.0}{0.560 \pm 0.011}{1.1}
\nlset{single-head-linear/forced/checked-theses-independence-f1}{0.655}{0.055}{3}{65.5}{0.655 \pm 0.055}{5.5}
\nlset{single-head-linear/forced/checked-theses-negation-f1}{0.252}{0.153}{3}{25.2}{0.252 \pm 0.153}{15.3}
\nlset{single-head-linear/forced/checked-theses-reverse-f1}{0.658}{0.066}{3}{65.8}{0.658 \pm 0.066}{6.6}
\nlset{single-head-linear/forced/far-errors}{0.075}{0.004}{3}{7.5}{0.075 \pm 0.004}{0.4}
\nlset{single-head-linear/forced/fracas-all-acc}{0.684}{0.002}{3}{68.4}{0.684 \pm 0.002}{0.2}
\nlset{single-head-linear/forced/fracas-single-acc}{0.689}{0.005}{3}{68.9}{0.689 \pm 0.005}{0.5}
\nlset{single-head-linear/forced/lingnli-acc}{0.881}{0.004}{3}{88.1}{0.881 \pm 0.004}{0.4}
\nlset{single-head-linear/forced/med-acc}{0.673}{0.009}{3}{67.3}{0.673 \pm 0.009}{0.9}
\nlset{single-head-linear/forced/mnli-mm-acc}{0.891}{0.002}{3}{89.1}{0.891 \pm 0.002}{0.2}
\nlset{single-head-linear/forced/mnli-mm-eq-share}{0.001}{0.000}{3}{0.1}{0.001 \pm 0.000}{0.0}
\nlset{single-head-linear/forced/own-test-ece}{0.040}{0.002}{3}{4.0}{0.040 \pm 0.002}{0.2}
\nlset{single-head-linear/forced/philosophy-test-f1}{0.395}{0.009}{3}{39.5}{0.395 \pm 0.009}{0.9}
\nlset{single-head-linear/forced/philosophy-test-hard-f1}{0.346}{0.002}{3}{34.6}{0.346 \pm 0.002}{0.2}
\nlset{single-head-linear/forced/sicck-acc}{0.663}{0.017}{3}{66.3}{0.663 \pm 0.017}{1.7}
\nlset{single-head-linear/forced/sick-test-acc}{0.793}{0.004}{3}{79.3}{0.793 \pm 0.004}{0.4}
\nlset{single-head-linear/forced/sick7-alternation-f1}{0.551}{0.010}{3}{55.1}{0.551 \pm 0.010}{1.0}
\nlset{single-head-linear/forced/sick7-f1}{0.650}{0.002}{3}{65.0}{0.650 \pm 0.002}{0.2}
\nlset{single-head-linear/forced/sick7-far-errors}{0.053}{0.006}{3}{5.3}{0.053 \pm 0.006}{0.6}
\nlset{single-head-linear/forced/sick7-negation-f1}{0.514}{0.002}{3}{51.4}{0.514 \pm 0.002}{0.2}
\nlset{single-head-linear/forced/wanli-acc}{0.751}{0.001}{3}{75.1}{0.751 \pm 0.001}{0.1}
\nlset{single-head-linear/llm/crowd/agree-anli-test-acc}{0.716}{}{1}{71.6}{0.716}{}
\nlset{single-head-linear/llm/crowd/agree-anli-test-n}{1751}{}{1}{1751}{1751}{}
\nlset{single-head-linear/llm/crowd/agree-lingnli-dev-acc}{0.916}{}{1}{91.6}{0.916}{}
\nlset{single-head-linear/llm/crowd/agree-lingnli-dev-n}{4668}{}{1}{4668}{4668}{}
\nlset{single-head-linear/llm/crowd/agree-mnli-mismatched-acc}{0.936}{}{1}{93.6}{0.936}{}
\nlset{single-head-linear/llm/crowd/agree-mnli-mismatched-n}{6673}{}{1}{6673}{6673}{}
\nlset{single-head-linear/llm/crowd/agree-sick-acc}{0.898}{}{1}{89.8}{0.898}{}
\nlset{single-head-linear/llm/crowd/agree-sick-n}{4408}{}{1}{4408}{4408}{}
\nlset{single-head-linear/llm/crowd/agree-wanli-test-acc}{0.818}{}{1}{81.8}{0.818}{}
\nlset{single-head-linear/llm/crowd/agree-wanli-test-n}{3744}{}{1}{3744}{3744}{}
\nlset{single-head-linear/llm/crowd/all-anli-test-acc}{0.669}{}{1}{66.9}{0.669}{}
\nlset{single-head-linear/llm/crowd/all-anli-test-n}{2426}{}{1}{2426}{2426}{}
\nlset{single-head-linear/llm/crowd/all-lingnli-dev-acc}{0.882}{}{1}{88.2}{0.882}{}
\nlset{single-head-linear/llm/crowd/all-lingnli-dev-n}{6994}{}{1}{6994}{6994}{}
\nlset{single-head-linear/llm/crowd/all-mnli-mismatched-acc}{0.907}{}{1}{90.7}{0.907}{}
\nlset{single-head-linear/llm/crowd/all-mnli-mismatched-n}{8996}{}{1}{8996}{8996}{}
\nlset{single-head-linear/llm/crowd/all-sick-acc}{0.877}{}{1}{87.7}{0.877}{}
\nlset{single-head-linear/llm/crowd/all-sick-n}{4888}{}{1}{4888}{4888}{}
\nlset{single-head-linear/llm/crowd/all-wanli-test-acc}{0.755}{}{1}{75.5}{0.755}{}
\nlset{single-head-linear/llm/crowd/all-wanli-test-n}{4845}{}{1}{4845}{4845}{}
\nlset{single-head-linear/llm/crowd/anli-acc}{0.663}{}{1}{66.3}{0.663}{}
\nlset{single-head-linear/llm/crowd/checked-terms-acc}{0.350}{}{1}{35.0}{0.350}{}
\nlset{single-head-linear/llm/crowd/checked-terms-alternation-f1}{0.350}{}{1}{35.0}{0.350}{}
\nlset{single-head-linear/llm/crowd/checked-terms-cover-f1}{0.174}{}{1}{17.4}{0.174}{}
\nlset{single-head-linear/llm/crowd/checked-terms-equivalence-f1}{0.320}{}{1}{32.0}{0.320}{}
\nlset{single-head-linear/llm/crowd/checked-terms-forward-f1}{0.488}{}{1}{48.8}{0.488}{}
\nlset{single-head-linear/llm/crowd/checked-terms-independence-f1}{0.337}{}{1}{33.7}{0.337}{}
\nlset{single-head-linear/llm/crowd/checked-terms-negation-f1}{0.000}{}{1}{0.0}{0.000}{}
\nlset{single-head-linear/llm/crowd/checked-terms-reverse-f1}{0.600}{}{1}{60.0}{0.600}{}
\nlset{single-head-linear/llm/crowd/checked-theses-acc}{0.836}{}{1}{83.6}{0.836}{}
\nlset{single-head-linear/llm/crowd/checked-theses-alternation-f1}{0.833}{}{1}{83.3}{0.833}{}
\nlset{single-head-linear/llm/crowd/checked-theses-cover-f1}{0.857}{}{1}{85.7}{0.857}{}
\nlset{single-head-linear/llm/crowd/checked-theses-equivalence-f1}{0.833}{}{1}{83.3}{0.833}{}
\nlset{single-head-linear/llm/crowd/checked-theses-forward-f1}{0.833}{}{1}{83.3}{0.833}{}
\nlset{single-head-linear/llm/crowd/checked-theses-independence-f1}{0.727}{}{1}{72.7}{0.727}{}
\nlset{single-head-linear/llm/crowd/checked-theses-negation-f1}{0.950}{}{1}{95.0}{0.950}{}
\nlset{single-head-linear/llm/crowd/checked-theses-reverse-f1}{0.829}{}{1}{82.9}{0.829}{}
\nlset{single-head-linear/llm/crowd/far-errors}{0.103}{}{1}{10.3}{0.103}{}
\nlset{single-head-linear/llm/crowd/fracas-all-acc}{0.728}{}{1}{72.8}{0.728}{}
\nlset{single-head-linear/llm/crowd/fracas-single-acc}{0.776}{}{1}{77.6}{0.776}{}
\nlset{single-head-linear/llm/crowd/lingnli-acc}{0.879}{}{1}{87.9}{0.879}{}
\nlset{single-head-linear/llm/crowd/med-acc}{0.734}{}{1}{73.4}{0.734}{}
\nlset{single-head-linear/llm/crowd/mnli-mm-acc}{0.900}{}{1}{90.0}{0.900}{}
\nlset{single-head-linear/llm/crowd/mnli-mm-eq-share}{0.195}{}{1}{19.5}{0.195}{}
\nlset{single-head-linear/llm/crowd/own-test-ece}{0.037}{}{1}{3.7}{0.037}{}
\nlset{single-head-linear/llm/crowd/philosophy-test-f1}{0.708}{}{1}{70.8}{0.708}{}
\nlset{single-head-linear/llm/crowd/philosophy-test-hard-f1}{0.634}{}{1}{63.4}{0.634}{}
\nlset{single-head-linear/llm/crowd/sicck-acc}{0.669}{}{1}{66.9}{0.669}{}
\nlset{single-head-linear/llm/crowd/sick-test-acc}{0.851}{}{1}{85.1}{0.851}{}
\nlset{single-head-linear/llm/crowd/sick7-alternation-f1}{0.695}{}{1}{69.5}{0.695}{}
\nlset{single-head-linear/llm/crowd/sick7-f1}{0.784}{}{1}{78.4}{0.784}{}
\nlset{single-head-linear/llm/crowd/sick7-far-errors}{0.067}{}{1}{6.7}{0.067}{}
\nlset{single-head-linear/llm/crowd/sick7-negation-f1}{0.946}{}{1}{94.6}{0.946}{}
\nlset{single-head-linear/llm/crowd/wanli-acc}{0.752}{}{1}{75.2}{0.752}{}
\nlset{single-head-linear/llm/drop/agree-anli-test-acc}{0.777}{0.002}{3}{77.7}{0.777 \pm 0.002}{0.2}
\nlset{single-head-linear/llm/drop/agree-anli-test-n}{1751}{0.000}{3}{1751}{1751 \pm 0.000}{}
\nlset{single-head-linear/llm/drop/agree-lingnli-dev-acc}{0.942}{0.002}{3}{94.2}{0.942 \pm 0.002}{0.2}
\nlset{single-head-linear/llm/drop/agree-lingnli-dev-n}{4668}{0.000}{3}{4668}{4668 \pm 0.000}{}
\nlset{single-head-linear/llm/drop/agree-mnli-mismatched-acc}{0.949}{0.002}{3}{94.9}{0.949 \pm 0.002}{0.2}
\nlset{single-head-linear/llm/drop/agree-mnli-mismatched-n}{6673}{0.000}{3}{6673}{6673 \pm 0.000}{}
\nlset{single-head-linear/llm/drop/agree-sick-acc}{0.907}{0.003}{3}{90.7}{0.907 \pm 0.003}{0.3}
\nlset{single-head-linear/llm/drop/agree-sick-n}{4408}{0.000}{3}{4408}{4408 \pm 0.000}{}
\nlset{single-head-linear/llm/drop/agree-wanli-test-acc}{0.885}{0.004}{3}{88.5}{0.885 \pm 0.004}{0.4}
\nlset{single-head-linear/llm/drop/agree-wanli-test-n}{3744}{0.000}{3}{3744}{3744 \pm 0.000}{}
\nlset{single-head-linear/llm/drop/all-anli-test-acc}{0.660}{0.001}{3}{66.0}{0.660 \pm 0.001}{0.1}
\nlset{single-head-linear/llm/drop/all-anli-test-n}{2426}{0.000}{3}{2426}{2426 \pm 0.000}{}
\nlset{single-head-linear/llm/drop/all-lingnli-dev-acc}{0.822}{0.003}{3}{82.2}{0.822 \pm 0.003}{0.3}
\nlset{single-head-linear/llm/drop/all-lingnli-dev-n}{6994}{0.000}{3}{6994}{6994 \pm 0.000}{}
\nlset{single-head-linear/llm/drop/all-mnli-mismatched-acc}{0.872}{0.001}{3}{87.2}{0.872 \pm 0.001}{0.1}
\nlset{single-head-linear/llm/drop/all-mnli-mismatched-n}{8996}{0.000}{3}{8996}{8996 \pm 0.000}{}
\nlset{single-head-linear/llm/drop/all-sick-acc}{0.871}{0.003}{3}{87.1}{0.871 \pm 0.003}{0.3}
\nlset{single-head-linear/llm/drop/all-sick-n}{4888}{0.000}{3}{4888}{4888 \pm 0.000}{}
\nlset{single-head-linear/llm/drop/all-wanli-test-acc}{0.760}{0.003}{3}{76.0}{0.760 \pm 0.003}{0.3}
\nlset{single-head-linear/llm/drop/all-wanli-test-n}{4845}{0.000}{3}{4845}{4845 \pm 0.000}{}
\nlset{single-head-linear/llm/drop/anli-acc}{0.653}{0.005}{3}{65.3}{0.653 \pm 0.005}{0.5}
\nlset{single-head-linear/llm/drop/checked-terms-acc}{0.360}{0.023}{3}{36.0}{0.360 \pm 0.023}{2.3}
\nlset{single-head-linear/llm/drop/checked-terms-alternation-f1}{0.402}{0.067}{3}{40.2}{0.402 \pm 0.067}{6.7}
\nlset{single-head-linear/llm/drop/checked-terms-cover-f1}{0.246}{0.077}{3}{24.6}{0.246 \pm 0.077}{7.7}
\nlset{single-head-linear/llm/drop/checked-terms-equivalence-f1}{0.306}{0.065}{3}{30.6}{0.306 \pm 0.065}{6.5}
\nlset{single-head-linear/llm/drop/checked-terms-forward-f1}{0.579}{0.029}{3}{57.9}{0.579 \pm 0.029}{2.9}
\nlset{single-head-linear/llm/drop/checked-terms-independence-f1}{0.284}{0.014}{3}{28.4}{0.284 \pm 0.014}{1.4}
\nlset{single-head-linear/llm/drop/checked-terms-negation-f1}{0.150}{0.096}{3}{15.0}{0.150 \pm 0.096}{9.6}
\nlset{single-head-linear/llm/drop/checked-terms-reverse-f1}{0.570}{0.049}{3}{57.0}{0.570 \pm 0.049}{4.9}
\nlset{single-head-linear/llm/drop/checked-theses-acc}{0.871}{0.014}{3}{87.1}{0.871 \pm 0.014}{1.4}
\nlset{single-head-linear/llm/drop/checked-theses-alternation-f1}{0.909}{0.000}{3}{90.9}{0.909 \pm 0.000}{0.0}
\nlset{single-head-linear/llm/drop/checked-theses-cover-f1}{0.898}{0.046}{3}{89.8}{0.898 \pm 0.046}{4.6}
\nlset{single-head-linear/llm/drop/checked-theses-equivalence-f1}{0.841}{0.022}{3}{84.1}{0.841 \pm 0.022}{2.2}
\nlset{single-head-linear/llm/drop/checked-theses-forward-f1}{0.789}{0.011}{3}{78.9}{0.789 \pm 0.011}{1.1}
\nlset{single-head-linear/llm/drop/checked-theses-independence-f1}{0.804}{0.073}{3}{80.4}{0.804 \pm 0.073}{7.3}
\nlset{single-head-linear/llm/drop/checked-theses-negation-f1}{0.942}{0.013}{3}{94.2}{0.942 \pm 0.013}{1.3}
\nlset{single-head-linear/llm/drop/checked-theses-reverse-f1}{0.912}{0.013}{3}{91.2}{0.912 \pm 0.013}{1.3}
\nlset{single-head-linear/llm/drop/far-errors}{0.113}{0.004}{3}{11.3}{0.113 \pm 0.004}{0.4}
\nlset{single-head-linear/llm/drop/fracas-all-acc}{0.750}{0.011}{3}{75.0}{0.750 \pm 0.011}{1.1}
\nlset{single-head-linear/llm/drop/fracas-single-acc}{0.787}{0.011}{3}{78.7}{0.787 \pm 0.011}{1.1}
\nlset{single-head-linear/llm/drop/lingnli-acc}{0.818}{0.002}{3}{81.8}{0.818 \pm 0.002}{0.2}
\nlset{single-head-linear/llm/drop/med-acc}{0.765}{0.009}{3}{76.5}{0.765 \pm 0.009}{0.9}
\nlset{single-head-linear/llm/drop/mnli-mm-acc}{0.862}{0.001}{3}{86.2}{0.862 \pm 0.001}{0.1}
\nlset{single-head-linear/llm/drop/mnli-mm-eq-share}{0.208}{0.004}{3}{20.8}{0.208 \pm 0.004}{0.4}
\nlset{single-head-linear/llm/drop/own-test-ece}{0.043}{0.001}{3}{4.3}{0.043 \pm 0.001}{0.1}
\nlset{single-head-linear/llm/drop/philosophy-test-f1}{0.765}{0.004}{3}{76.5}{0.765 \pm 0.004}{0.4}
\nlset{single-head-linear/llm/drop/philosophy-test-hard-f1}{0.674}{0.007}{3}{67.4}{0.674 \pm 0.007}{0.7}
\nlset{single-head-linear/llm/drop/sicck-acc}{0.691}{0.009}{3}{69.1}{0.691 \pm 0.009}{0.9}
\nlset{single-head-linear/llm/drop/sick-test-acc}{0.862}{0.002}{3}{86.2}{0.862 \pm 0.002}{0.2}
\nlset{single-head-linear/llm/drop/sick7-alternation-f1}{0.767}{0.008}{3}{76.7}{0.767 \pm 0.008}{0.8}
\nlset{single-head-linear/llm/drop/sick7-f1}{0.800}{0.003}{3}{80.0}{0.800 \pm 0.003}{0.3}
\nlset{single-head-linear/llm/drop/sick7-far-errors}{0.082}{0.005}{3}{8.2}{0.082 \pm 0.005}{0.5}
\nlset{single-head-linear/llm/drop/sick7-negation-f1}{0.954}{0.002}{3}{95.4}{0.954 \pm 0.002}{0.2}
\nlset{single-head-linear/llm/drop/wanli-acc}{0.756}{0.003}{3}{75.6}{0.756 \pm 0.003}{0.3}
\nlset{single-head-linear/llm/replace/agree-anli-test-acc}{0.793}{}{1}{79.3}{0.793}{}
\nlset{single-head-linear/llm/replace/agree-anli-test-n}{1751}{}{1}{1751}{1751}{}
\nlset{single-head-linear/llm/replace/agree-lingnli-dev-acc}{0.922}{}{1}{92.2}{0.922}{}
\nlset{single-head-linear/llm/replace/agree-lingnli-dev-n}{4668}{}{1}{4668}{4668}{}
\nlset{single-head-linear/llm/replace/agree-mnli-mismatched-acc}{0.934}{}{1}{93.4}{0.934}{}
\nlset{single-head-linear/llm/replace/agree-mnli-mismatched-n}{6673}{}{1}{6673}{6673}{}
\nlset{single-head-linear/llm/replace/agree-sick-acc}{0.873}{}{1}{87.3}{0.873}{}
\nlset{single-head-linear/llm/replace/agree-sick-n}{4408}{}{1}{4408}{4408}{}
\nlset{single-head-linear/llm/replace/agree-wanli-test-acc}{0.887}{}{1}{88.7}{0.887}{}
\nlset{single-head-linear/llm/replace/agree-wanli-test-n}{3744}{}{1}{3744}{3744}{}
\nlset{single-head-linear/llm/replace/all-anli-test-acc}{0.641}{}{1}{64.1}{0.641}{}
\nlset{single-head-linear/llm/replace/all-anli-test-n}{2426}{}{1}{2426}{2426}{}
\nlset{single-head-linear/llm/replace/all-lingnli-dev-acc}{0.736}{}{1}{73.6}{0.736}{}
\nlset{single-head-linear/llm/replace/all-lingnli-dev-n}{6994}{}{1}{6994}{6994}{}
\nlset{single-head-linear/llm/replace/all-mnli-mismatched-acc}{0.805}{}{1}{80.5}{0.805}{}
\nlset{single-head-linear/llm/replace/all-mnli-mismatched-n}{8996}{}{1}{8996}{8996}{}
\nlset{single-head-linear/llm/replace/all-sick-acc}{0.809}{}{1}{80.9}{0.809}{}
\nlset{single-head-linear/llm/replace/all-sick-n}{4888}{}{1}{4888}{4888}{}
\nlset{single-head-linear/llm/replace/all-wanli-test-acc}{0.749}{}{1}{74.9}{0.749}{}
\nlset{single-head-linear/llm/replace/all-wanli-test-n}{4845}{}{1}{4845}{4845}{}
\nlset{single-head-linear/llm/replace/anli-acc}{0.635}{}{1}{63.5}{0.635}{}
\nlset{single-head-linear/llm/replace/checked-terms-acc}{0.364}{}{1}{36.4}{0.364}{}
\nlset{single-head-linear/llm/replace/checked-terms-alternation-f1}{0.323}{}{1}{32.3}{0.323}{}
\nlset{single-head-linear/llm/replace/checked-terms-cover-f1}{0.320}{}{1}{32.0}{0.320}{}
\nlset{single-head-linear/llm/replace/checked-terms-equivalence-f1}{0.370}{}{1}{37.0}{0.370}{}
\nlset{single-head-linear/llm/replace/checked-terms-forward-f1}{0.647}{}{1}{64.7}{0.647}{}
\nlset{single-head-linear/llm/replace/checked-terms-independence-f1}{0.291}{}{1}{29.1}{0.291}{}
\nlset{single-head-linear/llm/replace/checked-terms-negation-f1}{0.000}{}{1}{0.0}{0.000}{}
\nlset{single-head-linear/llm/replace/checked-terms-reverse-f1}{0.606}{}{1}{60.6}{0.606}{}
\nlset{single-head-linear/llm/replace/checked-theses-acc}{0.879}{}{1}{87.9}{0.879}{}
\nlset{single-head-linear/llm/replace/checked-theses-alternation-f1}{0.905}{}{1}{90.5}{0.905}{}
\nlset{single-head-linear/llm/replace/checked-theses-cover-f1}{0.974}{}{1}{97.4}{0.974}{}
\nlset{single-head-linear/llm/replace/checked-theses-equivalence-f1}{0.750}{}{1}{75.0}{0.750}{}
\nlset{single-head-linear/llm/replace/checked-theses-forward-f1}{0.821}{}{1}{82.1}{0.821}{}
\nlset{single-head-linear/llm/replace/checked-theses-independence-f1}{0.809}{}{1}{80.9}{0.809}{}
\nlset{single-head-linear/llm/replace/checked-theses-negation-f1}{0.974}{}{1}{97.4}{0.974}{}
\nlset{single-head-linear/llm/replace/checked-theses-reverse-f1}{0.905}{}{1}{90.5}{0.905}{}
\nlset{single-head-linear/llm/replace/far-errors}{0.102}{}{1}{10.2}{0.102}{}
\nlset{single-head-linear/llm/replace/fracas-all-acc}{0.751}{}{1}{75.1}{0.751}{}
\nlset{single-head-linear/llm/replace/fracas-single-acc}{0.792}{}{1}{79.2}{0.792}{}
\nlset{single-head-linear/llm/replace/lingnli-acc}{0.733}{}{1}{73.3}{0.733}{}
\nlset{single-head-linear/llm/replace/med-acc}{0.803}{}{1}{80.3}{0.803}{}
\nlset{single-head-linear/llm/replace/mnli-mm-acc}{0.796}{}{1}{79.6}{0.796}{}
\nlset{single-head-linear/llm/replace/mnli-mm-eq-share}{0.195}{}{1}{19.5}{0.195}{}
\nlset{single-head-linear/llm/replace/own-test-ece}{0.042}{}{1}{4.2}{0.042}{}
\nlset{single-head-linear/llm/replace/philosophy-test-f1}{0.773}{}{1}{77.3}{0.773}{}
\nlset{single-head-linear/llm/replace/philosophy-test-hard-f1}{0.678}{}{1}{67.8}{0.678}{}
\nlset{single-head-linear/llm/replace/sicck-acc}{0.662}{}{1}{66.2}{0.662}{}
\nlset{single-head-linear/llm/replace/sick-test-acc}{0.826}{}{1}{82.6}{0.826}{}
\nlset{single-head-linear/llm/replace/sick7-alternation-f1}{0.663}{}{1}{66.3}{0.663}{}
\nlset{single-head-linear/llm/replace/sick7-f1}{0.772}{}{1}{77.2}{0.772}{}
\nlset{single-head-linear/llm/replace/sick7-far-errors}{0.069}{}{1}{6.9}{0.069}{}
\nlset{single-head-linear/llm/replace/sick7-negation-f1}{0.953}{}{1}{95.3}{0.953}{}
\nlset{single-head-linear/llm/replace/wanli-acc}{0.745}{}{1}{74.5}{0.745}{}
\nlset{single-head-linear/set0.1/crowd/agree-anli-test-acc}{0.722}{}{1}{72.2}{0.722}{}
\nlset{single-head-linear/set0.1/crowd/agree-anli-test-n}{1751}{}{1}{1751}{1751}{}
\nlset{single-head-linear/set0.1/crowd/agree-lingnli-dev-acc}{0.921}{}{1}{92.1}{0.921}{}
\nlset{single-head-linear/set0.1/crowd/agree-lingnli-dev-n}{4668}{}{1}{4668}{4668}{}
\nlset{single-head-linear/set0.1/crowd/agree-mnli-mismatched-acc}{0.938}{}{1}{93.8}{0.938}{}
\nlset{single-head-linear/set0.1/crowd/agree-mnli-mismatched-n}{6673}{}{1}{6673}{6673}{}
\nlset{single-head-linear/set0.1/crowd/agree-sick-acc}{0.901}{}{1}{90.1}{0.901}{}
\nlset{single-head-linear/set0.1/crowd/agree-sick-n}{4408}{}{1}{4408}{4408}{}
\nlset{single-head-linear/set0.1/crowd/agree-wanli-test-acc}{0.830}{}{1}{83.0}{0.830}{}
\nlset{single-head-linear/set0.1/crowd/agree-wanli-test-n}{3744}{}{1}{3744}{3744}{}
\nlset{single-head-linear/set0.1/crowd/all-anli-test-acc}{0.674}{}{1}{67.4}{0.674}{}
\nlset{single-head-linear/set0.1/crowd/all-anli-test-n}{2426}{}{1}{2426}{2426}{}
\nlset{single-head-linear/set0.1/crowd/all-lingnli-dev-acc}{0.885}{}{1}{88.5}{0.885}{}
\nlset{single-head-linear/set0.1/crowd/all-lingnli-dev-n}{6994}{}{1}{6994}{6994}{}
\nlset{single-head-linear/set0.1/crowd/all-mnli-mismatched-acc}{0.910}{}{1}{91.0}{0.910}{}
\nlset{single-head-linear/set0.1/crowd/all-mnli-mismatched-n}{8996}{}{1}{8996}{8996}{}
\nlset{single-head-linear/set0.1/crowd/all-sick-acc}{0.882}{}{1}{88.2}{0.882}{}
\nlset{single-head-linear/set0.1/crowd/all-sick-n}{4888}{}{1}{4888}{4888}{}
\nlset{single-head-linear/set0.1/crowd/all-wanli-test-acc}{0.765}{}{1}{76.5}{0.765}{}
\nlset{single-head-linear/set0.1/crowd/all-wanli-test-n}{4845}{}{1}{4845}{4845}{}
\nlset{single-head-linear/set0.1/crowd/anli-acc}{0.664}{}{1}{66.4}{0.664}{}
\nlset{single-head-linear/set0.1/crowd/checked-terms-acc}{0.293}{}{1}{29.3}{0.293}{}
\nlset{single-head-linear/set0.1/crowd/checked-terms-alternation-f1}{0.294}{}{1}{29.4}{0.294}{}
\nlset{single-head-linear/set0.1/crowd/checked-terms-cover-f1}{0.250}{}{1}{25.0}{0.250}{}
\nlset{single-head-linear/set0.1/crowd/checked-terms-equivalence-f1}{0.174}{}{1}{17.4}{0.174}{}
\nlset{single-head-linear/set0.1/crowd/checked-terms-forward-f1}{0.412}{}{1}{41.2}{0.412}{}
\nlset{single-head-linear/set0.1/crowd/checked-terms-independence-f1}{0.265}{}{1}{26.5}{0.265}{}
\nlset{single-head-linear/set0.1/crowd/checked-terms-negation-f1}{0.182}{}{1}{18.2}{0.182}{}
\nlset{single-head-linear/set0.1/crowd/checked-terms-reverse-f1}{0.467}{}{1}{46.7}{0.467}{}
\nlset{single-head-linear/set0.1/crowd/checked-theses-acc}{0.836}{}{1}{83.6}{0.836}{}
\nlset{single-head-linear/set0.1/crowd/checked-theses-alternation-f1}{0.870}{}{1}{87.0}{0.870}{}
\nlset{single-head-linear/set0.1/crowd/checked-theses-cover-f1}{0.947}{}{1}{94.7}{0.947}{}
\nlset{single-head-linear/set0.1/crowd/checked-theses-equivalence-f1}{0.684}{}{1}{68.4}{0.684}{}
\nlset{single-head-linear/set0.1/crowd/checked-theses-forward-f1}{0.722}{}{1}{72.2}{0.722}{}
\nlset{single-head-linear/set0.1/crowd/checked-theses-independence-f1}{0.818}{}{1}{81.8}{0.818}{}
\nlset{single-head-linear/set0.1/crowd/checked-theses-negation-f1}{0.974}{}{1}{97.4}{0.974}{}
\nlset{single-head-linear/set0.1/crowd/checked-theses-reverse-f1}{0.821}{}{1}{82.1}{0.821}{}
\nlset{single-head-linear/set0.1/crowd/far-errors}{0.090}{}{1}{9.0}{0.090}{}
\nlset{single-head-linear/set0.1/crowd/fracas-all-acc}{0.743}{}{1}{74.3}{0.743}{}
\nlset{single-head-linear/set0.1/crowd/fracas-single-acc}{0.776}{}{1}{77.6}{0.776}{}
\nlset{single-head-linear/set0.1/crowd/lingnli-acc}{0.882}{}{1}{88.2}{0.882}{}
\nlset{single-head-linear/set0.1/crowd/med-acc}{0.717}{}{1}{71.7}{0.717}{}
\nlset{single-head-linear/set0.1/crowd/mnli-mm-acc}{0.902}{}{1}{90.2}{0.902}{}
\nlset{single-head-linear/set0.1/crowd/mnli-mm-eq-share}{0.240}{}{1}{24.0}{0.240}{}
\nlset{single-head-linear/set0.1/crowd/own-test-ece}{0.041}{}{1}{4.1}{0.041}{}
\nlset{single-head-linear/set0.1/crowd/philosophy-test-f1}{0.716}{}{1}{71.6}{0.716}{}
\nlset{single-head-linear/set0.1/crowd/philosophy-test-hard-f1}{0.620}{}{1}{62.0}{0.620}{}
\nlset{single-head-linear/set0.1/crowd/sicck-acc}{0.660}{}{1}{66.0}{0.660}{}
\nlset{single-head-linear/set0.1/crowd/sick-test-acc}{0.850}{}{1}{85.0}{0.850}{}
\nlset{single-head-linear/set0.1/crowd/sick7-alternation-f1}{0.676}{}{1}{67.6}{0.676}{}
\nlset{single-head-linear/set0.1/crowd/sick7-f1}{0.767}{}{1}{76.7}{0.767}{}
\nlset{single-head-linear/set0.1/crowd/sick7-far-errors}{0.060}{}{1}{6.0}{0.060}{}
\nlset{single-head-linear/set0.1/crowd/sick7-negation-f1}{0.938}{}{1}{93.8}{0.938}{}
\nlset{single-head-linear/set0.1/crowd/wanli-acc}{0.762}{}{1}{76.2}{0.762}{}
\nlset{single-head-linear/set0.1/drop/agree-anli-test-acc}{0.774}{}{1}{77.4}{0.774}{}
\nlset{single-head-linear/set0.1/drop/agree-anli-test-n}{1751}{}{1}{1751}{1751}{}
\nlset{single-head-linear/set0.1/drop/agree-lingnli-dev-acc}{0.948}{}{1}{94.8}{0.948}{}
\nlset{single-head-linear/set0.1/drop/agree-lingnli-dev-n}{4668}{}{1}{4668}{4668}{}
\nlset{single-head-linear/set0.1/drop/agree-mnli-mismatched-acc}{0.956}{}{1}{95.6}{0.956}{}
\nlset{single-head-linear/set0.1/drop/agree-mnli-mismatched-n}{6673}{}{1}{6673}{6673}{}
\nlset{single-head-linear/set0.1/drop/agree-sick-acc}{0.914}{}{1}{91.4}{0.914}{}
\nlset{single-head-linear/set0.1/drop/agree-sick-n}{4408}{}{1}{4408}{4408}{}
\nlset{single-head-linear/set0.1/drop/agree-wanli-test-acc}{0.893}{}{1}{89.3}{0.893}{}
\nlset{single-head-linear/set0.1/drop/agree-wanli-test-n}{3744}{}{1}{3744}{3744}{}
\nlset{single-head-linear/set0.1/drop/all-anli-test-acc}{0.664}{}{1}{66.4}{0.664}{}
\nlset{single-head-linear/set0.1/drop/all-anli-test-n}{2426}{}{1}{2426}{2426}{}
\nlset{single-head-linear/set0.1/drop/all-lingnli-dev-acc}{0.825}{}{1}{82.5}{0.825}{}
\nlset{single-head-linear/set0.1/drop/all-lingnli-dev-n}{6994}{}{1}{6994}{6994}{}
\nlset{single-head-linear/set0.1/drop/all-mnli-mismatched-acc}{0.877}{}{1}{87.7}{0.877}{}
\nlset{single-head-linear/set0.1/drop/all-mnli-mismatched-n}{8996}{}{1}{8996}{8996}{}
\nlset{single-head-linear/set0.1/drop/all-sick-acc}{0.876}{}{1}{87.6}{0.876}{}
\nlset{single-head-linear/set0.1/drop/all-sick-n}{4888}{}{1}{4888}{4888}{}
\nlset{single-head-linear/set0.1/drop/all-wanli-test-acc}{0.769}{}{1}{76.9}{0.769}{}
\nlset{single-head-linear/set0.1/drop/all-wanli-test-n}{4845}{}{1}{4845}{4845}{}
\nlset{single-head-linear/set0.1/drop/anli-acc}{0.659}{}{1}{65.9}{0.659}{}
\nlset{single-head-linear/set0.1/drop/checked-terms-acc}{0.343}{}{1}{34.3}{0.343}{}
\nlset{single-head-linear/set0.1/drop/checked-terms-alternation-f1}{0.378}{}{1}{37.8}{0.378}{}
\nlset{single-head-linear/set0.1/drop/checked-terms-cover-f1}{0.357}{}{1}{35.7}{0.357}{}
\nlset{single-head-linear/set0.1/drop/checked-terms-equivalence-f1}{0.174}{}{1}{17.4}{0.174}{}
\nlset{single-head-linear/set0.1/drop/checked-terms-forward-f1}{0.471}{}{1}{47.1}{0.471}{}
\nlset{single-head-linear/set0.1/drop/checked-terms-independence-f1}{0.300}{}{1}{30.0}{0.300}{}
\nlset{single-head-linear/set0.1/drop/checked-terms-negation-f1}{0.182}{}{1}{18.2}{0.182}{}
\nlset{single-head-linear/set0.1/drop/checked-terms-reverse-f1}{0.500}{}{1}{50.0}{0.500}{}
\nlset{single-head-linear/set0.1/drop/checked-theses-acc}{0.879}{}{1}{87.9}{0.879}{}
\nlset{single-head-linear/set0.1/drop/checked-theses-alternation-f1}{0.930}{}{1}{93.0}{0.930}{}
\nlset{single-head-linear/set0.1/drop/checked-theses-cover-f1}{0.947}{}{1}{94.7}{0.947}{}
\nlset{single-head-linear/set0.1/drop/checked-theses-equivalence-f1}{0.811}{}{1}{81.1}{0.811}{}
\nlset{single-head-linear/set0.1/drop/checked-theses-forward-f1}{0.789}{}{1}{78.9}{0.789}{}
\nlset{single-head-linear/set0.1/drop/checked-theses-independence-f1}{0.783}{}{1}{78.3}{0.783}{}
\nlset{single-head-linear/set0.1/drop/checked-theses-negation-f1}{0.950}{}{1}{95.0}{0.950}{}
\nlset{single-head-linear/set0.1/drop/checked-theses-reverse-f1}{0.947}{}{1}{94.7}{0.947}{}
\nlset{single-head-linear/set0.1/drop/far-errors}{0.106}{}{1}{10.6}{0.106}{}
\nlset{single-head-linear/set0.1/drop/fracas-all-acc}{0.760}{}{1}{76.0}{0.760}{}
\nlset{single-head-linear/set0.1/drop/fracas-single-acc}{0.809}{}{1}{80.9}{0.809}{}
\nlset{single-head-linear/set0.1/drop/lingnli-acc}{0.822}{}{1}{82.2}{0.822}{}
\nlset{single-head-linear/set0.1/drop/med-acc}{0.761}{}{1}{76.1}{0.761}{}
\nlset{single-head-linear/set0.1/drop/mnli-mm-acc}{0.867}{}{1}{86.7}{0.867}{}
\nlset{single-head-linear/set0.1/drop/mnli-mm-eq-share}{0.226}{}{1}{22.6}{0.226}{}
\nlset{single-head-linear/set0.1/drop/own-test-ece}{0.044}{}{1}{4.4}{0.044}{}
\nlset{single-head-linear/set0.1/drop/philosophy-test-f1}{0.774}{}{1}{77.4}{0.774}{}
\nlset{single-head-linear/set0.1/drop/philosophy-test-hard-f1}{0.679}{}{1}{67.9}{0.679}{}
\nlset{single-head-linear/set0.1/drop/sicck-acc}{0.688}{}{1}{68.8}{0.688}{}
\nlset{single-head-linear/set0.1/drop/sick-test-acc}{0.868}{}{1}{86.8}{0.868}{}
\nlset{single-head-linear/set0.1/drop/sick7-alternation-f1}{0.781}{}{1}{78.1}{0.781}{}
\nlset{single-head-linear/set0.1/drop/sick7-f1}{0.802}{}{1}{80.2}{0.802}{}
\nlset{single-head-linear/set0.1/drop/sick7-far-errors}{0.072}{}{1}{7.2}{0.072}{}
\nlset{single-head-linear/set0.1/drop/sick7-negation-f1}{0.956}{}{1}{95.6}{0.956}{}
\nlset{single-head-linear/set0.1/drop/wanli-acc}{0.766}{}{1}{76.6}{0.766}{}
\nlset{single-head-linear/set0.1/replace/agree-anli-test-acc}{0.790}{}{1}{79.0}{0.790}{}
\nlset{single-head-linear/set0.1/replace/agree-anli-test-n}{1751}{}{1}{1751}{1751}{}
\nlset{single-head-linear/set0.1/replace/agree-lingnli-dev-acc}{0.922}{}{1}{92.2}{0.922}{}
\nlset{single-head-linear/set0.1/replace/agree-lingnli-dev-n}{4668}{}{1}{4668}{4668}{}
\nlset{single-head-linear/set0.1/replace/agree-mnli-mismatched-acc}{0.936}{}{1}{93.6}{0.936}{}
\nlset{single-head-linear/set0.1/replace/agree-mnli-mismatched-n}{6673}{}{1}{6673}{6673}{}
\nlset{single-head-linear/set0.1/replace/agree-sick-acc}{0.871}{}{1}{87.1}{0.871}{}
\nlset{single-head-linear/set0.1/replace/agree-sick-n}{4408}{}{1}{4408}{4408}{}
\nlset{single-head-linear/set0.1/replace/agree-wanli-test-acc}{0.894}{}{1}{89.4}{0.894}{}
\nlset{single-head-linear/set0.1/replace/agree-wanli-test-n}{3744}{}{1}{3744}{3744}{}
\nlset{single-head-linear/set0.1/replace/all-anli-test-acc}{0.634}{}{1}{63.4}{0.634}{}
\nlset{single-head-linear/set0.1/replace/all-anli-test-n}{2426}{}{1}{2426}{2426}{}
\nlset{single-head-linear/set0.1/replace/all-lingnli-dev-acc}{0.735}{}{1}{73.5}{0.735}{}
\nlset{single-head-linear/set0.1/replace/all-lingnli-dev-n}{6994}{}{1}{6994}{6994}{}
\nlset{single-head-linear/set0.1/replace/all-mnli-mismatched-acc}{0.811}{}{1}{81.1}{0.811}{}
\nlset{single-head-linear/set0.1/replace/all-mnli-mismatched-n}{8996}{}{1}{8996}{8996}{}
\nlset{single-head-linear/set0.1/replace/all-sick-acc}{0.807}{}{1}{80.7}{0.807}{}
\nlset{single-head-linear/set0.1/replace/all-sick-n}{4888}{}{1}{4888}{4888}{}
\nlset{single-head-linear/set0.1/replace/all-wanli-test-acc}{0.754}{}{1}{75.4}{0.754}{}
\nlset{single-head-linear/set0.1/replace/all-wanli-test-n}{4845}{}{1}{4845}{4845}{}
\nlset{single-head-linear/set0.1/replace/anli-acc}{0.629}{}{1}{62.9}{0.629}{}
\nlset{single-head-linear/set0.1/replace/checked-terms-acc}{0.371}{}{1}{37.1}{0.371}{}
\nlset{single-head-linear/set0.1/replace/checked-terms-alternation-f1}{0.375}{}{1}{37.5}{0.375}{}
\nlset{single-head-linear/set0.1/replace/checked-terms-cover-f1}{0.429}{}{1}{42.9}{0.429}{}
\nlset{single-head-linear/set0.1/replace/checked-terms-equivalence-f1}{0.320}{}{1}{32.0}{0.320}{}
\nlset{single-head-linear/set0.1/replace/checked-terms-forward-f1}{0.588}{}{1}{58.8}{0.588}{}
\nlset{single-head-linear/set0.1/replace/checked-terms-independence-f1}{0.299}{}{1}{29.9}{0.299}{}
\nlset{single-head-linear/set0.1/replace/checked-terms-negation-f1}{0.095}{}{1}{9.5}{0.095}{}
\nlset{single-head-linear/set0.1/replace/checked-terms-reverse-f1}{0.545}{}{1}{54.5}{0.545}{}
\nlset{single-head-linear/set0.1/replace/checked-theses-acc}{0.907}{}{1}{90.7}{0.907}{}
\nlset{single-head-linear/set0.1/replace/checked-theses-alternation-f1}{0.927}{}{1}{92.7}{0.927}{}
\nlset{single-head-linear/set0.1/replace/checked-theses-cover-f1}{0.947}{}{1}{94.7}{0.947}{}
\nlset{single-head-linear/set0.1/replace/checked-theses-equivalence-f1}{0.889}{}{1}{88.9}{0.889}{}
\nlset{single-head-linear/set0.1/replace/checked-theses-forward-f1}{0.842}{}{1}{84.2}{0.842}{}
\nlset{single-head-linear/set0.1/replace/checked-theses-independence-f1}{0.870}{}{1}{87.0}{0.870}{}
\nlset{single-head-linear/set0.1/replace/checked-theses-negation-f1}{0.950}{}{1}{95.0}{0.950}{}
\nlset{single-head-linear/set0.1/replace/checked-theses-reverse-f1}{0.927}{}{1}{92.7}{0.927}{}
\nlset{single-head-linear/set0.1/replace/far-errors}{0.098}{}{1}{9.8}{0.098}{}
\nlset{single-head-linear/set0.1/replace/fracas-all-acc}{0.743}{}{1}{74.3}{0.743}{}
\nlset{single-head-linear/set0.1/replace/fracas-single-acc}{0.770}{}{1}{77.0}{0.770}{}
\nlset{single-head-linear/set0.1/replace/lingnli-acc}{0.732}{}{1}{73.2}{0.732}{}
\nlset{single-head-linear/set0.1/replace/med-acc}{0.792}{}{1}{79.2}{0.792}{}
\nlset{single-head-linear/set0.1/replace/mnli-mm-acc}{0.804}{}{1}{80.4}{0.804}{}
\nlset{single-head-linear/set0.1/replace/mnli-mm-eq-share}{0.206}{}{1}{20.6}{0.206}{}
\nlset{single-head-linear/set0.1/replace/own-test-ece}{0.045}{}{1}{4.5}{0.045}{}
\nlset{single-head-linear/set0.1/replace/philosophy-test-f1}{0.782}{}{1}{78.2}{0.782}{}
\nlset{single-head-linear/set0.1/replace/philosophy-test-hard-f1}{0.684}{}{1}{68.4}{0.684}{}
\nlset{single-head-linear/set0.1/replace/sicck-acc}{0.657}{}{1}{65.7}{0.657}{}
\nlset{single-head-linear/set0.1/replace/sick-test-acc}{0.824}{}{1}{82.4}{0.824}{}
\nlset{single-head-linear/set0.1/replace/sick7-alternation-f1}{0.667}{}{1}{66.7}{0.667}{}
\nlset{single-head-linear/set0.1/replace/sick7-f1}{0.770}{}{1}{77.0}{0.770}{}
\nlset{single-head-linear/set0.1/replace/sick7-far-errors}{0.068}{}{1}{6.8}{0.068}{}
\nlset{single-head-linear/set0.1/replace/sick7-negation-f1}{0.955}{}{1}{95.5}{0.955}{}
\nlset{single-head-linear/set0.1/replace/wanli-acc}{0.751}{}{1}{75.1}{0.751}{}
\nlset{single-head-linear/set0.3/crowd/agree-anli-test-acc}{0.728}{}{1}{72.8}{0.728}{}
\nlset{single-head-linear/set0.3/crowd/agree-anli-test-n}{1751}{}{1}{1751}{1751}{}
\nlset{single-head-linear/set0.3/crowd/agree-lingnli-dev-acc}{0.924}{}{1}{92.4}{0.924}{}
\nlset{single-head-linear/set0.3/crowd/agree-lingnli-dev-n}{4668}{}{1}{4668}{4668}{}
\nlset{single-head-linear/set0.3/crowd/agree-mnli-mismatched-acc}{0.938}{}{1}{93.8}{0.938}{}
\nlset{single-head-linear/set0.3/crowd/agree-mnli-mismatched-n}{6673}{}{1}{6673}{6673}{}
\nlset{single-head-linear/set0.3/crowd/agree-sick-acc}{0.903}{}{1}{90.3}{0.903}{}
\nlset{single-head-linear/set0.3/crowd/agree-sick-n}{4408}{}{1}{4408}{4408}{}
\nlset{single-head-linear/set0.3/crowd/agree-wanli-test-acc}{0.825}{}{1}{82.5}{0.825}{}
\nlset{single-head-linear/set0.3/crowd/agree-wanli-test-n}{3744}{}{1}{3744}{3744}{}
\nlset{single-head-linear/set0.3/crowd/all-anli-test-acc}{0.679}{}{1}{67.9}{0.679}{}
\nlset{single-head-linear/set0.3/crowd/all-anli-test-n}{2426}{}{1}{2426}{2426}{}
\nlset{single-head-linear/set0.3/crowd/all-lingnli-dev-acc}{0.888}{}{1}{88.8}{0.888}{}
\nlset{single-head-linear/set0.3/crowd/all-lingnli-dev-n}{6994}{}{1}{6994}{6994}{}
\nlset{single-head-linear/set0.3/crowd/all-mnli-mismatched-acc}{0.910}{}{1}{91.0}{0.910}{}
\nlset{single-head-linear/set0.3/crowd/all-mnli-mismatched-n}{8996}{}{1}{8996}{8996}{}
\nlset{single-head-linear/set0.3/crowd/all-sick-acc}{0.883}{}{1}{88.3}{0.883}{}
\nlset{single-head-linear/set0.3/crowd/all-sick-n}{4888}{}{1}{4888}{4888}{}
\nlset{single-head-linear/set0.3/crowd/all-wanli-test-acc}{0.762}{}{1}{76.2}{0.762}{}
\nlset{single-head-linear/set0.3/crowd/all-wanli-test-n}{4845}{}{1}{4845}{4845}{}
\nlset{single-head-linear/set0.3/crowd/anli-acc}{0.669}{}{1}{66.9}{0.669}{}
\nlset{single-head-linear/set0.3/crowd/checked-terms-acc}{0.314}{}{1}{31.4}{0.314}{}
\nlset{single-head-linear/set0.3/crowd/checked-terms-alternation-f1}{0.350}{}{1}{35.0}{0.350}{}
\nlset{single-head-linear/set0.3/crowd/checked-terms-cover-f1}{0.091}{}{1}{9.1}{0.091}{}
\nlset{single-head-linear/set0.3/crowd/checked-terms-equivalence-f1}{0.240}{}{1}{24.0}{0.240}{}
\nlset{single-head-linear/set0.3/crowd/checked-terms-forward-f1}{0.444}{}{1}{44.4}{0.444}{}
\nlset{single-head-linear/set0.3/crowd/checked-terms-independence-f1}{0.324}{}{1}{32.4}{0.324}{}
\nlset{single-head-linear/set0.3/crowd/checked-terms-negation-f1}{0.095}{}{1}{9.5}{0.095}{}
\nlset{single-head-linear/set0.3/crowd/checked-terms-reverse-f1}{0.452}{}{1}{45.2}{0.452}{}
\nlset{single-head-linear/set0.3/crowd/checked-theses-acc}{0.829}{}{1}{82.9}{0.829}{}
\nlset{single-head-linear/set0.3/crowd/checked-theses-alternation-f1}{0.889}{}{1}{88.9}{0.889}{}
\nlset{single-head-linear/set0.3/crowd/checked-theses-cover-f1}{0.889}{}{1}{88.9}{0.889}{}
\nlset{single-head-linear/set0.3/crowd/checked-theses-equivalence-f1}{0.703}{}{1}{70.3}{0.703}{}
\nlset{single-head-linear/set0.3/crowd/checked-theses-forward-f1}{0.757}{}{1}{75.7}{0.757}{}
\nlset{single-head-linear/set0.3/crowd/checked-theses-independence-f1}{0.818}{}{1}{81.8}{0.818}{}
\nlset{single-head-linear/set0.3/crowd/checked-theses-negation-f1}{0.950}{}{1}{95.0}{0.950}{}
\nlset{single-head-linear/set0.3/crowd/checked-theses-reverse-f1}{0.780}{}{1}{78.0}{0.780}{}
\nlset{single-head-linear/set0.3/crowd/far-errors}{0.094}{}{1}{9.4}{0.094}{}
\nlset{single-head-linear/set0.3/crowd/fracas-all-acc}{0.740}{}{1}{74.0}{0.740}{}
\nlset{single-head-linear/set0.3/crowd/fracas-single-acc}{0.787}{}{1}{78.7}{0.787}{}
\nlset{single-head-linear/set0.3/crowd/lingnli-acc}{0.885}{}{1}{88.5}{0.885}{}
\nlset{single-head-linear/set0.3/crowd/med-acc}{0.717}{}{1}{71.7}{0.717}{}
\nlset{single-head-linear/set0.3/crowd/mnli-mm-acc}{0.903}{}{1}{90.3}{0.903}{}
\nlset{single-head-linear/set0.3/crowd/mnli-mm-eq-share}{0.223}{}{1}{22.3}{0.223}{}
\nlset{single-head-linear/set0.3/crowd/own-test-ece}{0.042}{}{1}{4.2}{0.042}{}
\nlset{single-head-linear/set0.3/crowd/philosophy-test-f1}{0.718}{}{1}{71.8}{0.718}{}
\nlset{single-head-linear/set0.3/crowd/philosophy-test-hard-f1}{0.633}{}{1}{63.3}{0.633}{}
\nlset{single-head-linear/set0.3/crowd/sicck-acc}{0.666}{}{1}{66.6}{0.666}{}
\nlset{single-head-linear/set0.3/crowd/sick-test-acc}{0.856}{}{1}{85.6}{0.856}{}
\nlset{single-head-linear/set0.3/crowd/sick7-alternation-f1}{0.700}{}{1}{70.0}{0.700}{}
\nlset{single-head-linear/set0.3/crowd/sick7-f1}{0.783}{}{1}{78.3}{0.783}{}
\nlset{single-head-linear/set0.3/crowd/sick7-far-errors}{0.060}{}{1}{6.0}{0.060}{}
\nlset{single-head-linear/set0.3/crowd/sick7-negation-f1}{0.947}{}{1}{94.7}{0.947}{}
\nlset{single-head-linear/set0.3/crowd/wanli-acc}{0.760}{}{1}{76.0}{0.760}{}
\nlset{single-head-linear/set0.3/drop/agree-anli-test-acc}{0.782}{0.007}{3}{78.2}{0.782 \pm 0.007}{0.7}
\nlset{single-head-linear/set0.3/drop/agree-anli-test-n}{1751}{0.000}{3}{1751}{1751 \pm 0.000}{}
\nlset{single-head-linear/set0.3/drop/agree-lingnli-dev-acc}{0.943}{0.002}{3}{94.3}{0.943 \pm 0.002}{0.2}
\nlset{single-head-linear/set0.3/drop/agree-lingnli-dev-n}{4668}{0.000}{3}{4668}{4668 \pm 0.000}{}
\nlset{single-head-linear/set0.3/drop/agree-mnli-mismatched-acc}{0.953}{0.003}{3}{95.3}{0.953 \pm 0.003}{0.3}
\nlset{single-head-linear/set0.3/drop/agree-mnli-mismatched-n}{6673}{0.000}{3}{6673}{6673 \pm 0.000}{}
\nlset{single-head-linear/set0.3/drop/agree-sick-acc}{0.908}{0.001}{3}{90.8}{0.908 \pm 0.001}{0.1}
\nlset{single-head-linear/set0.3/drop/agree-sick-n}{4408}{0.000}{3}{4408}{4408 \pm 0.000}{}
\nlset{single-head-linear/set0.3/drop/agree-wanli-test-acc}{0.889}{0.002}{3}{88.9}{0.889 \pm 0.002}{0.2}
\nlset{single-head-linear/set0.3/drop/agree-wanli-test-n}{3744}{0.000}{3}{3744}{3744 \pm 0.000}{}
\nlset{single-head-linear/set0.3/drop/all-anli-test-acc}{0.666}{0.007}{3}{66.6}{0.666 \pm 0.007}{0.7}
\nlset{single-head-linear/set0.3/drop/all-anli-test-n}{2426}{0.000}{3}{2426}{2426 \pm 0.000}{}
\nlset{single-head-linear/set0.3/drop/all-lingnli-dev-acc}{0.822}{0.001}{3}{82.2}{0.822 \pm 0.001}{0.1}
\nlset{single-head-linear/set0.3/drop/all-lingnli-dev-n}{6994}{0.000}{3}{6994}{6994 \pm 0.000}{}
\nlset{single-head-linear/set0.3/drop/all-mnli-mismatched-acc}{0.878}{0.002}{3}{87.8}{0.878 \pm 0.002}{0.2}
\nlset{single-head-linear/set0.3/drop/all-mnli-mismatched-n}{8996}{0.000}{3}{8996}{8996 \pm 0.000}{}
\nlset{single-head-linear/set0.3/drop/all-sick-acc}{0.873}{0.001}{3}{87.3}{0.873 \pm 0.001}{0.1}
\nlset{single-head-linear/set0.3/drop/all-sick-n}{4888}{0.000}{3}{4888}{4888 \pm 0.000}{}
\nlset{single-head-linear/set0.3/drop/all-wanli-test-acc}{0.764}{0.003}{3}{76.4}{0.764 \pm 0.003}{0.3}
\nlset{single-head-linear/set0.3/drop/all-wanli-test-n}{4845}{0.000}{3}{4845}{4845 \pm 0.000}{}
\nlset{single-head-linear/set0.3/drop/anli-acc}{0.659}{0.005}{3}{65.9}{0.659 \pm 0.005}{0.5}
\nlset{single-head-linear/set0.3/drop/checked-terms-acc}{0.350}{0.029}{3}{35.0}{0.350 \pm 0.029}{2.9}
\nlset{single-head-linear/set0.3/drop/checked-terms-alternation-f1}{0.356}{0.064}{3}{35.6}{0.356 \pm 0.064}{6.4}
\nlset{single-head-linear/set0.3/drop/checked-terms-cover-f1}{0.280}{0.095}{3}{28.0}{0.280 \pm 0.095}{9.5}
\nlset{single-head-linear/set0.3/drop/checked-terms-equivalence-f1}{0.259}{0.103}{3}{25.9}{0.259 \pm 0.103}{10.3}
\nlset{single-head-linear/set0.3/drop/checked-terms-forward-f1}{0.560}{0.033}{3}{56.0}{0.560 \pm 0.033}{3.3}
\nlset{single-head-linear/set0.3/drop/checked-terms-independence-f1}{0.285}{0.015}{3}{28.5}{0.285 \pm 0.015}{1.5}
\nlset{single-head-linear/set0.3/drop/checked-terms-negation-f1}{0.124}{0.050}{3}{12.4}{0.124 \pm 0.050}{5.0}
\nlset{single-head-linear/set0.3/drop/checked-terms-reverse-f1}{0.575}{0.027}{3}{57.5}{0.575 \pm 0.027}{2.7}
\nlset{single-head-linear/set0.3/drop/checked-theses-acc}{0.888}{0.011}{3}{88.8}{0.888 \pm 0.011}{1.1}
\nlset{single-head-linear/set0.3/drop/checked-theses-alternation-f1}{0.923}{0.012}{3}{92.3}{0.923 \pm 0.012}{1.2}
\nlset{single-head-linear/set0.3/drop/checked-theses-cover-f1}{0.956}{0.016}{3}{95.6}{0.956 \pm 0.016}{1.6}
\nlset{single-head-linear/set0.3/drop/checked-theses-equivalence-f1}{0.841}{0.045}{3}{84.1}{0.841 \pm 0.045}{4.5}
\nlset{single-head-linear/set0.3/drop/checked-theses-forward-f1}{0.818}{0.035}{3}{81.8}{0.818 \pm 0.035}{3.5}
\nlset{single-head-linear/set0.3/drop/checked-theses-independence-f1}{0.812}{0.034}{3}{81.2}{0.812 \pm 0.034}{3.4}
\nlset{single-head-linear/set0.3/drop/checked-theses-negation-f1}{0.958}{0.014}{3}{95.8}{0.958 \pm 0.014}{1.4}
\nlset{single-head-linear/set0.3/drop/checked-theses-reverse-f1}{0.905}{0.022}{3}{90.5}{0.905 \pm 0.022}{2.2}
\nlset{single-head-linear/set0.3/drop/far-errors}{0.110}{0.003}{3}{11.0}{0.110 \pm 0.003}{0.3}
\nlset{single-head-linear/set0.3/drop/fracas-all-acc}{0.749}{0.010}{3}{74.9}{0.749 \pm 0.010}{1.0}
\nlset{single-head-linear/set0.3/drop/fracas-single-acc}{0.798}{0.014}{3}{79.8}{0.798 \pm 0.014}{1.4}
\nlset{single-head-linear/set0.3/drop/lingnli-acc}{0.819}{0.001}{3}{81.9}{0.819 \pm 0.001}{0.1}
\nlset{single-head-linear/set0.3/drop/med-acc}{0.749}{0.028}{3}{74.9}{0.749 \pm 0.028}{2.8}
\nlset{single-head-linear/set0.3/drop/mnli-mm-acc}{0.868}{0.003}{3}{86.8}{0.868 \pm 0.003}{0.3}
\nlset{single-head-linear/set0.3/drop/mnli-mm-eq-share}{0.221}{0.001}{3}{22.1}{0.221 \pm 0.001}{0.1}
\nlset{single-head-linear/set0.3/drop/own-test-ece}{0.044}{0.001}{3}{4.4}{0.044 \pm 0.001}{0.1}
\nlset{single-head-linear/set0.3/drop/philosophy-test-f1}{0.779}{0.003}{3}{77.9}{0.779 \pm 0.003}{0.3}
\nlset{single-head-linear/set0.3/drop/philosophy-test-hard-f1}{0.683}{0.004}{3}{68.3}{0.683 \pm 0.004}{0.4}
\nlset{single-head-linear/set0.3/drop/sicck-acc}{0.689}{0.008}{3}{68.9}{0.689 \pm 0.008}{0.8}
\nlset{single-head-linear/set0.3/drop/sick-test-acc}{0.863}{0.004}{3}{86.3}{0.863 \pm 0.004}{0.4}
\nlset{single-head-linear/set0.3/drop/sick7-alternation-f1}{0.769}{0.009}{3}{76.9}{0.769 \pm 0.009}{0.9}
\nlset{single-head-linear/set0.3/drop/sick7-f1}{0.800}{0.006}{3}{80.0}{0.800 \pm 0.006}{0.6}
\nlset{single-head-linear/set0.3/drop/sick7-far-errors}{0.078}{0.004}{3}{7.8}{0.078 \pm 0.004}{0.4}
\nlset{single-head-linear/set0.3/drop/sick7-negation-f1}{0.953}{0.003}{3}{95.3}{0.953 \pm 0.003}{0.3}
\nlset{single-head-linear/set0.3/drop/wanli-acc}{0.761}{0.004}{3}{76.1}{0.761 \pm 0.004}{0.4}
\nlset{single-head-linear/set0.3/replace/agree-anli-test-acc}{0.798}{}{1}{79.8}{0.798}{}
\nlset{single-head-linear/set0.3/replace/agree-anli-test-n}{1751}{}{1}{1751}{1751}{}
\nlset{single-head-linear/set0.3/replace/agree-lingnli-dev-acc}{0.925}{}{1}{92.5}{0.925}{}
\nlset{single-head-linear/set0.3/replace/agree-lingnli-dev-n}{4668}{}{1}{4668}{4668}{}
\nlset{single-head-linear/set0.3/replace/agree-mnli-mismatched-acc}{0.939}{}{1}{93.9}{0.939}{}
\nlset{single-head-linear/set0.3/replace/agree-mnli-mismatched-n}{6673}{}{1}{6673}{6673}{}
\nlset{single-head-linear/set0.3/replace/agree-sick-acc}{0.876}{}{1}{87.6}{0.876}{}
\nlset{single-head-linear/set0.3/replace/agree-sick-n}{4408}{}{1}{4408}{4408}{}
\nlset{single-head-linear/set0.3/replace/agree-wanli-test-acc}{0.893}{}{1}{89.3}{0.893}{}
\nlset{single-head-linear/set0.3/replace/agree-wanli-test-n}{3744}{}{1}{3744}{3744}{}
\nlset{single-head-linear/set0.3/replace/all-anli-test-acc}{0.649}{}{1}{64.9}{0.649}{}
\nlset{single-head-linear/set0.3/replace/all-anli-test-n}{2426}{}{1}{2426}{2426}{}
\nlset{single-head-linear/set0.3/replace/all-lingnli-dev-acc}{0.741}{}{1}{74.1}{0.741}{}
\nlset{single-head-linear/set0.3/replace/all-lingnli-dev-n}{6994}{}{1}{6994}{6994}{}
\nlset{single-head-linear/set0.3/replace/all-mnli-mismatched-acc}{0.816}{}{1}{81.6}{0.816}{}
\nlset{single-head-linear/set0.3/replace/all-mnli-mismatched-n}{8996}{}{1}{8996}{8996}{}
\nlset{single-head-linear/set0.3/replace/all-sick-acc}{0.811}{}{1}{81.1}{0.811}{}
\nlset{single-head-linear/set0.3/replace/all-sick-n}{4888}{}{1}{4888}{4888}{}
\nlset{single-head-linear/set0.3/replace/all-wanli-test-acc}{0.754}{}{1}{75.4}{0.754}{}
\nlset{single-head-linear/set0.3/replace/all-wanli-test-n}{4845}{}{1}{4845}{4845}{}
\nlset{single-head-linear/set0.3/replace/anli-acc}{0.641}{}{1}{64.1}{0.641}{}
\nlset{single-head-linear/set0.3/replace/checked-terms-acc}{0.343}{}{1}{34.3}{0.343}{}
\nlset{single-head-linear/set0.3/replace/checked-terms-alternation-f1}{0.357}{}{1}{35.7}{0.357}{}
\nlset{single-head-linear/set0.3/replace/checked-terms-cover-f1}{0.240}{}{1}{24.0}{0.240}{}
\nlset{single-head-linear/set0.3/replace/checked-terms-equivalence-f1}{0.296}{}{1}{29.6}{0.296}{}
\nlset{single-head-linear/set0.3/replace/checked-terms-forward-f1}{0.588}{}{1}{58.8}{0.588}{}
\nlset{single-head-linear/set0.3/replace/checked-terms-independence-f1}{0.275}{}{1}{27.5}{0.275}{}
\nlset{single-head-linear/set0.3/replace/checked-terms-negation-f1}{0.091}{}{1}{9.1}{0.091}{}
\nlset{single-head-linear/set0.3/replace/checked-terms-reverse-f1}{0.571}{}{1}{57.1}{0.571}{}
\nlset{single-head-linear/set0.3/replace/checked-theses-acc}{0.893}{}{1}{89.3}{0.893}{}
\nlset{single-head-linear/set0.3/replace/checked-theses-alternation-f1}{0.927}{}{1}{92.7}{0.927}{}
\nlset{single-head-linear/set0.3/replace/checked-theses-cover-f1}{0.947}{}{1}{94.7}{0.947}{}
\nlset{single-head-linear/set0.3/replace/checked-theses-equivalence-f1}{0.824}{}{1}{82.4}{0.824}{}
\nlset{single-head-linear/set0.3/replace/checked-theses-forward-f1}{0.842}{}{1}{84.2}{0.842}{}
\nlset{single-head-linear/set0.3/replace/checked-theses-independence-f1}{0.851}{}{1}{85.1}{0.851}{}
\nlset{single-head-linear/set0.3/replace/checked-theses-negation-f1}{0.974}{}{1}{97.4}{0.974}{}
\nlset{single-head-linear/set0.3/replace/checked-theses-reverse-f1}{0.884}{}{1}{88.4}{0.884}{}
\nlset{single-head-linear/set0.3/replace/far-errors}{0.100}{}{1}{10.0}{0.100}{}
\nlset{single-head-linear/set0.3/replace/fracas-all-acc}{0.754}{}{1}{75.4}{0.754}{}
\nlset{single-head-linear/set0.3/replace/fracas-single-acc}{0.776}{}{1}{77.6}{0.776}{}
\nlset{single-head-linear/set0.3/replace/lingnli-acc}{0.736}{}{1}{73.6}{0.736}{}
\nlset{single-head-linear/set0.3/replace/med-acc}{0.801}{}{1}{80.1}{0.801}{}
\nlset{single-head-linear/set0.3/replace/mnli-mm-acc}{0.807}{}{1}{80.7}{0.807}{}
\nlset{single-head-linear/set0.3/replace/mnli-mm-eq-share}{0.204}{}{1}{20.4}{0.204}{}
\nlset{single-head-linear/set0.3/replace/own-test-ece}{0.043}{}{1}{4.3}{0.043}{}
\nlset{single-head-linear/set0.3/replace/philosophy-test-f1}{0.779}{}{1}{77.9}{0.779}{}
\nlset{single-head-linear/set0.3/replace/philosophy-test-hard-f1}{0.685}{}{1}{68.5}{0.685}{}
\nlset{single-head-linear/set0.3/replace/sicck-acc}{0.653}{}{1}{65.3}{0.653}{}
\nlset{single-head-linear/set0.3/replace/sick-test-acc}{0.829}{}{1}{82.9}{0.829}{}
\nlset{single-head-linear/set0.3/replace/sick7-alternation-f1}{0.685}{}{1}{68.5}{0.685}{}
\nlset{single-head-linear/set0.3/replace/sick7-f1}{0.771}{}{1}{77.1}{0.771}{}
\nlset{single-head-linear/set0.3/replace/sick7-far-errors}{0.066}{}{1}{6.6}{0.066}{}
\nlset{single-head-linear/set0.3/replace/sick7-negation-f1}{0.957}{}{1}{95.7}{0.957}{}
\nlset{single-head-linear/set0.3/replace/wanli-acc}{0.750}{}{1}{75.0}{0.750}{}
\nlset{single-head-linear/set0/crowd/agree-anli-test-acc}{0.725}{}{1}{72.5}{0.725}{}
\nlset{single-head-linear/set0/crowd/agree-anli-test-n}{1751}{}{1}{1751}{1751}{}
\nlset{single-head-linear/set0/crowd/agree-lingnli-dev-acc}{0.923}{}{1}{92.3}{0.923}{}
\nlset{single-head-linear/set0/crowd/agree-lingnli-dev-n}{4668}{}{1}{4668}{4668}{}
\nlset{single-head-linear/set0/crowd/agree-mnli-mismatched-acc}{0.938}{}{1}{93.8}{0.938}{}
\nlset{single-head-linear/set0/crowd/agree-mnli-mismatched-n}{6673}{}{1}{6673}{6673}{}
\nlset{single-head-linear/set0/crowd/agree-sick-acc}{0.899}{}{1}{89.9}{0.899}{}
\nlset{single-head-linear/set0/crowd/agree-sick-n}{4408}{}{1}{4408}{4408}{}
\nlset{single-head-linear/set0/crowd/agree-wanli-test-acc}{0.834}{}{1}{83.4}{0.834}{}
\nlset{single-head-linear/set0/crowd/agree-wanli-test-n}{3744}{}{1}{3744}{3744}{}
\nlset{single-head-linear/set0/crowd/all-anli-test-acc}{0.677}{}{1}{67.7}{0.677}{}
\nlset{single-head-linear/set0/crowd/all-anli-test-n}{2426}{}{1}{2426}{2426}{}
\nlset{single-head-linear/set0/crowd/all-lingnli-dev-acc}{0.885}{}{1}{88.5}{0.885}{}
\nlset{single-head-linear/set0/crowd/all-lingnli-dev-n}{6994}{}{1}{6994}{6994}{}
\nlset{single-head-linear/set0/crowd/all-mnli-mismatched-acc}{0.910}{}{1}{91.0}{0.910}{}
\nlset{single-head-linear/set0/crowd/all-mnli-mismatched-n}{8996}{}{1}{8996}{8996}{}
\nlset{single-head-linear/set0/crowd/all-sick-acc}{0.880}{}{1}{88.0}{0.880}{}
\nlset{single-head-linear/set0/crowd/all-sick-n}{4888}{}{1}{4888}{4888}{}
\nlset{single-head-linear/set0/crowd/all-wanli-test-acc}{0.765}{}{1}{76.5}{0.765}{}
\nlset{single-head-linear/set0/crowd/all-wanli-test-n}{4845}{}{1}{4845}{4845}{}
\nlset{single-head-linear/set0/crowd/anli-acc}{0.667}{}{1}{66.8}{0.667}{}
\nlset{single-head-linear/set0/crowd/checked-terms-acc}{0.264}{}{1}{26.4}{0.264}{}
\nlset{single-head-linear/set0/crowd/checked-terms-alternation-f1}{0.235}{}{1}{23.5}{0.235}{}
\nlset{single-head-linear/set0/crowd/checked-terms-cover-f1}{0.174}{}{1}{17.4}{0.174}{}
\nlset{single-head-linear/set0/crowd/checked-terms-equivalence-f1}{0.242}{}{1}{24.2}{0.242}{}
\nlset{single-head-linear/set0/crowd/checked-terms-forward-f1}{0.438}{}{1}{43.8}{0.438}{}
\nlset{single-head-linear/set0/crowd/checked-terms-independence-f1}{0.243}{}{1}{24.3}{0.243}{}
\nlset{single-head-linear/set0/crowd/checked-terms-negation-f1}{0.182}{}{1}{18.2}{0.182}{}
\nlset{single-head-linear/set0/crowd/checked-terms-reverse-f1}{0.345}{}{1}{34.5}{0.345}{}
\nlset{single-head-linear/set0/crowd/checked-theses-acc}{0.743}{}{1}{74.3}{0.743}{}
\nlset{single-head-linear/set0/crowd/checked-theses-alternation-f1}{0.792}{}{1}{79.2}{0.792}{}
\nlset{single-head-linear/set0/crowd/checked-theses-cover-f1}{0.857}{}{1}{85.7}{0.857}{}
\nlset{single-head-linear/set0/crowd/checked-theses-equivalence-f1}{0.691}{}{1}{69.1}{0.691}{}
\nlset{single-head-linear/set0/crowd/checked-theses-forward-f1}{0.571}{}{1}{57.1}{0.571}{}
\nlset{single-head-linear/set0/crowd/checked-theses-independence-f1}{0.744}{}{1}{74.4}{0.744}{}
\nlset{single-head-linear/set0/crowd/checked-theses-negation-f1}{0.850}{}{1}{85.0}{0.850}{}
\nlset{single-head-linear/set0/crowd/checked-theses-reverse-f1}{0.645}{}{1}{64.5}{0.645}{}
\nlset{single-head-linear/set0/crowd/far-errors}{0.140}{}{1}{14.0}{0.140}{}
\nlset{single-head-linear/set0/crowd/fracas-all-acc}{0.728}{}{1}{72.8}{0.728}{}
\nlset{single-head-linear/set0/crowd/fracas-single-acc}{0.754}{}{1}{75.4}{0.754}{}
\nlset{single-head-linear/set0/crowd/lingnli-acc}{0.883}{}{1}{88.3}{0.883}{}
\nlset{single-head-linear/set0/crowd/med-acc}{0.731}{}{1}{73.1}{0.731}{}
\nlset{single-head-linear/set0/crowd/mnli-mm-acc}{0.903}{}{1}{90.3}{0.903}{}
\nlset{single-head-linear/set0/crowd/mnli-mm-eq-share}{0.681}{}{1}{68.1}{0.681}{}
\nlset{single-head-linear/set0/crowd/own-test-ece}{0.059}{}{1}{5.9}{0.059}{}
\nlset{single-head-linear/set0/crowd/philosophy-test-f1}{0.676}{}{1}{67.6}{0.676}{}
\nlset{single-head-linear/set0/crowd/philosophy-test-hard-f1}{0.556}{}{1}{55.6}{0.556}{}
\nlset{single-head-linear/set0/crowd/sicck-acc}{0.666}{}{1}{66.6}{0.666}{}
\nlset{single-head-linear/set0/crowd/sick-test-acc}{0.849}{}{1}{84.9}{0.849}{}
\nlset{single-head-linear/set0/crowd/sick7-alternation-f1}{0.668}{}{1}{66.8}{0.668}{}
\nlset{single-head-linear/set0/crowd/sick7-f1}{0.774}{}{1}{77.4}{0.774}{}
\nlset{single-head-linear/set0/crowd/sick7-far-errors}{0.074}{}{1}{7.4}{0.074}{}
\nlset{single-head-linear/set0/crowd/sick7-negation-f1}{0.936}{}{1}{93.6}{0.936}{}
\nlset{single-head-linear/set0/crowd/wanli-acc}{0.763}{}{1}{76.3}{0.763}{}
\nlset{single-head-linear/set0/drop/agree-anli-test-acc}{0.774}{0.011}{3}{77.4}{0.774 \pm 0.011}{1.1}
\nlset{single-head-linear/set0/drop/agree-anli-test-n}{1751}{0.000}{3}{1751}{1751 \pm 0.000}{}
\nlset{single-head-linear/set0/drop/agree-lingnli-dev-acc}{0.944}{0.001}{3}{94.4}{0.944 \pm 0.001}{0.1}
\nlset{single-head-linear/set0/drop/agree-lingnli-dev-n}{4668}{0.000}{3}{4668}{4668 \pm 0.000}{}
\nlset{single-head-linear/set0/drop/agree-mnli-mismatched-acc}{0.952}{0.001}{3}{95.2}{0.952 \pm 0.001}{0.1}
\nlset{single-head-linear/set0/drop/agree-mnli-mismatched-n}{6673}{0.000}{3}{6673}{6673 \pm 0.000}{}
\nlset{single-head-linear/set0/drop/agree-sick-acc}{0.907}{0.004}{3}{90.7}{0.907 \pm 0.004}{0.4}
\nlset{single-head-linear/set0/drop/agree-sick-n}{4408}{0.000}{3}{4408}{4408 \pm 0.000}{}
\nlset{single-head-linear/set0/drop/agree-wanli-test-acc}{0.893}{0.004}{3}{89.3}{0.893 \pm 0.004}{0.4}
\nlset{single-head-linear/set0/drop/agree-wanli-test-n}{3744}{0.000}{3}{3744}{3744 \pm 0.000}{}
\nlset{single-head-linear/set0/drop/all-anli-test-acc}{0.661}{0.006}{3}{66.1}{0.661 \pm 0.006}{0.6}
\nlset{single-head-linear/set0/drop/all-anli-test-n}{2426}{0.000}{3}{2426}{2426 \pm 0.000}{}
\nlset{single-head-linear/set0/drop/all-lingnli-dev-acc}{0.826}{0.005}{3}{82.6}{0.826 \pm 0.005}{0.5}
\nlset{single-head-linear/set0/drop/all-lingnli-dev-n}{6994}{0.000}{3}{6994}{6994 \pm 0.000}{}
\nlset{single-head-linear/set0/drop/all-mnli-mismatched-acc}{0.880}{0.002}{3}{88.0}{0.880 \pm 0.002}{0.2}
\nlset{single-head-linear/set0/drop/all-mnli-mismatched-n}{8996}{0.000}{3}{8996}{8996 \pm 0.000}{}
\nlset{single-head-linear/set0/drop/all-sick-acc}{0.873}{0.003}{3}{87.3}{0.873 \pm 0.003}{0.3}
\nlset{single-head-linear/set0/drop/all-sick-n}{4888}{0.000}{3}{4888}{4888 \pm 0.000}{}
\nlset{single-head-linear/set0/drop/all-wanli-test-acc}{0.769}{0.004}{3}{76.9}{0.769 \pm 0.004}{0.4}
\nlset{single-head-linear/set0/drop/all-wanli-test-n}{4845}{0.000}{3}{4845}{4845 \pm 0.000}{}
\nlset{single-head-linear/set0/drop/anli-acc}{0.652}{0.004}{3}{65.2}{0.652 \pm 0.004}{0.4}
\nlset{single-head-linear/set0/drop/checked-terms-acc}{0.321}{0.033}{3}{32.1}{0.321 \pm 0.033}{3.3}
\nlset{single-head-linear/set0/drop/checked-terms-alternation-f1}{0.360}{0.060}{3}{36.0}{0.360 \pm 0.060}{6.0}
\nlset{single-head-linear/set0/drop/checked-terms-cover-f1}{0.318}{0.067}{3}{31.8}{0.318 \pm 0.067}{6.7}
\nlset{single-head-linear/set0/drop/checked-terms-equivalence-f1}{0.204}{0.064}{3}{20.4}{0.204 \pm 0.064}{6.4}
\nlset{single-head-linear/set0/drop/checked-terms-forward-f1}{0.476}{0.022}{3}{47.6}{0.476 \pm 0.022}{2.2}
\nlset{single-head-linear/set0/drop/checked-terms-independence-f1}{0.254}{0.011}{3}{25.4}{0.254 \pm 0.011}{1.1}
\nlset{single-head-linear/set0/drop/checked-terms-negation-f1}{0.252}{0.153}{3}{25.2}{0.252 \pm 0.153}{15.3}
\nlset{single-head-linear/set0/drop/checked-terms-reverse-f1}{0.480}{0.053}{3}{48.0}{0.480 \pm 0.053}{5.3}
\nlset{single-head-linear/set0/drop/checked-theses-acc}{0.843}{0.007}{3}{84.3}{0.843 \pm 0.007}{0.7}
\nlset{single-head-linear/set0/drop/checked-theses-alternation-f1}{0.877}{0.012}{3}{87.7}{0.877 \pm 0.012}{1.2}
\nlset{single-head-linear/set0/drop/checked-theses-cover-f1}{0.947}{0.000}{3}{94.7}{0.947 \pm 0.000}{0.0}
\nlset{single-head-linear/set0/drop/checked-theses-equivalence-f1}{0.752}{0.018}{3}{75.2}{0.752 \pm 0.018}{1.8}
\nlset{single-head-linear/set0/drop/checked-theses-forward-f1}{0.651}{0.046}{3}{65.1}{0.651 \pm 0.046}{4.6}
\nlset{single-head-linear/set0/drop/checked-theses-independence-f1}{0.803}{0.022}{3}{80.3}{0.803 \pm 0.022}{2.2}
\nlset{single-head-linear/set0/drop/checked-theses-negation-f1}{0.924}{0.025}{3}{92.4}{0.924 \pm 0.025}{2.5}
\nlset{single-head-linear/set0/drop/checked-theses-reverse-f1}{0.928}{0.016}{3}{92.8}{0.928 \pm 0.016}{1.6}
\nlset{single-head-linear/set0/drop/far-errors}{0.113}{0.006}{3}{11.3}{0.113 \pm 0.006}{0.6}
\nlset{single-head-linear/set0/drop/fracas-all-acc}{0.743}{0.008}{3}{74.3}{0.743 \pm 0.008}{0.8}
\nlset{single-head-linear/set0/drop/fracas-single-acc}{0.785}{0.003}{3}{78.5}{0.785 \pm 0.003}{0.3}
\nlset{single-head-linear/set0/drop/lingnli-acc}{0.823}{0.004}{3}{82.3}{0.823 \pm 0.004}{0.4}
\nlset{single-head-linear/set0/drop/med-acc}{0.731}{0.012}{3}{73.1}{0.731 \pm 0.012}{1.2}
\nlset{single-head-linear/set0/drop/mnli-mm-acc}{0.870}{0.001}{3}{87.0}{0.870 \pm 0.001}{0.1}
\nlset{single-head-linear/set0/drop/mnli-mm-eq-share}{0.458}{0.057}{3}{45.8}{0.458 \pm 0.057}{5.7}
\nlset{single-head-linear/set0/drop/own-test-ece}{0.049}{0.004}{3}{4.9}{0.049 \pm 0.004}{0.4}
\nlset{single-head-linear/set0/drop/philosophy-test-f1}{0.752}{0.002}{3}{75.2}{0.752 \pm 0.002}{0.2}
\nlset{single-head-linear/set0/drop/philosophy-test-hard-f1}{0.643}{0.004}{3}{64.3}{0.643 \pm 0.004}{0.4}
\nlset{single-head-linear/set0/drop/sicck-acc}{0.675}{0.010}{3}{67.5}{0.675 \pm 0.010}{1.0}
\nlset{single-head-linear/set0/drop/sick-test-acc}{0.854}{0.007}{3}{85.4}{0.854 \pm 0.007}{0.7}
\nlset{single-head-linear/set0/drop/sick7-alternation-f1}{0.747}{0.012}{3}{74.7}{0.747 \pm 0.012}{1.2}
\nlset{single-head-linear/set0/drop/sick7-f1}{0.782}{0.011}{3}{78.2}{0.782 \pm 0.011}{1.1}
\nlset{single-head-linear/set0/drop/sick7-far-errors}{0.074}{0.006}{3}{7.4}{0.074 \pm 0.006}{0.6}
\nlset{single-head-linear/set0/drop/sick7-negation-f1}{0.939}{0.002}{3}{93.9}{0.939 \pm 0.002}{0.2}
\nlset{single-head-linear/set0/drop/wanli-acc}{0.765}{0.004}{3}{76.5}{0.765 \pm 0.004}{0.4}
\nlset{single-head-linear/set0/replace/agree-anli-test-acc}{0.778}{}{1}{77.8}{0.778}{}
\nlset{single-head-linear/set0/replace/agree-anli-test-n}{1751}{}{1}{1751}{1751}{}
\nlset{single-head-linear/set0/replace/agree-lingnli-dev-acc}{0.926}{}{1}{92.6}{0.926}{}
\nlset{single-head-linear/set0/replace/agree-lingnli-dev-n}{4668}{}{1}{4668}{4668}{}
\nlset{single-head-linear/set0/replace/agree-mnli-mismatched-acc}{0.932}{}{1}{93.2}{0.932}{}
\nlset{single-head-linear/set0/replace/agree-mnli-mismatched-n}{6673}{}{1}{6673}{6673}{}
\nlset{single-head-linear/set0/replace/agree-sick-acc}{0.875}{}{1}{87.5}{0.875}{}
\nlset{single-head-linear/set0/replace/agree-sick-n}{4408}{}{1}{4408}{4408}{}
\nlset{single-head-linear/set0/replace/agree-wanli-test-acc}{0.893}{}{1}{89.3}{0.893}{}
\nlset{single-head-linear/set0/replace/agree-wanli-test-n}{3744}{}{1}{3744}{3744}{}
\nlset{single-head-linear/set0/replace/all-anli-test-acc}{0.629}{}{1}{62.9}{0.629}{}
\nlset{single-head-linear/set0/replace/all-anli-test-n}{2426}{}{1}{2426}{2426}{}
\nlset{single-head-linear/set0/replace/all-lingnli-dev-acc}{0.738}{}{1}{73.8}{0.738}{}
\nlset{single-head-linear/set0/replace/all-lingnli-dev-n}{6994}{}{1}{6994}{6994}{}
\nlset{single-head-linear/set0/replace/all-mnli-mismatched-acc}{0.807}{}{1}{80.7}{0.807}{}
\nlset{single-head-linear/set0/replace/all-mnli-mismatched-n}{8996}{}{1}{8996}{8996}{}
\nlset{single-head-linear/set0/replace/all-sick-acc}{0.812}{}{1}{81.2}{0.812}{}
\nlset{single-head-linear/set0/replace/all-sick-n}{4888}{}{1}{4888}{4888}{}
\nlset{single-head-linear/set0/replace/all-wanli-test-acc}{0.753}{}{1}{75.3}{0.753}{}
\nlset{single-head-linear/set0/replace/all-wanli-test-n}{4845}{}{1}{4845}{4845}{}
\nlset{single-head-linear/set0/replace/anli-acc}{0.627}{}{1}{62.7}{0.627}{}
\nlset{single-head-linear/set0/replace/checked-terms-acc}{0.357}{}{1}{35.7}{0.357}{}
\nlset{single-head-linear/set0/replace/checked-terms-alternation-f1}{0.312}{}{1}{31.2}{0.312}{}
\nlset{single-head-linear/set0/replace/checked-terms-cover-f1}{0.444}{}{1}{44.4}{0.444}{}
\nlset{single-head-linear/set0/replace/checked-terms-equivalence-f1}{0.320}{}{1}{32.0}{0.320}{}
\nlset{single-head-linear/set0/replace/checked-terms-forward-f1}{0.556}{}{1}{55.6}{0.556}{}
\nlset{single-head-linear/set0/replace/checked-terms-independence-f1}{0.299}{}{1}{29.9}{0.299}{}
\nlset{single-head-linear/set0/replace/checked-terms-negation-f1}{0.095}{}{1}{9.5}{0.095}{}
\nlset{single-head-linear/set0/replace/checked-terms-reverse-f1}{0.500}{}{1}{50.0}{0.500}{}
\nlset{single-head-linear/set0/replace/checked-theses-acc}{0.900}{}{1}{90.0}{0.900}{}
\nlset{single-head-linear/set0/replace/checked-theses-alternation-f1}{0.884}{}{1}{88.4}{0.884}{}
\nlset{single-head-linear/set0/replace/checked-theses-cover-f1}{0.974}{}{1}{97.4}{0.974}{}
\nlset{single-head-linear/set0/replace/checked-theses-equivalence-f1}{0.889}{}{1}{88.9}{0.889}{}
\nlset{single-head-linear/set0/replace/checked-theses-forward-f1}{0.842}{}{1}{84.2}{0.842}{}
\nlset{single-head-linear/set0/replace/checked-theses-independence-f1}{0.851}{}{1}{85.1}{0.851}{}
\nlset{single-head-linear/set0/replace/checked-theses-negation-f1}{0.919}{}{1}{91.9}{0.919}{}
\nlset{single-head-linear/set0/replace/checked-theses-reverse-f1}{0.950}{}{1}{95.0}{0.950}{}
\nlset{single-head-linear/set0/replace/far-errors}{0.100}{}{1}{10.0}{0.100}{}
\nlset{single-head-linear/set0/replace/fracas-all-acc}{0.760}{}{1}{76.0}{0.760}{}
\nlset{single-head-linear/set0/replace/fracas-single-acc}{0.792}{}{1}{79.2}{0.792}{}
\nlset{single-head-linear/set0/replace/lingnli-acc}{0.735}{}{1}{73.5}{0.735}{}
\nlset{single-head-linear/set0/replace/med-acc}{0.797}{}{1}{79.7}{0.797}{}
\nlset{single-head-linear/set0/replace/mnli-mm-acc}{0.799}{}{1}{79.9}{0.799}{}
\nlset{single-head-linear/set0/replace/mnli-mm-eq-share}{0.230}{}{1}{23.0}{0.230}{}
\nlset{single-head-linear/set0/replace/own-test-ece}{0.043}{}{1}{4.3}{0.043}{}
\nlset{single-head-linear/set0/replace/philosophy-test-f1}{0.780}{}{1}{78.0}{0.780}{}
\nlset{single-head-linear/set0/replace/philosophy-test-hard-f1}{0.675}{}{1}{67.5}{0.675}{}
\nlset{single-head-linear/set0/replace/sicck-acc}{0.670}{}{1}{67.0}{0.670}{}
\nlset{single-head-linear/set0/replace/sick-test-acc}{0.821}{}{1}{82.1}{0.821}{}
\nlset{single-head-linear/set0/replace/sick7-alternation-f1}{0.671}{}{1}{67.1}{0.671}{}
\nlset{single-head-linear/set0/replace/sick7-f1}{0.766}{}{1}{76.6}{0.766}{}
\nlset{single-head-linear/set0/replace/sick7-far-errors}{0.067}{}{1}{6.7}{0.067}{}
\nlset{single-head-linear/set0/replace/sick7-negation-f1}{0.946}{}{1}{94.6}{0.946}{}
\nlset{single-head-linear/set0/replace/wanli-acc}{0.750}{}{1}{75.0}{0.750}{}
\nlset{single-head-linear/set1/crowd/agree-anli-test-acc}{0.722}{}{1}{72.2}{0.722}{}
\nlset{single-head-linear/set1/crowd/agree-anli-test-n}{1751}{}{1}{1751}{1751}{}
\nlset{single-head-linear/set1/crowd/agree-lingnli-dev-acc}{0.915}{}{1}{91.5}{0.915}{}
\nlset{single-head-linear/set1/crowd/agree-lingnli-dev-n}{4668}{}{1}{4668}{4668}{}
\nlset{single-head-linear/set1/crowd/agree-mnli-mismatched-acc}{0.938}{}{1}{93.8}{0.938}{}
\nlset{single-head-linear/set1/crowd/agree-mnli-mismatched-n}{6673}{}{1}{6673}{6673}{}
\nlset{single-head-linear/set1/crowd/agree-sick-acc}{0.903}{}{1}{90.3}{0.903}{}
\nlset{single-head-linear/set1/crowd/agree-sick-n}{4408}{}{1}{4408}{4408}{}
\nlset{single-head-linear/set1/crowd/agree-wanli-test-acc}{0.821}{}{1}{82.1}{0.821}{}
\nlset{single-head-linear/set1/crowd/agree-wanli-test-n}{3744}{}{1}{3744}{3744}{}
\nlset{single-head-linear/set1/crowd/all-anli-test-acc}{0.678}{}{1}{67.8}{0.678}{}
\nlset{single-head-linear/set1/crowd/all-anli-test-n}{2426}{}{1}{2426}{2426}{}
\nlset{single-head-linear/set1/crowd/all-lingnli-dev-acc}{0.881}{}{1}{88.1}{0.881}{}
\nlset{single-head-linear/set1/crowd/all-lingnli-dev-n}{6994}{}{1}{6994}{6994}{}
\nlset{single-head-linear/set1/crowd/all-mnli-mismatched-acc}{0.909}{}{1}{90.9}{0.909}{}
\nlset{single-head-linear/set1/crowd/all-mnli-mismatched-n}{8996}{}{1}{8996}{8996}{}
\nlset{single-head-linear/set1/crowd/all-sick-acc}{0.882}{}{1}{88.2}{0.882}{}
\nlset{single-head-linear/set1/crowd/all-sick-n}{4888}{}{1}{4888}{4888}{}
\nlset{single-head-linear/set1/crowd/all-wanli-test-acc}{0.757}{}{1}{75.7}{0.757}{}
\nlset{single-head-linear/set1/crowd/all-wanli-test-n}{4845}{}{1}{4845}{4845}{}
\nlset{single-head-linear/set1/crowd/anli-acc}{0.668}{}{1}{66.8}{0.668}{}
\nlset{single-head-linear/set1/crowd/checked-terms-acc}{0.307}{}{1}{30.7}{0.307}{}
\nlset{single-head-linear/set1/crowd/checked-terms-alternation-f1}{0.359}{}{1}{35.9}{0.359}{}
\nlset{single-head-linear/set1/crowd/checked-terms-cover-f1}{0.174}{}{1}{17.4}{0.174}{}
\nlset{single-head-linear/set1/crowd/checked-terms-equivalence-f1}{0.182}{}{1}{18.2}{0.182}{}
\nlset{single-head-linear/set1/crowd/checked-terms-forward-f1}{0.444}{}{1}{44.4}{0.444}{}
\nlset{single-head-linear/set1/crowd/checked-terms-independence-f1}{0.299}{}{1}{29.9}{0.299}{}
\nlset{single-head-linear/set1/crowd/checked-terms-negation-f1}{0.000}{}{1}{0.0}{0.000}{}
\nlset{single-head-linear/set1/crowd/checked-terms-reverse-f1}{0.485}{}{1}{48.5}{0.485}{}
\nlset{single-head-linear/set1/crowd/checked-theses-acc}{0.850}{}{1}{85.0}{0.850}{}
\nlset{single-head-linear/set1/crowd/checked-theses-alternation-f1}{0.851}{}{1}{85.1}{0.851}{}
\nlset{single-head-linear/set1/crowd/checked-theses-cover-f1}{0.919}{}{1}{91.9}{0.919}{}
\nlset{single-head-linear/set1/crowd/checked-theses-equivalence-f1}{0.778}{}{1}{77.8}{0.778}{}
\nlset{single-head-linear/set1/crowd/checked-theses-forward-f1}{0.811}{}{1}{81.1}{0.811}{}
\nlset{single-head-linear/set1/crowd/checked-theses-independence-f1}{0.829}{}{1}{82.9}{0.829}{}
\nlset{single-head-linear/set1/crowd/checked-theses-negation-f1}{0.950}{}{1}{95.0}{0.950}{}
\nlset{single-head-linear/set1/crowd/checked-theses-reverse-f1}{0.810}{}{1}{81.0}{0.810}{}
\nlset{single-head-linear/set1/crowd/far-errors}{0.102}{}{1}{10.2}{0.102}{}
\nlset{single-head-linear/set1/crowd/fracas-all-acc}{0.743}{}{1}{74.3}{0.743}{}
\nlset{single-head-linear/set1/crowd/fracas-single-acc}{0.770}{}{1}{77.0}{0.770}{}
\nlset{single-head-linear/set1/crowd/lingnli-acc}{0.878}{}{1}{87.8}{0.878}{}
\nlset{single-head-linear/set1/crowd/med-acc}{0.736}{}{1}{73.6}{0.736}{}
\nlset{single-head-linear/set1/crowd/mnli-mm-acc}{0.902}{}{1}{90.2}{0.902}{}
\nlset{single-head-linear/set1/crowd/mnli-mm-eq-share}{0.206}{}{1}{20.6}{0.206}{}
\nlset{single-head-linear/set1/crowd/own-test-ece}{0.039}{}{1}{3.9}{0.039}{}
\nlset{single-head-linear/set1/crowd/philosophy-test-f1}{0.717}{}{1}{71.7}{0.717}{}
\nlset{single-head-linear/set1/crowd/philosophy-test-hard-f1}{0.625}{}{1}{62.5}{0.625}{}
\nlset{single-head-linear/set1/crowd/sicck-acc}{0.673}{}{1}{67.3}{0.673}{}
\nlset{single-head-linear/set1/crowd/sick-test-acc}{0.858}{}{1}{85.8}{0.858}{}
\nlset{single-head-linear/set1/crowd/sick7-alternation-f1}{0.699}{}{1}{69.9}{0.699}{}
\nlset{single-head-linear/set1/crowd/sick7-f1}{0.788}{}{1}{78.8}{0.788}{}
\nlset{single-head-linear/set1/crowd/sick7-far-errors}{0.071}{}{1}{7.1}{0.071}{}
\nlset{single-head-linear/set1/crowd/sick7-negation-f1}{0.942}{}{1}{94.2}{0.942}{}
\nlset{single-head-linear/set1/crowd/wanli-acc}{0.754}{}{1}{75.4}{0.754}{}
\nlset{single-head-linear/set1/drop/agree-anli-test-acc}{0.773}{}{1}{77.3}{0.773}{}
\nlset{single-head-linear/set1/drop/agree-anli-test-n}{1751}{}{1}{1751}{1751}{}
\nlset{single-head-linear/set1/drop/agree-lingnli-dev-acc}{0.942}{}{1}{94.2}{0.942}{}
\nlset{single-head-linear/set1/drop/agree-lingnli-dev-n}{4668}{}{1}{4668}{4668}{}
\nlset{single-head-linear/set1/drop/agree-mnli-mismatched-acc}{0.951}{}{1}{95.1}{0.951}{}
\nlset{single-head-linear/set1/drop/agree-mnli-mismatched-n}{6673}{}{1}{6673}{6673}{}
\nlset{single-head-linear/set1/drop/agree-sick-acc}{0.909}{}{1}{90.9}{0.909}{}
\nlset{single-head-linear/set1/drop/agree-sick-n}{4408}{}{1}{4408}{4408}{}
\nlset{single-head-linear/set1/drop/agree-wanli-test-acc}{0.890}{}{1}{89.0}{0.890}{}
\nlset{single-head-linear/set1/drop/agree-wanli-test-n}{3744}{}{1}{3744}{3744}{}
\nlset{single-head-linear/set1/drop/all-anli-test-acc}{0.660}{}{1}{66.0}{0.660}{}
\nlset{single-head-linear/set1/drop/all-anli-test-n}{2426}{}{1}{2426}{2426}{}
\nlset{single-head-linear/set1/drop/all-lingnli-dev-acc}{0.819}{}{1}{81.9}{0.819}{}
\nlset{single-head-linear/set1/drop/all-lingnli-dev-n}{6994}{}{1}{6994}{6994}{}
\nlset{single-head-linear/set1/drop/all-mnli-mismatched-acc}{0.873}{}{1}{87.3}{0.873}{}
\nlset{single-head-linear/set1/drop/all-mnli-mismatched-n}{8996}{}{1}{8996}{8996}{}
\nlset{single-head-linear/set1/drop/all-sick-acc}{0.872}{}{1}{87.2}{0.872}{}
\nlset{single-head-linear/set1/drop/all-sick-n}{4888}{}{1}{4888}{4888}{}
\nlset{single-head-linear/set1/drop/all-wanli-test-acc}{0.765}{}{1}{76.5}{0.765}{}
\nlset{single-head-linear/set1/drop/all-wanli-test-n}{4845}{}{1}{4845}{4845}{}
\nlset{single-head-linear/set1/drop/anli-acc}{0.652}{}{1}{65.2}{0.652}{}
\nlset{single-head-linear/set1/drop/checked-terms-acc}{0.371}{}{1}{37.1}{0.371}{}
\nlset{single-head-linear/set1/drop/checked-terms-alternation-f1}{0.439}{}{1}{43.9}{0.439}{}
\nlset{single-head-linear/set1/drop/checked-terms-cover-f1}{0.385}{}{1}{38.5}{0.385}{}
\nlset{single-head-linear/set1/drop/checked-terms-equivalence-f1}{0.174}{}{1}{17.4}{0.174}{}
\nlset{single-head-linear/set1/drop/checked-terms-forward-f1}{0.556}{}{1}{55.6}{0.556}{}
\nlset{single-head-linear/set1/drop/checked-terms-independence-f1}{0.312}{}{1}{31.2}{0.312}{}
\nlset{single-head-linear/set1/drop/checked-terms-negation-f1}{0.095}{}{1}{9.5}{0.095}{}
\nlset{single-head-linear/set1/drop/checked-terms-reverse-f1}{0.541}{}{1}{54.1}{0.541}{}
\nlset{single-head-linear/set1/drop/checked-theses-acc}{0.871}{}{1}{87.1}{0.871}{}
\nlset{single-head-linear/set1/drop/checked-theses-alternation-f1}{0.952}{}{1}{95.2}{0.952}{}
\nlset{single-head-linear/set1/drop/checked-theses-cover-f1}{0.889}{}{1}{88.9}{0.889}{}
\nlset{single-head-linear/set1/drop/checked-theses-equivalence-f1}{0.800}{}{1}{80.0}{0.800}{}
\nlset{single-head-linear/set1/drop/checked-theses-forward-f1}{0.811}{}{1}{81.1}{0.811}{}
\nlset{single-head-linear/set1/drop/checked-theses-independence-f1}{0.792}{}{1}{79.2}{0.792}{}
\nlset{single-head-linear/set1/drop/checked-theses-negation-f1}{0.950}{}{1}{95.0}{0.950}{}
\nlset{single-head-linear/set1/drop/checked-theses-reverse-f1}{0.905}{}{1}{90.5}{0.905}{}
\nlset{single-head-linear/set1/drop/far-errors}{0.110}{}{1}{11.0}{0.110}{}
\nlset{single-head-linear/set1/drop/fracas-all-acc}{0.749}{}{1}{74.9}{0.749}{}
\nlset{single-head-linear/set1/drop/fracas-single-acc}{0.798}{}{1}{79.8}{0.798}{}
\nlset{single-head-linear/set1/drop/lingnli-acc}{0.815}{}{1}{81.5}{0.815}{}
\nlset{single-head-linear/set1/drop/med-acc}{0.764}{}{1}{76.4}{0.764}{}
\nlset{single-head-linear/set1/drop/mnli-mm-acc}{0.864}{}{1}{86.4}{0.864}{}
\nlset{single-head-linear/set1/drop/mnli-mm-eq-share}{0.211}{}{1}{21.1}{0.211}{}
\nlset{single-head-linear/set1/drop/own-test-ece}{0.045}{}{1}{4.5}{0.045}{}
\nlset{single-head-linear/set1/drop/philosophy-test-f1}{0.769}{}{1}{76.9}{0.769}{}
\nlset{single-head-linear/set1/drop/philosophy-test-hard-f1}{0.676}{}{1}{67.6}{0.676}{}
\nlset{single-head-linear/set1/drop/sicck-acc}{0.699}{}{1}{69.9}{0.699}{}
\nlset{single-head-linear/set1/drop/sick-test-acc}{0.868}{}{1}{86.8}{0.868}{}
\nlset{single-head-linear/set1/drop/sick7-alternation-f1}{0.775}{}{1}{77.5}{0.775}{}
\nlset{single-head-linear/set1/drop/sick7-f1}{0.805}{}{1}{80.5}{0.805}{}
\nlset{single-head-linear/set1/drop/sick7-far-errors}{0.070}{}{1}{7.0}{0.070}{}
\nlset{single-head-linear/set1/drop/sick7-negation-f1}{0.957}{}{1}{95.7}{0.957}{}
\nlset{single-head-linear/set1/drop/wanli-acc}{0.762}{}{1}{76.2}{0.762}{}
\nlset{single-head-linear/set1/replace/agree-anli-test-acc}{0.786}{}{1}{78.6}{0.786}{}
\nlset{single-head-linear/set1/replace/agree-anli-test-n}{1751}{}{1}{1751}{1751}{}
\nlset{single-head-linear/set1/replace/agree-lingnli-dev-acc}{0.930}{}{1}{93.0}{0.930}{}
\nlset{single-head-linear/set1/replace/agree-lingnli-dev-n}{4668}{}{1}{4668}{4668}{}
\nlset{single-head-linear/set1/replace/agree-mnli-mismatched-acc}{0.942}{}{1}{94.2}{0.942}{}
\nlset{single-head-linear/set1/replace/agree-mnli-mismatched-n}{6673}{}{1}{6673}{6673}{}
\nlset{single-head-linear/set1/replace/agree-sick-acc}{0.889}{}{1}{88.9}{0.889}{}
\nlset{single-head-linear/set1/replace/agree-sick-n}{4408}{}{1}{4408}{4408}{}
\nlset{single-head-linear/set1/replace/agree-wanli-test-acc}{0.891}{}{1}{89.1}{0.891}{}
\nlset{single-head-linear/set1/replace/agree-wanli-test-n}{3744}{}{1}{3744}{3744}{}
\nlset{single-head-linear/set1/replace/all-anli-test-acc}{0.643}{}{1}{64.3}{0.643}{}
\nlset{single-head-linear/set1/replace/all-anli-test-n}{2426}{}{1}{2426}{2426}{}
\nlset{single-head-linear/set1/replace/all-lingnli-dev-acc}{0.753}{}{1}{75.3}{0.753}{}
\nlset{single-head-linear/set1/replace/all-lingnli-dev-n}{6994}{}{1}{6994}{6994}{}
\nlset{single-head-linear/set1/replace/all-mnli-mismatched-acc}{0.824}{}{1}{82.4}{0.824}{}
\nlset{single-head-linear/set1/replace/all-mnli-mismatched-n}{8996}{}{1}{8996}{8996}{}
\nlset{single-head-linear/set1/replace/all-sick-acc}{0.828}{}{1}{82.8}{0.828}{}
\nlset{single-head-linear/set1/replace/all-sick-n}{4888}{}{1}{4888}{4888}{}
\nlset{single-head-linear/set1/replace/all-wanli-test-acc}{0.753}{}{1}{75.3}{0.753}{}
\nlset{single-head-linear/set1/replace/all-wanli-test-n}{4845}{}{1}{4845}{4845}{}
\nlset{single-head-linear/set1/replace/anli-acc}{0.642}{}{1}{64.2}{0.642}{}
\nlset{single-head-linear/set1/replace/checked-terms-acc}{0.364}{}{1}{36.4}{0.364}{}
\nlset{single-head-linear/set1/replace/checked-terms-alternation-f1}{0.387}{}{1}{38.7}{0.387}{}
\nlset{single-head-linear/set1/replace/checked-terms-cover-f1}{0.308}{}{1}{30.8}{0.308}{}
\nlset{single-head-linear/set1/replace/checked-terms-equivalence-f1}{0.414}{}{1}{41.4}{0.414}{}
\nlset{single-head-linear/set1/replace/checked-terms-forward-f1}{0.606}{}{1}{60.6}{0.606}{}
\nlset{single-head-linear/set1/replace/checked-terms-independence-f1}{0.286}{}{1}{28.6}{0.286}{}
\nlset{single-head-linear/set1/replace/checked-terms-negation-f1}{0.095}{}{1}{9.5}{0.095}{}
\nlset{single-head-linear/set1/replace/checked-terms-reverse-f1}{0.514}{}{1}{51.4}{0.514}{}
\nlset{single-head-linear/set1/replace/checked-theses-acc}{0.886}{}{1}{88.6}{0.886}{}
\nlset{single-head-linear/set1/replace/checked-theses-alternation-f1}{0.905}{}{1}{90.5}{0.905}{}
\nlset{single-head-linear/set1/replace/checked-theses-cover-f1}{0.947}{}{1}{94.7}{0.947}{}
\nlset{single-head-linear/set1/replace/checked-theses-equivalence-f1}{0.833}{}{1}{83.3}{0.833}{}
\nlset{single-head-linear/set1/replace/checked-theses-forward-f1}{0.889}{}{1}{88.9}{0.889}{}
\nlset{single-head-linear/set1/replace/checked-theses-independence-f1}{0.800}{}{1}{80.0}{0.800}{}
\nlset{single-head-linear/set1/replace/checked-theses-negation-f1}{0.950}{}{1}{95.0}{0.950}{}
\nlset{single-head-linear/set1/replace/checked-theses-reverse-f1}{0.884}{}{1}{88.4}{0.884}{}
\nlset{single-head-linear/set1/replace/far-errors}{0.107}{}{1}{10.7}{0.107}{}
\nlset{single-head-linear/set1/replace/fracas-all-acc}{0.757}{}{1}{75.7}{0.757}{}
\nlset{single-head-linear/set1/replace/fracas-single-acc}{0.792}{}{1}{79.2}{0.792}{}
\nlset{single-head-linear/set1/replace/lingnli-acc}{0.750}{}{1}{75.0}{0.750}{}
\nlset{single-head-linear/set1/replace/med-acc}{0.795}{}{1}{79.5}{0.795}{}
\nlset{single-head-linear/set1/replace/mnli-mm-acc}{0.816}{}{1}{81.6}{0.816}{}
\nlset{single-head-linear/set1/replace/mnli-mm-eq-share}{0.203}{}{1}{20.3}{0.203}{}
\nlset{single-head-linear/set1/replace/own-test-ece}{0.042}{}{1}{4.2}{0.042}{}
\nlset{single-head-linear/set1/replace/philosophy-test-f1}{0.779}{}{1}{77.9}{0.779}{}
\nlset{single-head-linear/set1/replace/philosophy-test-hard-f1}{0.685}{}{1}{68.5}{0.685}{}
\nlset{single-head-linear/set1/replace/sicck-acc}{0.653}{}{1}{65.3}{0.653}{}
\nlset{single-head-linear/set1/replace/sick-test-acc}{0.841}{}{1}{84.1}{0.841}{}
\nlset{single-head-linear/set1/replace/sick7-alternation-f1}{0.712}{}{1}{71.2}{0.712}{}
\nlset{single-head-linear/set1/replace/sick7-f1}{0.787}{}{1}{78.7}{0.787}{}
\nlset{single-head-linear/set1/replace/sick7-far-errors}{0.071}{}{1}{7.1}{0.071}{}
\nlset{single-head-linear/set1/replace/sick7-negation-f1}{0.955}{}{1}{95.5}{0.955}{}
\nlset{single-head-linear/set1/replace/wanli-acc}{0.751}{}{1}{75.1}{0.751}{}
\nlset{single-head-linear/set3/crowd/agree-anli-test-acc}{0.724}{}{1}{72.4}{0.724}{}
\nlset{single-head-linear/set3/crowd/agree-anli-test-n}{1751}{}{1}{1751}{1751}{}
\nlset{single-head-linear/set3/crowd/agree-lingnli-dev-acc}{0.916}{}{1}{91.6}{0.916}{}
\nlset{single-head-linear/set3/crowd/agree-lingnli-dev-n}{4668}{}{1}{4668}{4668}{}
\nlset{single-head-linear/set3/crowd/agree-mnli-mismatched-acc}{0.939}{}{1}{93.9}{0.939}{}
\nlset{single-head-linear/set3/crowd/agree-mnli-mismatched-n}{6673}{}{1}{6673}{6673}{}
\nlset{single-head-linear/set3/crowd/agree-sick-acc}{0.906}{}{1}{90.6}{0.906}{}
\nlset{single-head-linear/set3/crowd/agree-sick-n}{4408}{}{1}{4408}{4408}{}
\nlset{single-head-linear/set3/crowd/agree-wanli-test-acc}{0.818}{}{1}{81.8}{0.818}{}
\nlset{single-head-linear/set3/crowd/agree-wanli-test-n}{3744}{}{1}{3744}{3744}{}
\nlset{single-head-linear/set3/crowd/all-anli-test-acc}{0.683}{}{1}{68.3}{0.683}{}
\nlset{single-head-linear/set3/crowd/all-anli-test-n}{2426}{}{1}{2426}{2426}{}
\nlset{single-head-linear/set3/crowd/all-lingnli-dev-acc}{0.882}{}{1}{88.2}{0.882}{}
\nlset{single-head-linear/set3/crowd/all-lingnli-dev-n}{6994}{}{1}{6994}{6994}{}
\nlset{single-head-linear/set3/crowd/all-mnli-mismatched-acc}{0.910}{}{1}{91.0}{0.910}{}
\nlset{single-head-linear/set3/crowd/all-mnli-mismatched-n}{8996}{}{1}{8996}{8996}{}
\nlset{single-head-linear/set3/crowd/all-sick-acc}{0.884}{}{1}{88.4}{0.884}{}
\nlset{single-head-linear/set3/crowd/all-sick-n}{4888}{}{1}{4888}{4888}{}
\nlset{single-head-linear/set3/crowd/all-wanli-test-acc}{0.754}{}{1}{75.4}{0.754}{}
\nlset{single-head-linear/set3/crowd/all-wanli-test-n}{4845}{}{1}{4845}{4845}{}
\nlset{single-head-linear/set3/crowd/anli-acc}{0.672}{}{1}{67.2}{0.672}{}
\nlset{single-head-linear/set3/crowd/checked-terms-acc}{0.329}{}{1}{32.9}{0.329}{}
\nlset{single-head-linear/set3/crowd/checked-terms-alternation-f1}{0.300}{}{1}{30.0}{0.300}{}
\nlset{single-head-linear/set3/crowd/checked-terms-cover-f1}{0.091}{}{1}{9.1}{0.091}{}
\nlset{single-head-linear/set3/crowd/checked-terms-equivalence-f1}{0.261}{}{1}{26.1}{0.261}{}
\nlset{single-head-linear/set3/crowd/checked-terms-forward-f1}{0.500}{}{1}{50.0}{0.500}{}
\nlset{single-head-linear/set3/crowd/checked-terms-independence-f1}{0.308}{}{1}{30.8}{0.308}{}
\nlset{single-head-linear/set3/crowd/checked-terms-negation-f1}{0.000}{}{1}{0.0}{0.000}{}
\nlset{single-head-linear/set3/crowd/checked-terms-reverse-f1}{0.645}{}{1}{64.5}{0.645}{}
\nlset{single-head-linear/set3/crowd/checked-theses-acc}{0.843}{}{1}{84.3}{0.843}{}
\nlset{single-head-linear/set3/crowd/checked-theses-alternation-f1}{0.844}{}{1}{84.4}{0.844}{}
\nlset{single-head-linear/set3/crowd/checked-theses-cover-f1}{0.889}{}{1}{88.9}{0.889}{}
\nlset{single-head-linear/set3/crowd/checked-theses-equivalence-f1}{0.800}{}{1}{80.0}{0.800}{}
\nlset{single-head-linear/set3/crowd/checked-theses-forward-f1}{0.865}{}{1}{86.5}{0.865}{}
\nlset{single-head-linear/set3/crowd/checked-theses-independence-f1}{0.791}{}{1}{79.1}{0.791}{}
\nlset{single-head-linear/set3/crowd/checked-theses-negation-f1}{0.905}{}{1}{90.5}{0.905}{}
\nlset{single-head-linear/set3/crowd/checked-theses-reverse-f1}{0.810}{}{1}{81.0}{0.810}{}
\nlset{single-head-linear/set3/crowd/far-errors}{0.097}{}{1}{9.7}{0.097}{}
\nlset{single-head-linear/set3/crowd/fracas-all-acc}{0.737}{}{1}{73.7}{0.737}{}
\nlset{single-head-linear/set3/crowd/fracas-single-acc}{0.765}{}{1}{76.5}{0.765}{}
\nlset{single-head-linear/set3/crowd/lingnli-acc}{0.878}{}{1}{87.8}{0.878}{}
\nlset{single-head-linear/set3/crowd/med-acc}{0.745}{}{1}{74.5}{0.745}{}
\nlset{single-head-linear/set3/crowd/mnli-mm-acc}{0.902}{}{1}{90.2}{0.902}{}
\nlset{single-head-linear/set3/crowd/mnli-mm-eq-share}{0.200}{}{1}{20.0}{0.200}{}
\nlset{single-head-linear/set3/crowd/own-test-ece}{0.039}{}{1}{3.9}{0.039}{}
\nlset{single-head-linear/set3/crowd/philosophy-test-f1}{0.709}{}{1}{70.9}{0.709}{}
\nlset{single-head-linear/set3/crowd/philosophy-test-hard-f1}{0.620}{}{1}{62.0}{0.620}{}
\nlset{single-head-linear/set3/crowd/sicck-acc}{0.660}{}{1}{66.0}{0.660}{}
\nlset{single-head-linear/set3/crowd/sick-test-acc}{0.865}{}{1}{86.5}{0.865}{}
\nlset{single-head-linear/set3/crowd/sick7-alternation-f1}{0.722}{}{1}{72.2}{0.722}{}
\nlset{single-head-linear/set3/crowd/sick7-f1}{0.798}{}{1}{79.8}{0.798}{}
\nlset{single-head-linear/set3/crowd/sick7-far-errors}{0.074}{}{1}{7.4}{0.074}{}
\nlset{single-head-linear/set3/crowd/sick7-negation-f1}{0.946}{}{1}{94.6}{0.946}{}
\nlset{single-head-linear/set3/crowd/wanli-acc}{0.750}{}{1}{75.0}{0.750}{}
\nlset{single-head-linear/set3/drop/agree-anli-test-acc}{0.776}{}{1}{77.6}{0.776}{}
\nlset{single-head-linear/set3/drop/agree-anli-test-n}{1751}{}{1}{1751}{1751}{}
\nlset{single-head-linear/set3/drop/agree-lingnli-dev-acc}{0.941}{}{1}{94.1}{0.941}{}
\nlset{single-head-linear/set3/drop/agree-lingnli-dev-n}{4668}{}{1}{4668}{4668}{}
\nlset{single-head-linear/set3/drop/agree-mnli-mismatched-acc}{0.952}{}{1}{95.2}{0.952}{}
\nlset{single-head-linear/set3/drop/agree-mnli-mismatched-n}{6673}{}{1}{6673}{6673}{}
\nlset{single-head-linear/set3/drop/agree-sick-acc}{0.909}{}{1}{90.9}{0.909}{}
\nlset{single-head-linear/set3/drop/agree-sick-n}{4408}{}{1}{4408}{4408}{}
\nlset{single-head-linear/set3/drop/agree-wanli-test-acc}{0.888}{}{1}{88.8}{0.888}{}
\nlset{single-head-linear/set3/drop/agree-wanli-test-n}{3744}{}{1}{3744}{3744}{}
\nlset{single-head-linear/set3/drop/all-anli-test-acc}{0.662}{}{1}{66.2}{0.662}{}
\nlset{single-head-linear/set3/drop/all-anli-test-n}{2426}{}{1}{2426}{2426}{}
\nlset{single-head-linear/set3/drop/all-lingnli-dev-acc}{0.819}{}{1}{81.9}{0.819}{}
\nlset{single-head-linear/set3/drop/all-lingnli-dev-n}{6994}{}{1}{6994}{6994}{}
\nlset{single-head-linear/set3/drop/all-mnli-mismatched-acc}{0.873}{}{1}{87.3}{0.873}{}
\nlset{single-head-linear/set3/drop/all-mnli-mismatched-n}{8996}{}{1}{8996}{8996}{}
\nlset{single-head-linear/set3/drop/all-sick-acc}{0.872}{}{1}{87.2}{0.872}{}
\nlset{single-head-linear/set3/drop/all-sick-n}{4888}{}{1}{4888}{4888}{}
\nlset{single-head-linear/set3/drop/all-wanli-test-acc}{0.762}{}{1}{76.2}{0.762}{}
\nlset{single-head-linear/set3/drop/all-wanli-test-n}{4845}{}{1}{4845}{4845}{}
\nlset{single-head-linear/set3/drop/anli-acc}{0.653}{}{1}{65.3}{0.653}{}
\nlset{single-head-linear/set3/drop/checked-terms-acc}{0.321}{}{1}{32.1}{0.321}{}
\nlset{single-head-linear/set3/drop/checked-terms-alternation-f1}{0.343}{}{1}{34.3}{0.343}{}
\nlset{single-head-linear/set3/drop/checked-terms-cover-f1}{0.250}{}{1}{25.0}{0.250}{}
\nlset{single-head-linear/set3/drop/checked-terms-equivalence-f1}{0.083}{}{1}{8.3}{0.083}{}
\nlset{single-head-linear/set3/drop/checked-terms-forward-f1}{0.541}{}{1}{54.1}{0.541}{}
\nlset{single-head-linear/set3/drop/checked-terms-independence-f1}{0.286}{}{1}{28.6}{0.286}{}
\nlset{single-head-linear/set3/drop/checked-terms-negation-f1}{0.095}{}{1}{9.5}{0.095}{}
\nlset{single-head-linear/set3/drop/checked-terms-reverse-f1}{0.529}{}{1}{52.9}{0.529}{}
\nlset{single-head-linear/set3/drop/checked-theses-acc}{0.893}{}{1}{89.3}{0.893}{}
\nlset{single-head-linear/set3/drop/checked-theses-alternation-f1}{0.930}{}{1}{93.0}{0.930}{}
\nlset{single-head-linear/set3/drop/checked-theses-cover-f1}{0.919}{}{1}{91.9}{0.919}{}
\nlset{single-head-linear/set3/drop/checked-theses-equivalence-f1}{0.857}{}{1}{85.7}{0.857}{}
\nlset{single-head-linear/set3/drop/checked-theses-forward-f1}{0.865}{}{1}{86.5}{0.865}{}
\nlset{single-head-linear/set3/drop/checked-theses-independence-f1}{0.809}{}{1}{80.9}{0.809}{}
\nlset{single-head-linear/set3/drop/checked-theses-negation-f1}{0.950}{}{1}{95.0}{0.950}{}
\nlset{single-head-linear/set3/drop/checked-theses-reverse-f1}{0.927}{}{1}{92.7}{0.927}{}
\nlset{single-head-linear/set3/drop/far-errors}{0.112}{}{1}{11.2}{0.112}{}
\nlset{single-head-linear/set3/drop/fracas-all-acc}{0.754}{}{1}{75.4}{0.754}{}
\nlset{single-head-linear/set3/drop/fracas-single-acc}{0.792}{}{1}{79.2}{0.792}{}
\nlset{single-head-linear/set3/drop/lingnli-acc}{0.815}{}{1}{81.5}{0.815}{}
\nlset{single-head-linear/set3/drop/med-acc}{0.752}{}{1}{75.2}{0.752}{}
\nlset{single-head-linear/set3/drop/mnli-mm-acc}{0.863}{}{1}{86.3}{0.863}{}
\nlset{single-head-linear/set3/drop/mnli-mm-eq-share}{0.208}{}{1}{20.8}{0.208}{}
\nlset{single-head-linear/set3/drop/own-test-ece}{0.042}{}{1}{4.2}{0.042}{}
\nlset{single-head-linear/set3/drop/philosophy-test-f1}{0.757}{}{1}{75.7}{0.757}{}
\nlset{single-head-linear/set3/drop/philosophy-test-hard-f1}{0.669}{}{1}{66.9}{0.669}{}
\nlset{single-head-linear/set3/drop/sicck-acc}{0.709}{}{1}{70.9}{0.709}{}
\nlset{single-head-linear/set3/drop/sick-test-acc}{0.872}{}{1}{87.2}{0.872}{}
\nlset{single-head-linear/set3/drop/sick7-alternation-f1}{0.787}{}{1}{78.7}{0.787}{}
\nlset{single-head-linear/set3/drop/sick7-f1}{0.808}{}{1}{80.8}{0.808}{}
\nlset{single-head-linear/set3/drop/sick7-far-errors}{0.091}{}{1}{9.1}{0.091}{}
\nlset{single-head-linear/set3/drop/sick7-negation-f1}{0.959}{}{1}{95.9}{0.959}{}
\nlset{single-head-linear/set3/drop/wanli-acc}{0.760}{}{1}{76.0}{0.760}{}
\nlset{single-head-linear/set3/replace/agree-anli-test-acc}{0.792}{}{1}{79.2}{0.792}{}
\nlset{single-head-linear/set3/replace/agree-anli-test-n}{1751}{}{1}{1751}{1751}{}
\nlset{single-head-linear/set3/replace/agree-lingnli-dev-acc}{0.934}{}{1}{93.4}{0.934}{}
\nlset{single-head-linear/set3/replace/agree-lingnli-dev-n}{4668}{}{1}{4668}{4668}{}
\nlset{single-head-linear/set3/replace/agree-mnli-mismatched-acc}{0.947}{}{1}{94.7}{0.947}{}
\nlset{single-head-linear/set3/replace/agree-mnli-mismatched-n}{6673}{}{1}{6673}{6673}{}
\nlset{single-head-linear/set3/replace/agree-sick-acc}{0.895}{}{1}{89.5}{0.895}{}
\nlset{single-head-linear/set3/replace/agree-sick-n}{4408}{}{1}{4408}{4408}{}
\nlset{single-head-linear/set3/replace/agree-wanli-test-acc}{0.885}{}{1}{88.5}{0.885}{}
\nlset{single-head-linear/set3/replace/agree-wanli-test-n}{3744}{}{1}{3744}{3744}{}
\nlset{single-head-linear/set3/replace/all-anli-test-acc}{0.655}{}{1}{65.5}{0.655}{}
\nlset{single-head-linear/set3/replace/all-anli-test-n}{2426}{}{1}{2426}{2426}{}
\nlset{single-head-linear/set3/replace/all-lingnli-dev-acc}{0.772}{}{1}{77.2}{0.772}{}
\nlset{single-head-linear/set3/replace/all-lingnli-dev-n}{6994}{}{1}{6994}{6994}{}
\nlset{single-head-linear/set3/replace/all-mnli-mismatched-acc}{0.839}{}{1}{83.9}{0.839}{}
\nlset{single-head-linear/set3/replace/all-mnli-mismatched-n}{8996}{}{1}{8996}{8996}{}
\nlset{single-head-linear/set3/replace/all-sick-acc}{0.837}{}{1}{83.7}{0.837}{}
\nlset{single-head-linear/set3/replace/all-sick-n}{4888}{}{1}{4888}{4888}{}
\nlset{single-head-linear/set3/replace/all-wanli-test-acc}{0.753}{}{1}{75.3}{0.753}{}
\nlset{single-head-linear/set3/replace/all-wanli-test-n}{4845}{}{1}{4845}{4845}{}
\nlset{single-head-linear/set3/replace/anli-acc}{0.649}{}{1}{64.9}{0.649}{}
\nlset{single-head-linear/set3/replace/checked-terms-acc}{0.364}{}{1}{36.4}{0.364}{}
\nlset{single-head-linear/set3/replace/checked-terms-alternation-f1}{0.438}{}{1}{43.8}{0.438}{}
\nlset{single-head-linear/set3/replace/checked-terms-cover-f1}{0.240}{}{1}{24.0}{0.240}{}
\nlset{single-head-linear/set3/replace/checked-terms-equivalence-f1}{0.308}{}{1}{30.8}{0.308}{}
\nlset{single-head-linear/set3/replace/checked-terms-forward-f1}{0.571}{}{1}{57.1}{0.571}{}
\nlset{single-head-linear/set3/replace/checked-terms-independence-f1}{0.283}{}{1}{28.3}{0.283}{}
\nlset{single-head-linear/set3/replace/checked-terms-negation-f1}{0.095}{}{1}{9.5}{0.095}{}
\nlset{single-head-linear/set3/replace/checked-terms-reverse-f1}{0.629}{}{1}{62.9}{0.629}{}
\nlset{single-head-linear/set3/replace/checked-theses-acc}{0.900}{}{1}{90.0}{0.900}{}
\nlset{single-head-linear/set3/replace/checked-theses-alternation-f1}{0.930}{}{1}{93.0}{0.930}{}
\nlset{single-head-linear/set3/replace/checked-theses-cover-f1}{1.000}{}{1}{100.0}{1.000}{}
\nlset{single-head-linear/set3/replace/checked-theses-equivalence-f1}{0.800}{}{1}{80.0}{0.800}{}
\nlset{single-head-linear/set3/replace/checked-theses-forward-f1}{0.865}{}{1}{86.5}{0.865}{}
\nlset{single-head-linear/set3/replace/checked-theses-independence-f1}{0.837}{}{1}{83.7}{0.837}{}
\nlset{single-head-linear/set3/replace/checked-theses-negation-f1}{0.974}{}{1}{97.4}{0.974}{}
\nlset{single-head-linear/set3/replace/checked-theses-reverse-f1}{0.884}{}{1}{88.4}{0.884}{}
\nlset{single-head-linear/set3/replace/far-errors}{0.101}{}{1}{10.1}{0.101}{}
\nlset{single-head-linear/set3/replace/fracas-all-acc}{0.757}{}{1}{75.7}{0.757}{}
\nlset{single-head-linear/set3/replace/fracas-single-acc}{0.787}{}{1}{78.7}{0.787}{}
\nlset{single-head-linear/set3/replace/lingnli-acc}{0.768}{}{1}{76.8}{0.768}{}
\nlset{single-head-linear/set3/replace/med-acc}{0.792}{}{1}{79.2}{0.792}{}
\nlset{single-head-linear/set3/replace/mnli-mm-acc}{0.830}{}{1}{83.0}{0.830}{}
\nlset{single-head-linear/set3/replace/mnli-mm-eq-share}{0.205}{}{1}{20.5}{0.205}{}
\nlset{single-head-linear/set3/replace/own-test-ece}{0.040}{}{1}{4.0}{0.040}{}
\nlset{single-head-linear/set3/replace/philosophy-test-f1}{0.780}{}{1}{78.0}{0.780}{}
\nlset{single-head-linear/set3/replace/philosophy-test-hard-f1}{0.685}{}{1}{68.5}{0.685}{}
\nlset{single-head-linear/set3/replace/sicck-acc}{0.681}{}{1}{68.1}{0.681}{}
\nlset{single-head-linear/set3/replace/sick-test-acc}{0.854}{}{1}{85.4}{0.854}{}
\nlset{single-head-linear/set3/replace/sick7-alternation-f1}{0.727}{}{1}{72.7}{0.727}{}
\nlset{single-head-linear/set3/replace/sick7-f1}{0.788}{}{1}{78.8}{0.788}{}
\nlset{single-head-linear/set3/replace/sick7-far-errors}{0.070}{}{1}{7.0}{0.070}{}
\nlset{single-head-linear/set3/replace/sick7-negation-f1}{0.957}{}{1}{95.7}{0.957}{}
\nlset{single-head-linear/set3/replace/wanli-acc}{0.748}{}{1}{74.8}{0.748}{}
\nlset{single-head/set0.3/drop/agree-anli-test-acc}{0.773}{}{1}{77.3}{0.773}{}
\nlset{single-head/set0.3/drop/agree-anli-test-n}{1751}{}{1}{1751}{1751}{}
\nlset{single-head/set0.3/drop/agree-lingnli-dev-acc}{0.946}{}{1}{94.6}{0.946}{}
\nlset{single-head/set0.3/drop/agree-lingnli-dev-n}{4668}{}{1}{4668}{4668}{}
\nlset{single-head/set0.3/drop/agree-mnli-mismatched-acc}{0.952}{}{1}{95.2}{0.952}{}
\nlset{single-head/set0.3/drop/agree-mnli-mismatched-n}{6673}{}{1}{6673}{6673}{}
\nlset{single-head/set0.3/drop/agree-sick-acc}{0.911}{}{1}{91.1}{0.911}{}
\nlset{single-head/set0.3/drop/agree-sick-n}{4408}{}{1}{4408}{4408}{}
\nlset{single-head/set0.3/drop/agree-wanli-test-acc}{0.888}{}{1}{88.8}{0.888}{}
\nlset{single-head/set0.3/drop/agree-wanli-test-n}{3744}{}{1}{3744}{3744}{}
\nlset{single-head/set0.3/drop/all-anli-test-acc}{0.659}{}{1}{65.9}{0.659}{}
\nlset{single-head/set0.3/drop/all-anli-test-n}{2426}{}{1}{2426}{2426}{}
\nlset{single-head/set0.3/drop/all-lingnli-dev-acc}{0.821}{}{1}{82.1}{0.821}{}
\nlset{single-head/set0.3/drop/all-lingnli-dev-n}{6994}{}{1}{6994}{6994}{}
\nlset{single-head/set0.3/drop/all-mnli-mismatched-acc}{0.873}{}{1}{87.3}{0.873}{}
\nlset{single-head/set0.3/drop/all-mnli-mismatched-n}{8996}{}{1}{8996}{8996}{}
\nlset{single-head/set0.3/drop/all-sick-acc}{0.875}{}{1}{87.5}{0.875}{}
\nlset{single-head/set0.3/drop/all-sick-n}{4888}{}{1}{4888}{4888}{}
\nlset{single-head/set0.3/drop/all-wanli-test-acc}{0.759}{}{1}{75.9}{0.759}{}
\nlset{single-head/set0.3/drop/all-wanli-test-n}{4845}{}{1}{4845}{4845}{}
\nlset{single-head/set0.3/drop/anli-acc}{0.646}{}{1}{64.6}{0.646}{}
\nlset{single-head/set0.3/drop/checked-terms-acc}{0.321}{}{1}{32.1}{0.321}{}
\nlset{single-head/set0.3/drop/checked-terms-alternation-f1}{0.410}{}{1}{41.0}{0.410}{}
\nlset{single-head/set0.3/drop/checked-terms-cover-f1}{0.231}{}{1}{23.1}{0.231}{}
\nlset{single-head/set0.3/drop/checked-terms-equivalence-f1}{0.174}{}{1}{17.4}{0.174}{}
\nlset{single-head/set0.3/drop/checked-terms-forward-f1}{0.529}{}{1}{52.9}{0.529}{}
\nlset{single-head/set0.3/drop/checked-terms-independence-f1}{0.297}{}{1}{29.7}{0.297}{}
\nlset{single-head/set0.3/drop/checked-terms-negation-f1}{0.000}{}{1}{0.0}{0.000}{}
\nlset{single-head/set0.3/drop/checked-terms-reverse-f1}{0.432}{}{1}{43.2}{0.432}{}
\nlset{single-head/set0.3/drop/checked-theses-acc}{0.871}{}{1}{87.1}{0.871}{}
\nlset{single-head/set0.3/drop/checked-theses-alternation-f1}{0.930}{}{1}{93.0}{0.930}{}
\nlset{single-head/set0.3/drop/checked-theses-cover-f1}{0.919}{}{1}{91.9}{0.919}{}
\nlset{single-head/set0.3/drop/checked-theses-equivalence-f1}{0.833}{}{1}{83.3}{0.833}{}
\nlset{single-head/set0.3/drop/checked-theses-forward-f1}{0.757}{}{1}{75.7}{0.757}{}
\nlset{single-head/set0.3/drop/checked-theses-independence-f1}{0.800}{}{1}{80.0}{0.800}{}
\nlset{single-head/set0.3/drop/checked-theses-negation-f1}{0.950}{}{1}{95.0}{0.950}{}
\nlset{single-head/set0.3/drop/checked-theses-reverse-f1}{0.905}{}{1}{90.5}{0.905}{}
\nlset{single-head/set0.3/drop/far-errors}{0.103}{}{1}{10.3}{0.103}{}
\nlset{single-head/set0.3/drop/fracas-all-acc}{0.740}{}{1}{74.0}{0.740}{}
\nlset{single-head/set0.3/drop/fracas-single-acc}{0.776}{}{1}{77.6}{0.776}{}
\nlset{single-head/set0.3/drop/lingnli-acc}{0.817}{}{1}{81.7}{0.817}{}
\nlset{single-head/set0.3/drop/med-acc}{0.760}{}{1}{76.0}{0.760}{}
\nlset{single-head/set0.3/drop/mnli-mm-acc}{0.864}{}{1}{86.4}{0.864}{}
\nlset{single-head/set0.3/drop/mnli-mm-eq-share}{0.218}{}{1}{21.8}{0.218}{}
\nlset{single-head/set0.3/drop/own-test-ece}{0.044}{}{1}{4.4}{0.044}{}
\nlset{single-head/set0.3/drop/philosophy-test-f1}{0.771}{}{1}{77.1}{0.771}{}
\nlset{single-head/set0.3/drop/philosophy-test-hard-f1}{0.668}{}{1}{66.8}{0.668}{}
\nlset{single-head/set0.3/drop/sicck-acc}{0.702}{}{1}{70.2}{0.702}{}
\nlset{single-head/set0.3/drop/sick-test-acc}{0.867}{}{1}{86.7}{0.867}{}
\nlset{single-head/set0.3/drop/sick7-alternation-f1}{0.772}{}{1}{77.2}{0.772}{}
\nlset{single-head/set0.3/drop/sick7-f1}{0.803}{}{1}{80.3}{0.803}{}
\nlset{single-head/set0.3/drop/sick7-far-errors}{0.074}{}{1}{7.4}{0.074}{}
\nlset{single-head/set0.3/drop/sick7-negation-f1}{0.954}{}{1}{95.4}{0.954}{}
\nlset{single-head/set0.3/drop/wanli-acc}{0.755}{}{1}{75.5}{0.755}{}

%% file: applications.tex
\newcommand\philrow[3]{#1 & \res{#2}{checked-#3-acc}
  & \res{#2}{checked-#3-equivalence-f1} & \res{#2}{checked-#3-forward-f1}
  & \res{#2}{checked-#3-reverse-f1} & \res{#2}{checked-#3-negation-f1}
  & \res{#2}{checked-#3-alternation-f1} & \res{#2}{checked-#3-cover-f1}
  & \res{#2}{checked-#3-independence-f1} \\}
\newcommand\philrowbest[3]{#1 & \best{\res{#2}{checked-#3-acc}}
  & \res{#2}{checked-#3-equivalence-f1} & \res{#2}{checked-#3-forward-f1}
  & \res{#2}{checked-#3-reverse-f1} & \res{#2}{checked-#3-negation-f1}
  & \res{#2}{checked-#3-alternation-f1} & \res{#2}{checked-#3-cover-f1}
  & \res{#2}{checked-#3-independence-f1} \\}

\section{Application: Philosophical theses}
\label{sec:application}

As an application, we finetune our dual head model to classify the relation between philosophical theses. These are positions taken in philosophical discourse, such as `God does not exist' or `the mind is identical to the brain'. Such sentences suit the task well. Comparing them requires logical rigour and precision, and philosophers typically argue deductively, so that premises ought to imply a conclusion. At the same time, theses are closer to ordinary language than the formal languages of mathematics or logic.

\paragraph{The corpus.} The philosophy corpus has two parts, which are kept separate in the published data (Table~\ref{tab:phil-corpus}). The first part consists of theses in the style of NLI data. For each of the subareas of philosophy listed on PhilPapers, an LLM (gpt-6-luna) was asked for two pairs of theses for each relation, together with the relation, in one request per area. The prompt explains the seven relations and asks for a doxastic reading. A world is a complete and coherent philosophical position, and one thesis entails another if accepting the first commits one to the second by meaning and logic alone. Since many theses claim to be necessary truths, a metaphysical reading would collapse most labels. Every sentence has to be a view that someone defends and others deny, which excludes trivial and merely descriptive sentences. To avoid repetition, the request for one area lists the theses already written for neighbouring areas.

The second part consists of short theses whose relation turns on what technical terms mean. These include synonyms (`haecceity' and `thisness'), false synonyms (`a priori' and `necessary'), narrower and broader terms in upward and downward monotone contexts, named positions that are defined as each other's denial (theism and atheism), and named positions that merely exclude each other because some view rejects both (foundationalism and coherentism). They were written by a stronger LLM (gpt-6.1-sol) with the same reading of the relations, for areas from the training split of the first part only. Most of them use the core vocabulary of an area, i.e.\ the positions and concepts an introductory textbook explains.

\begin{table}[htbp]
\centering
\caption{The philosophy corpus (pairs).}
\label{tab:phil-corpus}
\footnotesize
\setlength{\tabcolsep}{4pt}
\begin{tabular}{lrrrr}
\toprule
part & train & dev & test & evaluation set \\
\midrule
theses (NLI style) & 56,955 & 3,467 & 7,420 & 140 \\
term theses & 14,628 & -- & -- & 140 \\
\bottomrule
\end{tabular}
\end{table}

\begin{table*}[t]
\centering
\caption{Philosophical theses: accuracy and F1 per relation (in \%). Our models are averaged over three seeds.}
\label{tab:phil}
\footnotesize
\setlength{\tabcolsep}{3pt}
\begin{tabular}{l|r|rrrrrrr}
\toprule
\multicolumn{9}{c}{\textbf{Philosophical theses in NLI style}} \\
\multicolumn{9}{c}{140 generated test pairs, checked by hand} \\
\midrule
 & & \multicolumn{7}{c}{F1 per relation} \\
model & accuracy & $\eqv$ & $\fwd$ & $\rev$ & $\nega$ & $\alt$ & $\cov$ & $\ind$ \\
\midrule
\philrow{general model}{dual-head/set0.3/drop}{theses}
\philrow{philosophy finetune}{philosophy/dual-head}{theses}
\midrule
\philrow{gpt-6-luna}{llm/gpt-6-luna}{theses}
\philrow{gpt-6.1-terra}{llm/gpt-6.1-terra}{theses}
\philrow{gpt-6.1-sol}{llm/gpt-6.1-sol}{theses}
\philrow{gpt-6.2-sol}{llm/gpt-6.2-sol}{theses}
\philrow{gpt-6.2-astra}{llm/gpt-6.2-astra}{theses}
\philrow{Claude Haiku 5.5}{llm/claude-haiku-5-5}{theses}
\philrow{Claude Sonnet 5.5}{llm/claude-sonnet-5-5}{theses}
\philrowbest{Claude Opus 5.5}{llm/claude-opus-5-5}{theses}
\midrule
\multicolumn{9}{c}{\textbf{Philosophical term theses}} \\
\multicolumn{9}{c}{140 test pairs written by hand} \\
\midrule
 & & \multicolumn{7}{c}{F1 per relation} \\
model & accuracy & $\eqv$ & $\fwd$ & $\rev$ & $\nega$ & $\alt$ & $\cov$ & $\ind$ \\
\midrule
\philrow{general model}{dual-head/set0.3/drop}{terms}
\philrow{philosophy finetune}{philosophy/dual-head}{terms}
\midrule
\philrow{gpt-6-luna}{llm/gpt-6-luna}{terms}
\philrow{gpt-6.1-terra}{llm/gpt-6.1-terra}{terms}
\philrow{gpt-6.1-sol}{llm/gpt-6.1-sol}{terms}
\philrow{gpt-6.2-sol}{llm/gpt-6.2-sol}{terms}
\philrowbest{gpt-6.2-astra}{llm/gpt-6.2-astra}{terms}
\philrow{Claude Haiku 5.5}{llm/claude-haiku-5-5}{terms}
\philrow{Claude Sonnet 5.5}{llm/claude-sonnet-5-5}{terms}
\philrow{Claude Opus 5.5}{llm/claude-opus-5-5}{terms}
\bottomrule
\end{tabular}
\end{table*}

\paragraph{Split and training.} We split the first part by topic group (the first three levels of the PhilPapers category tree), so that no area of philosophy appears in two splits, and remove training pairs that share a sentence with a development or test pair. The term theses are used for training only. We finetune the general dual head model on both training parts for three epochs with a smaller learning rate, and call the result the philosophy finetune. Finetuning on philosophy alone makes the model forget much of what it learned before. We therefore replay a sample of the general training data during finetuning, which keeps the model close to the general model on every general test set.

\paragraph{Evaluation.} We evaluate on one set of 140 test pairs for each part, about 20 for each relation. For the theses in NLI style these are pairs picked at random from the test split, whose topics the model has never seen, and a philosopher checked their labels by hand. Pairs whose label was wrong or ambiguous were left out, and none was reworded or relabelled. For the term theses we wrote the 140 pairs ourselves, and a philosopher checked them as well. None of these pairs occurs in the training data, but their terms do. On both sets we compare our model with current LLMs, which answer with a prompt that explains the seven relations and the doxastic reading in the same way as the generation prompts.

\paragraph{Results.} Even without finetuning, the general model does reasonably well on the theses in NLI style (Table~\ref{tab:phil}, top). It fails on the term theses, however (bottom), and hardly recognises equivalent names or positions that are each other's denial. The general data teaches the relations, but not what philosophical terms mean. After finetuning, the model is far better on both test sets and keeps its general performance.

On the theses in NLI style the philosophy finetune is close to the best LLMs and better than most. This has to be read with care, since these pairs were generated by gpt-6-luna and the model learned exactly its conventions and style. The term theses were written independently of the generator and are a stricter test. Here the philosophy finetune is better than gpt-6-luna, Claude Haiku and Claude Sonnet and close to gpt-6.1-terra, but clearly behind the strongest LLMs. It now separates positions that are each other's denial from positions that merely exclude each other. Its remaining errors are mostly synonyms that share no word, such as `haecceity' and `thisness', rival positions that some third view rejects, and names of related but different positions that it takes for synonyms.

%% file: conclusion.tex
\section{Conclusion}

We have shown that the seven-way task of natural logic can be learned from existing NLI data. The three-way annotations do not determine one relation, but they determine a set of relations, and an LLM can decide which member of the set holds. Together with manufactured and synthetic pairs this gives a training corpus for all seven relations. Cross-encoders trained on it answer in seven classes, come close to three-way models of the same size on three-way test sets and are better on benchmarks of logical inference.

The LLM labels are the main source of this gain. Once they are in place, the label sets add little. Building the primitives of natural logic into the model helps only where the labels leave the relation open, since with definite labels a finetuned encoder learns the primitives on its own. What matters is how pairs are treated on which the LLM and the human annotators disagree. Most of these disagreements come from the human annotators reading more into a pair than the sentences say, and a hand check found the LLM right far more often than the crowd. Since the three-way test sets are scored against the crowd, they penalise a model that follows the stricter reading. A model meant to reproduce crowd judgements should therefore be trained differently from one meant to recover the logical relation. Dropping the disputed pairs is a compromise between the two, and this is how the model we release is trained.

The application to philosophical theses shows that a finetuned cross-encoder can classify the relations between philosophical positions. General data teaches the relations but not what the technical terms of a field mean, and targeted data on these terms closes much of that gap. On theses whose relation turns on such terms, the model is competitive with current LLMs, though still behind the strongest ones.

%% file: limitations.tex
\section*{Limitations}

Our results have several limitations. The 748,103 LLM labels are not checked one by one, and our evidence for them comes from hand checks of samples. The three-way test sets are scored against the crowd, so they cannot show which of the two readings is right where they disagree. A large seven-way test set of natural pairs labelled by hand would settle this, and it is the most useful next step. The philosophy test sets are small, and the theses in NLI style were generated by the same LLM as their training data.

%% file: appendix.tex
\appendix

\section{The join table}
\label{app:join}

\begin{table}[H]
\centering
\small
\caption{The part of the join table with a unique result, $r \bowtie s$ (row $r$, column $s$). Empty cells allow several relations; chains through them are discarded.}
\label{tab:join}
\begin{tabular}{c|ccccccc}
$\bowtie$ & $\eqv$ & $\fwd$ & $\rev$ & $\nega$ & $\alt$ & $\cov$ & $\ind$ \\
\hline
$\eqv$ & $\eqv$ & $\fwd$ & $\rev$ & $\nega$ & $\alt$ & $\cov$ & $\ind$ \\
$\fwd$ & $\fwd$ & $\fwd$ & & $\alt$ & $\alt$ & & \\
$\rev$ & $\rev$ & & $\rev$ & $\cov$ & & $\cov$ & \\
$\nega$ & $\nega$ & $\cov$ & $\alt$ & $\eqv$ & $\rev$ & $\fwd$ & \\
$\alt$ & $\alt$ & & $\alt$ & $\fwd$ & & $\fwd$ & \\
$\cov$ & $\cov$ & $\cov$ & & $\rev$ & $\rev$ & & \\
$\ind$ & $\ind$ & & & & & & \\
\end{tabular}
\end{table}

\section{Generators}
\label{app:generators}

\paragraph{PAWS argument swaps.} A PAWS-Wiki non-paraphrase counts as an argument swap (Section~\ref{sec:setrelation}) if it has the same named entities in a different order, at most two other edits once the entities are masked, the swapped entities are linked by a predicate and not merely listed, and the predicate is not symmetric, such as `married' or `met'.

\paragraph{Generator tables.} Table~\ref{tab:edits} lists the edits of the modifier generator (Section~\ref{sec:modifiers}), Table~\ref{tab:negmaps} the relation of a negation distractor (Section~\ref{sec:distractors}) and Table~\ref{tab:synth} the families of the synthetic corpus (Section~\ref{sec:synth}).

\begin{table*}[t]
\centering
\small
\caption{Edits of the modifier generator and the relation $s \;\rho\; m(s)$ they induce, for $s$ = \emph{a man is sitting}. The relations of the determiners assume existential import.}
\label{tab:edits}
\begin{tabular}{l l c}
\toprule
edit & result & relation between original sentence and result \\
\midrule
\textit{a} $\to$ \textit{some}, \textit{at least one} & \emph{some man is sitting} & $\eqv$ \\
\textit{a} $\to$ \textit{every}, \textit{each}, \textit{exactly one} & \emph{every man is sitting} & $\rev$ \\
\textit{a} $\to$ \textit{no} & \emph{no man is sitting} & $\nega$ \\
\textit{a} $\to$ \textit{not every} & \emph{not every man is sitting} & $\cov$ \\
\textit{a} $\to$ \textit{all but one} & \emph{all but one man is sitting} & $\ind$ \\
insert an adjective or adverb & \emph{a tired man is sitting} & $\rev$ (upward), $\fwd$ (downward) \\
replace a noun by a hypernym & \emph{a person is sitting} & $\fwd$ (upward), $\rev$ (downward) \\
negate the verb with \textit{not} & \emph{a man is not sitting} & $\nega$ \\
negate the verb with \textit{never} & \emph{a man is never sitting} & $\alt$ \\
\bottomrule
\end{tabular}
\end{table*}

\begin{table}[H]
\centering
\small
\caption{Relation of a negated pair, given the relation $r$ of the natural pair $(A, B)$.}
\label{tab:negmaps}
\begin{tabular}{l ccccccc}
\toprule
$A \mathrel{r} B$ & $\eqv$ & $\fwd$ & $\rev$ & $\nega$ & $\alt$ & $\cov$ & $\ind$ \\
\midrule
$(\neg A, B)$ & $\nega$ & $\cov$ & $\alt$ & $\eqv$ & $\rev$ & $\fwd$ & $\ind$ \\
$(\neg A, \neg B)$ & $\eqv$ & $\rev$ & $\fwd$ & $\nega$ & $\cov$ & $\alt$ & $\ind$ \\
$(\neg B, \neg A)$ & $\eqv$ & $\fwd$ & $\rev$ & $\nega$ & $\alt$ & $\cov$ & $\ind$ \\
\bottomrule
\end{tabular}
\end{table}

\begin{table*}[t]
\centering
\small
\setlength{\tabcolsep}{3pt}
\caption{Families of the synthetic corpus, with an example of each family taken from the training split.}
\label{tab:synth}
\begin{tabular}{p{0.13\linewidth} p{0.28\linewidth} p{0.5\linewidth}}
\toprule
family & scene & example \\
\midrule
unique value & one value out of a finite set (birthplace, rank, time) & \emph{The postcard Priya received was mailed from Naples} $\alt$ \emph{The postcard Priya received was mailed from either Chennai or Mombasa} \\
existential & which items of a set are present (instruments played, pets adopted) & \emph{Dmitri adopted neither a cat nor a rabbit from the shelter} $\cov$ \emph{Dmitri adopted a mammal from the shelter} \\
count & a number & \emph{The committee received 5 or more applications} $\nega$ \emph{The committee received fewer than 5 applications} \\
quantifier & how many of $n$ individuals have a property & \emph{At most four of the seven players scored in the final} $\cov$ \emph{At least two of the seven players scored in the final} \\
comparative / order & an ordering of two or three people or objects & \emph{Neither Leo nor Keiko is as fast as Amara} $\fwd$ \emph{Amara is not slower than Leo} \\
match & the result of a game between two teams & \emph{Dunmore did not beat Fenwick} $\nega$ \emph{Fenwick lost to Dunmore} \\
compound & conjunctions, disjunctions and negations of sentences from two independent scenes & \emph{Carrow beat Ivybridge, and David missed more than one lecture} $\nega$ \emph{It is not true that both David missed more than one lecture and Carrow beat Ivybridge} \\
\bottomrule
\end{tabular}
\end{table*}

\section{Derivation of the losses}
\label{app:losses}

\paragraph{Gradient of the set loss.} With $p = \mathrm{softmax}(z)$ and $P(S) = \sum_{r \in S} p_r$, the gradient of the set loss \eqref{eq:setloss} with respect to the logits is
\begin{equation}
    \frac{\partial \ell^{\mathrm{set}}}{\partial z_r} = p_r - \mathbf{1}[r \in S] \, \frac{p_r}{P(S)} .
\end{equation}
For $r \notin S$ the gradient is $p_r > 0$, so gradient descent lowers $z_r$ and probability is pushed out of the relations outside the set. For $r \in S$ it is $p_r(1 - 1/P(S))$, so probability flows into the set in proportion to how much the model already prefers each member. The loss is therefore indifferent to how the probability is distributed within the set.

\paragraph{The decoder.} Treating the four primitives as independent, a signature $t \in \{0,1\}^4$ has the probability
\begin{equation}
    P_q(t) = \prod_{k =1}^4 q_k^{t_k} \, (1 - q_k)^{1 - t_k} .
\end{equation}
Let $\mathcal{T} = \{t_r : r \in \mathcal{R}\}$ be the seven valid signatures. The decoder scores each relation by the log-likelihood of its signature and applies a softmax,
\begin{equation}
  \begin{split}
    s_r &= \log P_q(t_r) \\
        &= \sum_{k=1}^4 t_{rk} \log q_k + (1- t_{rk}) \log (1 - q_k), \\
    p_r &= \frac{e^{s_r}}{\sum_{r' \in \mathcal{R}} e^{s_{r'}}} ,
  \end{split}
    \label{eq:prim-decoder}
\end{equation}
so that
\begin{equation}
    p_r = P_q(T = t_r \, | \, T \in \mathcal{T}) ,
    \label{eq:prim-tempered}
\end{equation}
the probability of $r$'s signature given that the signature is valid. Since $\log q_k - \log (1 - q_k) = u_k$, each term of $s_r$ is $t_{rk} u_k + \log (1 - q_k)$. The second part is the same for every relation and cancels in the softmax, which gives \eqref{eq:prim-linear}.

\paragraph{Gradient through the decoder.} For a label $y$,
\begin{equation}
  \begin{split}
    \frac{\partial (- \log p_y)}{\partial u_k}
    &= \sum_{r} (p_r - \mathbf{1}[r =y]) \, t_{rk} \\
    &= \pi_k - t_{yk},
    \qquad \pi_k = \sum_r p_r \, t_{rk} ,
  \end{split}
\end{equation}
where $\pi_k$ is the probability of primitive $k$ implied by the predicted relation distribution.

\paragraph{The relation loss in terms of the primitives.} By \eqref{eq:prim-tempered} the loss of a label $y$ is
\begin{multline}
  -\log p_y = \\
  \underbrace{\sum_{k=1}^{4} \Big( -t_{yk} \log q_k - (1 - t_{yk}) \log (1 - q_k) \Big)}_{\text{binary cross-entropy on the four bits}} \\
  + \log P_q(T \in \mathcal{T}) ,
  \label{eq:prim-ce}
\end{multline}
the binary cross-entropy of the four primitive outputs against the label's signature plus a term that renormalises over the seven valid signatures and so penalises impossible patterns. For a set $S$ the set probability is $P(S) = P_{q}(T \in S) / P_{q}(T \in \mathcal{T})$. For example, for $\{\eqv, \fwd\}$
\begin{equation}
  \begin{split}
    \ell^{\mathrm{set}}(\{\eqv, \fwd\})
    &= -\log q_{\pfwd{}} - \log (1- q_{\pexc{}}) \\
    &\; - \log (1 - q_{\pexh{}}) + \log P_{q}(T \in \mathcal{T}).
  \end{split}
    \label{eq:prim-set}
\end{equation}
The first three terms are the binary cross-entropy on the fixed bits only, and the last term renormalises over the valid signatures. The other sets give similar formulas. Without the renormalisation term these are exactly the primitive loss \eqref{eq:prim-loss}.

\section{All runs}
\label{app:results}

Tables~\ref{tab:app-dual} to~\ref{tab:app-bce} give every run of the three models with the full range of $\lambda$ and of the BCE model, under every label policy. Columns are as in Table~\ref{tab:res-arch}. Forced, and LLM, Set and $\mathrm{Set{+}LLM}_{0.3}$ under drop are averaged over three seeds and given with their standard deviation, all other runs are one seed.

\renewcommand\res{\ressd}

\newcommand\farrow[2]{#1 & \res{#2}{sick-test-acc} & \res{#2}{sick7-far-errors} & \res{#2}{far-errors} \\}
\newcommand\appheader{%
 & \multicolumn{3}{c|}{SICK-7 F1} & \multicolumn{3}{c|}{set accuracy} & \multicolumn{3}{c|}{three-way accuracy} & EQ & \\
treatment & all & NEG & ALT & FraCaS & MED & SICCK & MNLI-mm & ANLI & LingNLI & share & ECE \\}
\newcommand\appblock[2]{%
\midrule
\multicolumn{12}{l}{\emph{#2}} \\
\resrow{LLM}{#1/llm/#2}
\resrow{Set}{#1/set0/#2}
\resrow{$\mathrm{Set{+}LLM}_{0.1}$}{#1/set0.1/#2}
\resrow{$\mathrm{Set{+}LLM}_{0.3}$}{#1/set0.3/#2}
\resrow{$\mathrm{Set{+}LLM}_1$}{#1/set1/#2}
\resrow{$\mathrm{Set{+}LLM}_3$}{#1/set3/#2}}
\newcommand\apptable[3]{%
\begin{table*}[t]
\centering
\caption{All runs of the #2 (in \%).}
\label{#3}
\scriptsize
\setlength{\tabcolsep}{2pt}
\begin{tabular}{l|rrr|rrr|rrr|rr}
\toprule
\multicolumn{12}{c}{\textbf{The #2 under every label treatment and policy}} \\
\midrule
\appheader
\midrule
\resrow{Forced}{#1/forced}
\appblock{#1}{replace}
\appblock{#1}{crowd}
\appblock{#1}{drop}
\bottomrule
\end{tabular}
\end{table*}}

\apptable{dual-head}{dual head}{tab:app-dual}
\apptable{single-head-linear}{linear single head}{tab:app-single}
\apptable{primitive-only}{primitive-only model}{tab:app-prim}

\begin{table*}[t]
\centering
\caption{All runs of the primitive-only (BCE) model (in \%). It has no $\lambda$, so Set is its only set treatment.}
\label{tab:app-bce}
\scriptsize
\setlength{\tabcolsep}{2pt}
\begin{tabular}{l|rrr|rrr|rrr|rr}
\toprule
\multicolumn{12}{c}{\textbf{The primitive-only (BCE) model under every label treatment and policy}} \\
\midrule
\appheader
\midrule
\resrow{Forced}{primitive-only-bce/forced}
\midrule
\multicolumn{12}{l}{\emph{replace}} \\
\resrow{LLM}{primitive-only-bce/llm/replace}
\resrow{Set}{primitive-only-bce/set/replace}
\midrule
\multicolumn{12}{l}{\emph{crowd}} \\
\resrow{LLM}{primitive-only-bce/llm/crowd}
\resrow{Set}{primitive-only-bce/set/crowd}
\midrule
\multicolumn{12}{l}{\emph{drop}} \\
\resrow{LLM}{primitive-only-bce/llm/drop}
\resrow{Set}{primitive-only-bce/set/drop}
\bottomrule
\end{tabular}
\end{table*}

\begin{table}[t]
\centering
\caption{Accuracy on SICK-7 and the share of errors that are two or more primitives away from the label, on SICK-7 and on all test pairs of our corpus where the crowd and the LLM agree (in \%, three seeds, drop policy).}
\label{tab:app-far}
\scriptsize
\setlength{\tabcolsep}{3pt}
\begin{tabular}{l|r|rr}
\toprule
\multicolumn{4}{c}{\textbf{How far the errors are from the label}} \\
\midrule
 & SICK-7 & \multicolumn{2}{c}{far errors} \\
model & accuracy & SICK-7 & our test \\
\midrule
\multicolumn{4}{l}{\emph{Forced}} \\
\farrow{dual head}{dual-head/forced}
\farrow{single head (linear)}{single-head-linear/forced}
\farrow{primitive-only}{primitive-only/forced}
\farrow{primitive-only (BCE)}{primitive-only-bce/forced}
\midrule
\multicolumn{4}{l}{\emph{LLM}} \\
\farrow{dual head}{dual-head/llm/drop}
\farrow{single head (linear)}{single-head-linear/llm/drop}
\farrow{primitive-only}{primitive-only/llm/drop}
\farrow{primitive-only (BCE)}{primitive-only-bce/llm/drop}
\midrule
\multicolumn{4}{l}{\emph{$\mathrm{Set{+}LLM}_{0.3}$}} \\
\farrow{dual head}{dual-head/set0.3/drop}
\farrow{single head (linear)}{single-head-linear/set0.3/drop}
\farrow{primitive-only}{primitive-only/set0.3/drop}
\farrow{primitive-only (BCE)}{primitive-only-bce/set/drop}
\bottomrule
\end{tabular}
\end{table}